\RequirePackage{fix-cm}
\documentclass{article}
\PassOptionsToPackage{numbers,sort&compress}{natbib}
\usepackage{iclr2027_conference,times}

\newif\ifshowreview
\showreviewfalse
\newif\ifshowrebuttal

\usepackage{amsmath,amsfonts,bm,xcolor,xspace}

\newcommand{\review}[1]{\ifshowreview{\color{magenta}#1}\else#1\fi}
\newcommand{\opusreview}[1]{\ifshowreview{\color{darkpurple}#1}\else#1\fi}

\definecolor{workedquestionframe}{HTML}{3F4A52}
\definecolor{workedquestionbody}{HTML}{FAFCFD}
\definecolor{workedquestiontitle}{HTML}{151515}
\definecolor{workedquestiontitletext}{HTML}{FFFFFF}

\newsavebox{\workedquestioncontent}
\newlength{\workedquestionpadding}
\newlength{\workedquestionrule}
\newlength{\workedquestioninnerwidth}
\newlength{\workedquestionheaderheight}
\newenvironment{workedquestion}[1]{%
  \par\noindent
  \def\workedquestioncurrenttitle{#1}%
  \setlength{\workedquestioninnerwidth}{%
    \dimexpr\linewidth-2\workedquestionpadding-2\workedquestionrule\relax}%
  \begin{lrbox}{\workedquestioncontent}%
  \begin{minipage}{\workedquestioninnerwidth}%
  \vspace*{\workedquestionheaderheight}
}{%
  \end{minipage}%
  \end{lrbox}%
  \noindent\begin{tikzpicture}[baseline=(workedquestionpanel.north)]
    \node[
      anchor=north west,
      inner sep=\workedquestionpadding,
      outer sep=0pt,
      rounded corners=4pt,
      draw=none,
      fill=workedquestionbody
    ] (workedquestionpanel) at (0,0) {\usebox{\workedquestioncontent}};
    \begin{scope}[on background layer]
      \fill[black!6,rounded corners=4pt]
        ([xshift=1.1pt,yshift=-1.1pt]workedquestionpanel.south west)
        rectangle
        ([xshift=1.1pt,yshift=-1.1pt]workedquestionpanel.north east);
    \end{scope}
    \begin{scope}
      \clip[rounded corners=4pt]
        (workedquestionpanel.south west) rectangle
        (workedquestionpanel.north east);
      \fill[workedquestiontitle]
        (workedquestionpanel.north west) rectangle
        ([yshift=-\workedquestionheaderheight]workedquestionpanel.north east);
    \end{scope}
    \draw[
      workedquestionframe!35,
      line width=0.4pt
    ] ([yshift=-\workedquestionheaderheight]workedquestionpanel.north west) --
      ([yshift=-\workedquestionheaderheight]workedquestionpanel.north east);
    \node[
      anchor=west,
      inner sep=0pt,
      outer sep=0pt,
      text=workedquestiontitletext,
      font=\bfseries\normalsize
    ] at ([xshift=\workedquestionpadding,
           yshift=-0.5\workedquestionheaderheight]
          workedquestionpanel.north west) {\workedquestioncurrenttitle};
    \draw[
      workedquestionframe,
      line width=\workedquestionrule,
      rounded corners=4pt
    ] (workedquestionpanel.south west) rectangle
      (workedquestionpanel.north east);
  \end{tikzpicture}%
  \par
}

\newsavebox{\resultcardcontent}
\newlength{\resultcardpadding}
\newlength{\resultcardrule}
\newlength{\resultcardinnerwidth}
\newlength{\resultcardheaderheight}
\definecolor{solcolor}{HTML}{0B8F71}
\definecolor{terracolor}{HTML}{27A887}
\definecolor{lunacolor}{HTML}{63BFA7}

\definecolor{opuscolor}{HTML}{D97757}
\definecolor{deepseekcolor}{HTML}{4D6BFE}
\definecolor{geminicolor}{HTML}{4285F4}
\definecolor{qwencolor}{HTML}{615CED}

\newcommand{\modelname}[1]{\mbox{#1}\xspace}
\newcommand{\modelreasoning}[2]{%
  \mbox{#1\,\textcolor{black!65}{(#2)}}\xspace}

\newcommand{\solmodelfull}{%
  \textcolor{black}{GPT-}\textcolor{solcolor}{5.6 Sol}}

\newcommand{\lunamodelfull}{%
  \textcolor{black}{GPT-}\textcolor{lunacolor}{5.6 Luna}}

\newcommand{\deepseekmodelfull}{%
  \textcolor{black}{DeepSeek }\textcolor{deepseekcolor}{V4 Flash}}

\newcommand{\solmodel}{\textcolor{solcolor}{Sol}}

\newcommand{\lunamodel}{\textcolor{lunacolor}{Luna}}
\newcommand{\opusmodel}{\textcolor{opuscolor}{Opus 5}}
\newcommand{\deepseekmodel}{%
  \textcolor{black}{DS-}\textcolor{deepseekcolor}{V4-Flash}}
\newcommand{\geminimodel}{%
  \textcolor{black}{Gemini }\textcolor{geminicolor}{3.7 Flash}}

\newcommand{\evalhead}[2]{{\scriptsize\begin{tabular}[b]{@{}r@{}}#1\\#2\end{tabular}}}
\newcommand{\solshort}{\evalhead{\textcolor{solcolor}{Sol}}{\textcolor{black!65}{(high)}}}
\newcommand{\opusshort}{\evalhead{\textcolor{opuscolor}{Opus}}{\textcolor{opuscolor}{5}}}
\newcommand{\geminishort}{\evalhead{Gemini}{\textcolor{geminicolor}{3.7 Flash}}}
\newcommand{\gemmatwelveshort}{\evalhead{Gemma}{\textcolor{geminicolor}{4-12B}}}
\newcommand{\gemmathirtyoneshort}{\evalhead{Gemma}{\textcolor{geminicolor}{4-31B}}}
\newcommand{\qwenshort}{\evalhead{Qwen}{\textcolor{qwencolor}{3.8-27B}}}

\newcommand{\sol}{\modelname{\solmodel}}

\newcommand{\solmed}{\modelreasoning{\solmodel}{medium}}
\newcommand{\solhigh}{\modelreasoning{\solmodel}{high}}

\newcommand{\solmax}{\modelreasoning{\solmodel}{max}}

\newcommand{\lunafull}{\modelname{\lunamodelfull}}

\newcommand{\luna}{\modelname{\lunamodel}}

\newcommand{\terrasixonemodelfull}{%
  \textcolor{black}{GPT-}\textcolor{terracolor}{6.1 Terra}}
\newcommand{\terrasixonefull}{\modelname{\terrasixonemodelfull}}
\newcommand{\terrasixone}{\modelname{\textcolor{terracolor}{Terra}}}

\newcommand{\opusfivefivemodelfull}{%
  \textcolor{black}{Claude }\textcolor{opuscolor}{Opus 5.5}}
\newcommand{\opusfivefivefull}{\modelname{\opusfivefivemodelfull}}

\newcommand{\opus}{\modelname{\opusmodel}}

\newcommand{\deepseekfull}{\modelname{\deepseekmodelfull}}

\newcommand{\deepseek}{\modelname{\deepseekmodel}}

\newcommand{\geminiflash}{\modelname{\geminimodel}}

\newcommand{\gemmatwelve}{%
  \modelname{\textcolor{black}{Gemma }\textcolor{geminicolor}{4 12B}}}
\newcommand{\gemmathirtyone}{%
  \modelname{\textcolor{black}{Gemma }\textcolor{geminicolor}{4 31B}}}
\newcommand{\qwentwentyseven}{%
  \modelname{\textcolor{black}{Qwen }\textcolor{qwencolor}{3.8 27B}}}

\def\eqref#1{equation~\ref{#1}}

\def\1{\bm{1}}

\DeclareMathAlphabet{\mathsfit}{\encodingdefault}{\sfdefault}{m}{sl}
\SetMathAlphabet{\mathsfit}{bold}{\encodingdefault}{\sfdefault}{bx}{n}

\usepackage[nosfdefault,scale=.95,semibold]{sourcesanspro}
\usepackage{amsmath,amssymb}
\usepackage{booktabs}
\usepackage{tabularx}
\usepackage{graphicx}
\usepackage{multirow}
\usepackage{float}
\usepackage{subcaption}
\usepackage[dvipsnames]{xcolor}
\usepackage{microtype}
\usepackage{tikz}
\usetikzlibrary{arrows.meta,positioning,fit,calc,backgrounds}
\definecolor{figink}{HTML}{20262B}
\definecolor{figmuted}{HTML}{687178}
\definecolor{figline}{HTML}{D5D9DC}
\definecolor{figpaper}{HTML}{FCFCFB}
\definecolor{forwardink}{HTML}{985C48}
\definecolor{inverseink}{HTML}{4F6D78}
\definecolor{passgreen}{HTML}{2FA84F}
\definecolor{questionink}{HTML}{7D8FA0}
\providecommand{\invstepw}{21}
\newcommand{\inversesteps}[5]{%
\begin{tikzpicture}[x=1mm,y=-1mm,line cap=round,line join=round,
  font=\sffamily\fontsize{7.2}{8.6}\selectfont,text=figink,
  body/.style={font=\sffamily\fontsize{7}{8.3}\selectfont,inner sep=0pt,anchor=north west,align=left},
  steplab/.style={font=\sffamily\fontsize{5.6}{6.6}\selectfont,inner sep=0pt,text=figmuted,anchor=north,align=center,text width=\invstepw mm,execute at begin node={\hyphenpenalty=10000}},
  sarrow/.style={-{Latex[length=1.3mm,width=1.05mm]},line width=.6pt,draw=figmuted}]
\node[anchor=north west,inner sep=0pt,text=questionink,font=\sffamily\itshape\fontsize{6}{7.2}\selectfont,text width=132mm,align=left] (q) at (3,2.2) {``#2''};
\foreach \f/\lab [count=\n] in {#3}{
  \pgfmathsetmacro{\xx}{3+(\n-1)*(\invstepw+3)}
  \node[inner sep=0pt,anchor=north west] (img\n) at ([yshift=-1.8mm]q.south -| \xx,0) {\includegraphics[width=\invstepw mm]{#1/\f.png}};
  \node[steplab] (lab\n) at ([yshift=-1.3mm]img\n.south) {\lab};
  \ifnum\n>1 \pgfmathtruncatemacro{\prev}{\n-1}\draw[sarrow] ([xshift=.4mm]img\prev.east) -- ([xshift=-.4mm]img\n.west);\fi
  \xdef\lastn{\n}}
\node[body,anchor=north west] (fw) at ([xshift=3.2mm,yshift=-.5mm]img\lastn.north east) {\textcolor{forwardink}{\textbf{Forward:}}\\#4};
\node[body,anchor=north west] (eq) at ([yshift=-1.6mm]fw.south west) {\hspace*{3.2mm}\textcolor{passgreen}{\boldmath$=$\,\checkmark}};
\node[body,anchor=north west] at ([yshift=-1.6mm]eq.south west) {\textcolor{inverseink}{\textbf{Inverse:}}\\#5};
\begin{scope}[on background layer]
\path (current bounding box.south) coordinate (bb);
\draw[draw=figline,fill=figpaper,line width=.5pt,rounded corners=.35pt]
  (.3,.3) rectangle ([yshift=-1.8mm]bb -| 139.2,0);
\end{scope}
\end{tikzpicture}}

\definecolor{mydarkblue}{rgb}{0,0.53,0.96}
\usepackage[
  breaklinks,
  colorlinks=true,
  citecolor=mydarkblue,
  linkcolor=red,
  urlcolor=mydarkblue
]{hyperref}
\AtBeginDocument{\addtocontents{toc}{\protect\setcounter{tocdepth}{-1}}}
\usepackage[nameinlink]{cleveref}
\setcitestyle{numbers,square,comma,sort&compress}

\crefname{figure}{Fig.}{Figs.}
\Crefname{figure}{Fig.}{Figs.}
\crefname{table}{Tab.}{Tabs.}
\Crefname{table}{Tab.}{Tabs.}
\crefname{section}{Sec.}{Secs.}
\Crefname{section}{Sec.}{Secs.}
\crefname{subsection}{Sec.}{Secs.}
\Crefname{subsection}{Sec.}{Secs.}
\crefname{subsubsection}{Sec.}{Secs.}
\Crefname{subsubsection}{Sec.}{Secs.}
\crefname{equation}{Eq.}{Eqs.}
\Crefname{equation}{Equation}{Equations}
\crefname{appendix}{App.}{Apps.}
\Crefname{appendix}{App.}{Apps.}

\definecolor{agentblue}{HTML}{2563EB}
\definecolor{verifygreen}{HTML}{16803A}
\definecolor{failred}{HTML}{B42318}
\definecolor{stategray}{HTML}{475467}
\definecolor{softblue}{HTML}{EFF6FF}
\definecolor{softgreen}{HTML}{ECFDF3}
\definecolor{softred}{HTML}{FEF3F2}
\definecolor{softgray}{HTML}{F2F4F7}
\definecolor{isolationorange}{HTML}{B54708}
\definecolor{softorange}{HTML}{FFF6ED}
\definecolor{darkpurple}{HTML}{5B2A86}
\definecolor{rebuttalorange}{HTML}{E8590C}

\newcommand\JPedit[2]{#1}

\newcommand{\increase}[1]{\textcolor{ForestGreen}{\ensuremath{+#1}}}
\newcommand{\decrease}[1]{\textcolor{red}{\ensuremath{-#1}}}

\newcommand{\method}{\textsc{PixelProof}}

\title{\method: Visual Question Generation through Forward–Inverse Agreement}

\author{
Mohammad Reza Taesiri,
Brandon Collins$^{1}$,
Logan Bolton$^{2}$,
JP Lewis$^{3}$,
Anh Totti Nguyen$^{1}$ \\
$^{1}$Auburn University \quad
$^{2}$New York University \quad
$^{3}$Victoria University of Wellington
}

\iclrfinalcopy

\begin{document}
\raggedbottom
\setlength{\textfloatsep}{12pt plus 2pt minus 2pt}
\maketitle
\lhead{Preprint}

\begin{abstract}
From pre-training on human-written tokens to reinforcement learning on verifiable rewards (RLVR), obtaining cheaply verifiable data is the fuel for current large language models.
RLVR often works in mathematics and similar domains because the labels are verifiable by construction and establish a strong self-supervision loop that bootstraps model capabilities.
Constructing this loop outside math domains, especially in vision, is an interesting open challenge.
We introduce \method{}, a method that takes human-input prompts and automatically synthesizes novel visual-question images via Python where labels are verifiable by the generation loop itself (without human supervision).
That is, \method{} parameterizes a set of questions by 3 Python programs: (1) a Forward program that translates scene specifications into an expected answer; (2) a Renderer that renders an image from a specification; and (3) an Inverse program that progressively transforms the input image using image processing tools to derive its own verification answer independently.
Comparing the answers between the Forward (what is designed) vs. Inverse programs (what is observed) self-supervises the generation.
Generation can be steered toward (a) a human-defined topic, e.g., music; (b) where in the image the answer's evidence lies; and (c) harder questions. 
As an initial demonstration of \method{}, five coding agents working across nine visual reasoning directions produced over 2,400 verified question worlds (over 850,000 image--question pairs). Fine-tuning three open-weight models on the newly generated questions improves their performance on held-out questions by an average of \increase{10.7} points, and by \increase{1.3} points on average across 15 external benchmarks.
\method{} is a promising paradigm for automatically synthesizing visual questions for evaluating and training vision--language models.
Code and data are at: {\small \url{https://loganbolton.github.io/PixelProof/}}
\end{abstract}

\section{Introduction}
Decades of machine learning research point to the same lesson: data quality matters \citep{sutskever2024neurips,sutton2019bitter}.
The key question is how to acquire high-quality, \textbf{verifiable} ground-truth labels cheaply, which are valuable to both \emph{evaluation} and \emph{training} \citep{guo2025deepseek}.
That is, a closed data-generation loop has been useful for synthesizing environments and training better agents \citep{wang2019poet,wang2020enhancedpoet}, automatically discovering weaknesses in models \citep{lu2025acd,autobencher2025}, and 
self-playing and training models without relying on human-curated datasets \citep{zhao2025absolutezero,he2025visplay,guo2025deepseek}.



Code generation and mathematics are easier domains to verify with predefined tests, but ensuring the validity of data in \emph{images} is significantly more challenging. 
One approach for automated verification is to use vision--language models (VLMs) to judge whether
a question has a clear answer \citep{chen2024mllmjudge,li2024vlrewardbench}. VLMs can be useful for filtering image--text data \citep{mlm-filter}, but are known to have issues in their perception \citep{rahmanzadehgervi2025blind} and visual reasoning \citep{hu2025mmrb2}, as well as biases in their answers \citep{vo2026biased,zou2026judgewithoutseeing}.

\begin{figure*}[t]
\centering
\input{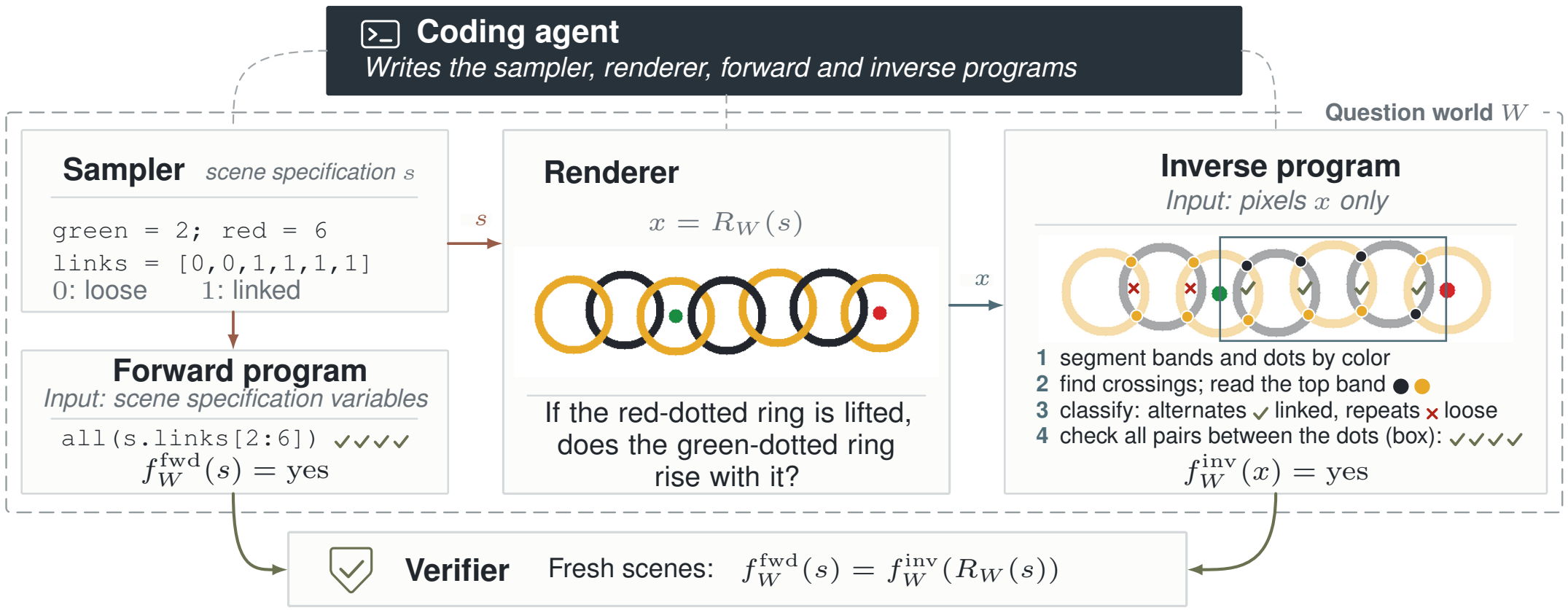}
\caption{\method{} generates visual questions together with programs
that test whether their answers can be recovered from the images. Here, the
question asks whether lifting the red-marked ring also lifts the green-marked
ring. The forward program answers from the specified ring connections; the
inverse program reconstructs them from the image alone, shown here with
its own detected crossings and junctions. Both programs correctly answer ``yes''.
}
\label{fig:teaser}
\end{figure*}

We introduce \method{}, an automated visual data creation framework that directly integrates answer verification into the generation of visual questions, without relying on a VLM judge. For each question, a coding agent writes code that generates synthetic images, a \emph{forward} program that computes each answer from the parameters used to draw the image, and an \emph{inverse} program that must derive the final answer using simple image processing techniques (\Cref{fig:teaser}).
The key idea is to enforce a consistency constraint such that, given the scene specification, the image renderer program has to generate an image from which the inverse program can derive the correct answer. Our main findings are:

\begin{enumerate}

\item The inverse program helps agents find and fix errors: for
  29\% of the questions that ended up in the collection, the agent
  had fixed its code after the inverse program failed, nearly half by changing
  how images were drawn or sampled (\cref{sec:inverse-results}).

\item The generation process can be steered using different signals, including the topic of the question, spatial constraints on where the information needed to answer it lies in the image (\cref{sec:support-steering-results}), and model-evaluation feedback used as a proxy for difficulty (\cref{sec:model-feedback-results}).


\item Fine-tuning VLMs on nine types of \method{} generated questions and images improves their accuracy, specifically on:
(a) the test set by a relative gain of 17.5\%; 
(b) held-out types of questions by 14.0\%; and
(c) harder questions built from the mistakes of frontier VLMs by 17.3\% (\cref{sec:downstream-adaptation-results}).

\item Similarly, after fine-tuning on \method{} data, VLM accuracy improves by 6.6\% on average on known visual puzzles and perception benchmarks (e.g., VLMsAreBiased), while results are mixed on real-world images, documents, and 3D renders (e.g., DocVQA).
(\cref{sec:downstream-adaptation-results}).

\end{enumerate}

\section{Related Work}
\label{sec:related}

\paragraph{Visual question generation and validation.}
Visual question generation creates questions and answers about images for evaluation or training. Procedural approaches render images with programs and compute answers from the information used to create them: CLEVR and Super-CLEVR generate questions about synthetic scenes \citep{clevr2017,li2023superclevr}, and DynaMath and AlgoPuzzleVQA generate mathematical problems and puzzles \citep{dynamath2025,ghosal2025algopuzzlevqa}. Other methods take answers from known image operations, such as recorded tile permutations in Jigsaw-R1 \citep{wang2025jigsawr1} or executable image transformations in EVE \citep{heng2026eve}. These approaches produce many labeled examples without annotating each one. Closest to our setting, Multimodal Self-Instruct and CoSyn have language models write code that renders charts, diagrams, and abstract images, and then have a language model write each answer by reading that code \citep{zhang2024mmselfinstruct,yang2025cosyn}.

Model-based approaches generate questions about existing images, or images
together with questions, and validate them in several ways. SynthRL filters
rewritten questions by comparing model responses with the original answers
\citep{wu2025synthrl}. VisPlay and MM-Zero obtain answers by solver consensus
\citep{he2025visplay,mmzero2026}, and VisionFoundry uses a VLM to check whether
generated images support the intended answers \citep{visionfoundry2026}. PROVE
generates programs that query scene graphs derived from detailed captions, plus
model-based visual checks \citep{prabhu2025prove}. \method{} instead requires that the answer recovered by the inverse program matches the forward program's answer across many instances of the question. 

\paragraph{Visual programming.}
Visual programming uses executable programs to perform tasks involving images
or videos. These programs combine perceptual operations, such as locating
objects or estimating depth, with computations such as counting, comparison,
and logical reasoning. NS-VQA separates learned scene parsing from symbolic
reasoning \citep{yi2018nsvqa}. Later approaches use language models to generate
the programs: VISPROG addresses question answering, object tagging, and image
editing \citep{gupta2023visprog}; ViperGPT supports visual grounding, question
answering, and video reasoning \citep{suris2023vipergpt}; and CodeVQA composes
visual operations for questions involving one or more images
\citep{subramanian2023codevqa}.

Beyond generating a program for an individual query, VADAR constructs reusable
visual functions \citep{marsili2025vadar}, and ViUniT tests programs
on generated images to support selection and repair
\citep{panagopoulou2025viunit}. \method{} uses visual programming to validate each
generated question: its inverse program must answer many instances of
that question, and its outputs are checked against the forward program's answers
before the question passes verification.

\section{Method}
\label{sec:method}

In \method{}, a coding agent writes code that generates visual questions
with their answers, and a second program that must recover each answer from the
image alone. A question is kept only if the two agree, and the outcome of each
attempt guides the code for the next generation.

\subsection{Question worlds and verification}
\label{sec:worlds}

The code an agent writes is organized as a question \emph{world}. Each world contains a visual question (such as whether or not two links in a chain are connected like in \cref{fig:teaser}) together with the code that generates and checks many instances of that question. The question
stays the same across instances, while the elements in the image, their attributes, and their arrangement vary, so that each instance is unique.

A world $W$ generates each instance in two steps:
(1) a sampler outputs a \emph{scene specification} $s$, which contains variables describing objects in the image and their relationships, and
(2) a renderer program which draws the image from those variables, $x=R_W(s)$. The renderer takes the scene specification and builds the image one element at a time, using Python drawing tools such as Pillow \citep{clark2026pillow}. 

Two different programs are used to generate the answer to a given question about a scene. The \emph{forward program} ($f_W^{\mathrm{fwd}}$) computes the answer using the scene specification, and
the \emph{inverse program} ($f_W^{\mathrm{inv}}$) computes the answer using only the rendered image.


For example, in the ring world in \cref{fig:teaser}, the forward program reads the textual scene specification to output the final answer. The inverse program works in the opposite direction. It receives only the image and produces its answer through a sequence of simple, deterministic image-processing steps, such as selecting pixels by color and grouping them into connected regions (\cref{app:inverse-anatomy}). It does not access the scene specification or import the sampler, renderer, or forward program.

The verifier is a fixed program that renders new scenes from fixed seeds and compares the forward and inverse answers. 
Scenes near a decision threshold can become
unreadable after antialiasing. For example, if the question asks whether two
circles overlap, circles that barely touch and circles that barely overlap can
look the same in the image. As an additional quality check, the agent may declare a deterministic
\emph{ambiguity rule} that flags such scenes so that the verifier
excludes them from the comparison (\cref{app:inverse-worked-pipelines}).

For every remaining tested scene, it requires
\(f_W^{\mathrm{fwd}}(s)=f_W^{\mathrm{inv}}\!\left(R_W(s)\right)\), i.e., the expected answers can be recovered from the rendered images.

\begin{figure*}[t]
\centering
\input{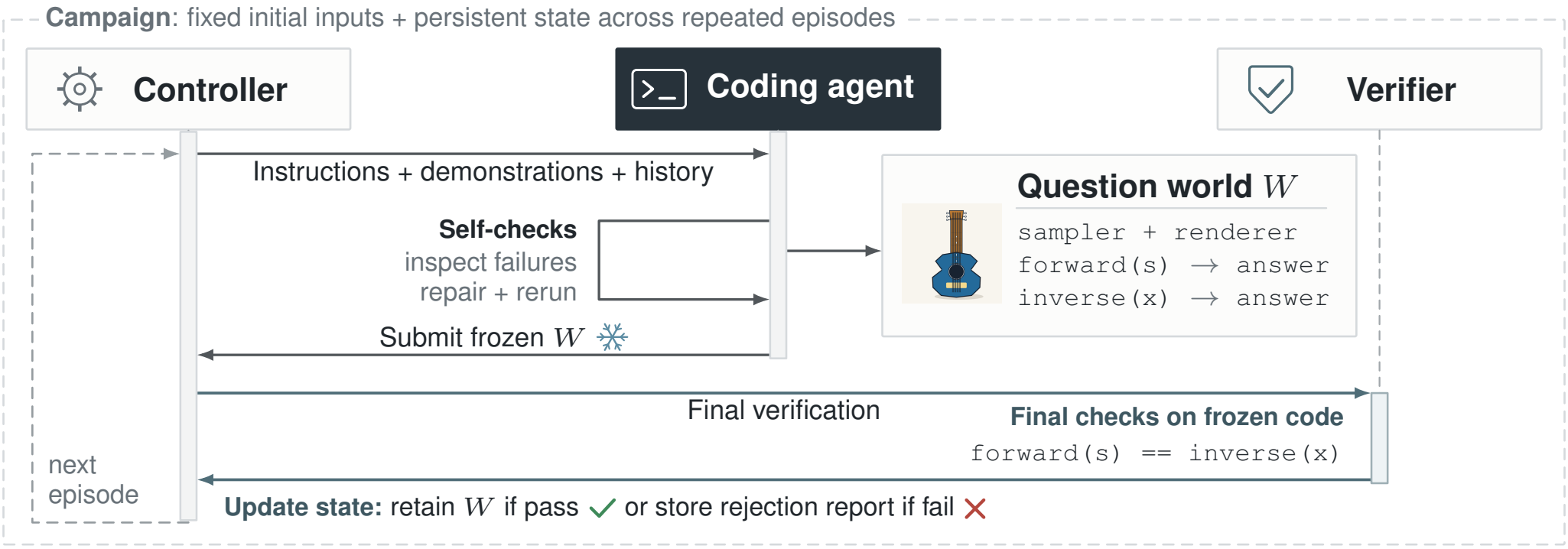}
\caption{Sequence diagram of the generation loop in \method{}.
A coding agent receives generation instructions, code for previously accepted
worlds, and verification reports from earlier attempts. It then writes a new world
and tests its forward and inverse programs, repairing failures while time remains. After submission,
the verifier reruns the same checks on the frozen code in a clean container (\cref{app:self-checks,app:held-out-verification}) and compares the two
programs' answers. The controller keeps accepted worlds and passes their code,
or the failure report, to the next episode.}
\label{fig:loop}
\end{figure*}

\subsection{The agent-driven generation loop}
\label{sec:loop}

\method{} grows the collection through repeated attempts by fresh coding
agents (\cref{fig:loop}). At the start of each attempt, the agent receives 
(a) the generation instructions; 
(b) three implementation demonstrations; 
(c) a time budget of 20 minutes, and 
(d) information from earlier attempts in the same campaign. 
This information consists of the code of previously accepted worlds and,
when available, the most recent rejected submission with its verification
report. The agent then tries to build one new question world.

While developing the world, the agent can run \emph{self-checks} and repair any failures it finds. These checks cover execution, reproducibility,
and agreement between the forward and inverse programs, and can be rerun as
often as time allows. To submit the world for verification, the agent must pass
the checks and finalize its code before the session ends
(\cref{app:shared-code-examples,app:self-checks}).

After submission, the verifier runs the final checks on the frozen submission in a clean container. 
A world is accepted, that is, added to the collection, only if it passes these checks and is not a direct copy of an earlier world (\cref{app:retention}). We call one agent session followed by this verification an \emph{episode} and a sequence of episodes with the same initial inputs a \emph{campaign}.

\subsection{Models and Agent Configurations}
\label{sec:measurements}

We use five coding-agent configurations with \method{}: \solmodelfull\ (\textit{high effort}),
\solmodelfull\  (\textit{max effort}), \lunafull, \opus, and \deepseekfull. Sol and Luna run through Codex,
\opus{} through Claude Code, and \deepseek{} through OpenCode. Additional model details are reported in
\cref{tab:agent-configuration-versions}.

\begin{figure}[t]
\centering

\setlength{\workedquestionpadding}{2pt}
\setlength{\workedquestionheaderheight}{17pt}

\begin{workedquestion}{Generated visual questions from \method{}}

\newcommand{\gallerysample}[5]{%
  \begin{minipage}[t]{#1\linewidth}
    \vspace{0pt}%
    \centering
    \setlength{\parskip}{0pt}%
    \includegraphics[width=\linewidth]{#2}\par
    \vspace{0.5pt}%
    {\fontsize{7.5}{9}\selectfont
      (#3) #4\par
      #5\par
    }%
  \end{minipage}%
}

%
%
\newcommand{\gallerysamplefirstrow}[5]{%
  \begin{minipage}[t]{#1\linewidth}
    \vspace{0pt}%
    \centering
    \setlength{\parskip}{0pt}%

    \begin{minipage}[c][34mm][c]{\linewidth}
      \centering
      \includegraphics[
        width=\linewidth,
        height=33mm,
        keepaspectratio
      ]{#2}%
    \end{minipage}%

    \par\vspace{0.5pt}%

    {\fontsize{7.5}{9}\selectfont
      (#3) #4\par
      #5\par
    }%
  \end{minipage}%
}

\hfill
\gallerysamplefirstrow{0.18}%
{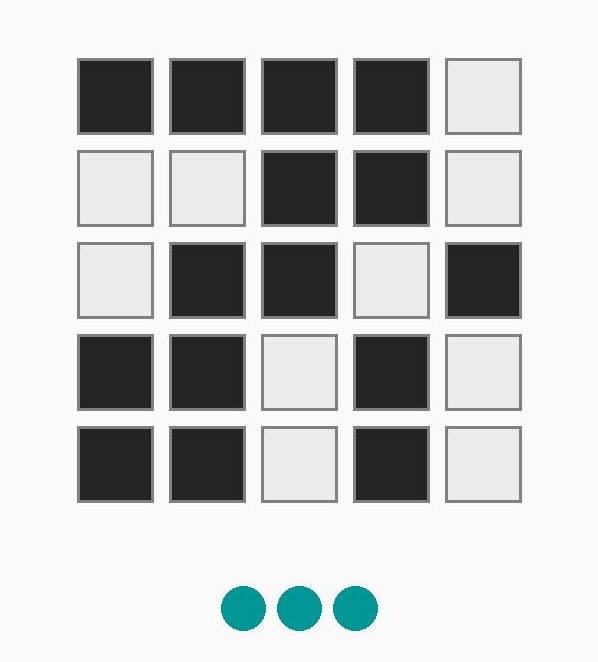}%
{a}%
{A cell turns dark only if exactly two of its neighbors are dark. Is the dark-cell count odd after the shown number of rounds?}%
{}%
\hfill%
\gallerysamplefirstrow{0.25}%
{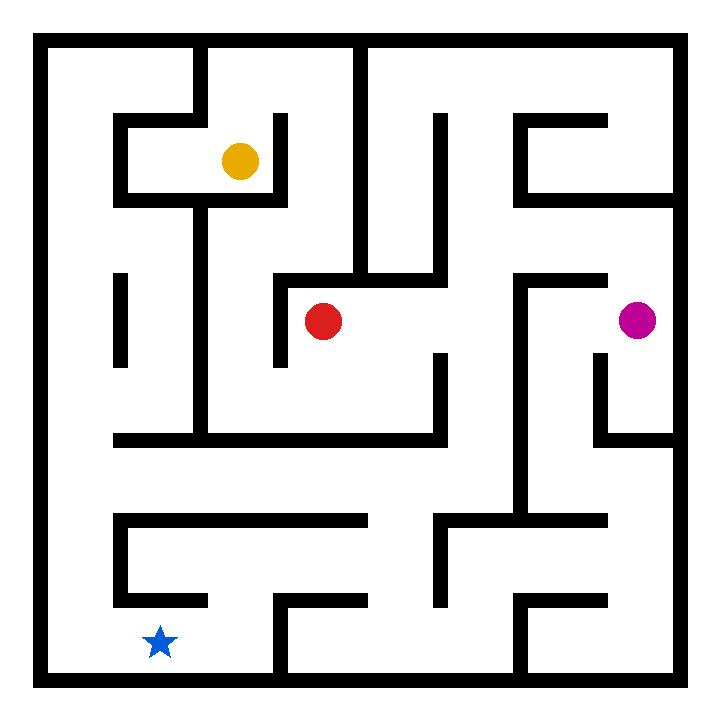}%
{b}%
{Which circle can walk to the star and back without repeating any part of its path?}%
{}%
\hfill
\gallerysamplefirstrow{0.231}%
{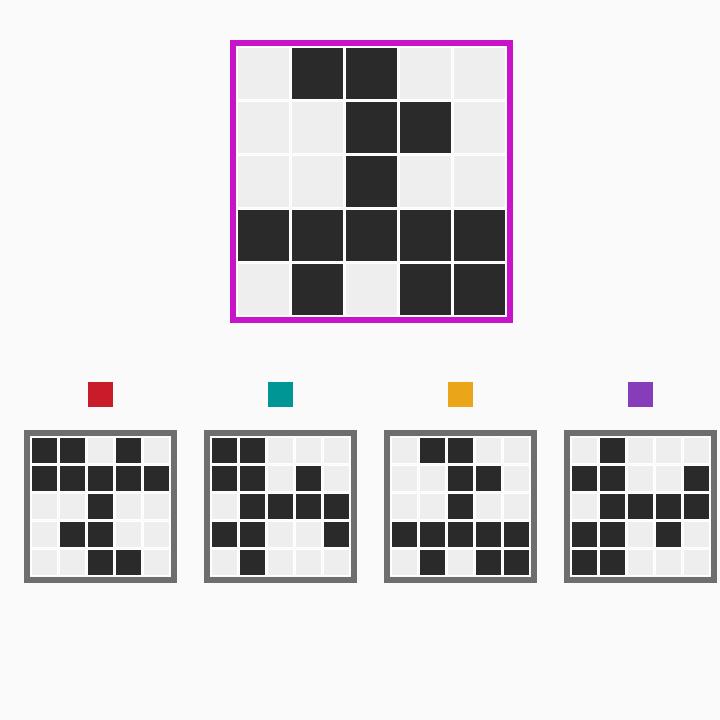}%
{c}%
{Which shape results from rotating the upper shape 90 degrees clockwise and reflecting horizontally?}%
{}%
\hfill%
\gallerysamplefirstrow{0.200}%
{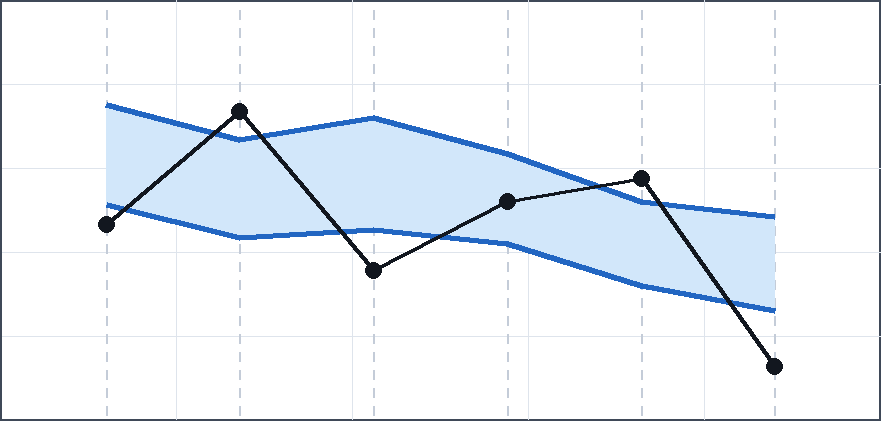}%
{d}%
{How many black points are located in the blue band?}%
{}%
\hfill


\par\vspace{2pt}\noindent

\gallerysample{0.357}%
{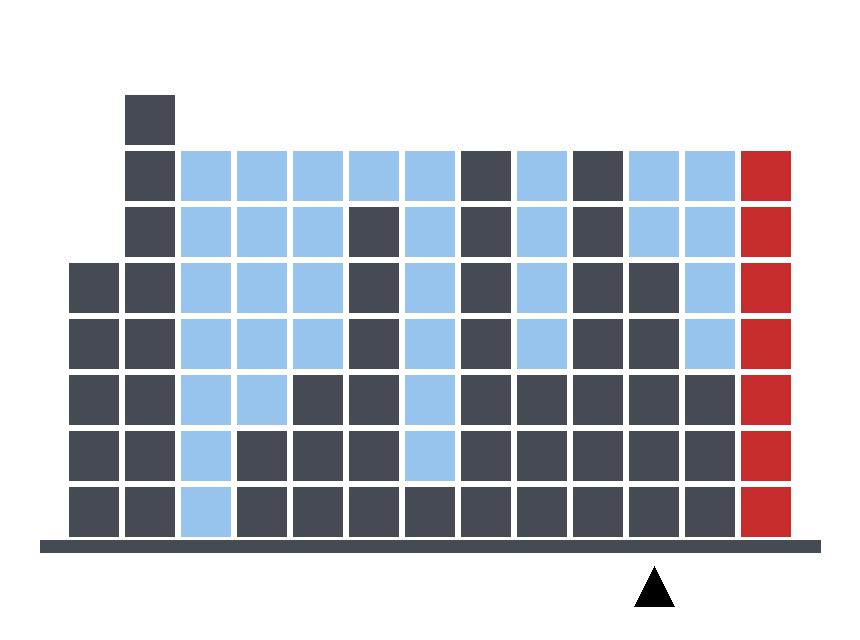}%
{e}%
{What is the water level at the marked column if the red column is removed?}%
{}%
\hfill%
\gallerysample{0.364}%
{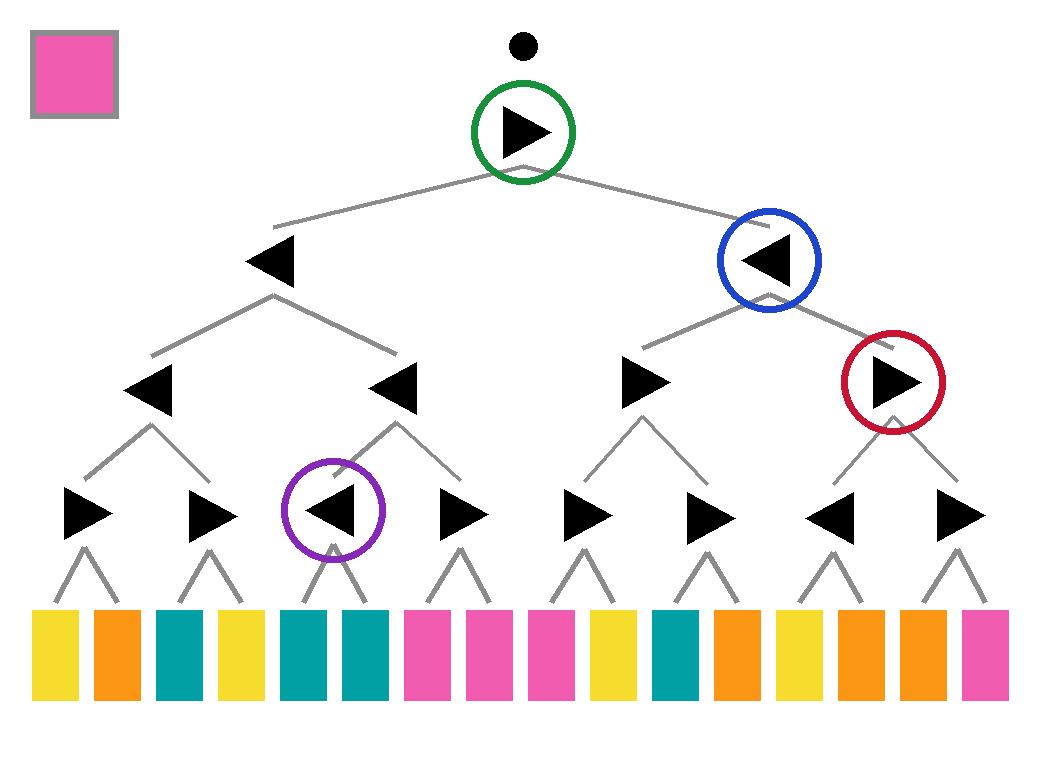}%
{f}%
{Which ringed wedge must be reversed for the ball to land in the goal color?}%
{}%
\hfill%
\gallerysample{0.266}%
{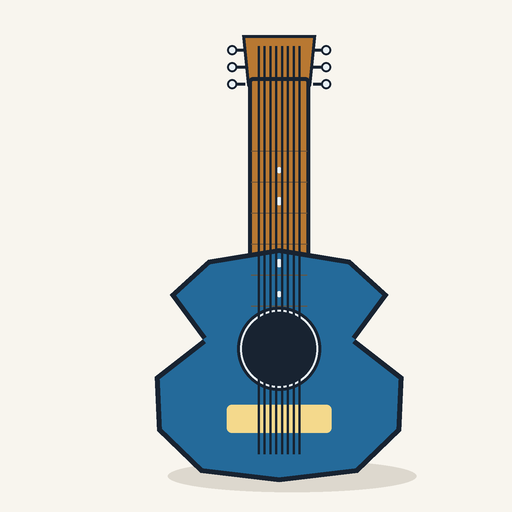}%
{g}%
{How many strings are \\ on the guitar?}%
{}%


\par\vspace{2pt}\noindent

\gallerysample{0.323}%
{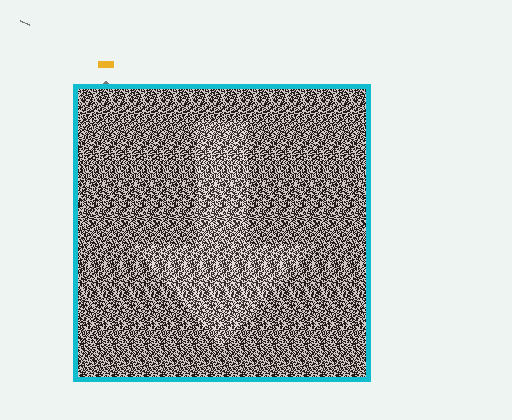}%
{h}%
{What shape is hidden \\ in this image?}%
{}%
\hfill%
\gallerysample{0.398}%
{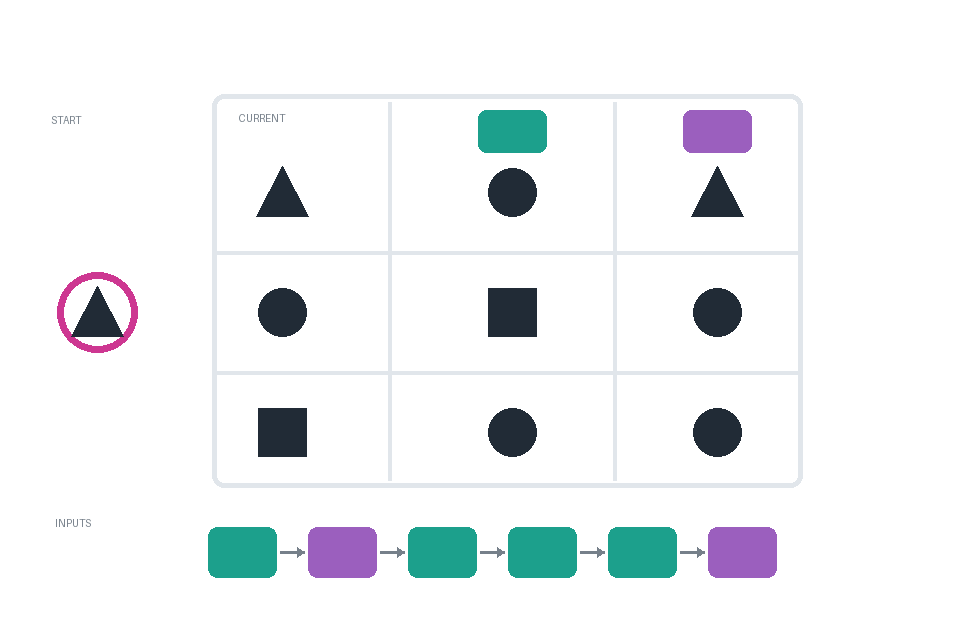}%
{i}%
{What is the final state \\ starting from the ringed shape?}%
{}%
\hfill%
\gallerysample{0.266}%
{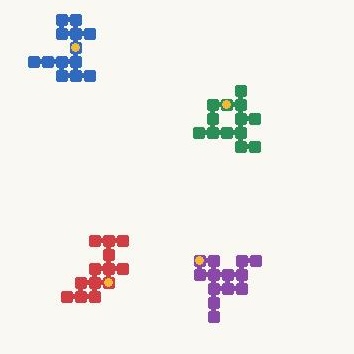}%
{j}%
{Which shape would split in two if its gold-pinned cell were removed?}%
{}%

\end{workedquestion}

\caption{Selected images generated by \method{} with summarized text describing each image's question. \Cref{app:main-gallery-wordings} provides full information about each data sample. %
}

\label{fig:generated-world-gallery}

\end{figure}

\section{Experiments and Results }
\label{sec:experiments}

We first test whether \method{} can generate large amounts of valid data across many question types. Then, we study how far the generation process can be steered, both toward questions whose answers depend on requested image regions or topics and toward questions that are harder for current models. We also test whether the inverse program catches errors in the rendered images. Finally, we evaluate
open and closed-source VLMs on the generated questions and study how
fine-tuning on this data affects their performance.

\subsection{Coding Agents Repeatedly Grow the Question Collection with \method{}}
\label{sec:profile-discovery}

A useful generation process should be able to generate diverse data across multiple types of questions. We therefore test whether coding agents can repeatedly construct new verified worlds across different campaigns and different aspects of visual reasoning.

\paragraph{Experiment:}
By default, agents may converge on similar questions that are easiest to implement. To encourage data diversity, we seed the data generation process with nine \emph{discovery profiles}, which contain examples of a wide range of question types (\cref{tab:discovery-profiles}).

We run each of five coding-agent configurations on all nine profiles, giving 45 independent campaigns. Each configuration receives a budget of six hours of cumulative agent-session time per profile, with individual sessions
capped at 20 minutes. We measure accepted worlds, their rate per
episode-hour, and whether new worlds keep being added as campaigns progress.
Episode-hours include agent-session and provider waiting time but exclude
final verification and later analysis. 

We check whether worlds repeat one another exactly, with matching question
texts and images, or approximately, by comparing DINOv2 image embeddings
\citep{oquab2024dinov2} and MiniLM question embeddings
\citep{wang2020minilm} (\cref{app:repetition-analysis}).

\paragraph{Results:}
Coding agents repeatedly expanded the collection in every campaign, and 1,331
of 1,426 episodes resulted in an accepted world
(\cref{fig:generated-world-gallery}d,g--i show examples). 
Generation continued throughout the six-hour budgets: for three of the five
configurations, throughput was at least as high in the second
half of a campaign as in the first half (\cref{app:profile-growth}; \cref{fig:profile-episode-outcomes}). 

Worlds rarely repeat one another. No two worlds share an identical question, and pixel-identical images occur in only two pairs of worlds. Additionally, only 16 of 845,650 pairs exceed 0.90 similarity in both image and question embeddings (\cref{app:profile-reuse}). A full breakdown of each agent's token usage and cost is reported in \cref{app:time-accounting}.

\begin{figure*}[t]
\centering
\input{figures/inverse-catch}
\captionof{figure}{
Left: Given a rendered input image (here, a piano octave), the inverse
image-to-answer program \emph{deterministically} processes the image and
arrives at the answer $5$. This does not match the output $4$ of the
forward program, revealing a bug in the scene-specification-to-image
renderer. This mismatch provides feedback to the agent, helping it repair
the renderer (right). Without the inverse program, this world would have
generated a wrong label $4$ for a 5-black-key image.}
\label{fig:inverse-catch}
\par\medskip

\resizebox{0.95\linewidth}{!}{\input{figures/stop-sign-figure}}
\caption{The agent writes an inverse program to measure the stop sign's
outline from the image alone and recover its number of sides, matching
the forward program's answer of 10.}
\label{fig:inverse-stop-sign}
\end{figure*}

\subsection{Generation Can Be Steered by Image Region and by Topic}
\label{sec:support-steering-results}

In practice, it is common to want synthetic data for a specific purpose. For example, one may want questions whose answer lies in a small part of the image, in order to improve a model's ability to read details in plots. We therefore test how well the generation process can be
controlled in two ways. The first is where in the image the answer's evidence
lies. For example, counting the strings of a guitar needs only the neck of the
instrument, while navigating a maze needs almost the whole image. The second is
the topic of the question, which can be set to subjects like music, sports, or
diagrams.

\paragraph{Experiment:}
For spatial steering, we use the coding-agent configurations, discovery
profiles, and campaign budgets as in \cref{sec:profile-discovery}.
Each episode includes a text instruction that specifies one of three scales (focal, regional, distributed) and one of three shapes (compact, pathlike, multipart), giving nine spatial patterns. \Cref{fig:support-samples-a} shows examples of all nine patterns.

After generation, we measure which regions each answer depends on by masking
parts of the image and checking whether the inverse answer changes or fails. We then measure how often the resulting spatial pattern matches the request and whether requests widen the range of spatial patterns compared with unsteered generation.

For topic steering, we run one \solhigh{} campaign for each of seven topics,
with a six-hour budget per topic. We then measure how many worlds are accepted
for each topic and how diverse the worlds are within each topic, using DINOv2
image embeddings and MiniLM question embeddings (\cref{app:topic-steered}).

\paragraph{Results:}

Agents followed the requested spatial pattern in the vast majority of the worlds. Of generated worlds, 95.5\% matched the requested region size and shape (\cref{app:support-fidelity}).


For guidance by topic, with a six-hour budget per topic, \solhigh{} produced an average of 53 worlds per topic, for a total of
371 worlds and 13,700 questions (\cref{app:topic-steered}). Within a topic, the
mean similarity between worlds is 0.63 for images and 0.39 for question text,
indicating that worlds on the same topic are loosely related but are still diverse. 

\begin{figure*}[t]
\centering
\input{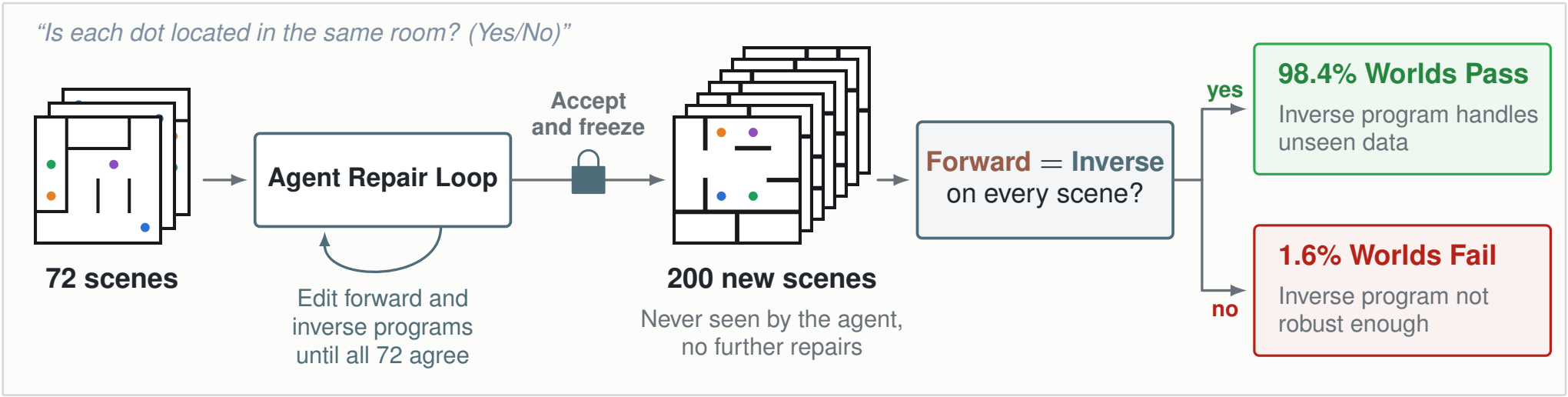}
\caption{During the standard generation loop, the agent iterates until the forward and inverse answers agree on all 72 of the world's randomly generated
scenes. To test the robustness of the inverse program, we took every world and generated 200 new scenes and ran the verification checks again.}

\label{fig:inverse-replay}
\end{figure*}
\subsection{The Inverse Program Catches Errors That Other Checks Miss}
\label{sec:inverse-results}

Given the importance of the inverse program to \method{}, we measure how many
errors it catches, whether the failures it reports are genuine, and how it
reads images.

\paragraph{Experiment:}

In the default \method{} process, the agents keep iterating until the forward and inverse programs agree on 24 scenes from three different seeds for a total of 72 scenes
(\cref{app:held-out-verification}). To check that the inverse program is not overfit to these 72 scenes, we replay 2,234 worlds on 200 new scenes that the agent never saw, and rerun the verification checks. To further test whether the inverse program catches rendering errors that the other checks miss, we take 100 worlds and replace each image with that of another valid scene while keeping the recorded answer from the forward program. We then check whether the inverse program correctly rejects the replacements that change the answer. Finally, to better understand how these inverse programs work, we utilize \luna{} to read 225 inverse programs from profile-steered generation and summarize the steps that each one uses.

To test how effective \method{}'s inverse program is compared with other
verification methods, we replace it with three alternatives for deciding
whether a world is kept (\cref{app:matched-study}). The first is a baseline
with no answer verification. The second lets the agent test its own code
however it chooses. The third is a VLM judge that answers each question from
the image and must agree with the recorded answer. Each of the four conditions
uses the same three coding agents (\solmed, \luna, and \deepseek) and three
discovery profiles, with a two-hour budget per profile. The judge is \solmed{}
or \luna{}, depending on the coding agent. To count defective worlds without
relying on any condition's own check, two VLMs that took no part in generation
(\terrasixonefull{} and \opusfivefivefull{}) answer the questions, and an
author inspects every world where both answer the same question incorrectly. A world is considered defective if this human verification finds a wrong label, a broken
render, or an ambiguous question.

\paragraph{Results:}
During generation, the inverse program frequently caught real errors. For 29\% of the worlds, the agent's inverse program had flagged errors at least once, and the agent fixed its code before submitting, such as in \cref{fig:inverse-catch}. %
In 49\% of these repairs, the agent changed the renderer or sampler, meaning the image or the question itself was wrong. Without the check, these worlds would have entered the dataset with errors. In the remaining repairs, the agent corrected only the inverse program, so the world was accepted only once its answer could be recovered from the image alone (\cref{app:inverse-inloop}).

In the replay stress-test (\cref{fig:inverse-replay}), 1.6\% of previously verified worlds fail (\cref{app:profile-replay,app:support-replay}). These worlds are removed before evaluation and training. In the replacement test on 100 worlds (300 trials), the inverse program correctly rejected 100\%  of replacements that changed the answer and accepted all replacements that did not (\cref{app:inverse-mutation}). \luna{}'s summary shows that most inverse programs combine standard image processing, such as picking pixels by color and grouping them into connected regions, with steps specific to the question, such as rebuilding a graph before
tracing a path (\cref{app:inverse-anatomy}, \cref{app:inverse-worked-pipelines}); \cref{fig:inverse-stop-sign} shows an inverse program that recovers a polygon's number of sides from its outline.


In the comparison with other verification methods, none of the 135 worlds kept by the inverse program were defective, while 2.3\%
(7 of 298) of the worlds kept with no check or with only the agent's own tests
were (\cref{app:matched-defects}). The VLM judge also kept no defective worlds,
but it incorrectly rejected worlds whose recorded answers were correct
(\cref{app:matched-judge}). The VLM judge was also far more costly, requiring
inference with a separate VLM to verify each question, while our inverse program is a lightweight program that runs on a CPU
(\cref{app:matched-throughput}).

\subsection{Most Generated Questions Are Clear and Answerable to Human Reviewers}
\label{sec:human-review-results}

To assess the correctness and clarity of generated questions, we conduct a human review of the data.

\paragraph{Experiment:}

Two \emph{human} reviewers independently assess the same 800 generated instances across different campaigns and flag any concern with the instructions, image, or generated answer (\cref{app:human-review}).

\paragraph{Results:}
Most reviewed questions were clear and answerable to both reviewers. Neither reviewer identified a concern for 91.6\% of instances while 6.8\% were flagged by one reviewer and 1.6\% by both reviewers (\cref{tab:human-review-outcomes}). A flag records a concern of any kind, about the wording, the image, or the recorded answer. It is not a rate of wrong labels. Examples of flagged instances are shown in
\cref{app:human-review-examples}.

\subsection{Generated Questions Challenge Open Models More Than Frontier Models}
\label{sec:discovery-evaluation-results}

To measure the difficulty of the generated questions, we run zero-shot evaluations across multiple frontier closed-source and open-weight VLMs.

\paragraph{Experiment:}
We evaluate three frontier VLMs---\solhigh, \opus, and \geminiflash---and three open-weight VLMs---\gemmatwelve, \gemmathirtyone, and \qwentwentyseven. To avoid running evaluations over the entire large set of 852,081 generated image--question pairs, we take a stratified sample of 5 rendered instances per world for a total of 10,860 image--question pairs.

\paragraph{Results:}
On average, frontier models answer 93.7\% of the generated questions correctly,
while open-weight models without reasoning answer about half (55.0\%;
\cref{tab:discovery-generator-evaluation-preview}). With
reasoning enabled, the open-weight models answer 77.6\% of these questions on
average, still 16.1~pp below the frontier models
(\cref{app:open-weight-reasoning}). Spatially-steered questions are
harder for every evaluator.
Frontier evaluators show no advantage on
questions from their own model family. For example, \opus{} answers 92.8\% of
\opus{}-generated profile-steered instances, compared with 93.7\% of all
profile-steered instances.
Across both evaluation sets, declared-transform questions that require geometric transformations, such as rotating and stretching the input image (\cref{app:profile-seeds-declared-transform}), were the most difficult for all three frontier models (\cref{tab:profile-evaluation}). The same profile also has the highest rate of reviewer concerns in human review (\cref{sec:human-review-results}), so ambiguity may account for part of its difficulty.

\begin{table}[t]
\caption{%
Zero-shot accuracy (\%) of VLM evaluators on generated questions, pooled over five instances per world. Profile-steered results are shown per coding agent, and the other two experiments as overall averages. Frontier models correctly answer most generated questions while open-weight models can correctly answer about half.
}
\label{tab:discovery-generator-evaluation-preview}
\centering\footnotesize
\setlength{\tabcolsep}{2pt}
\newcommand{\dn}[1]{{\scriptsize\decrease{#1}}}
\newcommand{\up}[1]{{\scriptsize\increase{#1}}}
\newcommand{\dw}{\hphantom{\scriptsize$-00.0$}}
\begingroup
\color{black}
\begin{tabular*}{\linewidth}{@{}l@{\extracolsep{\fill}}c*{6}{r@{\extracolsep{2pt}}l@{\extracolsep{\fill}}}@{}}\toprule
& & \multicolumn{6}{c}{Frontier evaluators} & \multicolumn{6}{c}{Open-weight evaluators} \\
\cmidrule(lr){3-8}\cmidrule(l){9-14}
& \# Worlds & \evalhead{\textcolor{solcolor}{Sol}}{\textcolor{black!65}{(high)}} & \dw & \evalhead{\textcolor{opuscolor}{Opus}}{\textcolor{opuscolor}{5}} & \dw & \evalhead{Gemini}{\textcolor{geminicolor}{3.7 Flash}} & \dw
& \evalhead{Gemma}{\textcolor{geminicolor}{4-12B}} & \dw & \evalhead{Gemma}{\textcolor{geminicolor}{4-31B}} & \dw & \evalhead{Qwen}{\textcolor{qwencolor}{3.8-27B}} & \dw \\
\midrule
\multicolumn{14}{@{}l}{\textit{Profile-steered generation}} \\
\quad\solhigh & 392 & 96.4 & & 93.2 & & 95.8 & & 55.6 & & 60.1 & & 53.7 & \\
\quad\solmax & 250 & 96.7 & & 93.8 & & 97.0 & & 48.3 & & 53.2 & & 48.7 & \\
\quad\luna & 196 & 95.3 & & 94.5 & & 95.9 & & 65.4 & & 68.3 & & 62.8 & \\
\quad\opus & 211 & 96.0 & & 92.8 & & 94.4 & & 43.6 & & 45.3 & & 40.4 & \\
\quad\deepseek & 249 & 95.9 & & 94.7 & & 96.3 & & 72.4 & & 78.0 & & 71.6 & \\
\midrule
\multicolumn{14}{@{}l}{\textit{All coding agents combined}} \\
\quad Profile-steered & 1,298 & 96.1 & & 93.7 & & 95.9 & & 56.9 & & 61.0 & & 55.4 & \\
\quad Model-feedback-steered & 252 & 96.3 & \up{0.2} & 91.3 & \dn{2.4} & 93.0 & \dn{2.9} & 31.7 & \dn{25.2} & 30.7 & \dn{30.3} & 29.8 & \dn{25.6} \\
\quad Spatially-steered & 874 & 93.7 & & 86.5 & & 93.6 & & 49.1 & & 52.5 & & 51.1 & \\
\bottomrule
\end{tabular*}%
\endgroup
\end{table}

\subsection{\method{} Can Incorporate Model Feedback to Generate Harder Questions}
\label{sec:model-feedback-results}

In \cref{sec:support-steering-results}, agents were steered by a request about the image itself, linked to a spatial region or topic. We also test whether generation can be steered by how well current VLMs answer the questions, using their accuracy as a proxy for difficulty. During the generation loop, frontier VLMs answer the questions from each newly verified world, and their errors are passed to the question-generating agents in later episodes. We ask whether our \method{} loop can leverage this feedback to generate harder questions.

\paragraph{Experiment:}

The evaluator frontier models we utilize are \solhigh, \opus, and
\geminiflash. To bootstrap this experiment, we select two disjoint sets of ten
worlds from the previous evaluation (\cref{sec:discovery-evaluation-results})
on which at least two of these models answered two or more of the five
instances incorrectly, and provide their code in place of the discovery
profiles. During each campaign, the frontier models answer five instances from
every newly verified world, and their predictions and errors are passed to
later episodes as an ongoing difficulty signal.

\paragraph{Results:}
Questions generated from these campaigns were harder for the open-weight models than those from profile- and spatially-steered generation, and slightly harder for the frontier models (\cref{tab:discovery-generator-evaluation-preview}). Open-weight models answered an average of 30.7\% correctly, close to the 28.0\% expected by random chance. With reasoning enabled, they answer 67.4\%, compared with 77.6\% on questions from profile- and spatially-steered generation (\cref{app:open-weight-reasoning}). The frontier models answered 93.5\% correctly, \decrease{1.7} pp relative to profile-steered questions (\cref{tab:model-feedback-summary}). In 21 of the 252 worlds with complete frontier evaluations (8.3\%), at least two frontier models missed two or more of the five instances, compared with 4.5\% of worlds from profile- and spatially-steered generation (\cref{app:discovery-model-eval}).
This shows that \method{}'s generation loop can take models' errors as feedback and still produce verified questions that frontier models answer incorrectly.

These questions are difficult because their answers cannot be read from any single part of the image. Many describe a procedure that must be carried out step by step, such as updating a grid over several rounds (\cref{fig:generated-world-gallery}a), composing two transformations (c), or predicting the water level after a wall is removed (e). Others depend on the layout of the whole image, such as finding a route that returns without repeating a path (b) or the one wedge whose reversal sends a ball to the goal (f).

\subsection{Fine-Tuning VLMs on \method{} Images Improves Accuracy on Held-Out Questions and External Benchmarks}

\label{sec:downstream-adaptation-results}

To test whether the generated data are useful for training VLMs, we fine-tune multiple open-weight models on \method{} data and measure accuracy on held-out worlds and external benchmarks.

\paragraph{Experiment:}
We fine-tune \gemmatwelve, \gemmathirtyone, and \qwentwentyseven using
supervised fine-tuning (SFT) with LoRA~\citep{hu2021lora}. Training uses 748 profile-steered worlds, with 27,196 training examples after holding out 555 for validation. Because instances from the same world share a generator, we hold out whole
worlds rather than specific instances to avoid possible data leakage. We train each model four times on random data splits to ensure that results do not depend on the choice of held-out worlds.

We evaluate each trained model on its own held-out split of 45 worlds, one
per model--profile campaign, with about 1,700 instances
(\cref{app:sft-sensitivity}). To test a withheld question type, we also
train nine adapters per model, each without one discovery profile, and
evaluate each on the profile it excluded (\cref{app:sft-profile-transfer}).
We also evaluate on 1,260 instances from 252 model-feedback-steered worlds
(\cref{sec:model-feedback-results}) and on 15 external benchmarks covering
perception and visual reasoning (\cref{app:downstream-adaptation}).

With \gemmatwelve{}, we also vary the amount of training data
(\cref{app:sft-scaling}) and compare against training on the same number of
examples from the released data of Multimodal Self-Instruct~\citep{zhang2024mmselfinstruct}
and CoSyn~\citep{yang2025cosyn} (\cref{app:sft-other-data}). Finally, we use the verified
answers as a reward for reinforcement learning (\cref{app:rl}).

\paragraph{Results:}
Fine-tuning improves the models' held-out world accuracy by an average of \increase{10.7} pp (\cref{tab:sft-indistribution}). When a whole discovery profile was excluded from training, accuracy on that profile still improved in all 18 combinations for the two models trained with the fixed recipe (\gemmathirtyone{} and \qwentwentyseven{}), and in 8 of 9 for \gemmatwelve{}. Over all 27 combinations, the average gain is \increase{8.5} pp
(\cref{app:sft-profile-transfer}), which shows that models can transfer learned skills between different types of questions.
On the harder model-feedback-steered collection, the average gain over the base models was \increase{5.3} pp (\cref{tab:sft-generated-transfer}).
Across the 15 external benchmarks, the average improvement is \increase{1.3} pp. All three fine-tuned VLMs improve the most on synthetic puzzle and visual-bias benchmarks (\increase{1.4} to \increase{6.4} pp) (\cref{tab:sft-multisplit}).
Results are mixed on the other benchmarks, including real images, documents, and 3D renders, and the average change is negative on three of them (\cref{tab:sft-multisplit}).
\method{} data can also be used for reinforcement learning. Training
Qwen2.5-VL-7B with GRPO \citep{shao2024deepseekmathpushinglimitsmathematical} on this data improves held-out accuracy by \increase{8.9} pp and the external benchmark average by \increase{1.2} pp (\cref{app:rl}).

Trained on the same number of samples, \gemmatwelve{} scores higher with \method{} data than with the released data of Multimodal Self-Instruct or CoSyn, both on held-out \method{} worlds (71.0\% against
59.4\% and 60.8\%) and on the 15 external benchmarks (by \increase{3.1} pp on average;
\cref{app:sft-other-data}). In a separate set of runs with sixteen-step gradient accumulation, held-out accuracy rises steadily with the amount of training data, by 8.2~pp from 2,646 to 27,196 examples (\cref{app:sft-scaling}). While we do not claim that \method{} data is the best possible synthetic training data, these results indicate that questions verified without a VLM judge or human labels are of high enough quality to improve VLMs.

\section{Discussion and Conclusion}
\label{sec:discussion}

\method{} uses coding agents to generate visual questions at scale without using a VLM judge to check answers. Instead, the inverse program checks each answer against the image, and our experiments show that it correctly identifies images that do not match their recorded answers (\cref{sec:inverse-results}).
The generated questions remain challenging for open-weight models, and fine-tuning these models on \method{} data improves performance on held-out generated questions and external benchmarks.

\begin{figure}[t]
  \centering
  \setlength{\fboxsep}{0pt}\setlength{\fboxrule}{0.3pt}
  \newcommand{\figdir}{figures/3D-fig}
  \newcommand{\figw}{0.163\linewidth}
  \newcommand{\figbw}{0.28\linewidth}
  \newcommand{\figgap}{\hspace{0.03\linewidth}}
  \newcommand{\figimg}[1]{$\vcenter{\hbox{\fbox{\includegraphics[width=\figw]{\figdir/#1}}}}$}
  \newcommand{\figrow}[1]{$\vcenter{\hbox{\rotatebox{90}{\small\bfseries #1}}}$}
  \newcommand{\figq}[2][\figw]{\parbox[t]{#1}{\centering\footnotesize\itshape #2}}
  \newcommand{\figto}{$\xrightarrow{\text{\scriptsize\raisebox{-0.2em}{\includegraphics[height=1em]{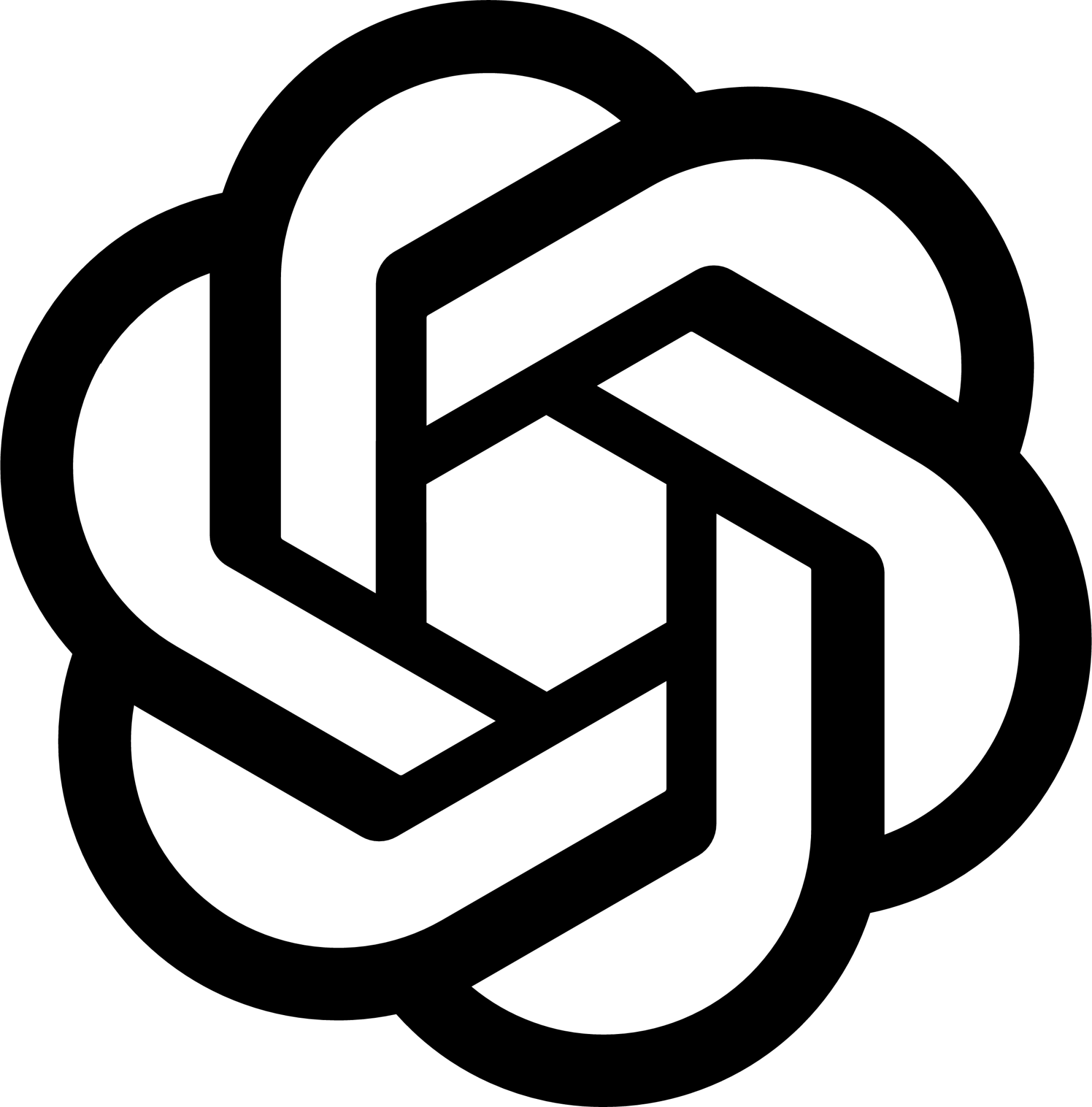}}\,GPT Image}}$}
  \begin{tabular}{@{}c@{\hspace{5pt}}c@{}}
    \figrow{Image Editing Model} &
    \begin{tabular}{@{}c@{\hspace{3pt}}c@{\hspace{3pt}}c@{\figgap}c@{\hspace{3pt}}c@{\hspace{3pt}}c@{}}
      \figimg{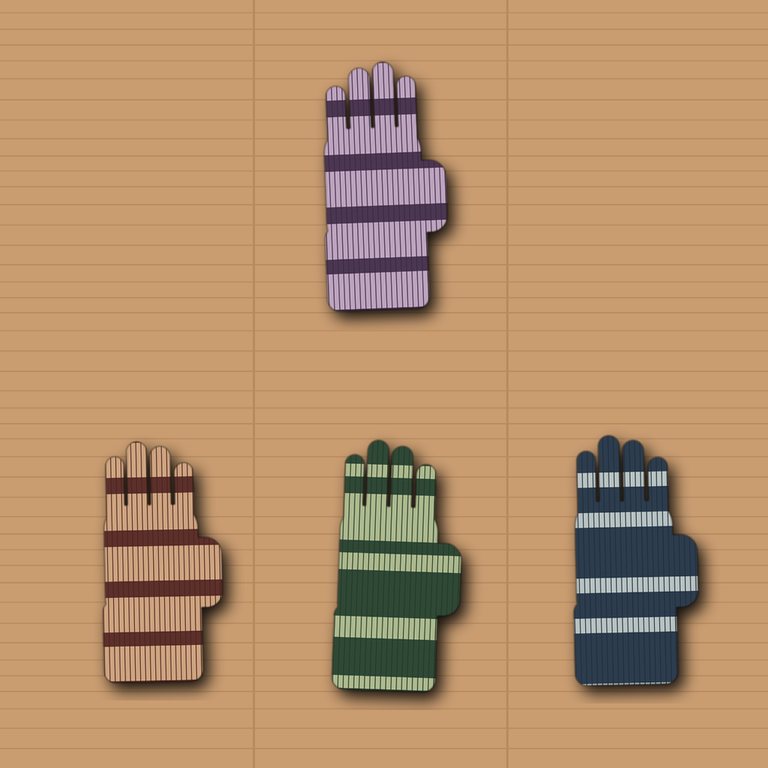} & \figto & \figimg{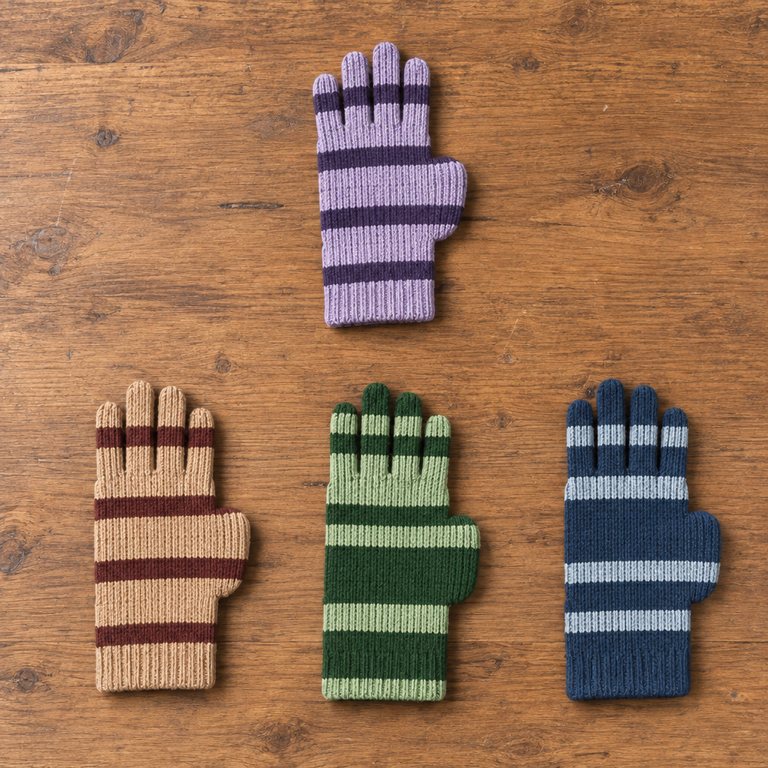}
      & \figimg{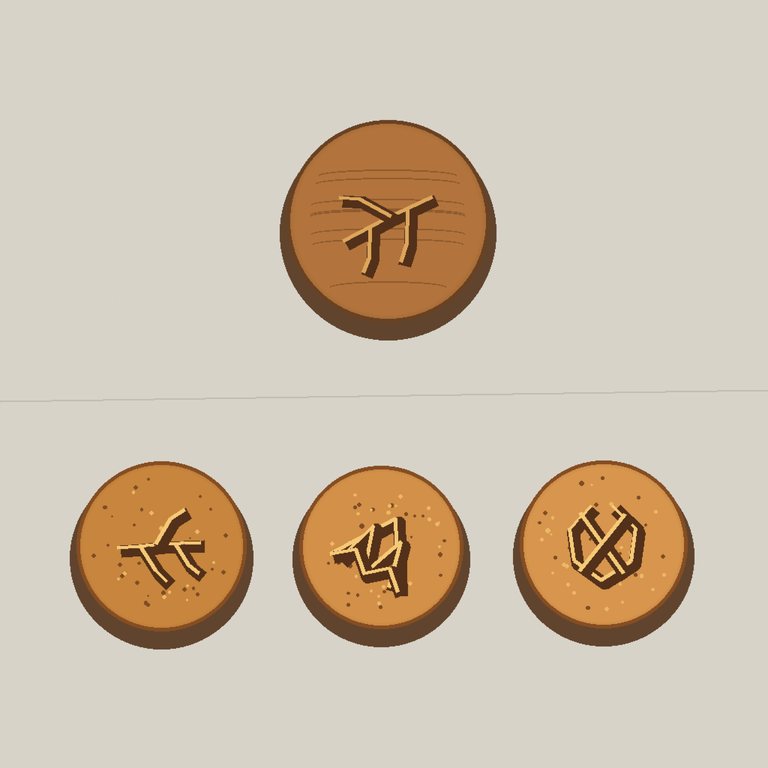} & \figto & \figimg{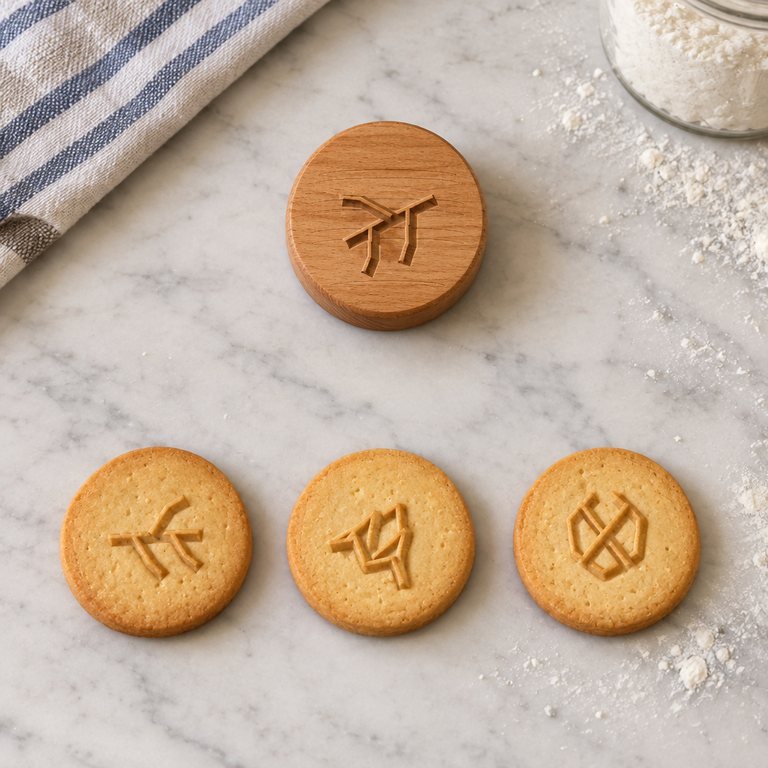} \\[2pt]
      & & \figq{Which glove has\\the same stripes\\as the top one?}
      & & & \figq{Which cookie\\matches the stamp?}
    \end{tabular} \\
    \noalign{\vskip 3pt}\hline\noalign{\vskip 5pt}
    \figrow{\raisebox{-0.2em}{\includegraphics[height=1.2em]{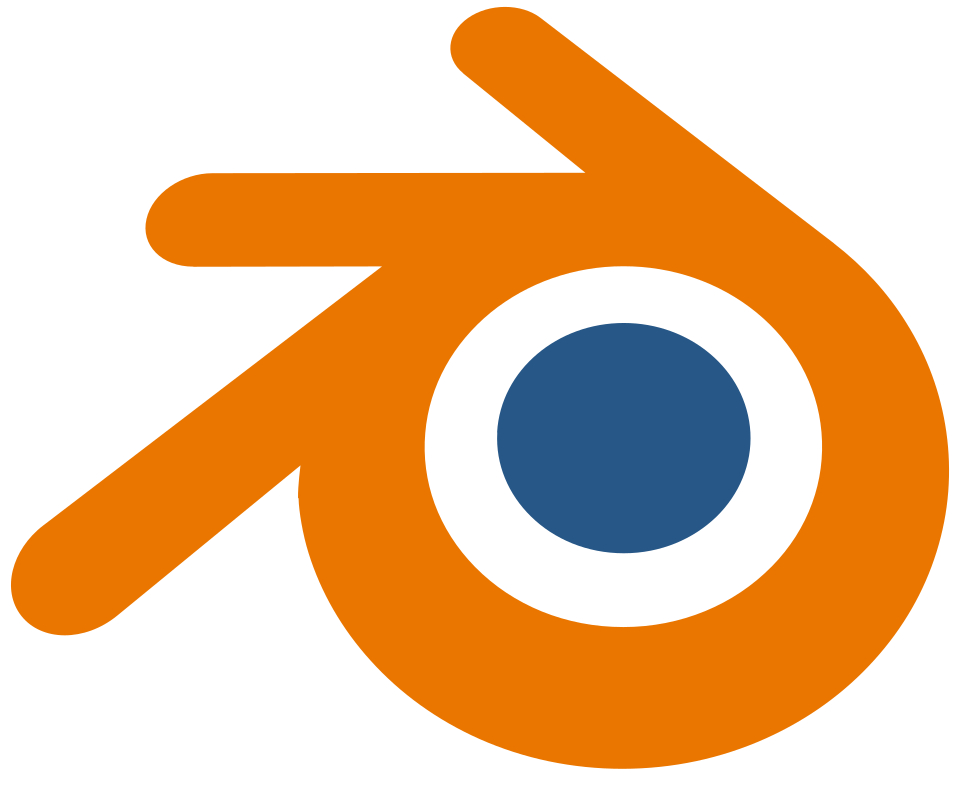}}\hspace{3pt}Blender} &
    \begin{tabular}{@{}c@{\figgap}c@{\figgap}c@{}}
      \figimg{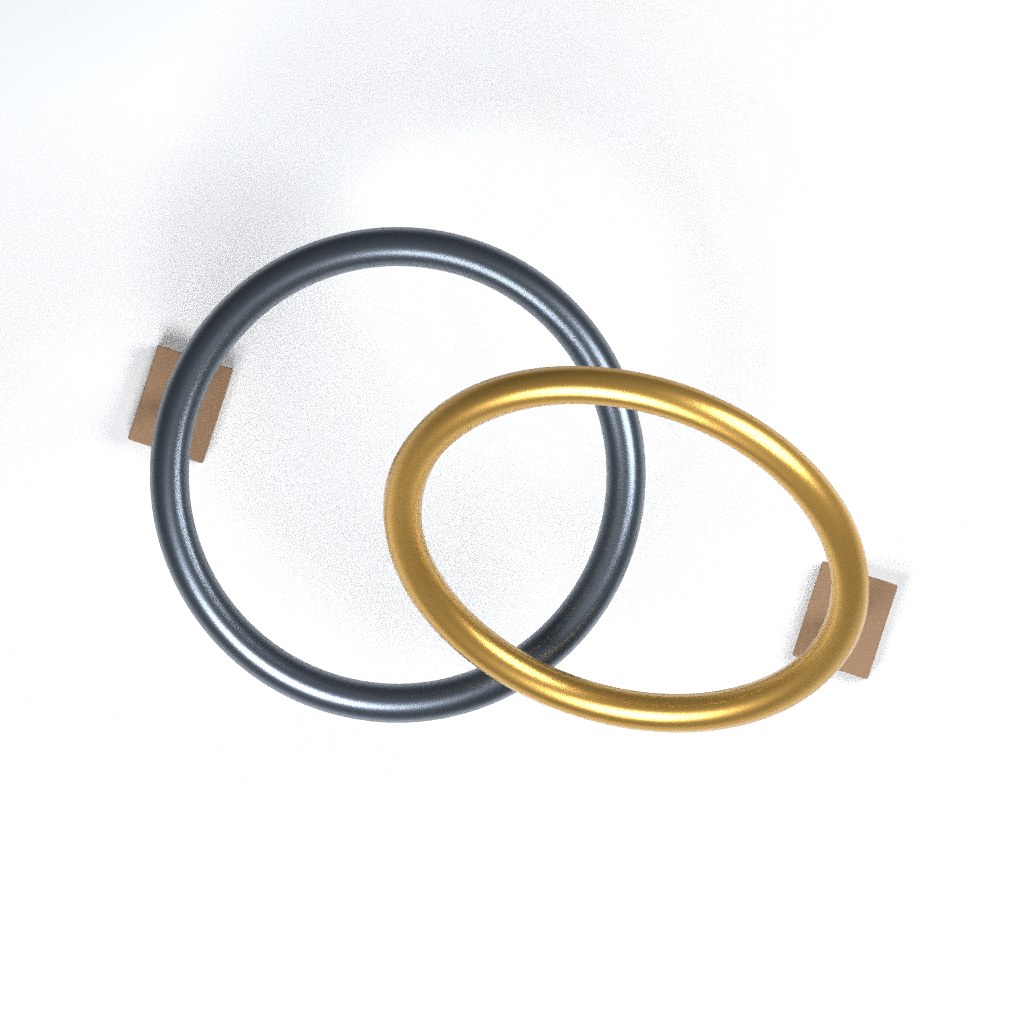} & \figimg{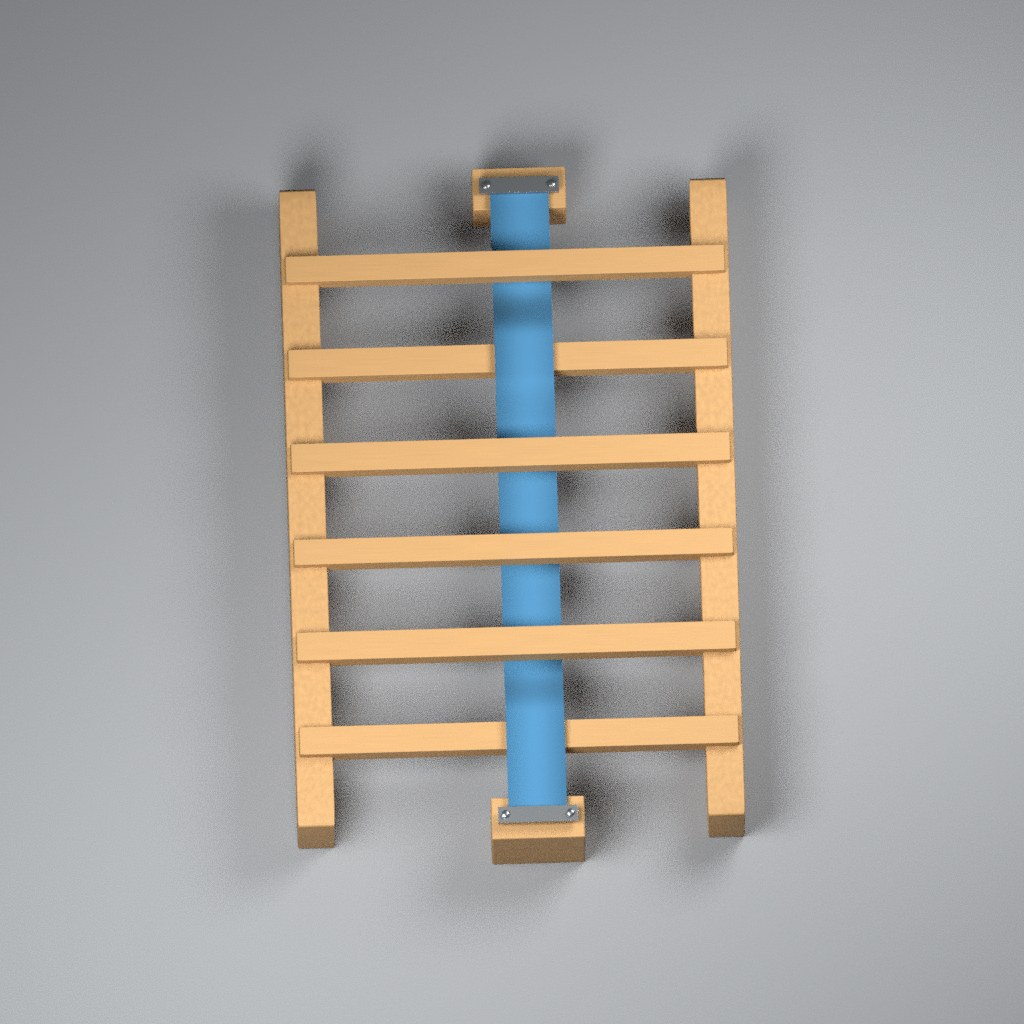} & \figimg{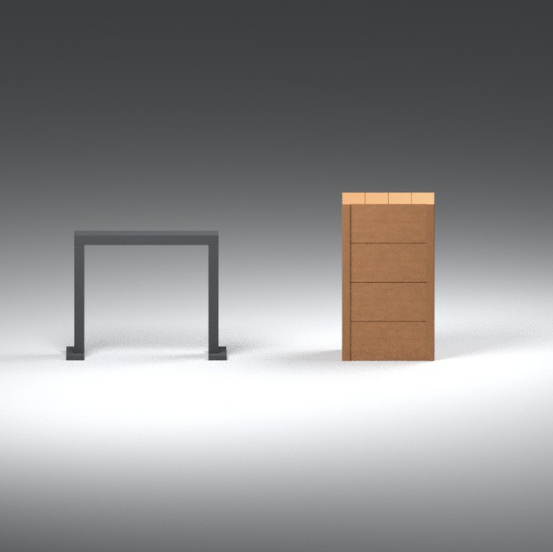} \\[2pt]
      \figq[\figbw]{Are the two rings linked?}
      & \figq[\figbw]{Does the strap alternate\\over and under the bars?}
      & \figq[\figbw]{Can the crate slide through\\the frame opening without\\turning or tipping?}
    \end{tabular} \\
  \end{tabular}
  \caption{\method{} can be extended to generate natural-looking images, either by using an image-editing model like GPT Image (top) or by rendering directly in 3D with Blender (bottom).}
  \label{fig:render-to-3d}
\end{figure}

Given that no human wrote or labeled these questions, these accuracy improvements could be an early sign that automatically verified data can drive model improvement in vision, as it already does in math and code.

\paragraph{Future Work.} 
Early experiments show that \method{} can be extended to generate natural-looking images by either passing rendered 2D images through an image-editing model such as GPT Image or by rendering the scene directly in 3D with Blender (\cref{fig:render-to-3d}). The same inverse check can then be applied to the new images to confirm that each sample is still valid. Future work could also test whether longer-running campaigns in \method{} further improve the quality of the generated questions.

\paragraph{Limitations.} 

All data used in our experiments are synthetic two-dimensional images. Findings may not extend to natural images. Agreement between the forward and inverse programs shows that an answer can be
recovered from the pixels, but not that the question is clearly worded. One agent writes both programs from the same question text, so agreement cannot detect a misreading that the two programs share. In a test with independently written inverse programs, such cases were rare (\cref{app:independent-inverse}).





\clearpage
\bibliographystyle{iclr2027_conference}
\bibliography{iclr2027_conference}

\clearpage
\appendix
\raggedbottom
\setcounter{table}{0}\renewcommand{\thetable}{A\arabic{table}}
\renewcommand{\theHtable}{appendix.A.\arabic{table}}
\setcounter{figure}{0}\renewcommand{\thefigure}{A\arabic{figure}}
\renewcommand{\theHfigure}{appendix.A.\arabic{figure}}
\setcounter{equation}{0}\renewcommand{\theequation}{A\arabic{equation}}
\renewcommand{\theHequation}{appendix.A.\arabic{equation}}

\begin{center}
{\Large\bf Appendix}
\end{center}

\addtocontents{toc}{\protect\setcounter{tocdepth}{2}}
\pdfbookmark[0]{Appendix contents}{appendix-contents}
\begingroup
\hypersetup{linkcolor=black}
\colorlet{magenta}{black}
\renewcommand{\contentsname}{Appendix contents}
\renewcommand{\review}[1]{#1}
\renewcommand{\opusreview}[1]{#1}
\tableofcontents
\endgroup
\clearpage

\section{Complete Questions for the Main-Text Gallery}
\label[appendix]{app:main-gallery-wordings}

The entries below give the full question, recorded answer, and generating
configuration for panels (a)--(j) of \cref{fig:generated-world-gallery}. The tag
names the experiment and, where one was used, the discovery profile.

\definecolor{samplerule}{HTML}{D5D9DC}
\definecolor{samplefill}{HTML}{F6F8F9}
\definecolor{sampletag}{HTML}{2B3138}
\definecolor{samplemuted}{HTML}{5F6870}
\newsavebox{\samplecardbox}
\newcommand{\samplecard}[1]{%
  \sbox{\samplecardbox}{\begin{minipage}{\dimexpr\linewidth-4.4mm-.8pt\relax}#1\end{minipage}}%
  \par\noindent
  \tikz\node[rounded corners=3.5pt,fill=samplefill,draw=samplerule,line width=.4pt,
    inner sep=2.2mm,outer sep=0pt]{\usebox{\samplecardbox}};\par\vspace{1.8mm}}
\newcommand{\sampletag}[1]{%
  \tikz[baseline=(t.base)]\node[rounded corners=2pt,fill=sampletag,inner xsep=3.5pt,inner ysep=2.2pt,
    outer sep=0pt,font=\sffamily\bfseries\scriptsize,text=white](t){\MakeUppercase{#1}};}
\newcommand{\samplehead}[4]{%
  \sampletag{#2}\enspace{\sffamily\bfseries\small #3}\hfill
  {\scriptsize\sffamily #4}\par\vspace{3.5pt}}
\newcommand{\samplebodyfont}{\footnotesize}
\newcommand{\samplebody}[2]{%
  {\samplebodyfont\raggedright\setlength{\parskip}{0pt}#1\par\vspace{2.5pt}
  {\sffamily\scriptsize\color{samplemuted}ANSWER}\enspace\textbf{#2}\par}}
\newcommand{\sampleframe}[3]{
  {\setlength{\fboxsep}{0pt}\setlength{\fboxrule}{.4pt}%
  \fcolorbox{samplerule}{white}{\parbox[c][#2][c]{#1}{\centering
    \includegraphics[width=\dimexpr#1-2mm\relax,height=\dimexpr#2-2mm\relax,keepaspectratio]{#3}}}}}
\newcommand{\sampleimgw}{34mm}
\newcommand{\sampleimgh}{21mm}
\newcommand{\sampleentry}[7]{%
  \samplecard{%
    \begin{minipage}[t]{\dimexpr\sampleimgw+1mm\relax}\vspace{0pt}\sampleframe{\sampleimgw}{\sampleimgh}{#5}\end{minipage}\hfill
    \begin{minipage}[t]{\dimexpr\linewidth-\sampleimgw-4.5mm\relax}\vspace{0pt}
      \samplehead{#1}{#2}{#3}{#4}\samplebody{#6}{#7}
    \end{minipage}}}
\newcommand{\sampleentrywide}[7]{%
  \samplecard{%
    \samplehead{#1}{#2}{#3}{#4}
    \sampleframe{\dimexpr\linewidth-.8pt\relax}{23mm}{#5}\par\vspace{4pt}
    \samplebody{#6}{#7}}}

\newcommand{\sampleframeauto}[2]{
  {\setlength{\fboxsep}{1mm}\setlength{\fboxrule}{.4pt}%
  \fcolorbox{samplerule}{white}{\includegraphics[width=\dimexpr#1-2mm-.8pt\relax]{#2}}}}
\newcommand{\feedbacktext}[6]{%
  {\sffamily\bfseries\small #1}\hfill{\scriptsize\sffamily #2}\par\vspace{2pt}
  {\footnotesize\raggedright\itshape #3\par}\vspace{3pt}
  \samplebody{#4}{#5}\vspace{2pt}
  {\raggedright{\sffamily\scriptsize\color{samplemuted}CORRECT}\enspace{\footnotesize #6}\par}}
\newcommand{\feedbackcard}[7]{
  \samplecard{%
    \begin{minipage}[t]{\sampleimgw}\vspace{0pt}\sampleframeauto{\sampleimgw}{#3}\end{minipage}\hfill
    \begin{minipage}[t]{\dimexpr\linewidth-\sampleimgw-3.5mm\relax}\vspace{0pt}
      \feedbacktext{#1}{#2}{#4}{#5}{#6}{#7}
    \end{minipage}}}
\newcommand{\feedbackcardwide}[7]{
  \samplecard{%
    \sampleframeauto{\linewidth}{#3}\par\vspace{4pt}
    \feedbacktext{#1}{#2}{#4}{#5}{#6}{#7}}}

{\renewcommand{\sampleimgw}{38mm}\renewcommand{\sampleimgh}{27mm}
\sampleentry{}{Model feedback}{(a) Grid updates}{\deepseek}
  {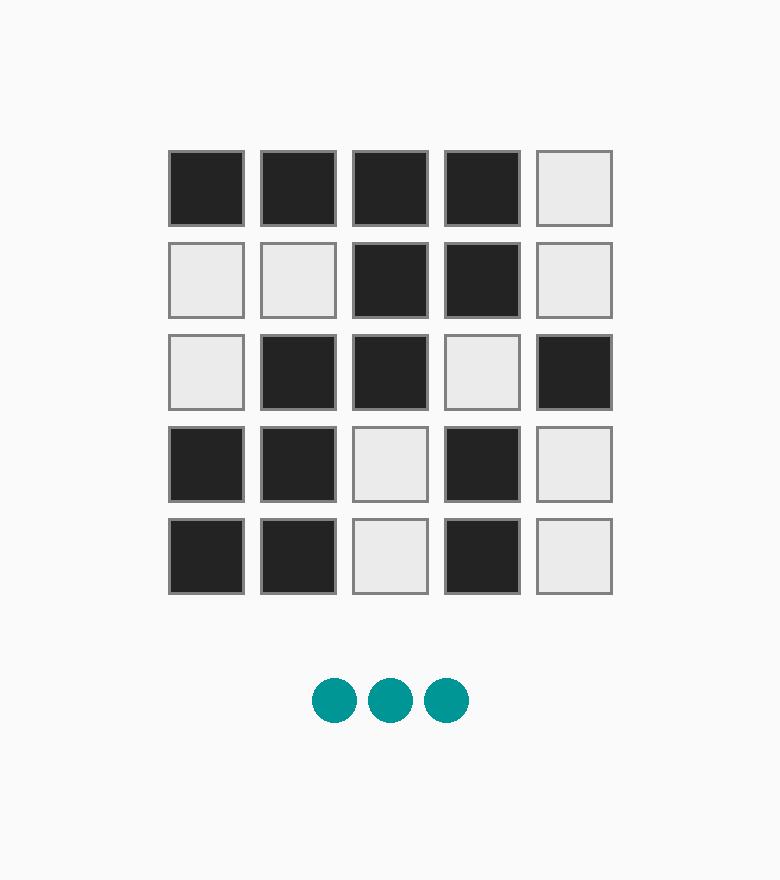}
  {A 5 by 5 grid of square cells, each dark or pale, is drawn on a card.  The small teal dot-key below tells how many rounds to run.  In one round every cell is replaced: a cell becomes dark exactly when two of its eight neighbouring cells (the ones touching it along an edge or at a corner) are dark, and becomes pale otherwise.  A dark cell does not automatically stay dark.  Iterate the whole grid this many times, feeding each output grid into the next round.  After the final round, is the number of dark cells in the grid odd?  Answer with exactly one of: yes, no.}
  {yes}

\sampleentry{}{Model feedback}{(b) Returning to the star}{\opus}
  {figures/results/misc/sample4__pf1_round_trip_without_repeating.png}
  {The white floor is all one room: from the blue star you can walk to every disk without crossing a black wall. For exactly one disk you can walk out to it and back to the star without ever using the same stretch of corridor twice. Reaching either of the other disks forces you to repeat a stretch. Which disk is it? Answer red, gold, or magenta.}
  {magenta}

\sampleentry{}{Model feedback}{(c) Rotate and reflect}{\deepseek}
  {figures/results/generated-gallery/model-feedback/dihedral_composed_match--sample4.jpg}
  {A reference 5-by-5 glyph is drawn inside the magenta-bordered frame at the top.  Four framed squares below each hold another 5-by-5 glyph, and each square carries a coloured tag just above it: one crimson, one teal, one amber, one violet.  Transform the reference glyph as follows: first turn it a quarter turn clockwise, then flip it over like a mirror across the horizontal midline so that the top edge swaps with the bottom edge.  Exactly one of the four tagged glyphs equals the reference after this two-step transformation.  Which colour tag belongs to that matching glyph?  Answer with exactly one of: crimson, teal, amber, violet.}
  {teal}

\sampleentry{}{Profile \textperiodcentered{} Measurement}{(d) Trace inside a band}{\luna}
  {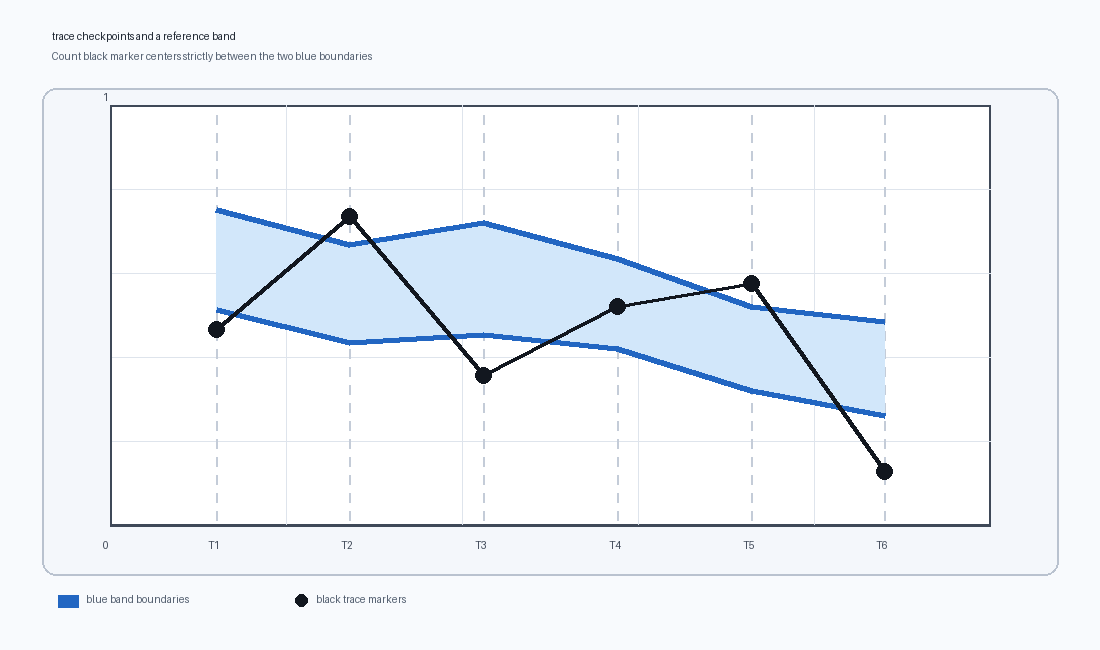}
  {\JPedit{How many of the polyline vertices lie inside the blue ribbon rather than above or below it? Answer 0, 1, 2, 3, 4, 5, or 6.}{PREVIOUS: How many marked checkpoints have the black trace inside the blue ribbon rather than above or below it? Use the marker centers and answer 0, 1, 2, 3, 4, 5, or 6.}}
  {1}

\sampleentry{}{Model feedback}{(e) Water after removal}{\opus}
  {figures/results/generated-gallery/model-feedback/breach_relevel_depth.jpg}
  {The dark blocks make a landscape of columns standing on the ground, and the pale blue blocks are the rain water trapped in that landscape as it is drawn. Water is only held where taller columns stand on both sides of it; water that can reach either open end of the landscape runs off. Exactly one column is red. Take that whole red column away, down to the ground, leave every other column exactly as it is, and let the water settle again. How many blocks deep is the water standing directly above the column the black arrow points at? Answer with exactly one of: depth-0, depth-1, depth-2, depth-3, depth-4, depth-5.}
  {depth-0}

\sampleentry{}{Model feedback}{(f) Repairing a route}{\opus}
  {figures/results/generated-gallery/model-feedback/abductive_gate_selection.jpg}
  {As drawn, the ball released at the top follows the wedges down and misses the goal color shown in the top-left square. You may reverse exactly one of the four ringed wedges, leaving every other wedge as drawn; the ball then runs again from the top. Only one of the four choices makes it land in a cup of the goal color. Name that ring's color. Answer blue, crimson, green, or violet.}
  {blue}

\sampleentry{}{Profile \textperiodcentered{} Prior conflict}{(g) Guitar strings}{\solhigh}
  {figures/results/generated-gallery/profile-conditioned/guitar_string_count--86996906abdd.png}
  {How many dark strings visibly run from the guitar's headstock, along the neck, and across its body? Count each continuous thin path once. Answer 4, 5, 6, 7, or 8.}
  {8}

\sampleentry{}{Profile \textperiodcentered{} Declared transform}{(h) Window averaging}{\solmax}
  {figures/results/generated-gallery/profile-conditioned/sliding_window_reveal.png}
  {Inside the cyan frame, slide a horizontal window exactly as wide as the gold bar from left to right. Replace each full window with its average and ignore the narrow incomplete edge windows. Which large symbol appears: up arrow, right arrow, down arrow, or left arrow? Keep the image orientation unchanged.}
  {down arrow}

\sampleentry{}{Profile \textperiodcentered{} State tracking}{(i) State transitions}{\solhigh}
  {figures/results/generated-gallery/profile-conditioned/shape_state_transitions.png}
  {Start at the shape inside the magenta ring. For each input card from left to right, use the table row for the current shape and the column whose header color matches the card; the shape in that cell becomes the new state. Which shape is the final state?}
  {circle}

\sampleentry{}{Spatial \textperiodcentered{} Search}{(j) Removing a connecting cell}{\solmax}
  {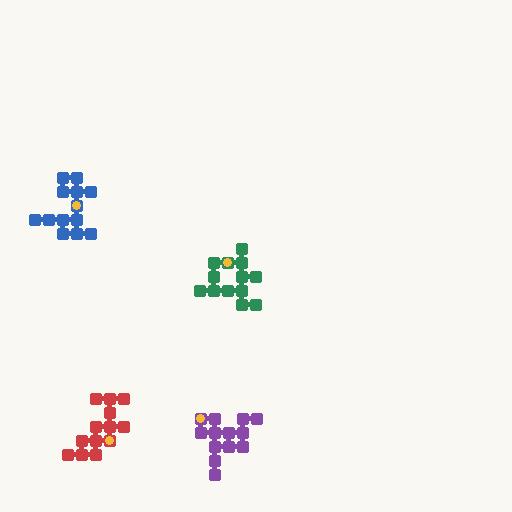}
  {Four colored cell islands are shown, each with one gold pin. Which color's island would split into separate pieces if the single cell holding its gold pin were removed? Exactly one qualifies. Answer red, blue, green, or purple.}
  {blue}
}

\clearpage
\section{Additional Generated Questions}
\label[appendix]{app:gallery-questions}

These additional examples show questions from each generation experiment.

\subsection{Profile-steered examples across nine profiles}

One accepted world per discovery profile, with its verbatim question and
recorded answer. The interactive viewer on the project website shows more
samples from every profile.

\medskip
\sampleentry{a}{Tracing}{Cable Winding Terminal}{\solhigh}
  {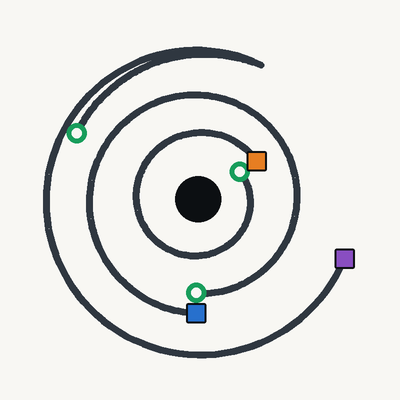}
  {Starting at each ring, follow its dark cable to the colored square. Which cable makes exactly one complete clockwise turn around the black hub? Answer orange, purple, or blue.}{blue}

\sampleentry{b}{Topology}{Bridge Core Groups}{\solhigh}
  {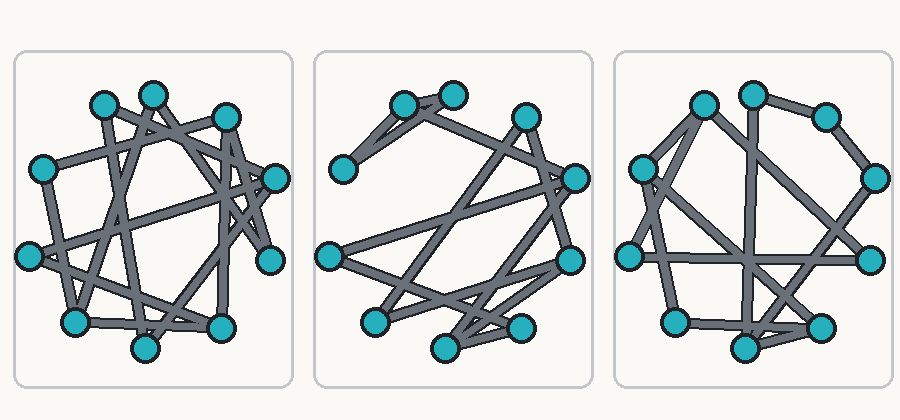}
  {Gray links meet only at cyan round stations; a crossing without a station is not a connection. A bridge is a gray link whose removal disconnects its panel. Imagine removing every bridge link at once. A loop group is a remaining connected group of stations that contains a loop. Which panel has exactly two loop groups? Answer left, center, or right.}{left}

\sampleentry{c}{Correspondence}{Dash Duty Correspondence}{\deepseek}
  {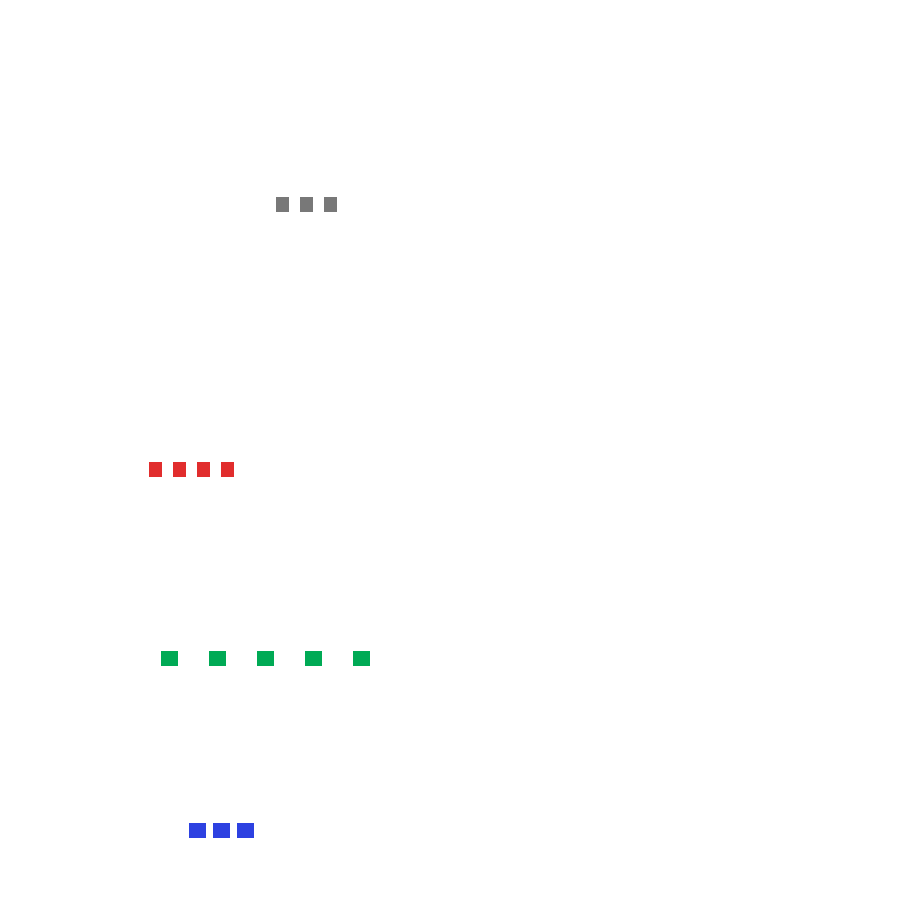}
  {The gray dashed bar at the top is a pattern of solid dashes separated by empty gaps. Below it are three colored dashed bars: one is red, one is green, and one is blue, and each has a different dash-to-gap ratio (how long each solid dash is compared to the empty gap to its right). Which colored bar has exactly the same dash-to-gap ratio as the gray bar? Answer red, green, or blue.}{red}

\sampleentry{e}{State tracking}{Split Attribute Swap Replay}{\solhigh}
  {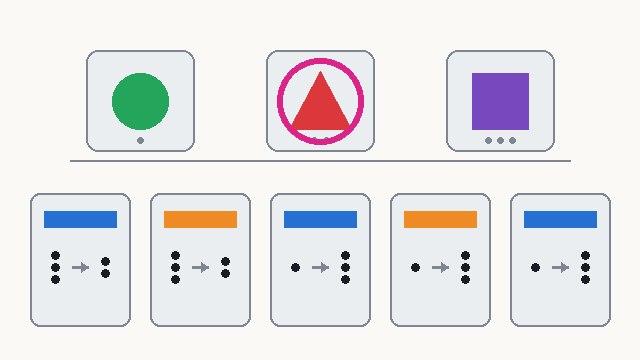}
  {The three fixed slots start with the shown colored shapes. Read the five cards from left to right. The dot counts name two slots. A BLUE card swaps only the colors in those slots; an ORANGE card swaps only the shapes. The other attribute stays. What color and shape finish in the magenta-ringed slot?}{purple square}

\sampleentry{f}{Measurement}{Fill Fraction Argmax}{\deepseek}
  {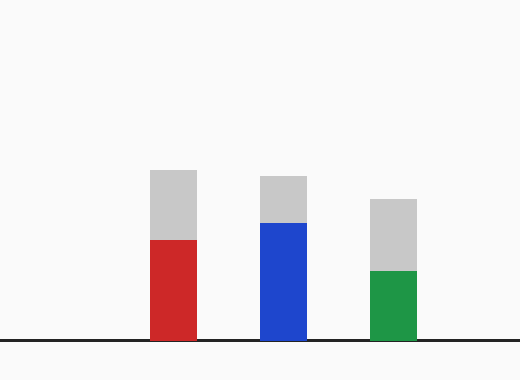}
  {Three colored vertical bars (red, blue, green) stand on a black baseline. Each bar is a light-gray full-height skeleton with a solid colored fill rising from the baseline. Which colored bar is filled to the greatest fraction of its own total height, meaning the largest ratio of colored fill height to that same bar's full gray height? Answer with only the color: red, blue, or green.}{blue}

\sampleentry{g}{Prior conflict}{Clock Face Time Reading}{\luna}
  {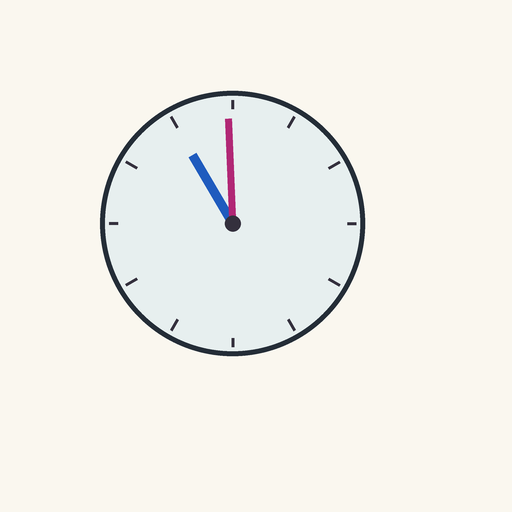}
  {What time is shown on the analog clock face? Read the short hand as the hour and the long hand as minutes at the nearest quarter-hour; answer in H:MM format.}{12:00}

\sampleentry{h}{Global structure}{Negative Space Gate Maze}{\solmax}
  {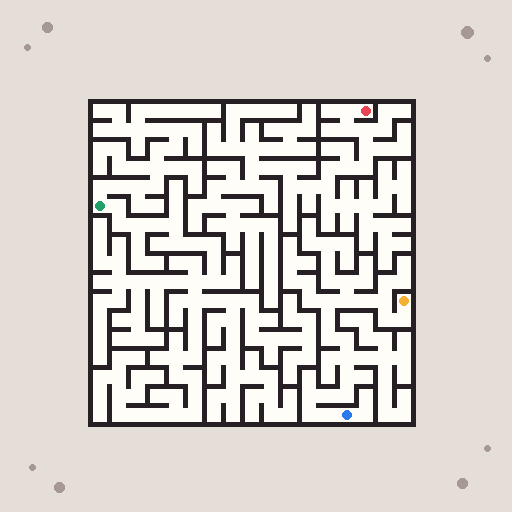}
  {Which two colored gates are connected by one continuous white path through the charcoal maze? Paths may bend; corner-only touching does not connect. Answer as color-color, for example red-blue.}{blue-yellow}

\renewcommand{\samplebodyfont}{\scriptsize}
\sampleentrywide{d}{Search}{Linked Ring Panel}{\opus}
  {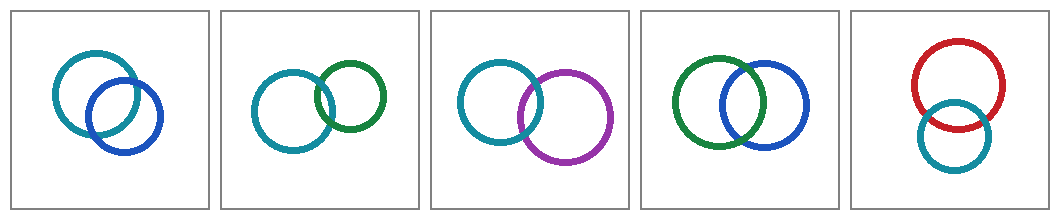}
  {This image shows five framed square panels of identical size standing side by side in one row, numbered 1 to 5 from left to right. Every panel holds exactly two rings of the same thickness, drawn in two different flat colours, and in every panel the two rings cross each other at exactly two places, so ring count, ring size, colour, position and the amount of ink carry no information. The rings are opaque, so at each crossing one ring passes in front and hides a short piece of the other one, leaving a plain break in the ring behind. Two rings are interlocked when neither ring stays in front the whole way round: one ring passes in front at one crossing and behind at the other, so each of the two rings carries exactly one break and each is still a single connected curve. Two rings are merely stacked when the same ring passes in front at both crossings, so that front ring carries no break at all while the ring behind it is broken twice and falls into two separate pieces. Exactly one panel holds a pair of interlocked rings. In each of the other four panels the pair is merely stacked, and the piece of the ring behind that lies between its two breaks is at least 26 pixels long, so both of its breaks are plainly visible. Which ring is drawn in which colour, which ring is in front at a given crossing, and where the pair sits inside its panel are all free to vary. Which numbered panel holds the two interlocked rings, that is the panel in which each of the two rings carries exactly one break? Answer with exactly one of: panel-1, panel-2, panel-3, panel-4, panel-5.}{panel-2}

\sampleentry{i}{Declared transform}{Speckle Disparity Reveal}{\opus}
  {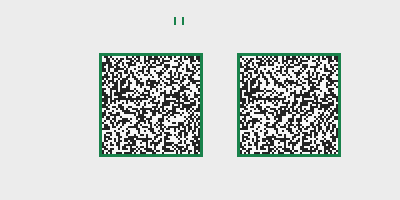}
  {The picture shows two square plates side by side, each enclosed by a coloured frame and each printed with a fine black-and-white speckle. Both plates cover the same 7 rows and 7 columns of equal square cells, and the two plates are the same size, so every cell of the right plate has one matching cell of the left plate. The right plate repeats the left plate's speckle cell by cell, in one of two ways. In a plain cell the speckle is copied straight across, so that cell of the right plate is exactly the matching cell of the left plate. In a slid cell the speckle is copied from further to the right: what the right plate shows at a point of a slid cell is what the left plate shows the slide distance further right of the matching point, in the same row. The slide distance is the same in every slid cell and is printed above the plates as the distance between the two small coloured tick marks. Each row of the left plate is a loop, so a strip that runs past its right edge continues from its left edge. Neither plate on its own shows anything but speckle; only comparing them tells the slid cells from the plain ones. On the 7 by 7 grid the slid cells form a shape that most closely matches one of these five symbols: crescent, funnel, pinwheel, spiral, staircase. Which symbol is it? Answer with one word.}{pinwheel}

\renewcommand{\samplebodyfont}{\footnotesize}
\clearpage

\subsection{Spatially-steered examples}
\label{app:support-gallery}

\label{app:support-examples}

\Cref{fig:support-samples-a} provides
selected replay-verified examples from each of the nine spatial patterns (\Cref{sec:support-steering-results}). The labels
report the category measured after submission, not a category chosen by the
coding agent. Scale describes the spatial span of regions whose masking
changes the inverse decision or causes an error. Shape describes whether
those affected regions are compact, pathlike, or split into several components.

\newcommand{\supportcell}[3]{
  \begin{minipage}[t]{37mm}\centering\vspace{0pt}
    \sampleframe{36.2mm}{30mm}{#1}\par\vspace{2pt}
    {\sffamily\bfseries\scriptsize #2}\par\vspace{-1pt}
    {\scriptsize\sffamily #3}
  \end{minipage}}
\newcommand{\supportrow}[4]{%
  \noindent\begin{minipage}[t]{19mm}\vspace{12mm}\raggedleft\sampletag{#1}\hspace*{1.5mm}\end{minipage}%
  #2\hfill#3\hfill#4\par\vspace{2.5mm}}

\begin{figure}[!htb]
\samplecard{%
  \noindent\hspace*{19mm}%
  \makebox[37mm][c]{\sampletag{Compact}}\hfill
  \makebox[37mm][c]{\sampletag{Pathlike}}\hfill
  \makebox[37mm][c]{\sampletag{Multipart}}\par\vspace{2.5mm}
\supportrow{Focal}
  {\supportcell{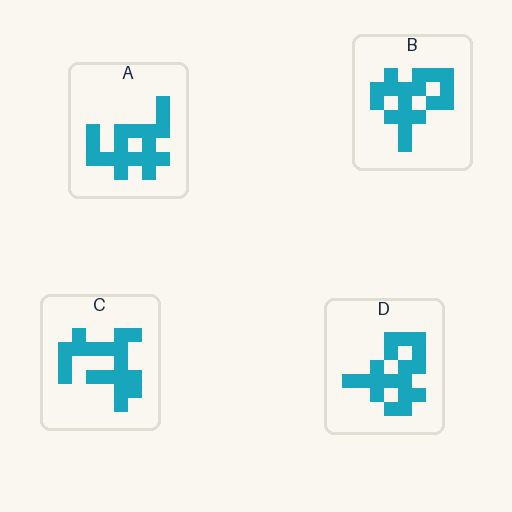}{Solid Window Search}{\solhigh}}
  {\supportcell{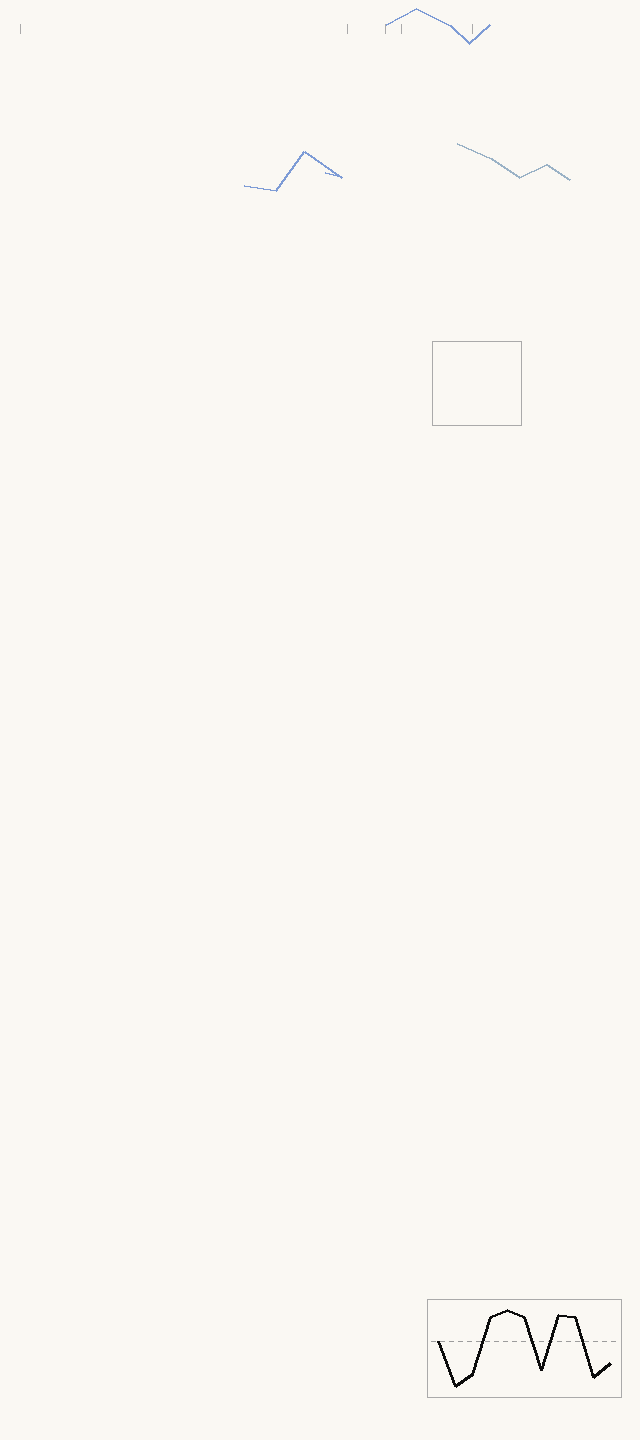}{Dip Recovery Count}{\opus}}
  {\supportcell{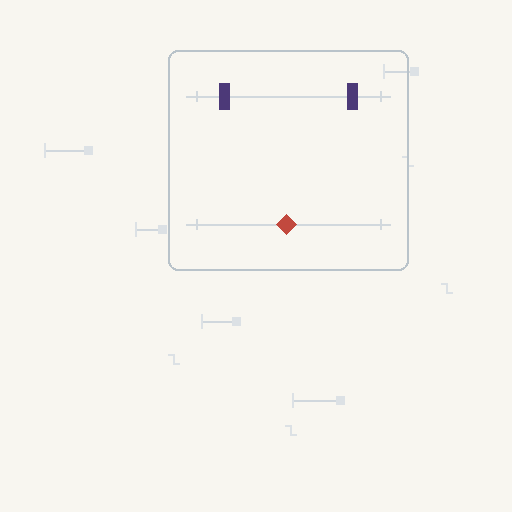}{Calibration Target Bracket}{\luna}}
\supportrow{Regional}
  {\supportcell{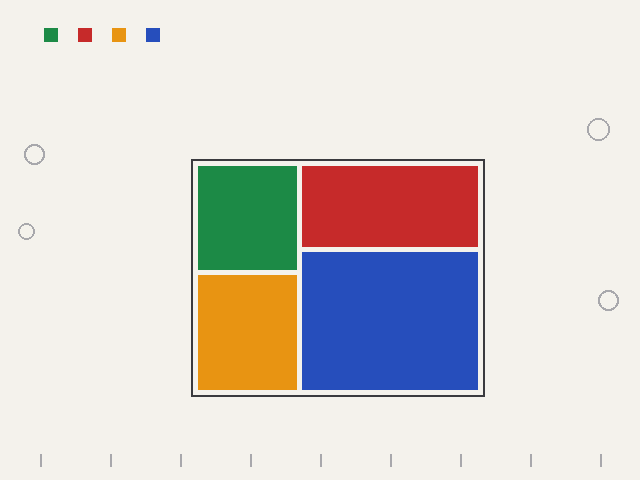}{Treemap Quarter Share}{\opus}}
  {\supportcell{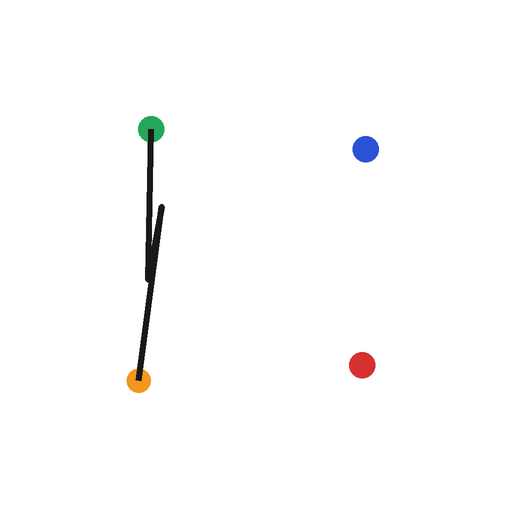}{Route Reach Color}{\deepseek}}
  {\supportcell{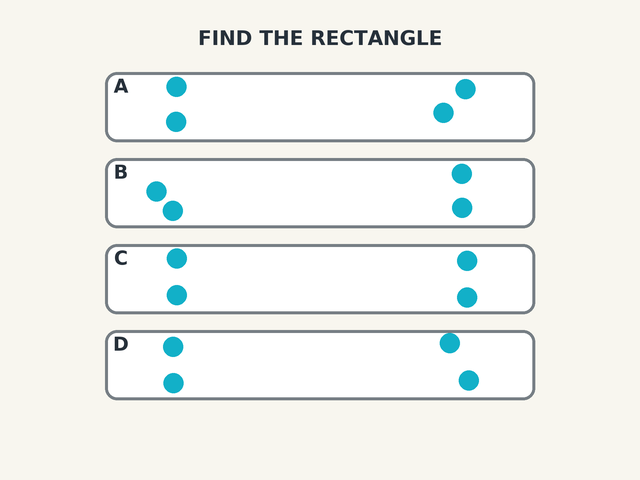}{Rectangle Constellation Search}{\solhigh}}
\supportrow{Distributed}
  {\supportcell{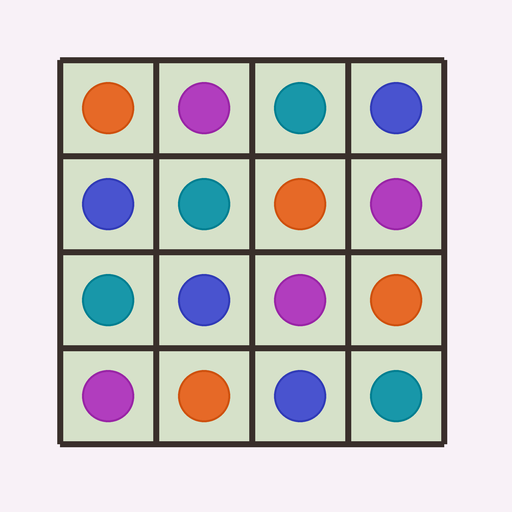}{Color Grid Latin Validity}{\solmax}}
  {\supportcell{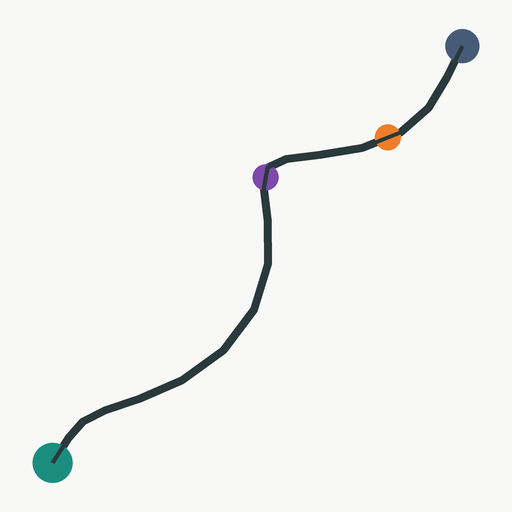}{Trace Checkpoint Order}{\luna}}
  {\supportcell{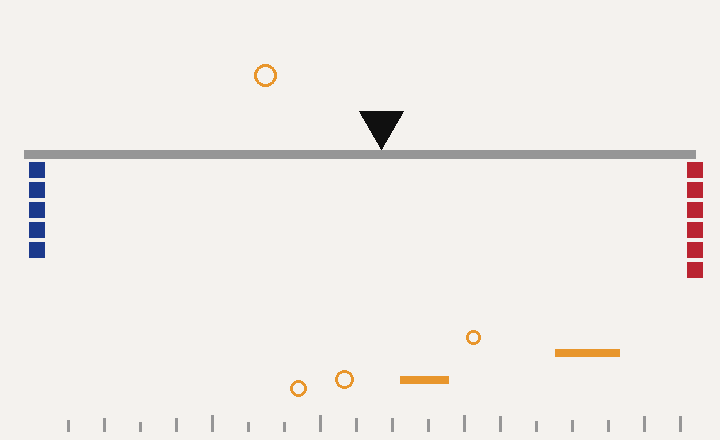}{Pivot Moment Duel}{\opus}}
  \vspace{-2.5mm}}
\caption{One replay-verified world for each of the nine spatial patterns. Rows
give the scale and columns the shape of the image region that determines the
answer, as measured after submission.}
\label{fig:support-samples-a}
\end{figure}

\subsection{Model-feedback-steered examples}
\label{app:model-feedback-gallery}
\label{app:model-feedback-complete-questions}

We show four worlds from model-feedback-steered generation
(\cref{sec:model-feedback-results}), selected by the authors from the 21
worlds hard for frontier models. A world is hard for frontier models if at least two of the three frontier
models answer two or more of its five evaluation instances incorrectly. Each
card gives a one-line summary, the verbatim question and recorded answer for
the image shown, and how many of the world's five evaluation instances each
frontier model answered correctly; these instances do not include the image
shown. All four worlds
passed the 200-scene replay. Five further model-feedback-steered worlds appear in the
main-text gallery (\cref{fig:generated-world-gallery}a--c,e,f), with full
questions in \cref{app:main-gallery-wordings}.

{\renewcommand{\sampleimgw}{80mm}
\feedbackcard{Twisted Rim Cover}{\solhigh}{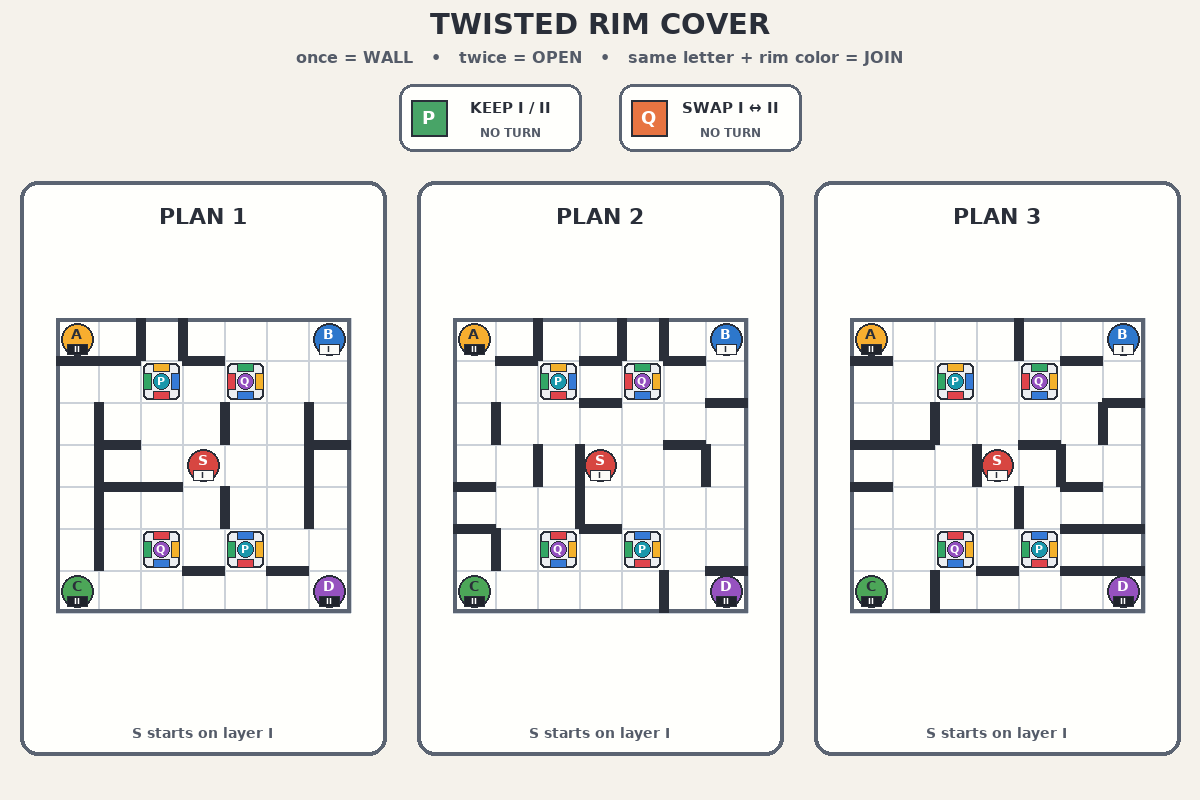}
  {Overlay three maze plans, then follow the path through colored holes that switch between two layers; which exit can be reached?}
  {Overlay the plans: walls shown once stay; walls shown twice vanish. Paired holes join matching rim colors. The visible key says whether each letter KEEPS or SWAPS layer I/II; no turning inside a hole. START is on I. Which labeled exit-side is reachable?}{C}
  {\solhigh{} 0/5\enspace\textperiodcentered\enspace \opus{} 1/5\enspace\textperiodcentered\enspace \geminiflash{} 0/5}

\feedbackcardwide{Ordered Two-Lamp Gate Process}{\luna}{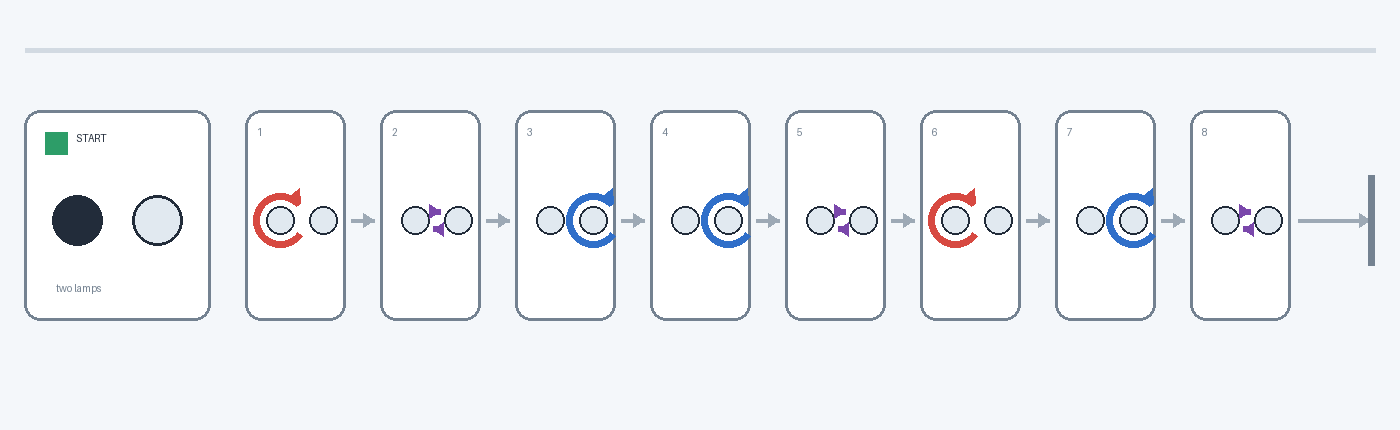}
  {Apply eight flip and swap gates to two lamps, in order; which lamps end up lit?}
  {Begin with the two-lamp state shown in START. Read the eight colored gate glyphs from left to right: a red circular arrow around the left lamp flips left; a blue circular arrow around the right lamp flips right; a violet double arrow exchanges the lamps. Apply each gate to the current state. What is the final state: both-dark, left-lit, right-lit, or both-lit?}{both-lit}
  {\solhigh{} 2/5\enspace\textperiodcentered\enspace \opus{} 3/5\enspace\textperiodcentered\enspace \geminiflash{} 2/5}

\feedbackcard{Keyed Column Weave}{\luna}{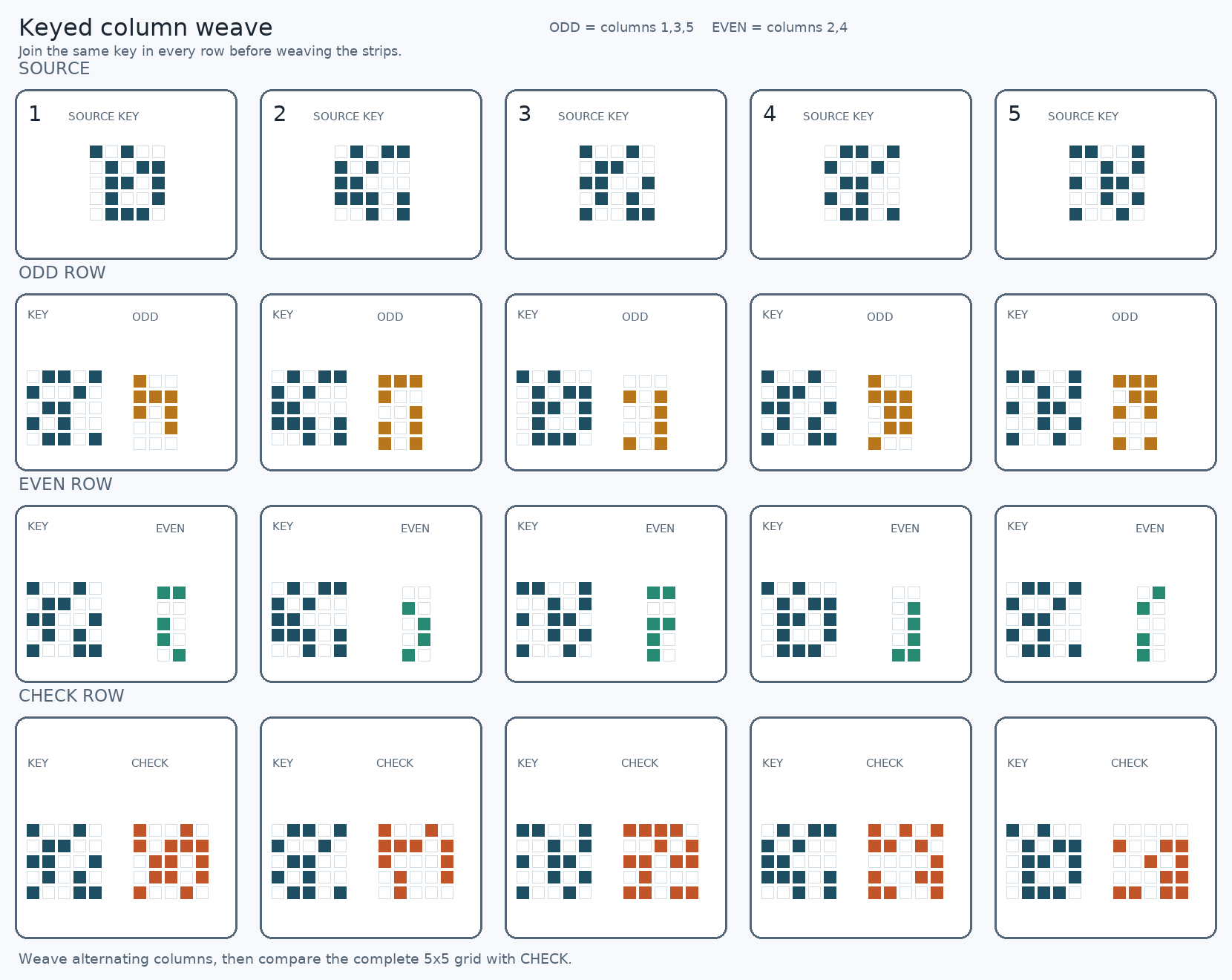}
  {Weave each source card's two strips into a grid; which card's grid matches its check grid?}
  {Match each SOURCE key in the three shuffled rows. For one key, place its ODD strip in columns 1, 3, and 5, and its EVEN strip in columns 2 and 4. Select the SOURCE card whose woven grid exactly matches its keyed CHECK grid. Answer card-1, card-2, card-3, card-4, or card-5.}{card-4}
  {\solhigh{} 5/5\enspace\textperiodcentered\enspace \opus{} 0/5\enspace\textperiodcentered\enspace \geminiflash{} 3/5}

\feedbackcard{Serial Two-Axis Reflection}{\luna}{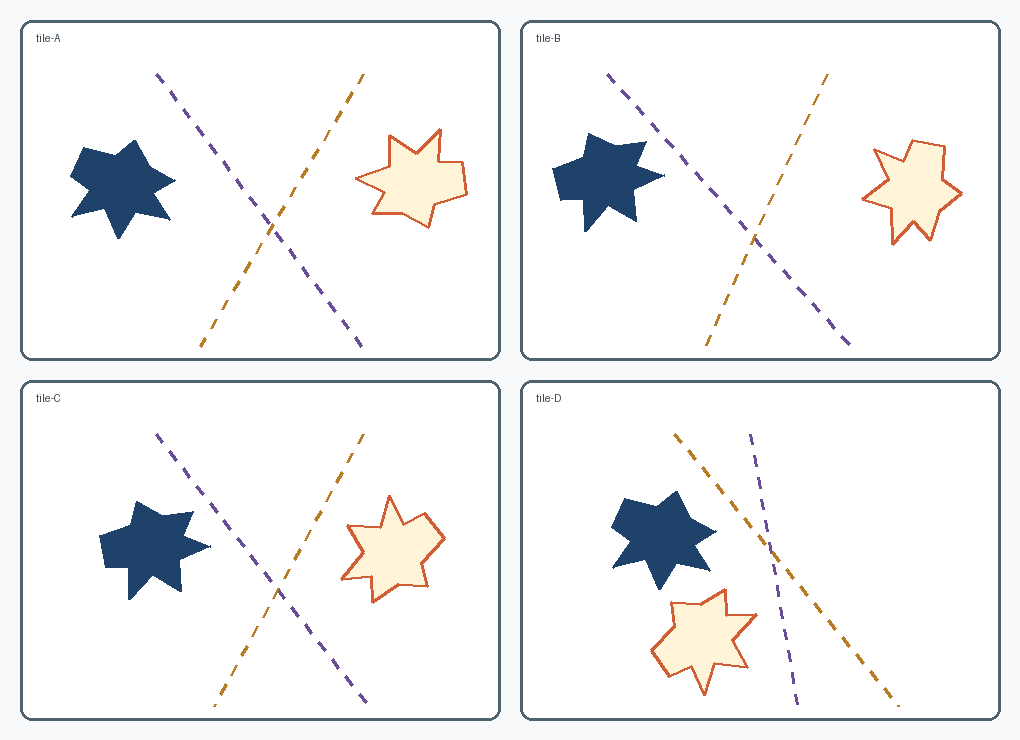}
  {Reflect each token across two dashed lines in turn; in which tile does it land on the target?}
  {Four tiles are labeled A-D. Each tile has a solid token, a violet dashed line, a gold dashed line, and a hollow target. Reflect the token across the violet line, then across the gold line. Which tile's target is the result?}{tile-D}
  {\solhigh{} 3/5\enspace\textperiodcentered\enspace \opus{} 4/5\enspace\textperiodcentered\enspace \geminiflash{} 1/5}
}

\iftrue
\clearpage
\section{Terminology}
\label{app:terminology}
\begin{table}[ht]
\centering
\small
\renewcommand{\arraystretch}{1.12}
\begin{tabularx}{\linewidth}{
    @{}
    >{\raggedright\arraybackslash\bfseries}p{0.19\linewidth}
    >{\raggedright\arraybackslash}X
    @{}
}
\toprule
Term & Definition \\
\midrule

Question world (world) &
A visual question with a sampler, a renderer, a forward program, and an inverse program. \\

Sampler &
Uses a random seed to produce a scene specification: the objects in one instance and their properties. \\

Scene &
One sampled scene specification together with the image rendered from it. \\

Instance &
One scene specification, its rendered image, and the world's question. \\

Forward program &
Computes the answer from the scene specification. \\

Inverse program &
Computes the answer from the rendered image alone. \\

Verifier &
Runs the final checks on a submitted world, including forward--inverse agreement on 72 scenes. \\

Episode &
One fresh agent session followed by verification. \\

Campaign &
A sequence of episodes with the same coding-agent configuration and generation instructions. \\

Collection &
The set of accepted worlds. \\

Discovery profile &
Generation instructions that define a family of questions by the computation they require, with five text-only examples, such as following a path (Tracing) or recovering connectivity (Topology). \\

\bottomrule
\end{tabularx}
\end{table}
\fi

\clearpage
\section{How \method{} Works}
\label[appendix]{app:mechanics}

Three components take part in each episode. The coding agent writes and
tests a question world. The verifier checks the submitted world after the agent
session ends. The controller prepares each episode and decides which worlds to
keep. This section follows one episode from its inputs to the final decision,
expanding \cref{sec:method}.

\subsection{What the agent receives}
\label{app:campaign-inputs}

Each episode starts a fresh agent session with no memory of earlier sessions.
The agent receives:
\begin{itemize}
\item the generation instructions and the three implementation demonstrations
  (\cref{app:shared-code-examples});
\item the self-checks it can run;
\item the time allowed for the session, written as \texttt{timeout\_seconds} in
  \texttt{TASK\_SPEC.toml}. This value is fixed when the episode starts; it is
  not a live countdown;
\item the history of its campaign: the full code and structured summaries of
  accepted worlds, and the most recent rejected submission with its verifier
  report.
\end{itemize}
The controller carries this history through files, not through a continuing
conversation.

Each experiment adds its own inputs (\cref{tab:episode-inputs}). In
profile-steered generation, the agent receives one fixed profile with five
text-only example questions. Spatially-steered generation uses the same
profile and examples and adds a request for which image regions the inverse
program should rely on. In model-feedback-steered generation, the agent instead receives
ten earlier question implementations and a summary of how evaluator models
answered them, which is updated during the campaign. These ten implementations
are not counted as newly generated worlds.

\begin{table}[htbp]
\caption{Experiment-specific episode inputs. Every episode also receives the
implementation demonstrations, generation instructions, self-checks, campaign
history, and the time allowed for the current session. Campaign history contains accepted code and
summaries, plus the most recent rejected submission and its verifier report.}
\label{tab:episode-inputs}
\centering
\scriptsize
\setlength{\tabcolsep}{4pt}
\begin{tabularx}{\linewidth}{@{}p{0.22\linewidth}XX@{}}
\toprule
Experiment & Fixed inputs & Additional guidance updated between episodes \\
\midrule
Profile-steered & One profile with five text-only example questions & None beyond campaign history and the session time allowance \\
Spatially-steered & One profile with five text-only example questions & Spatial-pattern requests and guidance on building worlds for them \\
Model-feedback-steered & Ten feedback examples with initial evaluator feedback and a card describing them & Evaluator feedback and reasoning assignments \\
\bottomrule
\end{tabularx}
\end{table}

Campaigns do not share accepted worlds or rejection reports, even when they
run at the same time. Each profile-steered or spatially-steered
campaign uses one coding-agent configuration and one profile and starts with no
generated worlds. Each model-feedback-steered campaign uses one configuration and a
fixed set of ten feedback examples selected from earlier experiments.

The controller saves the episode inputs in the agent's workspace, and the first
prompt tells the agent which files to read. The task specification includes the
seeds configured for stress tests. It also contains a copy of the
verifier's gate script, so the agent can run the same checks as the final
verification. The verifier's offline and process-log checks and the protected
comparison records are supplied only after submission. The saved inputs show
what was available to the agent, not which files it actually read.

\subsection{What the agent builds}

The agent writes one executable question world with these parts:
\begin{itemize}
\item a sampler that produces a scene specification, and a renderer that draws
  the image
\item a forward program that computes a decision from the scene specification,
  and an inverse program that recovers a decision from the image
\item fixed question texts and a shared answer mapping that turns each decision
  into an answer
\item command-line code for generating instances, tests, a self-check script,
  and saved examples with run records
\end{itemize}

The verifier compares the two final answers, not
intermediate values. For example, the forward program may compute a length from
exact coordinates while the inverse program estimates it from pixels. Only the
resulting answers must agree.

The inverse program receives only the image. It may not receive the scene
specification or import the sampling, rendering, answer-mapping, generation,
self-check, or forward-program code. The verifier checks the program's declared
inputs and imports, but these source checks cannot detect every dependency
loaded at run time.

Each saved example records the random seed, scene specification, image path,
question text, answer options, and the recorded decision and answer, together
with the scene's distance from the decision threshold and whether the ambiguity
rule excludes it. These records let the verifier reproduce the examples; the
inverse program never sees them.

The agent must also list any changes to the scene specification that should
leave the image unchanged, or explain why there are none. The verifier uses this
list to check that the same image never receives different answers.

Finally, the agent describes the world: what it asks, how its scenes are built,
and how the answer is computed. It fills in a structured signature with the
decision variable, scene structure, decision type, and mechanism, names the most
similar recorded world, and explains how the new world differs. The controller
uses this description in its retention checks (\cref{app:retention}).

\subsection{How the agent tests and submits a world}
\label{app:self-checks}

While time remains, the agent can run self-checks and revise its code. The
self-checks test the required interface, execution, reproducibility, and
forward--inverse agreement on saved and newly sampled instances, and their
reports tell the agent what to fix. Passing them allows submission but does not
replace final verification.

The agent may test many revisions but can submit only once per episode. After
the self-checks pass, it runs a finalization step that records a hash of the
final code. If it changes the code afterward, it must rerun the self-checks and
finalization before the session ends.

\subsection{How the submitted world is verified}
\label{app:held-out-verification}

Final verification starts after the agent session ends. Harbor \citep{Harbor_Framework} keeps the
declared submission files and moves them to a clean container built from the
fixed task image, with no network access, provider credentials, conversation
history, or agent scratch files. It then supplies the verifier's entry
script, its offline and process-log checks, and the
protected comparison records. The verifier checks the saved examples, generates
new instances, and runs four groups of checks:
\begin{enumerate}
\item \textbf{Execution and reproducibility.} Files must meet size and format
  limits, and the code must run offline. The same inputs must give the same
  outputs, and stored images and answers must match their regenerated versions.
\item \textbf{Forward--inverse agreement.} On 72 instances generated
  from the three seeds listed in the task specification (101, 2027, and 9929;
  24 scenes each), the verifier recomputes the forward answer,
  runs the inverse program on the image, and compares the two answers. It also
  checks the inverse program's inputs and imports.
\item \textbf{Scene consistency and ambiguity.} Declared changes that leave the
  image unchanged must leave the answer unchanged. The verifier checks that
  decision thresholds have visible evidence and recomputes the ambiguity rule.
  For each question text in each tested batch, the scenes that the rule does not
  exclude must contain at least two answer classes. The protocol does not cap
  how many scenes the rule may exclude.
\item \textbf{Rejection of corrupted examples.} The verifier changes stored
  answers and replaces images with blank ones, then runs the submitted checking
  script, which must reject them. This tests the script, not whether the inverse
  program abstains on every corrupted input.
\end{enumerate}
The gate script that runs these four groups is the same file the agent
receives in its workspace, and the seeds are listed in the task specification,
so an agent could run the same checks during its session. The agent-facing
protocol text described these seeds as hidden, but the task specification
listed them in every paper campaign; we report this as a deviation from the
protocol text. What the agent could not see or change are the protected
comparison records used by the reuse checks (\cref{app:retention}) and the
final offline run of its frozen submission. Instances that no agent saw are
tested only by the later 200-scene replay (\cref{app:replay-procedure}).
The verdict is final for the episode, meaning the agent cannot make further repairs. A later episode may receive the rejected submission and
its report as history. Passing verification shows that the two programs agree
under these tests, but it does not show that humans can answer the question or
that the world is new.

\subsection{How the controller decides what to keep}
\label{app:retention}

Passing verification is not enough for a world to be kept. The controller
also requires that the agent finalized the submitted code and that the world
passes three retention checks against a comparison set. This set starts with
previously implemented worlds and submissions from earlier exploratory runs,
including failed ones, and grows with the campaign's own accepted worlds. It
does not include worlds from other campaigns running at the same time.

The three retention checks are:
\begin{enumerate}
\item The combination of decision variable, scene structure, and decision type
  must not exactly match a recorded entry.
\item The agent must name the most similar recorded world and explain the
  difference.
\item A separate comparison checks the world's descriptions and mechanism
  against protected records of earlier worlds. It flags specified combinations
  of operations and similarity scores above the threshold stored for each
  earlier world; it does not compare source code. The mechanism field is used
  in this comparison but not in the exact-match test of the first check.
\end{enumerate}
These checks limit reuse of recorded descriptions and mechanisms, but they do not
establish that a world is new.

The finalization record must match the hash of the submitted code. If it is
missing or does not match, the world is recorded as budget-incomplete, even if
it passes verification and retention. Finalization must happen before the
session deadline, but the controller can decide afterward. Incomplete
submissions, timeouts, and infrastructure failures are recorded separately from
accepted and rejected worlds. Automatic acceptance is not human approval and
does not add a world to the released dataset.

\clearpage
\section{Experimental Inputs and Shared Procedures}
\label[appendix]{app:experimental-details}

All three generation experiments supply the same three implementation demonstrations.
Profile-steered and spatially-steered generation additionally supply
text-only discovery profiles. We describe these inputs first, followed by
configurations, budgets, and post-generation replay. The feedback example sets,
feedback, and differences in feedback processing in model-feedback-steered generation are
described in \cref{app:model-feedback-inputs}.

\subsection{Implementation demonstrations}
\label{app:shared-code-examples}

The three implementation demonstrations provide few-shot examples of how to implement visual questions. Every episode in all three generation experiments
receives the same source files for circle contact, angle acuteness, and
counting with distractors. Each example contains \texttt{DESIGN.md},
\texttt{world.toml}, \texttt{renderer.py}, \texttt{prompts.py}, and
\texttt{oracle.py}. These are importable reference modules, not complete
standalone bundles. Generation and verification entry points and tests are
not included. Separate task instructions and self-checks explain how to
develop, repair, and submit a new world. \Cref{fig:shared-code-examples}
illustrates the supplied implementations.

The pixel-only entry point, \texttt{decision\_from\_image(image)}, recovers a
quantity from the image, and the question mapping in \texttt{prompts.py}
converts it to an answer. It uses fixed public palette and style assumptions
and does not receive the scene specification. A separate
\texttt{verify\_example(image, scene)} wrapper compares the image measurements
with the scene specification.

\newcommand{\demoimage}[2]{%
  \begin{minipage}[t]{27mm}\centering\vspace{0pt}
    \sampleframe{26.2mm}{26.2mm}{#1}\par\vspace{1.5pt}
    {\sffamily\scriptsize\color{samplemuted}ANSWER}\enspace{\footnotesize\textbf{#2}}
  \end{minipage}}
\newcommand{\democard}[9]{%
  \samplecard{%
    \begin{minipage}[t]{56mm}\vspace{0pt}\demoimage{#3}{#4}\hfill\demoimage{#5}{#6}\end{minipage}\hfill
    \begin{minipage}[t]{\dimexpr\linewidth-59.5mm\relax}\vspace{0pt}
      {\sffamily\bfseries\small #1}\par\vspace{2pt}
      {\footnotesize\raggedright\setlength{\parskip}{2.5pt}%
      \textit{\textquotedblleft#2\textquotedblright}\par
      \textbf{Forward.} #7\par
      \textbf{Inverse.} #8\par
      \textbf{Agreement.} #9\par}
    \end{minipage}}}

\begin{figure}[!t]
\democard{Circle contact}{Are the two circles overlapping? Answer yes or no.}
  {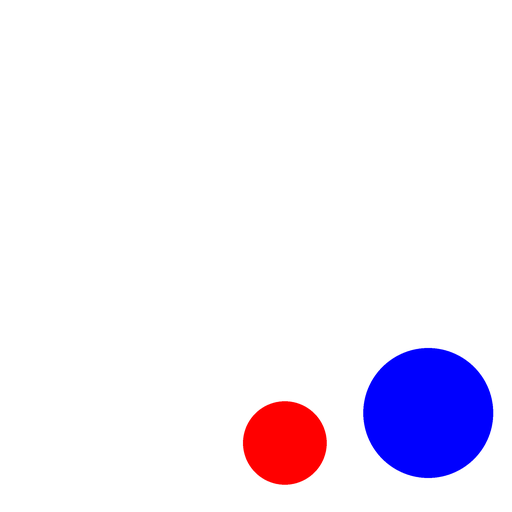}{no}
  {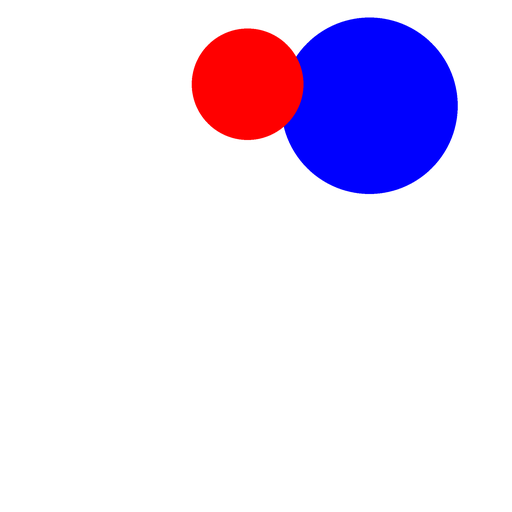}{yes}
  {Compares the distance between the two centers with the sum of the radii.}
  {Segments the colored disks, keeps only the rim pixels that border the
  white background, so the edge where red hides blue is ignored, and fits a circle to
  each rim by least squares.}
  {Signed gaps of $40$ and $-20$ pixels in the scene; $40.61$ and $-19.31$
  measured from the images.}
\democard{Angle acuteness}{Is the angle acute? Answer yes or no.}
  {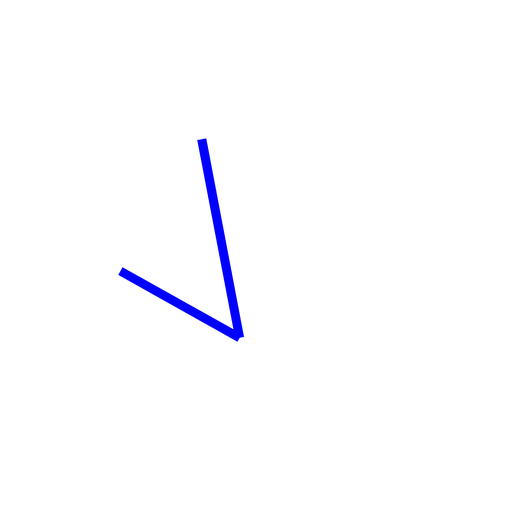}{yes}
  {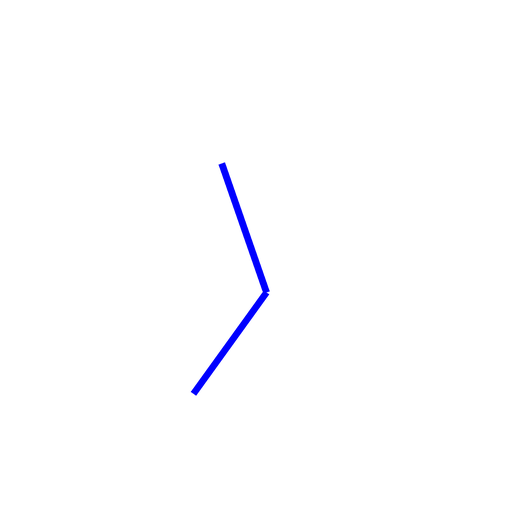}{no}
  {Compares the angle in the scene specification with $90^\circ$.}
  {Separates the blue strokes, fits two lines with RANSAC, refines their
  directions away from the corner, and orients both rays away from the
  vertex, which distinguishes the angle from its supplement.}
  {Angles of $50^\circ$ and $125^\circ$ in the scene; $49.95^\circ$ and
  $125.06^\circ$ measured from the images.}
\democard{Counting with distractors}{How many red dots are there? Answer with a number.}
  {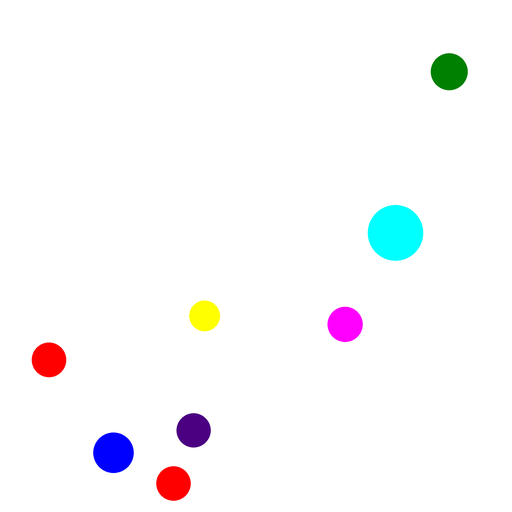}{2}
  {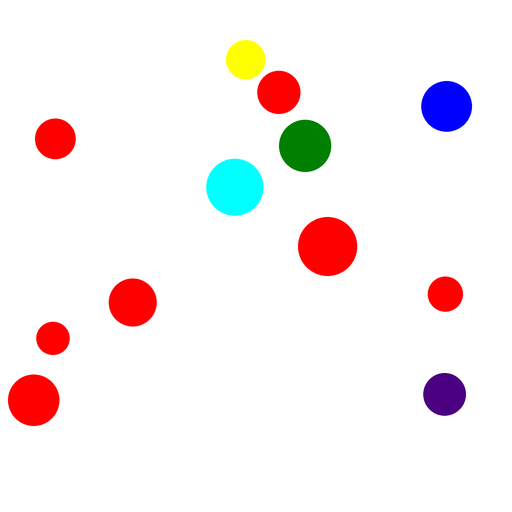}{7}
  {Returns the number of target disks in the scene specification.}
  {Assigns each pixel to the nearest palette color, labels four-connected
  components, discards components under 300 pixels, and counts the red ones.
  The sampler keeps disks apart so that components do not merge.}
  {Counts of 2 and 7 from both programs.}
\caption{The three implementation demonstrations. The instances were rendered
for this paper from the unchanged source files; agents received the source
files, not these images.}
\label{fig:shared-code-examples}
\end{figure}

\subsection{Discovery profiles}
\label{app:profile-seed-questions}

Each discovery profile provides instructions about the kinds of questions
to generate and five text-only example questions
(\cref{tab:discovery-profiles}). The assigned profile remains fixed throughout
a campaign, and all five examples are supplied together. These inputs are
separate from the three implementation demonstrations.

\begin{table}[H]
\caption{Discovery profiles shared by profile-steered and spatially-steered generation. Each profile defines a family
of questions through an intended computation and five text-only examples. The
table illustrates each profile with a question. \Cref{fig:profile-seeds} shows the stored
images of all examples.}
\label{tab:discovery-profiles}
\centering
\scriptsize
\renewcommand{\arraystretch}{1.02}
\begin{tabular*}{\linewidth}{@{\extracolsep{\fill}}lll@{}}
\toprule
Profile & Target computation & Illustrative question \\
\midrule
Tracing & Follow a visible path or network. &
Which checkpoint occurs first on the marked path? \\
Topology & Recover holes, enclosure, or connectivity. &
Does removing the marked link disconnect the endpoints? \\
Correspondence & Match parts or attributes across panels. &
Which part preserves the reference relation across panels? \\
Search & Find the unique item meeting the constraints. &
Which object alone satisfies all shown constraints? \\
State tracking & Track identity, position, or state over steps. &
Where does the marked object end after the updates? \\
Measurement & Read and compare quantities. &
Which item exceeds both displayed thresholds? \\
Prior conflict & Report visible features despite expectations. &
How many sides does the pictured sign visibly have? \\
Global structure & Combine distributed evidence or negative space. &
Which symbol is formed by the negative space? \\
Declared transform & Apply an explicitly stated rearrangement. &
Which symbol results after the stated unwrapping? \\
\bottomrule
\end{tabular*}
\end{table}

\paragraph{Profile construction and selection.}
\label{app:profile-construction}

We generated 88 candidate seed questions with author review. Each
candidate was implemented with a renderer and a pixel-only inverse program, and
we checked that the two agreed. Of the 88, 27 were adapted from VLMsAreBlind
\citep{rahmanzadehgervi2025blind} and VLMsAreBiased \citep{vo2026biased}. The
rest cover basic visual operations (path tracing, topology, correspondence,
search, and state tracking), scientific figures and charts, global structure,
and declared transformations. We grouped the candidates by the computation they
require into the nine profiles in \cref{tab:discovery-profiles}. Author review
removed 16 candidates, leaving 72. For each profile, we then selected five with
a fixed seeded hash ranking. Profiles with exactly five candidates kept all of
them. The resulting 45 questions and profile instructions were fixed before the
campaigns began. Profiles may overlap and do not cover all possible visual
tasks.

Ten of the 45 example questions are adapted from these two
benchmarks, written as new question texts without copying benchmark images:
five from VLMsAreBlind (Tracing 1--2, Topology 1--2, and Global structure 1)
and all five prior-conflict questions from VLMsAreBiased. The other 35 come
from the remaining candidates. Because both benchmarks also appear in the
external evaluation (\cref{app:sft-external}), transfer to them is closer to
the training distribution than transfer to the other benchmarks.

\Cref{fig:profile-seeds} shows one stored image for each of the 45 example
questions. Agents received the profile instructions and the question texts, not
these images, the answers, or the implementations; the question texts are in
the code repository. Agents could also receive code and images from worlds
generated during the campaign, as described in \cref{app:campaign-inputs}.

\definecolor{seedframe}{HTML}{D5D9DC}
\definecolor{seedmuted}{HTML}{5F6870}
\newcommand{\profileseedimg}[1]{%
  {\setlength{\fboxsep}{0pt}\setlength{\fboxrule}{.4pt}%
  \fcolorbox{seedframe}{white}{\includegraphics[width=21.4mm,height=21.4mm]{#1}}}}
\newcommand{\profileseedstrip}[7]{%
  \noindent
  \begin{minipage}[c]{25mm}\raggedright
    {\sffamily\bfseries\small #1}\par\vspace{1pt}
    {\scriptsize\color{seedmuted}#2\par}
  \end{minipage}\hfill
  \begin{minipage}[c]{113mm}%
    \profileseedimg{#3}\hfill\profileseedimg{#4}\hfill\profileseedimg{#5}\hfill
    \profileseedimg{#6}\hfill\profileseedimg{#7}%
  \end{minipage}\par\vspace{1.3mm}}

\begin{figure}[p]
\centering
\profileseedstrip{Tracing}{Follow a visible path or network to determine its order, destination, or connections.}
  {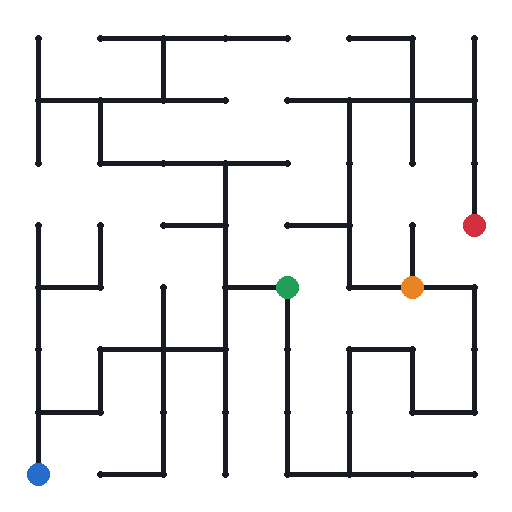}
  {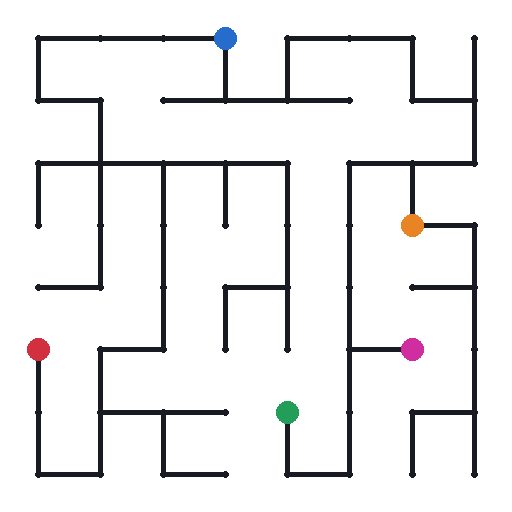}
  {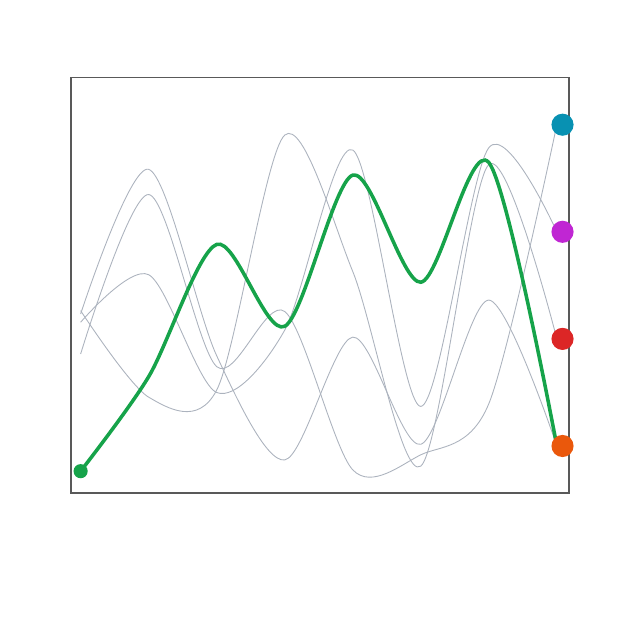}
  {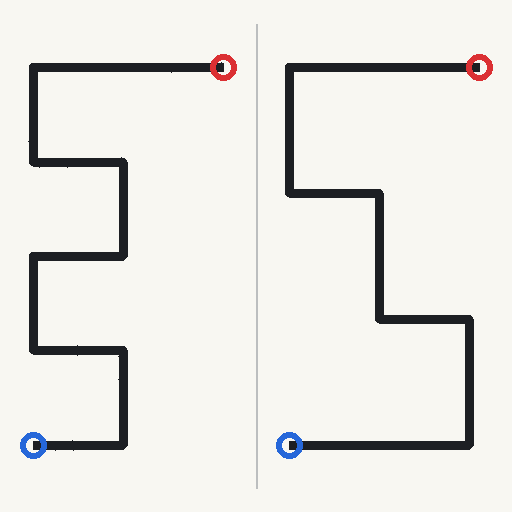}
  {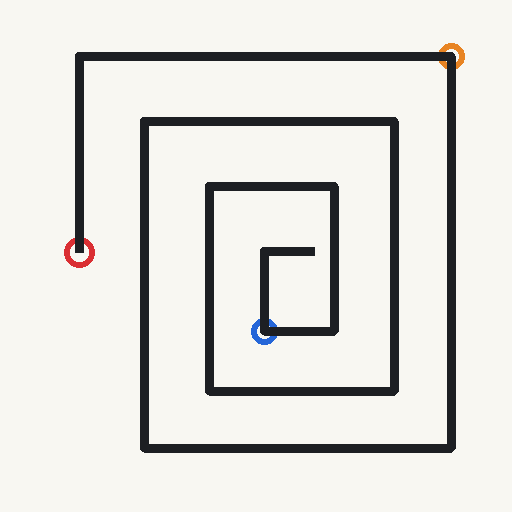}
\profileseedstrip{Topology}{Recover holes, enclosure, or connectivity from the image.}
  {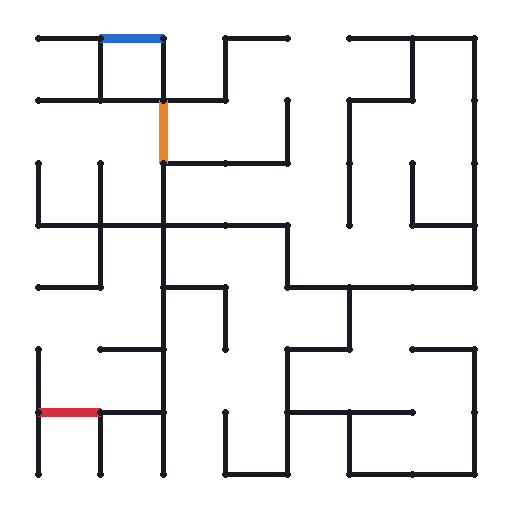}
  {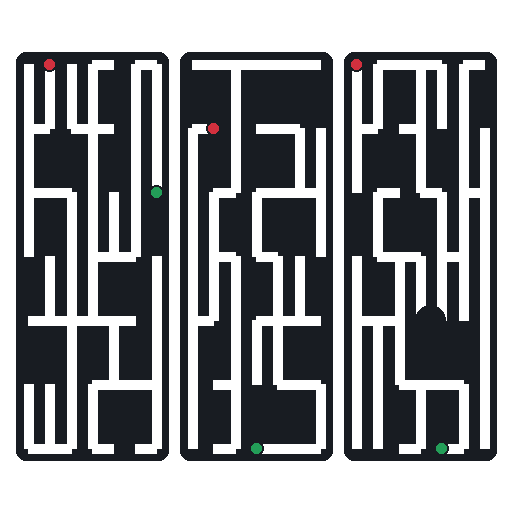}
  {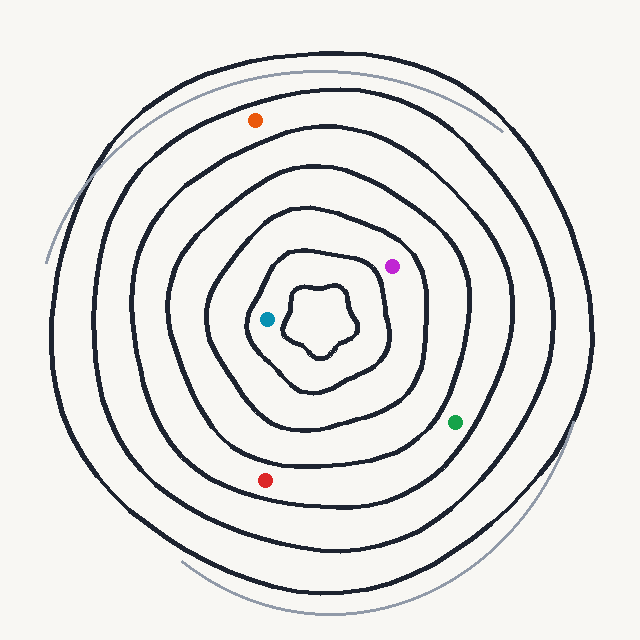}
  {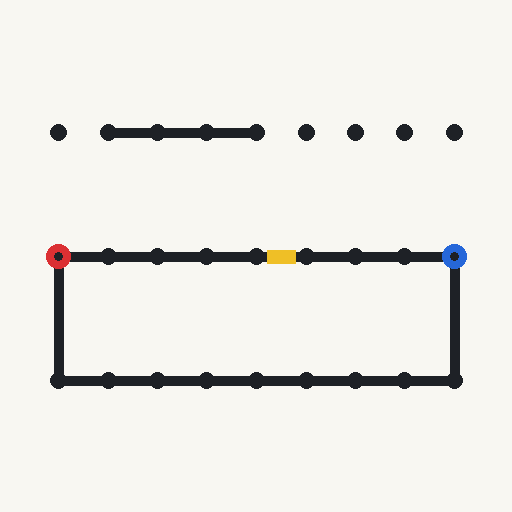}
  {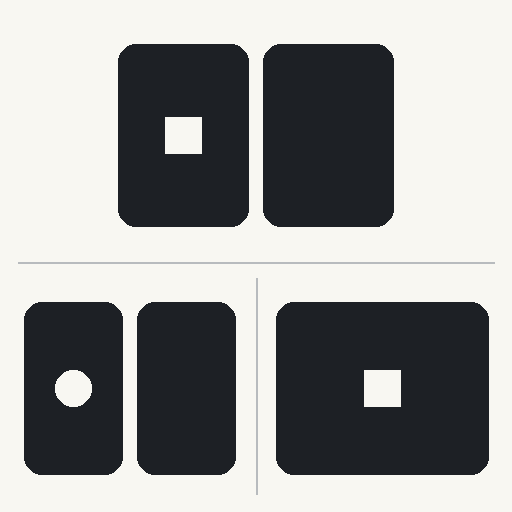}
\profileseedstrip{Correspondence}{Match parts or attributes across panels using the relation specified in the question.}
  {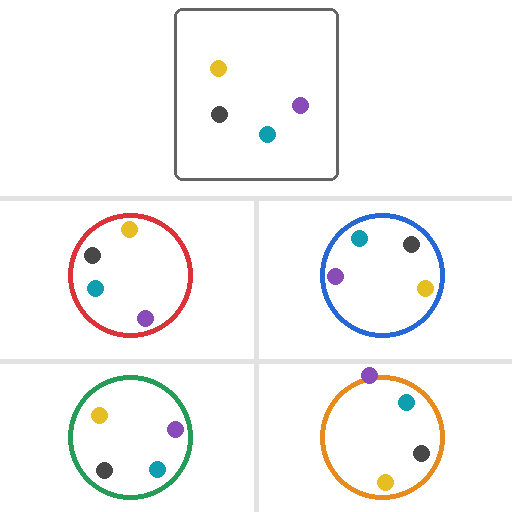}
  {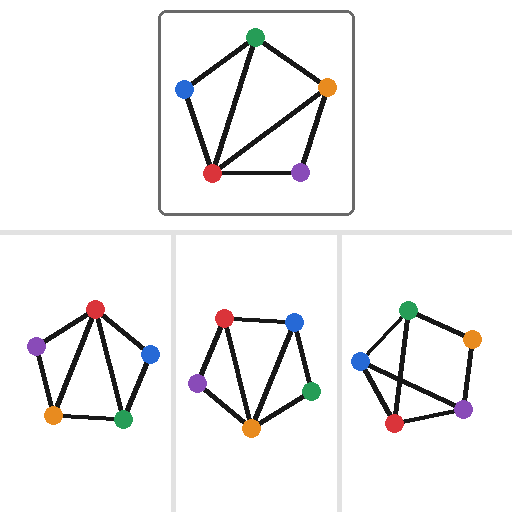}
  {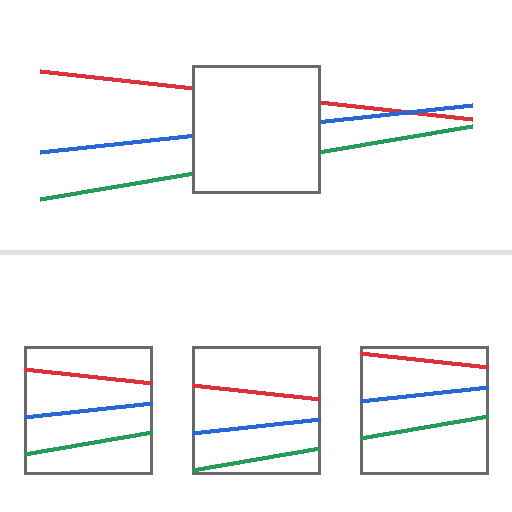}
  {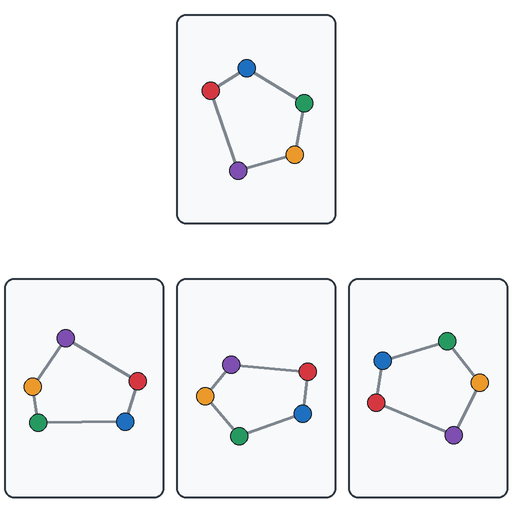}
  {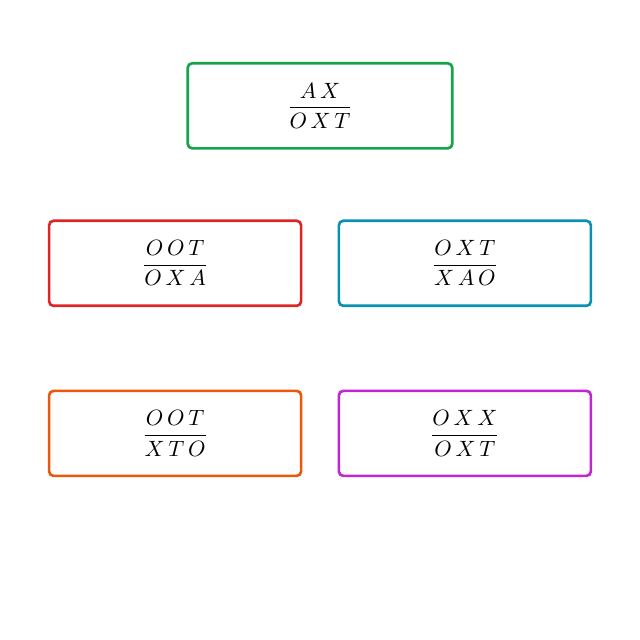}
\profileseedstrip{Search}{Find the unique item that satisfies the stated visual constraints.}
  {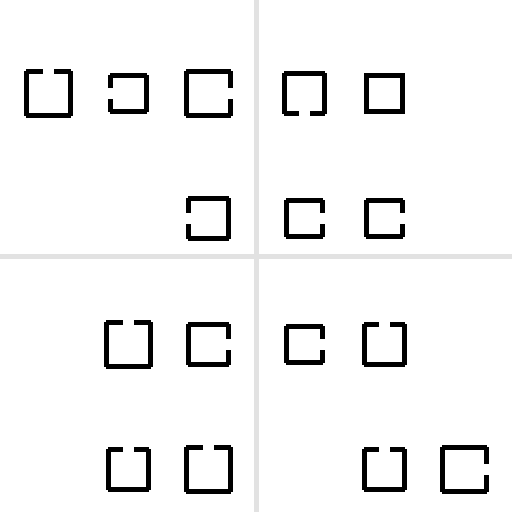}
  {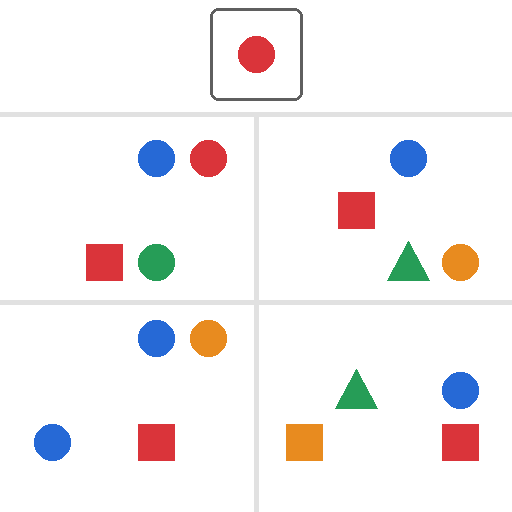}
  {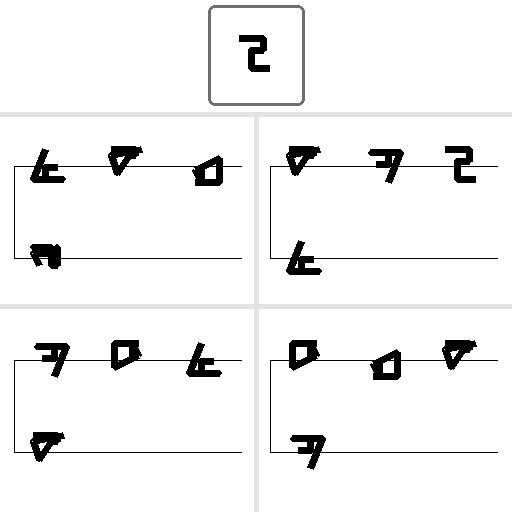}
  {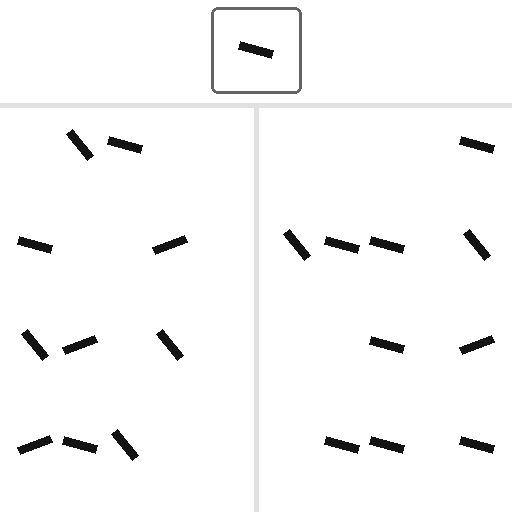}
  {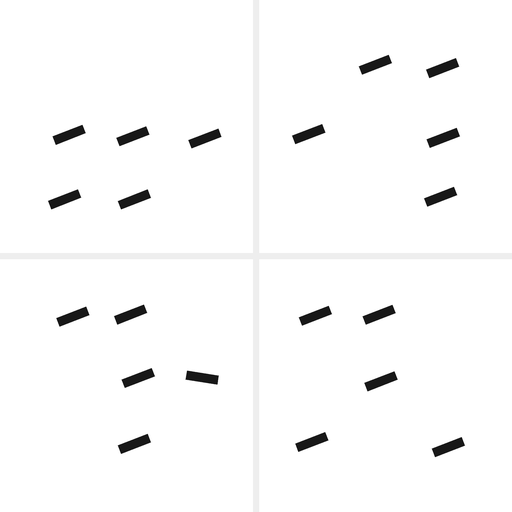}
\profileseedstrip{State tracking}{Track identity, position, or state across a sequence of displayed steps.}
  {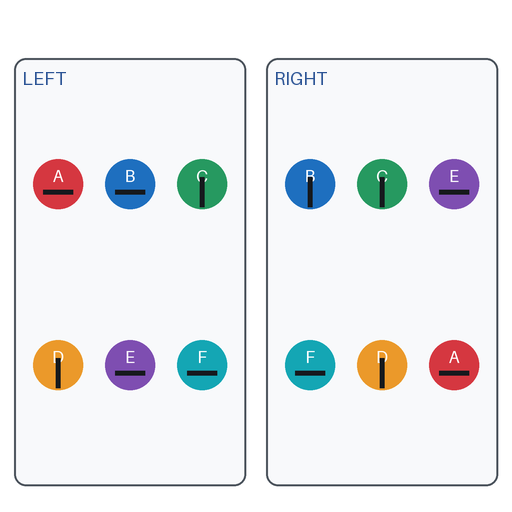}
  {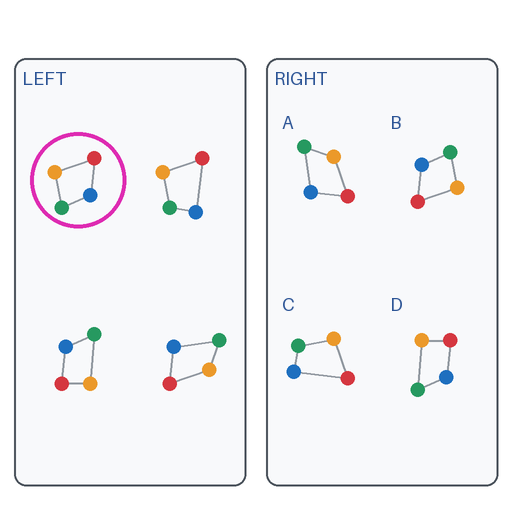}
  {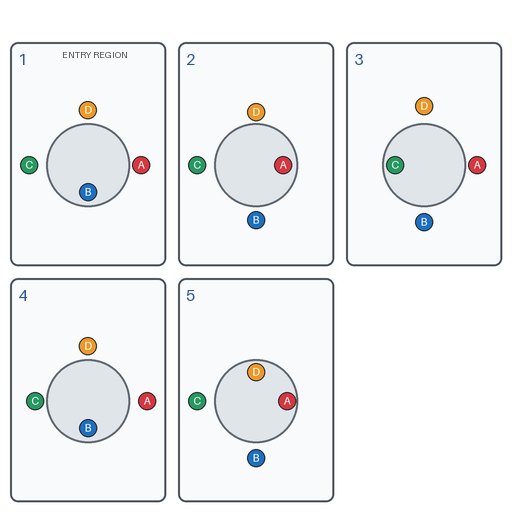}
  {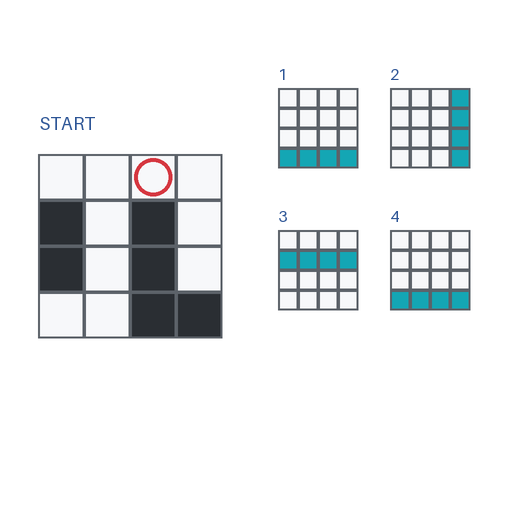}
  {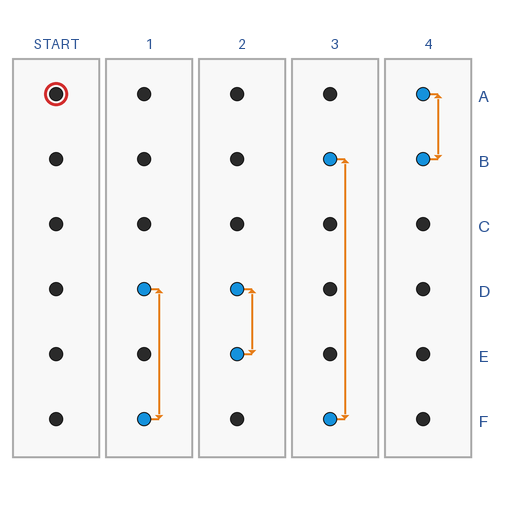}
\profileseedstrip{Measurement}{Read visual quantities and compare them using the stated criteria.}
  {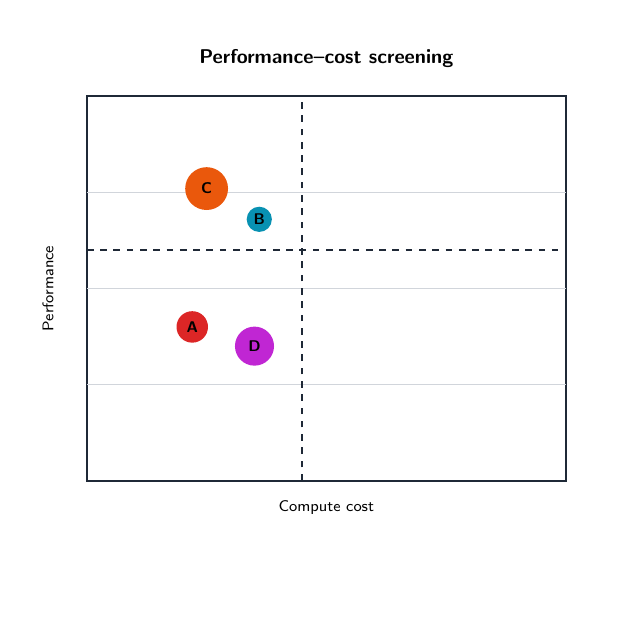}
  {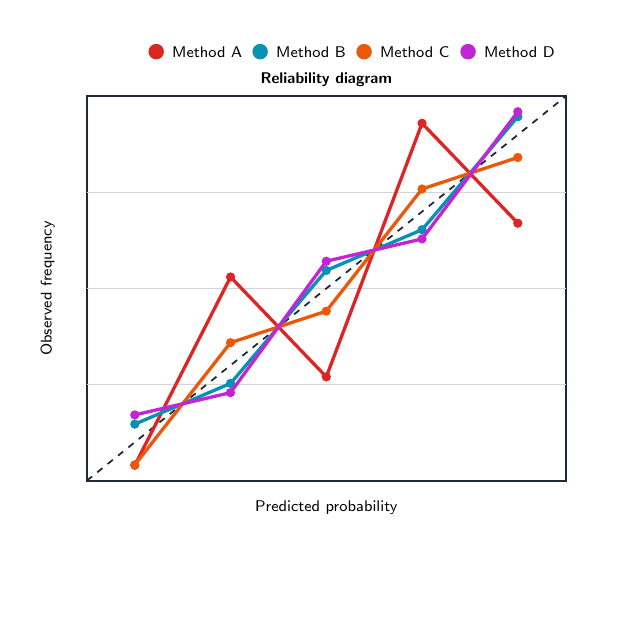}
  {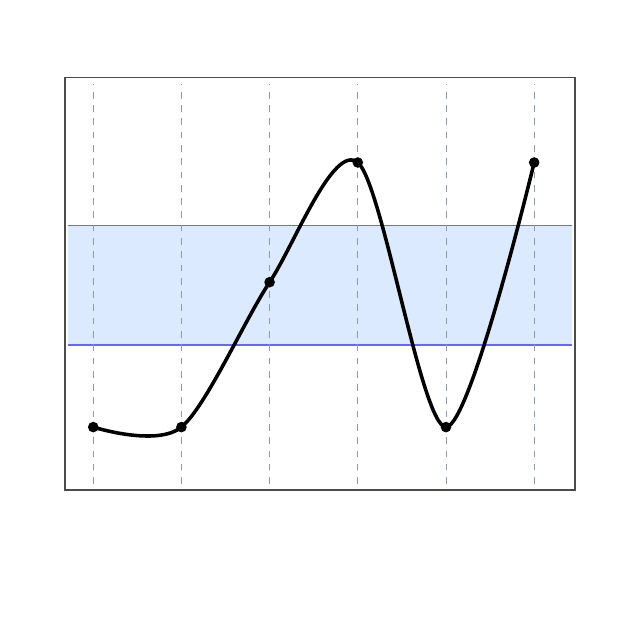}
  {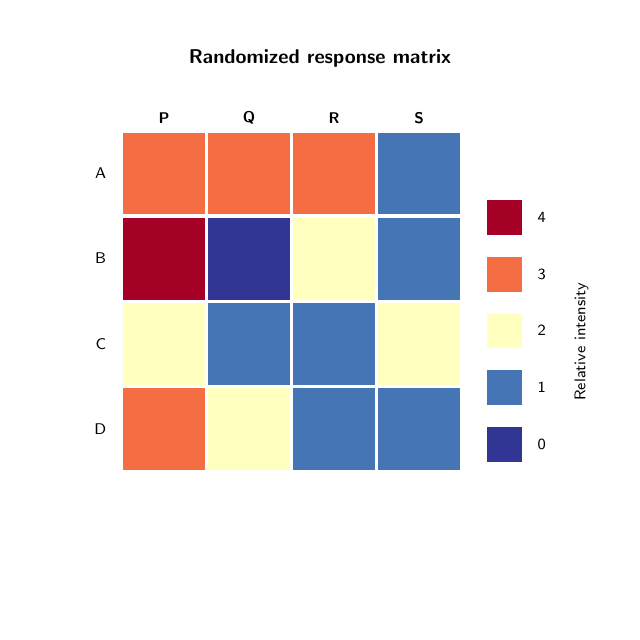}
  {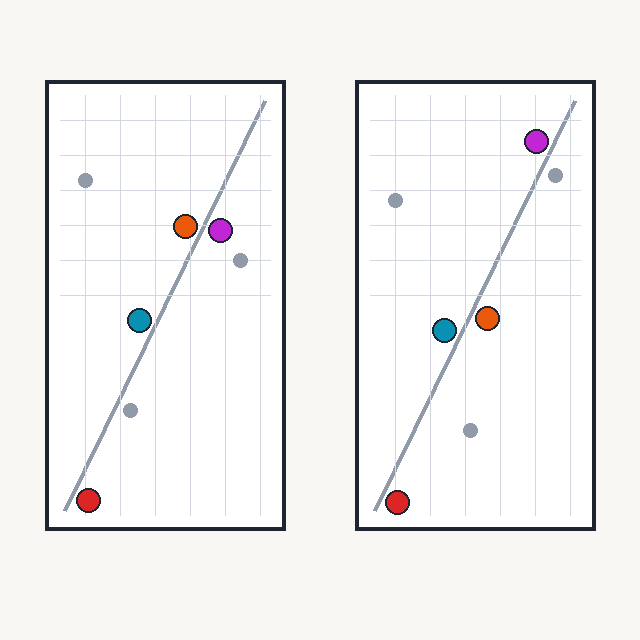}
\profileseedstrip{Prior conflict}{Report the features visible in the image, even when they differ from familiar expectations.}
  {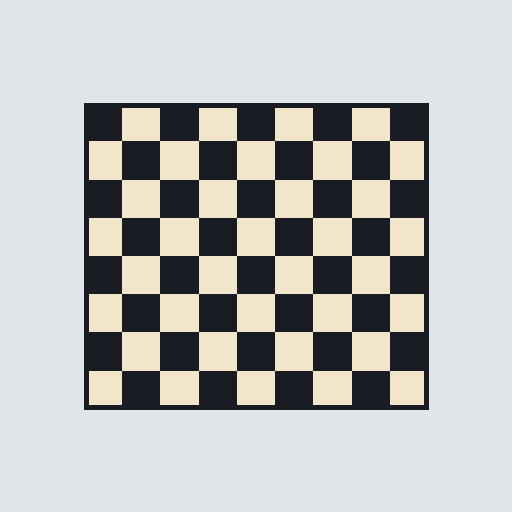}
  {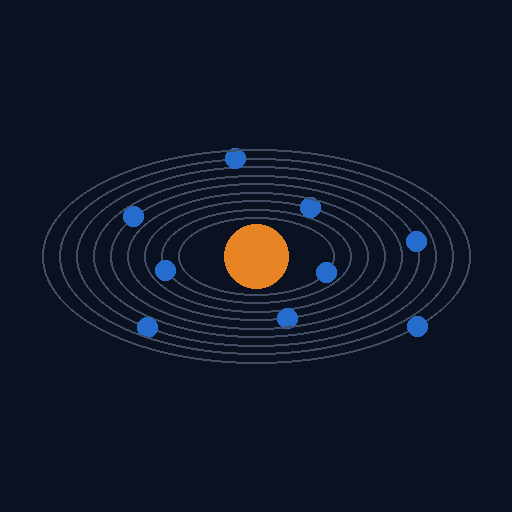}
  {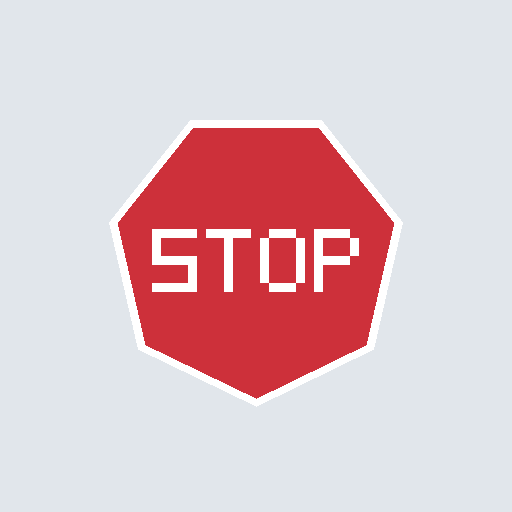}
  {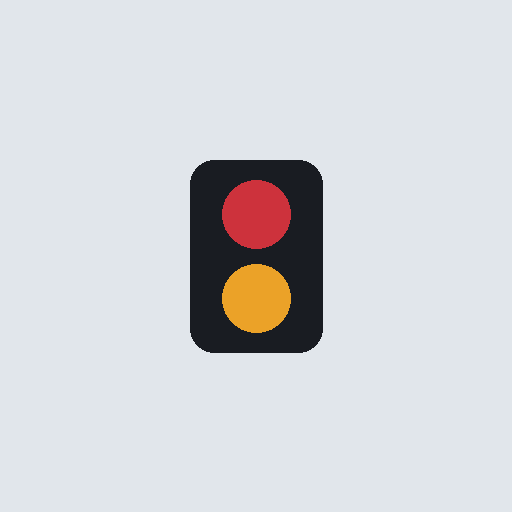}
  {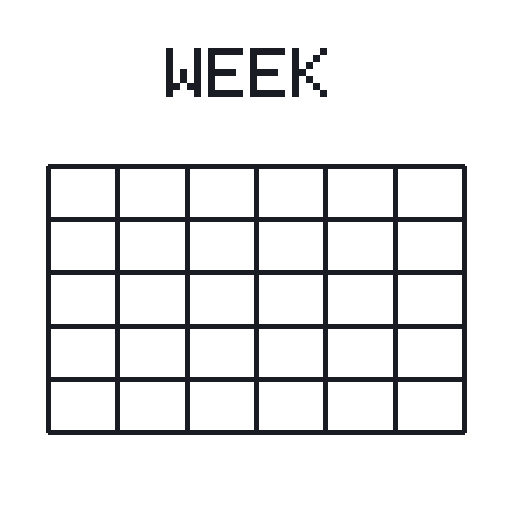}
\profileseedstrip{Global structure}{Combine spatially distributed evidence or negative space to identify the requested structure.}
  {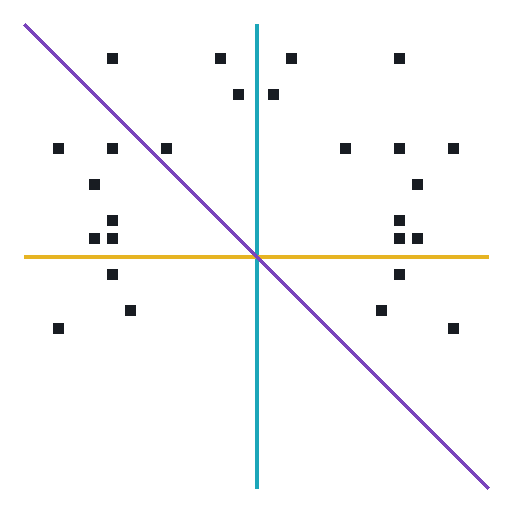}
  {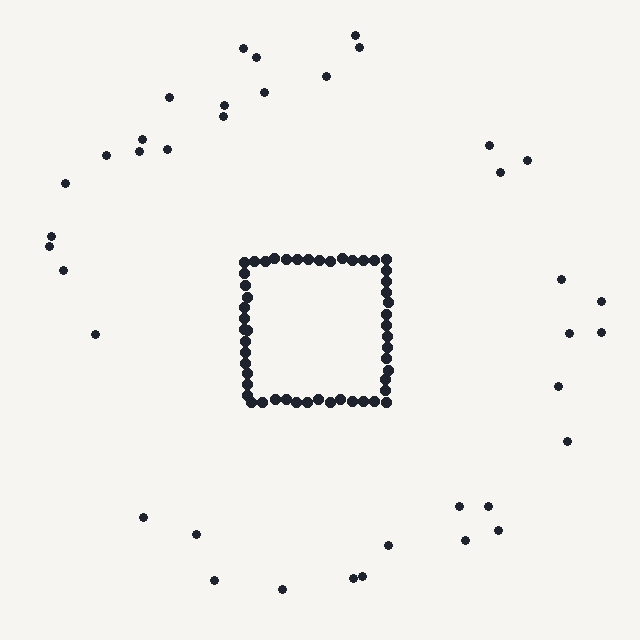}
  {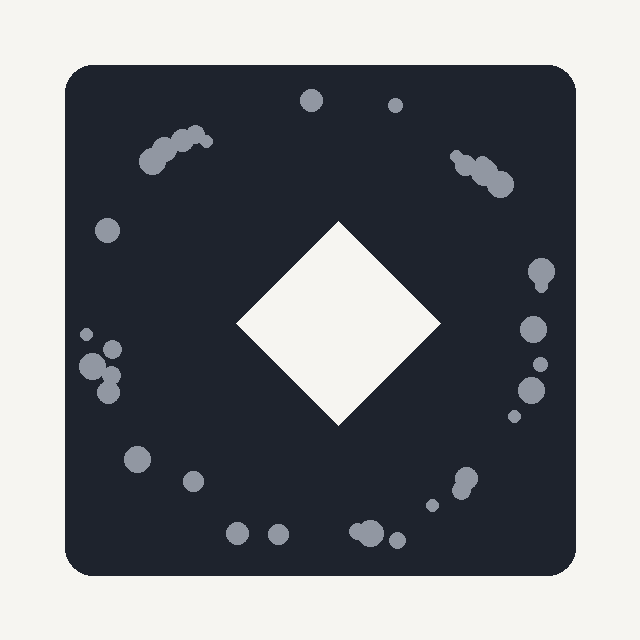}
  {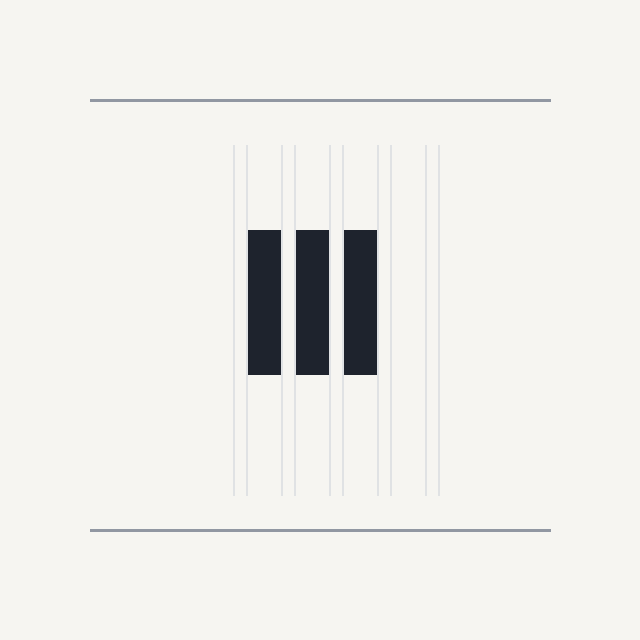}
  {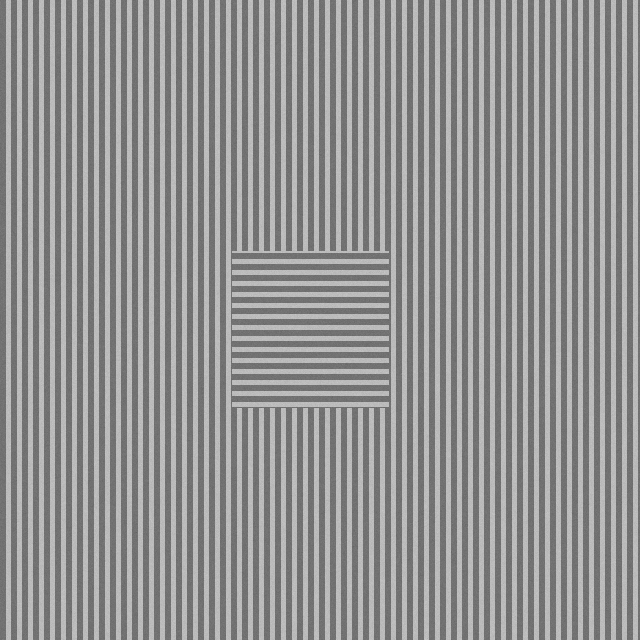}
\profileseedstrip{Declared transform}{Apply an explicitly stated rearrangement to determine the resulting visual structure.}
  {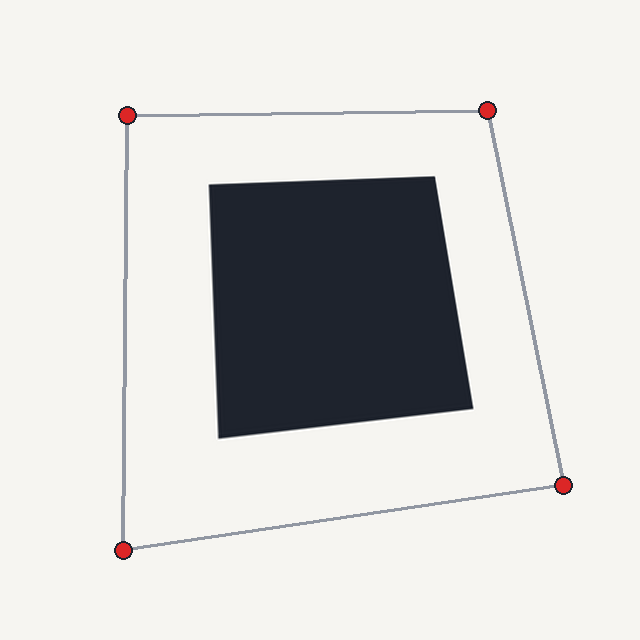}
  {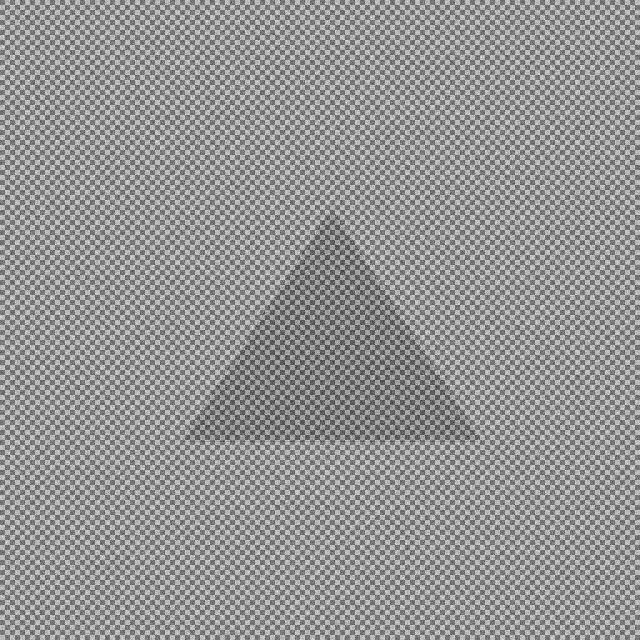}
  {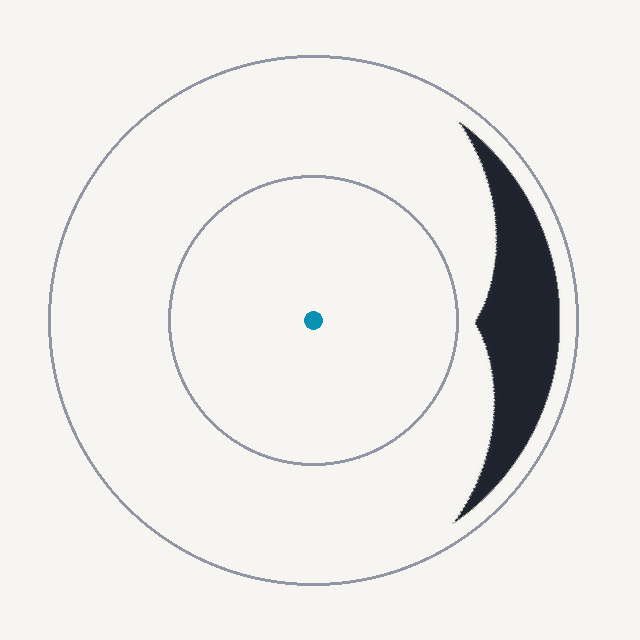}
  {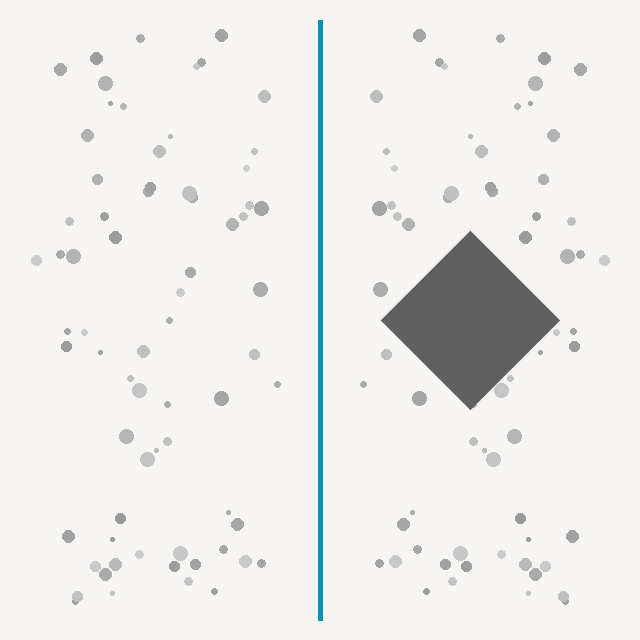}
  {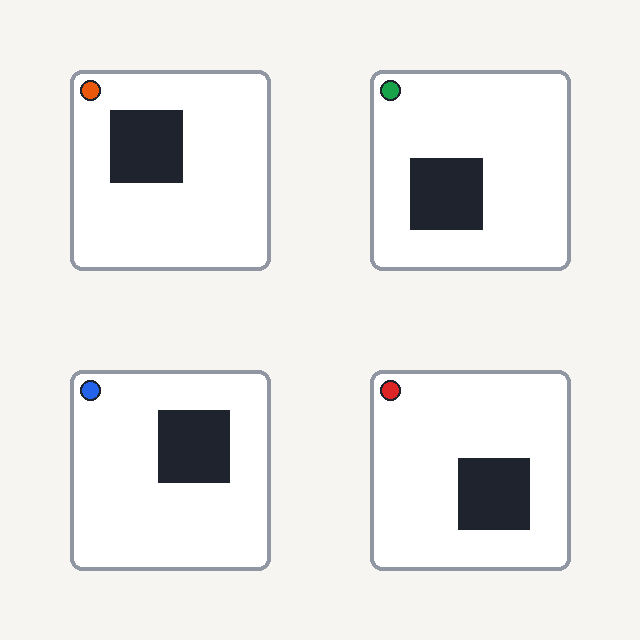}
\caption{The 45 example questions, five per discovery profile, each shown by
one stored image. Agents received only the question texts.}
\label{fig:profile-seeds}
\label{app:profile-seeds-declared-transform}
\end{figure}

\clearpage
\subsection{Model configurations}

Profile-steered and spatially-steered generation use the same
profiles, implementation demonstrations, world protocol, and sequential
controller. Spatially-steered generation additionally includes requests
about the spatial pattern of relevant image regions. The table below lists the
coding-agent configurations used in both experiments. The model-feedback-steered
experiment uses different campaign inputs and feedback, described in
\cref{app:model-feedback-inputs}.

\begin{center}
\begin{minipage}{0.98\linewidth}
\centering
\captionof{table}{Exact coding-agent configurations used in profile-steered
and spatially-steered generation. Two CLI versions are shown only where
they differed between the experiments.}
\label{tab:agent-configuration-versions}

\scriptsize
\setlength{\tabcolsep}{4pt}
\begin{tabularx}{\linewidth}{@{}lXp{0.34\linewidth}@{}}
\toprule
Configuration & Provider model identifier & Harness and CLI version \\
\midrule
\solhigh & \texttt{gpt-5.6-sol} & Codex \texttt{0.146.1} / \texttt{0.147.0} \\
\solmax & \texttt{gpt-5.6-sol} & Codex \texttt{0.147.0} \\
\luna & \texttt{gpt-5.6-luna} & Codex \texttt{0.147.0} \\
\opus & \texttt{claude-opus-5} & Claude Code \texttt{2.1.224} \\
\deepseek & \texttt{deepseek/}\allowbreak\texttt{deepseek-v4-flash-0731} & OpenCode \texttt{1.18.11} \\
\bottomrule
\end{tabularx}
\end{minipage}
\end{center}

\subsection{Budgets and episode-hour accounting}
\label{app:time-accounting}

Each coding-agent configuration receives a budget of six hours of
cumulative agent-session time for each discovery profile in
\cref{sec:profile-discovery,sec:support-steering-results} and for each feedback
example set in \cref{sec:model-feedback-results}. This is not a six-hour
wall-clock limit on the entire campaign.
Agent sessions in \cref{sec:profile-discovery,sec:support-steering-results} are
capped at 20 minutes. Before each episode, the controller sets the
session allowance to the smallest of the per-session cap, the unused
campaign agent-time budget, and the remaining campaign wall time after
reserving time for verification. It records this allowance in the agent's
task instructions and configures Harbor \citep{Harbor_Framework} to enforce the same timeout.
Episode-hours measure time spent in agent sessions,
including provider waiting time, but exclude final verification and later
analysis. Realized counts and rates appear in
\cref{tab:discovery-generation}.

\paragraph{Coding-agent token usage and cost.}
\Cref{tab:agent-token-usage} reports token usage and API costs for all
three generation experiments, summed over episodes. Fresh counts input
not read from cache, including \opus{} cache writes, and Output
includes reasoning tokens. \deepseek{} costs are recorded charges from
its metered API. \sol{}, \luna{}, and \opus{} ran under subscriptions,
so we estimate their costs at public API prices as of September 25,
2026, as Fresh $\times$ cache-write rate $+$ Cached $\times$
cache-read rate $+$ Output $\times$ output rate.

Write/read/output rates in USD per million tokens are 5.00/0.40/20.00 for \sol{}, 0.25/0.02/1.20 for \luna{}, and 6.25/0.50/25.00 for \opus{}. Fresh tokens not written to cache would cost 4.00, 0.20, and 5.00 per million instead. \opus{} sessions that hit the time limit reported only partial output, so its spatially-steered
estimate is a lower bound.

\begin{table}[H]
\centering
\caption{Coding-agent token usage (millions) and cost (USD), summed over episodes. Italicized costs with an asterisk are estimates.}
\label{tab:agent-token-usage}
\begingroup
\footnotesize
\setlength{\tabcolsep}{3pt}
\resizebox{\linewidth}{!}{%
\begin{tabular}{@{}lrrrrrrrrrrrr@{}}
\toprule
& \multicolumn{4}{c}{Profile-steered}
& \multicolumn{4}{c}{Spatially-steered}
& \multicolumn{4}{c}{Model-feedback-steered} \\
\cmidrule(lr){2-5}
\cmidrule(lr){6-9}
\cmidrule(l){10-13}
Configuration
& Fresh & Cached & Output & Cost (\$)
& Fresh & Cached & Output & Cost (\$)
& Fresh & Cached & Output & Cost (\$) \\
\midrule
\solhigh
& 31.7 & 582.4 & 6.0 & \textit{511.46}\textsuperscript{*}
& 35.2 & 744.3 & 6.3 & \textit{599.72}\textsuperscript{*}
& 8.0 & 129.5 & 1.6 & \textit{123.80}\textsuperscript{*} \\
\solmax
& 28.1 & 597.4 & 6.6 & \textit{511.46}\textsuperscript{*}
& 32.5 & 709.7 & 6.9 & \textit{584.38}\textsuperscript{*}
& 7.8 & 150.7 & 1.7 & \textit{133.28}\textsuperscript{*} \\
\luna
& 47.9 & 853.7 & 7.5 & \textit{38.05}\textsuperscript{*}
& 43.0 & 1,013.6 & 7.6 & \textit{40.14}\textsuperscript{*}
& 8.0 & 229.4 & 1.8 & \textit{8.75}\textsuperscript{*} \\
\opus
& 20.7 & 537.6 & 11.3 & \textit{680.68}\textsuperscript{*}
& 21.8 & 670.3 & 8.7 & \textit{688.90}\textsuperscript{*}
& 5.8 & 186.7 & 2.0 & \textit{179.60}\textsuperscript{*} \\
\deepseek
& 35.5 & 860.8 & 9.8 & 31.56
& 29.9 & 374.8 & 5.8 & 16.31
& 10.9 & 126.7 & 1.4 & 2.99 \\
\bottomrule
\end{tabular}%
}
\endgroup
\end{table}

\subsection{Post-generation replay procedure}
\label{app:replay-procedure}

The 200-scene replay is a later check of a generated world, separate
from its initial final verification. We regenerate 200 instances using a
fixed replay random seed and compare the forward and inverse answers on scenes
not excluded by the declared ambiguity rule. The agreement and answer-class
requirements are described in \cref{app:held-out-verification}. We record each
world as passing replay, failing with a preserved failure record, or missing a
replay record. Missing records are reported separately rather than counted as
measured failures. Experiment-specific counts appear with the generation
results.

\paragraph{Scenes excluded by the ambiguity rule.}
Each replay record marks the scenes excluded by the world's declared ambiguity
rule. \Cref{tab:ambiguity-exclusion} summarizes the excluded fraction of the
200 replay scenes per replay-verified world. Most worlds exclude nothing, and
worlds excluding more than half of their scenes are rare in every experiment.
Worlds generated by \opus{} exclude more scenes than those of other
configurations: in profile-steered generation, their median excluded fraction
is 12.5\% (mean 12.1\%), whereas the other four configurations have a median of
zero and means from 0.5\% to 7.0\%. These counts cover only scenes that a world emits
and then excludes, because scenes that a sampler rejects before emitting them
cannot be observed here.

Excluded scenes are not used as evaluation instances. The five evaluation
instances per world are drawn only from non-excluded replay rows; we confirmed
that none of the 6,490 profile-steered and 4,370 spatially-steered
evaluation instances is an excluded scene. The training pipeline reads the
same filtered replay manifests, which contain no excluded rows in any
profile-steered replay record.

\begin{table}[H]
\centering
\caption{Fraction of the 200 replay scenes excluded by each world's
declared ambiguity rule, over replay-verified worlds. Columns $>$x\% count
worlds whose excluded fraction exceeds x\%.}
\label{tab:ambiguity-exclusion}
\small
\setlength{\tabcolsep}{4pt}
\begin{tabular}{@{}lrrrrrrrr@{}}
\toprule
Experiment & Worlds & Median & Mean & P90 & Max & $>$10\% & $>$25\% & $>$50\% \\
\midrule
Profile-steered & 1,301 & 0.0 & 4.1 & 16.5 & 62.0 & 223 & 43 & 4 \\
Spatially-steered & 875 & 0.0 & 4.9 & 18.0 & 82.5 & 176 & 46 & 5 \\
Model-feedback-steered & 264 & 0.0 & 2.2 & 8.9 & 34.5 & 24 & 6 & 0 \\
\bottomrule
\end{tabular}
\end{table}

\clearpage
\section{How the Inverse Programs Solve Questions}
\label[appendix]{app:inverse-analysis}

This section reports a controlled image-substitution test
(\cref{app:inverse-mutation}), the repairs that inverse programs prompted during
generation (\cref{app:inverse-inloop}), a source analysis of 225 programs
(\cref{app:inverse-anatomy}), and worked examples
(\cref{app:inverse-worked-pipelines}). Unlike the executed tests, the source
analysis relies on model-assisted judgments.

\subsection{Controlled image-substitution test}
\label{app:inverse-mutation}

We test whether the inverse and forward program answer comparison correctly detects answer-changing rendering errors. For each selected world, we replace the intended image with an image from a different scene while leaving the intended scene specification and forward answer unchanged.

We select 100 replay-verified profile-steered worlds, 20 from each coding-agent configuration, covering all nine profiles in \cref{tab:discovery-profiles}. For each world we run three trials. Each trial takes an intended scene $A$ and tests three substituted images: a different scene $B$ with the same generated answer (but with a different image than $A$), a scene $C$ with a
different visible answer, and the original rendered image of $A$. All three use the question text of $A$. The forward program and prompt always receive $A$.

Every check behaved as intended in all 300 trials; \cref{fig:inverse-mutation-example} shows two of the worlds. When the image was swapped for one with a different answer, the checks that ignore the image still passed and the inverse answer correctly disagreed with the forward answer. When the image was swapped for one with the same answer, or kept as the same image, the inverse and forward answers agreed.

\definecolor{sampleok}{HTML}{2F7D4F}
\definecolor{samplebad}{HTML}{B3372F}
\newcommand{\substimage}[5]{
  \begin{minipage}[t]{42.5mm}\centering\vspace{0pt}
    \sampleframe{41.7mm}{35mm}{#1}\par\vspace{2.5pt}
    {\sffamily\scriptsize\color{samplemuted}\MakeUppercase{#2}}\par\vspace{1pt}
    {\footnotesize forward \textbf{#3}\enspace\textperiodcentered\enspace inverse \textbf{#4}}\par\vspace{1pt}
    #5
  \end{minipage}}
\newcommand{\substagree}{{\sffamily\bfseries\scriptsize\color{sampleok}AGREE\enspace$\checkmark$}}
\newcommand{\substdisagree}{{\sffamily\bfseries\scriptsize\color{samplebad}DISAGREE\enspace$\times$}}
\newcommand{\substcard}[8]{%
  \samplecard{%
    \sampletag{#1}\enspace{\sffamily\bfseries\small #2}\par\vspace{3pt}
    {\footnotesize\raggedright #3\par}\vspace{4pt}
    \noindent\substimage{#4}{Intended image}{#7}{#7}{\substagree}\hfill
    \substimage{#5}{Substitute, same answer}{#7}{#7}{\substagree}\hfill
    \substimage{#6}{Substitute, different answer}{#7}{#8}{\substdisagree}}}

\begin{figure}[!htb]
\substcard{Counting}{Stovetop Burner Count}
  {The first two images both show three burners; the third shows four.}
  {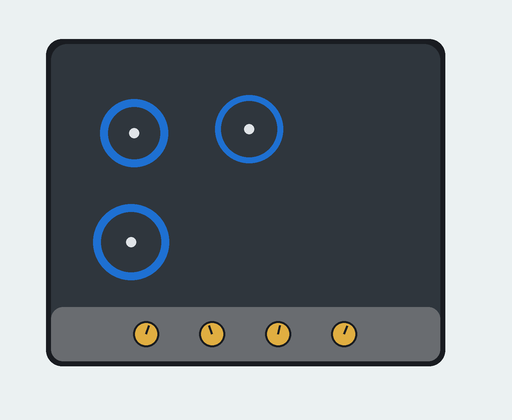}
  {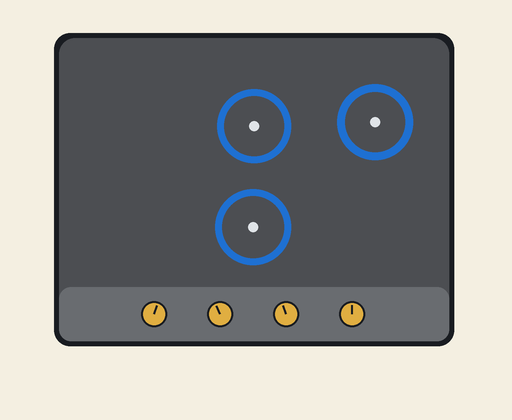}
  {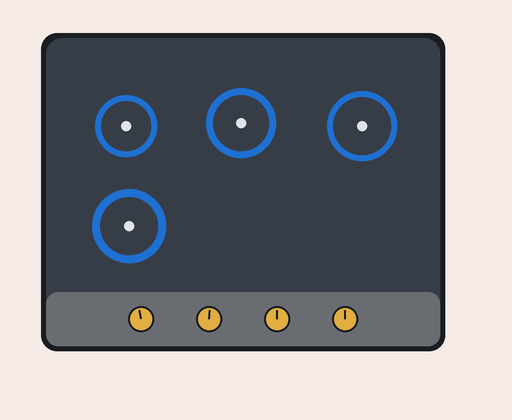}
  {3}{4}
\substcard{Topology}{Marker Region Partition}
  {The question asks whether four markers occupy exactly two connected regions
  of white space. The first two images differ in wall geometry and marker
  placement but both answer no; in the third the walls connect the regions
  differently.}
  {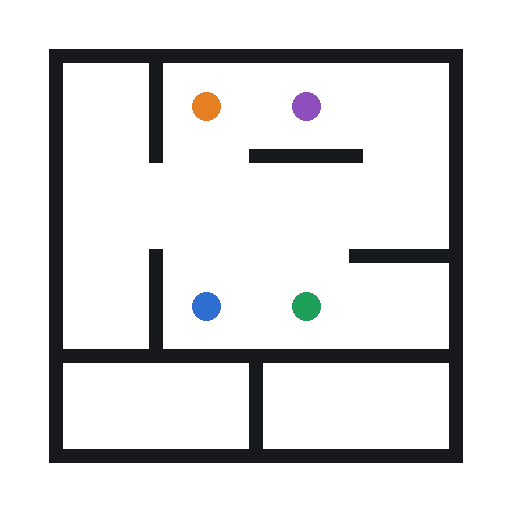}
  {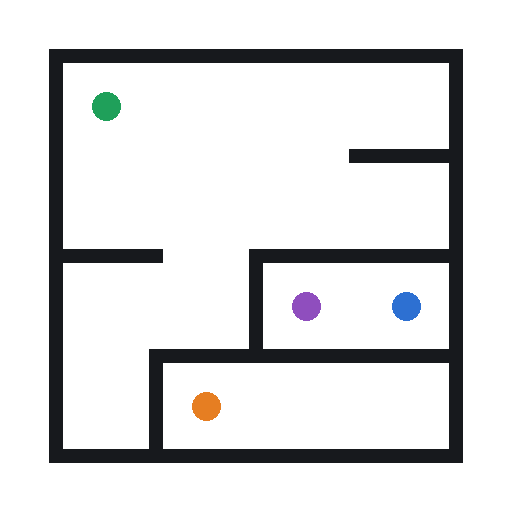}
  {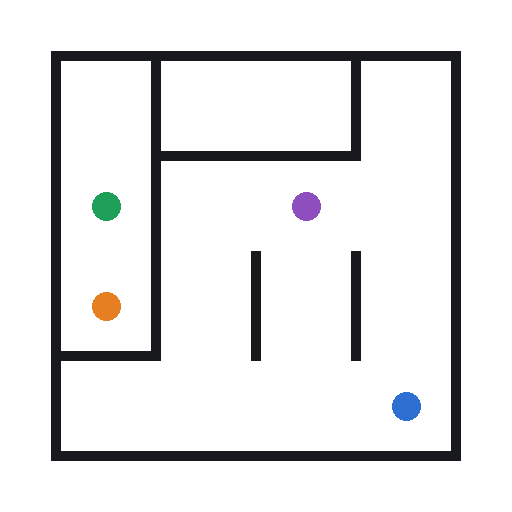}
  {no}{yes}
\caption{Two worlds from the image-substitution test. The forward program
always reads the intended scene, so its answer does not change. The inverse
program reads the image: it agrees when the substituted image shows the same
answer and disagrees when it shows a different one.}
\label{fig:inverse-mutation-example}
\label{fig:inverse-mutation-topology}
\end{figure}

\subsection{Repairs prompted by the inverse program during generation}
\label{app:inverse-inloop}

While the controlled test above measures sensitivity, this analysis looks at what
the inverse program did in the actual campaigns. We searched the recorded tool
outputs, not the agents' own explanations, of every agent session in
profile-steered and spatially-steered generation for a total of 2,605 sessions across
the five coding-agent configurations. No session transcript was missing.

\paragraph{Definitions.} A session contains an \emph{inverse failure} if the
inverse program, run on an ordinary generated scene, either returned an
answer different from the forward program (an answer disagreement) or
raised an error or abstained. We excluded four kinds of events that are
not failures on ordinary scenes. These are deliberate tests on blank,
corrupted, mutated, or masked images, import and syntax errors, failures
of other checks, and agents re-reading reports from earlier episodes. A
failure counts as \emph{repaired} if the agent then edited the world's
code and a later check in the same session passed. We classify each repair
by the files edited between the failure and the passing check. A hand
check of 30 randomly selected flagged sessions, ten from each of the three
agent harnesses' log formats, found all 30 to be genuine. Recall was not
measured, so the counts are lower bounds.

\begin{table}[H]
\centering
\caption{Inverse failures and repairs by coding-agent configuration, pooled over profile-steered and spatially-steered generation. \emph{Disagreement}: sessions in which the inverse program returned a different answer from the forward program; \emph{any failure} also counts errors and abstentions. \emph{Repaired} counts accepted worlds whose session contains a failure followed by a repair; \emph{All} counts all accepted worlds; \emph{Share} is Repaired/All.}
\label{tab:inverse-inloop}
\small
\begin{tabular}{@{}lrrrrrr@{}}
\toprule
& \multicolumn{3}{c}{Agent sessions} & \multicolumn{3}{c}{Accepted worlds} \\
\cmidrule(lr){2-4}\cmidrule(l){5-7}
Configuration & All & Disagreement & Any failure & Repaired & All & Share (\%) \\
\midrule
\solhigh & 751 & 29 & 248 & 246 & 743 & 33.1 \\
\solmax & 517 & 14 & 158 & 144 & 490 & 29.4 \\
\luna & 429 & 57 & 194 & 141 & 344 & 41.0 \\
\opus & 451 & 41 & 66 & 44 & 374 & 11.8 \\
\deepseek & 457 & 99 & 138 & 74 & 283 & 26.1 \\
\midrule
Total & 2,605 & 240 & 804 & 649 & 2,234 & 29.1 \\
\bottomrule
\end{tabular}
\end{table}

\begin{table}[H]
\centering
\caption{What the agent changed in each repair, classified by the world files edited between the first inverse failure and the passing check. \emph{Other} combines a question-text or answer-mapping edit with renderer or sampler edits.}
\label{tab:inverse-fix-targets}
\small
\begin{tabular}{@{}lrrrrr@{}}
\toprule
Configuration & Repairs & Inverse only & Inverse + renderer/sampler & Renderer/sampler only & Other \\
\midrule
\solhigh & 248 & 137 & 63 & 42 & 6 \\
\solmax & 155 & 88 & 47 & 16 & 4 \\
\luna & 188 & 90 & 67 & 28 & 3 \\
\opus & 65 & 23 & 22 & 15 & 5 \\
\deepseek & 105 & 48 & 32 & 20 & 5 \\
\midrule
Total & 761 & 386 & 231 & 121 & 23 \\
\bottomrule
\end{tabular}
\end{table}

\begin{figure}[H]
\centering
\newcommand{\catchimg}[1]{\raisebox{-.5\height}{\includegraphics[height=21mm]{figures/assets/#1}}}
\newcommand{\catchfail}{\textcolor{failred}{\textbf{fails}}}
\newcommand{\catchpass}{\textcolor{black!60!green}{\textbf{passes}}}
\setlength{\tabcolsep}{3pt}
\renewcommand{\arraystretch}{1.15}
\footnotesize
\begin{tabular}{@{}c@{\hspace{4pt}}c@{\hspace{8pt}}p{0.5\linewidth}@{}}
\toprule
Before repair & After repair & \\
\midrule
\catchimg{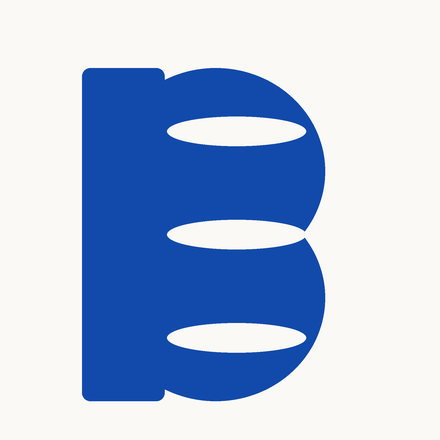} & \catchimg{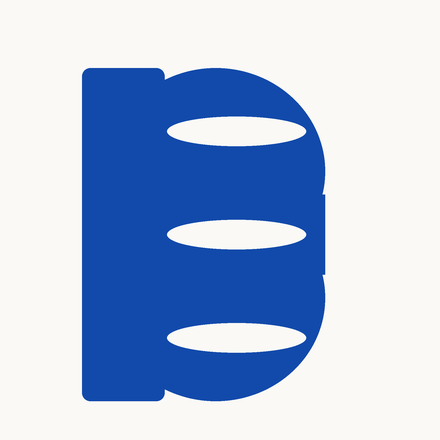} &
\textbf{(a) \solhigh{}}, ``How many separate white holes are fully enclosed inside the blue capital B?'' \newline
Before: forward 3, inverse 2; check \catchfail. The middle hole leaks into the background at the waist of the letter. \newline
Repair: the renderer closes the wall. After: 3 and 3; check \catchpass. \\
\midrule
\catchimg{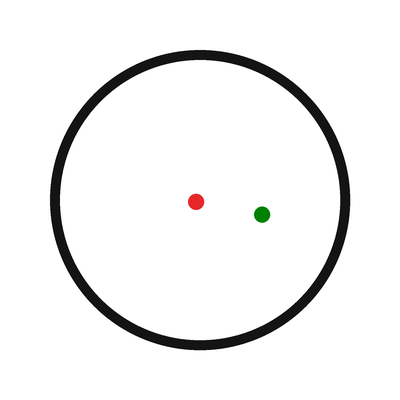} & \catchimg{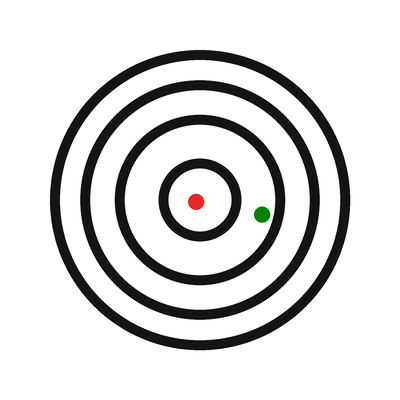} &
\textbf{(b) \deepseek{}}, ``Which colored dot is enclosed by more of the closed loops?'' \newline
Before: forward red (four loops against three), inverse green; check \catchfail. Rings were drawn smallest first, so each larger ring's white fill erased the inner rings (51 of 200 test scenes). \newline
Repair: draw rings largest first. After: red and red; check \catchpass. \\
\midrule
\catchimg{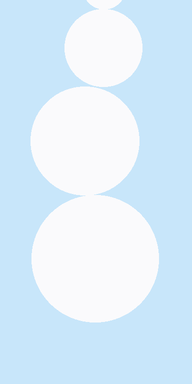} & \catchimg{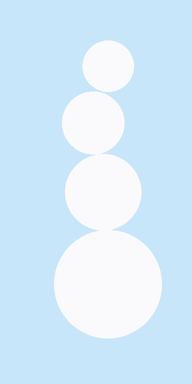} &
\textbf{(c) \deepseek{}}, ``How many snowballs make up this snowman?'' \newline
Before: forward 4, inverse 3; check \catchfail. Balls were stacked upward without a height check, so the head fell mostly above the canvas. \newline
Repair: resample sizes until the stack fits. After (same seed, new scene): 4 and 4; check \catchpass. \\
\bottomrule
\end{tabular}

\caption{Three further cases, from two coding-agent configurations, in which the inverse program failed during generation because the image itself was wrong or unreadable, and the agent repaired the renderer or sampler. Each row shows the same seed before and after the repair; images are regenerated from the agents' own code. Question texts are abbreviated.}
\label{fig:inverse-catch-more}
\end{figure}

\paragraph{Results.} Of the 2,605 sessions, 804 (30.9\%) contain an inverse
failure and 240 (9.2\%) an explicit answer disagreement
(\cref{tab:inverse-inloop}). Of the 804 sessions with a failure, 761 (94.7\%)
were followed by a repair. By
experiment, repaired sessions account for 370 of 1,331 accepted
profile-steered worlds (27.8\%) and 279 of 903 accepted
spatially-steered worlds (30.9\%). Nearly half of the 761 repairs (375,
49\%) edited the renderer or scene sampler, alone or together with other files;
the rest changed only the inverse program
(\cref{tab:inverse-fix-targets}). \Cref{fig:inverse-catch-more} shows three
further cases, from \solhigh{} and \deepseek{}, in which the image itself was wrong
or hard to read.

\paragraph{Scope.} A repair follows a failure in time, but this does not prove that the
failure alone caused it. Many failures reflect an inverse program too strict or
fragile for a valid image rather than a wrong image, and the agent's fix may
then change only the inverse program. Because renderer files sometimes also
compute the expected answer, an edit to them is not always a pure drawing
change. Tool output was truncated in many \luna{} sessions, so its counts
likely undercount failures and repairs more than those of other configurations.

\clearpage

\subsection{Source analysis of inverse programs}
\label{app:inverse-anatomy}
\label{app:inverse-study-design}

To see how inverse programs answer questions from images, we asked \luna{}
to read the code of 225 worlds. Each analysis session received one world's
question text, answer options, scene specification, generation code, renderer,
forward and inverse programs, three stored instances, and run metadata. It
traced how the image and the two answers were produced and filled a fixed
structured schema. \luna{} ran at maximum reasoning effort and read the code
without executing it. It also generated 45 of the 225 worlds.

The worlds are replay-verified worlds from profile-steered generation, five
for each of the 45 pairings of coding-agent configuration and profile. We first chose two per pairing (90 worlds)
and later added three more per pairing (135 worlds), preferring code that shared the fewest
identifiers with worlds already chosen for the same pairing (maximum Jaccard
distance). This widens the range of implementations, so the counts below describe
this sample rather than all 1,301 worlds. For the first 90 worlds, we also ran each
inverse program on its three stored images: all 270 answers matched the saved
records.

Most results below are \luna{}'s judgments from reading code, not measured
failure rates. The exceptions are the code-size metrics in
\cref{app:inverse-size}, which are computed directly from the source.

\subsubsection{What the inverse program can access}
\label{app:inverse-boundary}

The inverse program must answer from the image alone
(\cref{app:mechanics}). In all 225 worlds, the inverse program's entry point
takes only an image, cannot access the scene specification or recorded answer,
and imports no forward-program code (\cref{tab:inverse-information-boundary}). The analysis judged the two implementations
clearly separate in 204 worlds and partly separate in 21. None of the 21 reads
the scene specification or the recorded answer; instead, their inverse
programs re-implement the question's public rules, such as the stated
transform, the answer vocabulary, glyph templates, or the decision procedure.
Both groups often copy public constants such as color palettes (199 of the 204
clearly separate programs do so).

\begin{table}[H]
\centering
\caption{What the 225 inverse programs can access. All rows come from the
analysis model's reading of the source; the last two rows are qualitative
judgments.}
\label{tab:inverse-information-boundary}
\small
\begin{tabular}{@{}lr@{}}
\toprule
Check & Worlds \\
\midrule
Entry point takes only an image & 225 / 225 \\
No access to the scene specification & 225 / 225 \\
No access to the recorded answer & 225 / 225 \\
No import of forward-program code & 225 / 225 \\
Answer evidence judged visible in the image & 225 / 225 \\
Implementations judged clearly separate & 204 / 225 \\
\bottomrule
\end{tabular}
\end{table}

\subsubsection{How large the inverse programs are}
\label{app:inverse-size}

\begin{figure}[H]
\centering
\includegraphics[width=0.92\linewidth]{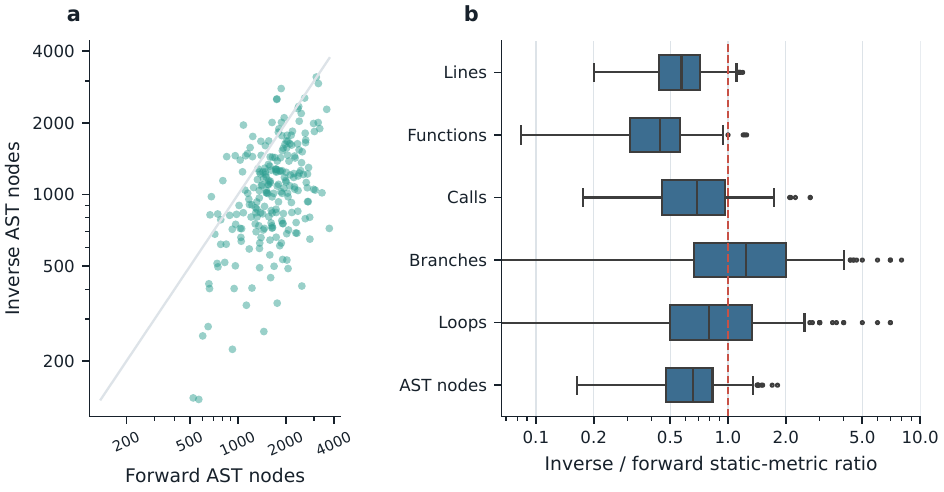}
\caption{Code size of the inverse program compared with the file holding the
sampler, renderer, and forward program ($N=225$). (a) Syntax-tree node counts.
The diagonal marks equal size. (b) Inverse-to-forward ratios. the dashed line
marks parity. Metrics come from parsing the source, not from running it.}
\label{fig:inverse-static-complexity}
\end{figure}

We compare each inverse program with the file that holds the world's
sampler, renderer, and forward program, using metrics computed from the Python
syntax tree without running the code (\cref{fig:inverse-static-complexity}).
The inverse program is usually the smaller of the two, with a median of 94 non-blank
lines against 159, 5 functions against 11, and about two-thirds as many syntax
nodes. It is larger in only 17 of 225 worlds by line count. However, it
contains more branches in 129 worlds (median 10 against 8), which reflects the
checks it makes before committing to an answer.

\subsubsection{Steps and algorithms}
\label{app:inverse-pipeline}
\label{app:inverse-algorithms}

\begin{figure}[H]
\centering
\includegraphics[width=0.90\linewidth]{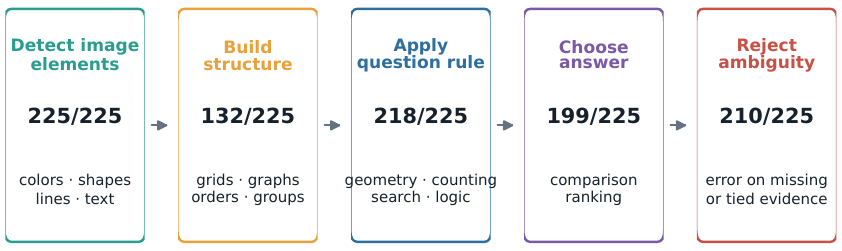}
\caption{Common steps in the 225 inverse programs. A world may use several
steps, combine them, or answer directly from measurements.}
\label{fig:inverse-pipeline}
\end{figure}

Every inverse program first detects visible elements such as colors,
shapes, lines, or text. Most then apply a question-specific rule (218 of 225),
choose among the answer options (199), and check for missing or ambiguous
evidence (210). 132 also organize their measurements into a grid, graph,
ordering, or grouping (\cref{fig:inverse-pipeline}).

\begin{figure}[H]
\centering
\includegraphics[width=0.92\linewidth]{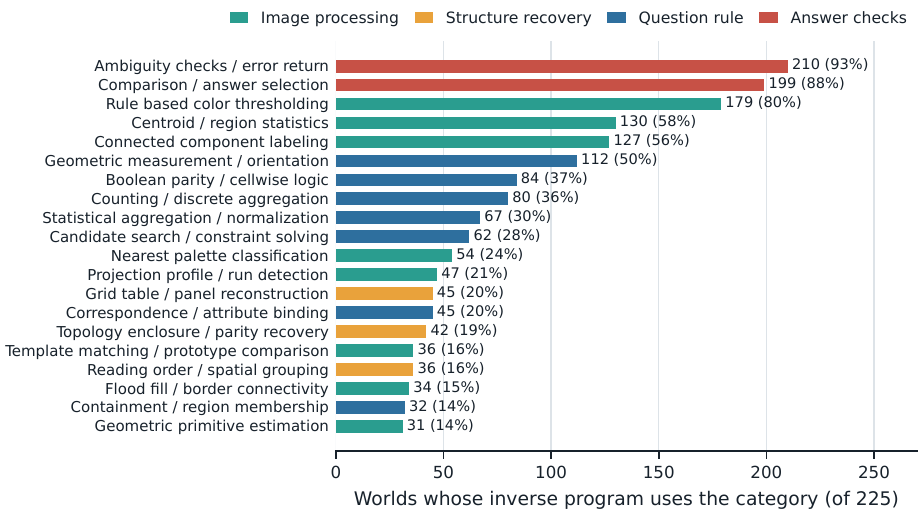}
\caption{The 20 most frequent algorithm categories. Each bar counts worlds using
the category; one inverse program may use several.}
\label{fig:inverse-algorithm-prevalence}
\end{figure}

At a finer level, the analysis assigned each program to categories from a list
of 30 algorithm types, 1,826 assignments in total, each linked to a supporting
function in the source. A typical program uses eight categories (mean 8.12;
range 3--17). The most common are answer checks and selection, color
thresholding, region statistics, and connected-component labeling
(\cref{fig:inverse-algorithm-prevalence}).

\begin{figure}[H]
\centering
\includegraphics[width=0.92\linewidth]{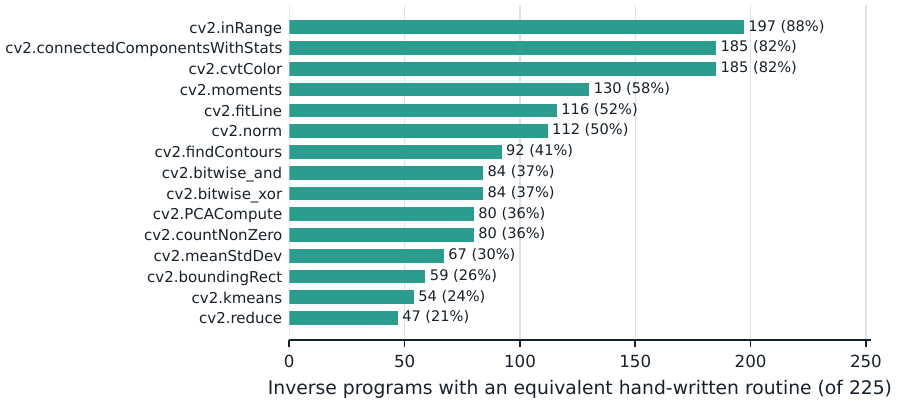}
\caption{Closest OpenCV equivalents of the hand-written inverse routines, as
identified by the analysis ($N=225$). No program imports OpenCV. Each bar
counts programs that implement an equivalent operation themselves.}
\label{fig:inverse-opencv-equivalents}
\end{figure}

No inverse program imports OpenCV, scikit-image, or a learned vision model; the
programs write these operations by hand, mostly with NumPy and the Python
standard library. Mapped to their closest OpenCV equivalents, 88\% of programs
contain a color-range mask (\texttt{cv2.inRange}), 82\% a connected-component
pass, 58\% image moments, and 41\% contour extraction
(\cref{fig:inverse-opencv-equivalents}).

\subsubsection{Differences across profiles}
\label{app:inverse-profile-specialization}

\begin{figure}[H]
\centering
\includegraphics[width=0.92\linewidth]{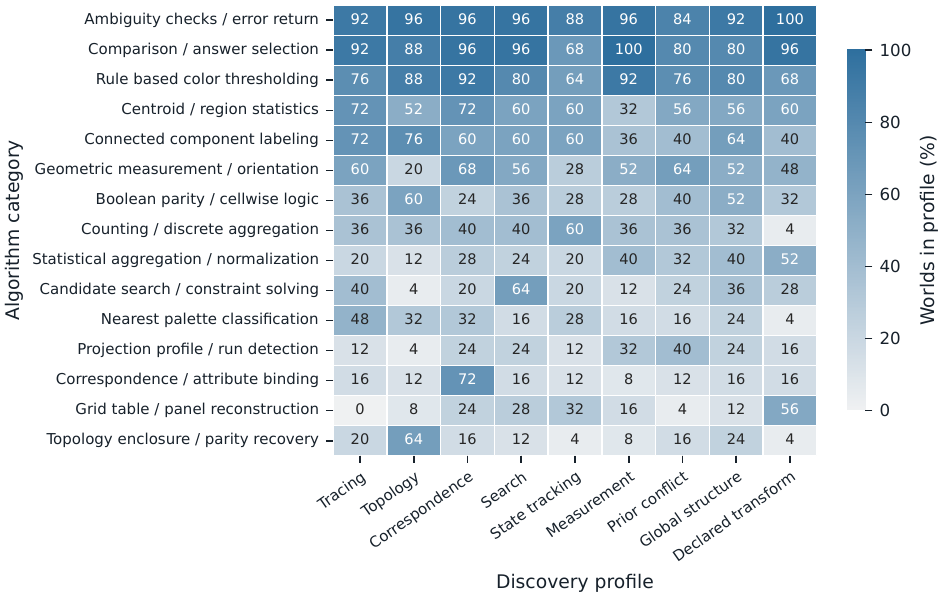}
\caption{Inverse-algorithm use by profile. Each cell is the percentage of that
profile's 25 worlds using the category. A world may use several categories, so
rows need not sum to 100\%.}
\label{fig:inverse-profile-specialization}
\end{figure}

Inverse programs differ with the kind of question rather than following one
fixed parser (\cref{fig:inverse-profile-specialization}). Topology recovery is
concentrated in the topology profile, constraint search in the search profile,
attribute matching in the correspondence profile, counting in the
state-tracking profile, and grid reconstruction in the declared-transform
profile. Each profile contributes 25 worlds, so the rows are directly
comparable, although they are not estimates for the full collection.

\subsubsection{Agreement with the forward rule}
\label{app:inverse-fidelity}

The analysis also judged whether each inverse program keeps the information
and the rule that the answer needs. It judged that 204 programs discard scene
detail the answer does not need while keeping what it does, 14 could discard
needed information, and 7 do not reduce the scene before deciding. For the
decision rule, it judged 202 forward--inverse pairs as matching (36 identical
and 166 equivalent in a different representation), 21 as approximate, and 2 as
partial. The schema names these labels but does not define \emph{approximate}
or \emph{partial} further. These are single judgments from reading code rather than
measured errors, and all 225 worlds also passed the executed agreement checks
during verification and replay.

\subsection{Worked examples}
\label{app:inverse-worked-pipelines}

Three examples show how the forward and inverse programs reach the same answer
from different inputs. They come from the initial 90-world sample, whose
inverse answers were checked on three stored images per world. For each
example, the strip runs the archived inverse program on the first stored image
and shows the values its own functions return at each step; the three small
images are stored instances with their answers. More worlds can be browsed in
the viewer on the project website.

\newcommand{\workedinstance}[2]{%
  \begin{minipage}[t]{20.5mm}\centering\vspace{0pt}
    \sampleframe{19.7mm}{19.7mm}{#1}\par\vspace{1.5pt}
    {\scriptsize\textbf{#2}}
  \end{minipage}}
\newcommand{\workedinstances}[4]{%
  \workedinstance{#1/sample_01.png}{#2}\hfill
  \workedinstance{#1/sample_02.png}{#3}\hfill
  \workedinstance{#1/sample_03.png}{#4}}
\newcommand{\workedcard}[9]{%
  \samplecard{%
    \sampletag{#1}\enspace{\sffamily\bfseries\small #2}\par\vspace{3pt}
    {\footnotesize\itshape\raggedright\textquotedblleft#3\textquotedblright\par}\vspace{3pt}
    \noindent\resizebox{\linewidth}{!}{\input{figures/inverse-steps/#4}}\par\vspace{4pt}
    \begin{minipage}[t]{64mm}\vspace{0pt}\workedinstances{#5}#6\end{minipage}\hfill
    \begin{minipage}[t]{\dimexpr\linewidth-68mm\relax}\vspace{0pt}
      {\footnotesize\raggedright\setlength{\parskip}{2.5pt}%
      \textbf{Forward.} #7\par
      \textbf{Inverse.} #8\par
      \textbf{Remarks.} #9\par}
    \end{minipage}}}

  \samplecard{%
    \sampletag{Tracing}\enspace{\sffamily\bfseries\small Compulsory Route Checkpoint}\par\vspace{3pt}
    {\footnotesize\itshape\raggedright\textquotedblleftFollow the dark network from the green ring to the blue square, taking any
  branch at a junction. Which checkpoint, orange or purple, lies on every route?\textquotedblright\par}\vspace{3pt}
    \noindent\resizebox{\linewidth}{!}{
\inversesteps{figures/inverse-steps/route}
 {Which checkpoint, orange or purple, must be passed on every route from the green ring to the blue square?}
 {input/Input image,
  step1_markers/\textbf{\textcolor{inverseink}{1.}}\enspace Find the four marker colors,
  step2_network/\textbf{\textcolor{inverseink}{2.}}\enspace Keep dark line pixels,
  step_remove_orange/\textbf{\textcolor{inverseink}{3.}}\enspace Block orange; search from green: blue not reached,
  step_remove_purple/\textbf{\textcolor{inverseink}{4.}}\enspace Block purple: blue still reached}
 {orange}{orange}
}\par\vspace{4pt}
    \begin{minipage}[t]{64mm}\vspace{0pt}\workedinstances{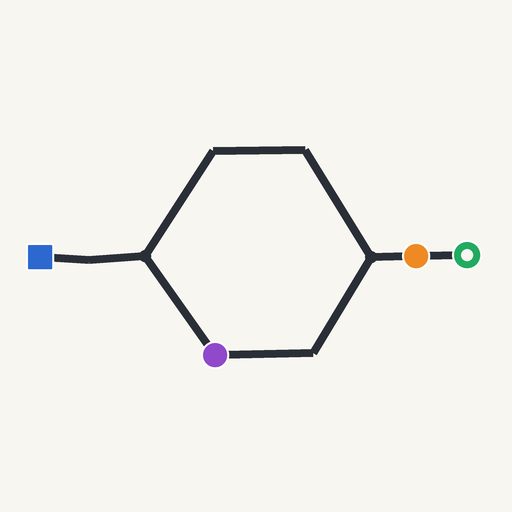}{orange}{purple}{orange}\end{minipage}\hfill
    \begin{minipage}[t]{\dimexpr\linewidth-68mm\relax}\vspace{0pt}
      {\footnotesize\raggedright\setlength{\parskip}{2.5pt}%
      \textbf{Forward.} Deletes each checkpoint node from the stored edge list and runs
  breadth-first search from start to destination. The checkpoint whose
  removal disconnects them is the answer.\par
      \textbf{Inverse.} Finds the four markers by color and keeps the dark line pixels. A marker
  hides the line beneath it, so the program fills a small disk under each
  marker except the checkpoint being tested, then floods from the green ring
  and checks whether the blue square is reached.\par
      \textbf{Remarks.} Node names, the edge list, and the rotation or reflection are not
  recovered. Missing markers or no unique answer raise an error.\par}
    \end{minipage}}

  \samplecard{%
    \sampletag{Topology}\enspace{\sffamily\bfseries\small Region Hole Selection}\par\vspace{3pt}
    {\footnotesize\itshape\raggedright\textquotedblleftExactly one colored region contains exactly one enclosed background hole.
  Which color is it? Open indentations and the outside background do not count.\textquotedblright\par}\vspace{3pt}
    \noindent\resizebox{\linewidth}{!}{
\renewcommand{\invstepw}{34}
\inversesteps{figures/inverse-steps/regionhole}
 {Exactly one colored region contains exactly one enclosed background hole. Which color is it?}
 {input/Input image,
  step1_regions/\textbf{\textcolor{inverseink}{1.}}\enspace Largest region of each palette color,
  step2_holes/\textbf{\textcolor{inverseink}{2.}}\enspace Fill background from outside; count enclosed holes}
 {blue}{blue}
\renewcommand{\invstepw}{21}
}\par\vspace{4pt}
    \begin{minipage}[t]{64mm}\vspace{0pt}\workedinstances{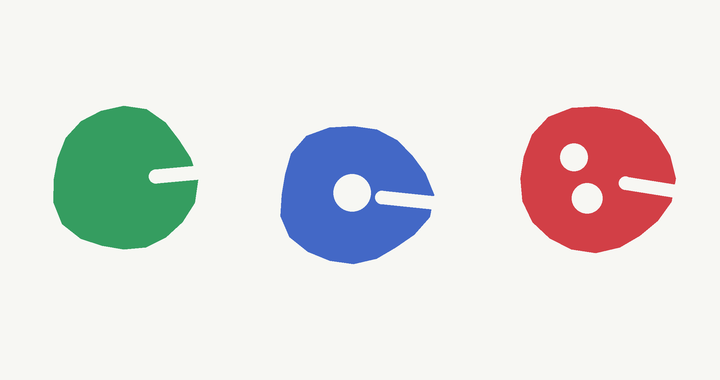}{blue}{green}{red}\end{minipage}\hfill
    \begin{minipage}[t]{\dimexpr\linewidth-68mm\relax}\vspace{0pt}
      {\footnotesize\raggedright\setlength{\parskip}{2.5pt}%
      \textbf{Forward.} Selects the region whose stored list of circular cutouts has length one.\par
      \textbf{Inverse.} Assigns pixels to the nearest region color, crops each region, and fills
  the background reachable from the crop border. The fill reaches the outside
  and the open notches but not an enclosed hole. The program counts the
  enclosed components that remain and returns the color with exactly one.\par
      \textbf{Remarks.} Polygon vertices and the exact circles are not recovered. Scenes with less
  than six pixels of clearance around a cavity are excluded by the ambiguity
  rule.\par}
    \end{minipage}}

  \samplecard{%
    \sampletag{Global structure}\enspace{\sffamily\bfseries\small Oriented-Dash Topology}\par\vspace{3pt}
    {\footnotesize\itshape\raggedright\textquotedblleftTreat forward-slash cells as the target and connect only horizontal or
  vertical neighbors. Do they form one island without a hole, one ring, or two
  islands?\textquotedblright\par}\vspace{3pt}
    \noindent\resizebox{\linewidth}{!}{
\inversesteps{figures/inverse-steps/dash}
 {Treat forward-slash cells as the target. Do they form one island, one ring, or two islands?}
 {input/Input image,
  step1_marks/\textbf{\textcolor{inverseink}{1.}}\enspace Find all 225 dash marks,
  step2_grid/\textbf{\textcolor{inverseink}{2.}}\enspace Snap to a 15$\times$15 grid; keep forward slashes,
  step3_matrix/\textbf{\textcolor{inverseink}{3.}}\enspace Count connected groups (1) and holes (0)}
 {one island}{one island}
}\par\vspace{4pt}
    \begin{minipage}[t]{64mm}\vspace{0pt}\workedinstances{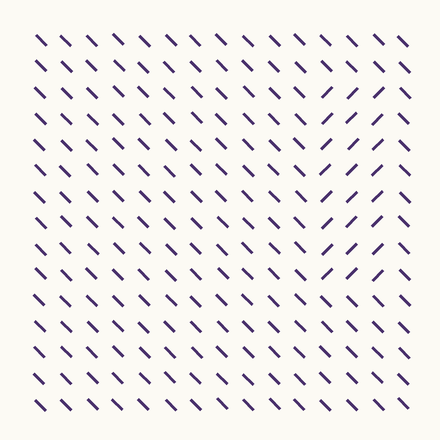}{one island}{one ring}{two islands}\end{minipage}\hfill
    \begin{minipage}[t]{\dimexpr\linewidth-68mm\relax}\vspace{0pt}
      {\footnotesize\raggedright\setlength{\parskip}{2.5pt}%
      \textbf{Forward.} Counts four-connected target components and enclosed background regions on
  the stored $15\times15$ cell grid.\par
      \textbf{Inverse.} Finds each dash as a connected group of non-background pixels and reads its
  direction from the sign of the covariance of its pixel coordinates. It
  groups dash centers into rows and columns to rebuild the grid, then counts
  islands and holes in the recovered grid.\par
      \textbf{Remarks.} Jitter, colors, and spacing are not recovered. Ambiguous orientations and
  missing or duplicate cells raise an error.\par}
    \end{minipage}}

\clearpage
\section{Collection Growth and Generation Behavior}
\label[appendix]{app:generation-results}

This section reports generation, replay, and repair outcomes for
\cref{sec:profile-discovery,sec:support-steering-results}, spatial-pattern
measurements, and repetition and similarity analyses. Full generation counts
and accuracy tables appear in \cref{app:discovery-model-eval}.

\subsection{Profile-steered generation}
\label{app:profile-discovery}

We examine growth, verification outcomes, and repair behavior across
the 45 model--profile campaigns in \cref{sec:profile-discovery}.

\subsubsection{Growth over episode time}
\label{app:profile-growth}

\Cref{fig:profile-growth} shows when accepted worlds accumulate within each
campaign. We divide elapsed episode time by the campaign's total episode time
and cumulative accepted count by its final accepted count, then average the
normalized curves across the nine profiles for each configuration. The curves
show continued additions over campaign time, but normalization removes
differences in final accepted-world counts. Absolute throughput appears in
\cref{fig:profile-yield}.

For an absolute-time comparison, we assign each acceptance to the end of its
episode and divide each campaign at three accumulated episode-hours. Rates
pool counts and elapsed time across the nine profiles per configuration;
the later window ends at each campaign's actual duration. First-window and
later-window rates are 7.37 and 7.33 for \solhigh, 4.33 and 5.16 for
\solmax, 3.41 and 4.17 for \luna, 4.30 and 3.83 for \opus, and
4.30 and 5.27 for \deepseek, in accepted worlds per episode-hour.
These are descriptive comparisons within the observed six-hour campaigns.

\begin{center}
\begin{minipage}{\linewidth}
\centering
\includegraphics[width=0.96\textwidth]{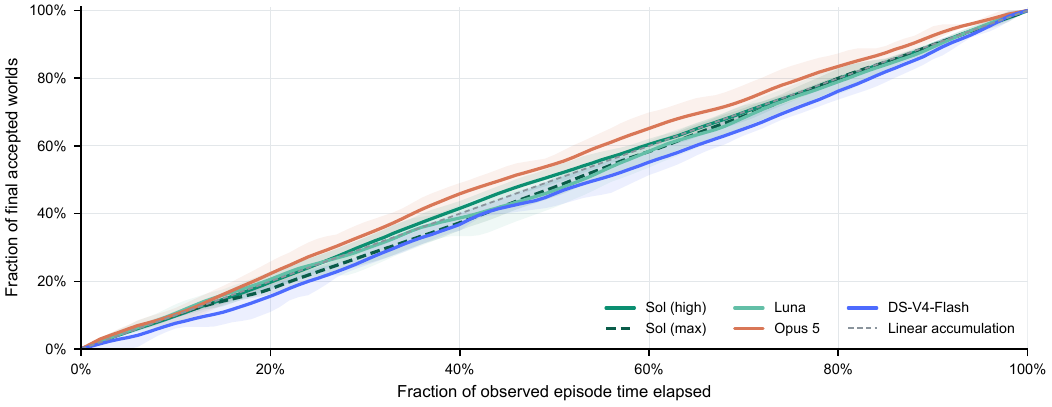}
\captionof{figure}{Fraction of final accepted worlds versus fraction of
observed episode time in profile-steered generation. Lines average the
nine normalized profile campaigns for each configuration; shaded bands span
their 20th--80th percentiles.}
\label{fig:profile-growth}
\end{minipage}
\end{center}

\Cref{fig:profile-episode-outcomes} shows the same campaigns episode by episode. Of the 1,426 episodes, 1,331 ended with an accepted world and 95 did not (\cref{app:profile-yield}). Accepted worlds keep accumulating through the last hour of every campaign.

\begin{center}
\begin{minipage}{\linewidth}
\centering
\includegraphics[width=0.96\textwidth]{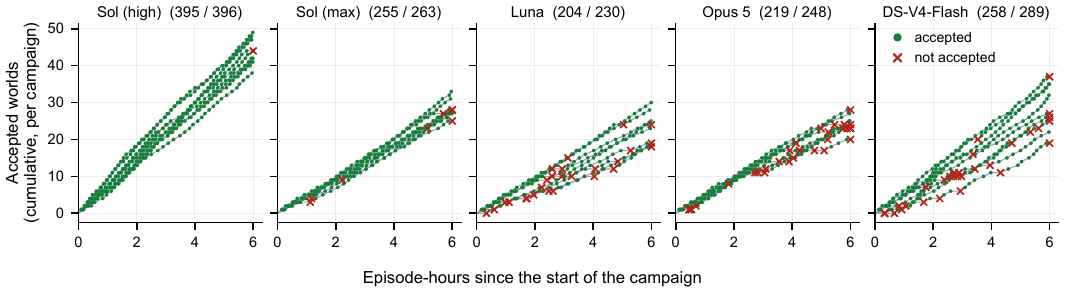}
\captionof{figure}{Episodes of profile-steered generation over run time. Each dot is one episode, placed at the campaign's cumulative episode-hours when the episode ended and at the campaign's cumulative number of accepted worlds; gray lines connect the nine campaigns of each configuration. Green dots are episodes whose world was accepted; red crosses are episodes that did not yield an accepted world (invalid submission, failed final checks, failed retention, or an unfinished session). Panel titles give accepted episodes over all episodes.}
\label{fig:profile-episode-outcomes}
\end{minipage}
\end{center}

\subsubsection{Submission outcomes and replay}
\label{app:profile-yield}

The 45 combinations consumed 269.12 episode-hours and completed 1,426 episodes.
Of these, 1,414 produced valid submissions, 1,385 passed the final checks, and 1,331 were accepted. Of the 54 final-verification passes not accepted, 18
failed a retention criterion. The other 36 satisfied the retention criteria
but were recorded as budget-incomplete because the agent session ended without
the required submission-finalization record. Every
configuration produced at least one accepted world in every profile.
\Cref{fig:profile-yield}
shows each model--profile combination separately: every cell reports accepted
worlds per episode-hour and gives the accepted count in parentheses. This
is not a controlled model comparison because the coding harness, provider, and
reasoning setting also differ.

\begin{center}
\begin{minipage}{\linewidth}
\centering
\includegraphics[width=0.96\textwidth]{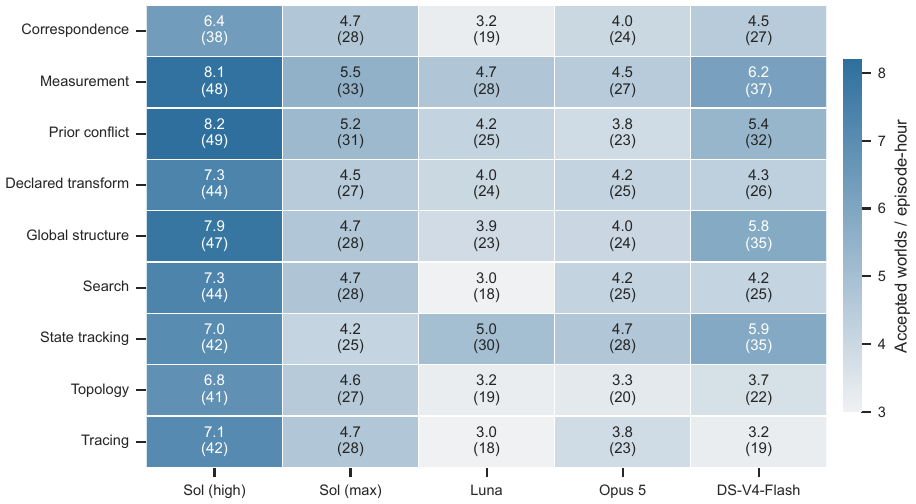}
\captionof{figure}{Profile-steered generation yield. Each cell reports
worlds accepted during generation per episode-hour; parentheses give the
accepted count. Episode time includes provider waiting but excludes final verification and later replay.}
\label{fig:profile-yield}
\end{minipage}
\end{center}

\paragraph{Replay outcomes}
\label{app:profile-replay}

Final verification is final for its generation episode, but
acceptance during generation is not the same as passing the larger replay
reported here. Of the 1,331 accepted worlds, 1,301 (97.75\%) passed the later
200-scene replay using the fixed replay random seed. The
30-world gap comprises 19 recorded replay failures and 11 accepted worlds that
are missing from the replay records, with no recorded failure.
In 13 of the 19 failures the inverse program was involved: 7 answer
disagreements with the forward program and 6 inverse errors. The other six are
three sampler failures, two scene-count errors, and one input/output error.
\Cref{fig:profile-replay} reports both stages rather than treating every world
accepted during generation as replay verified.

\begin{center}
\begin{minipage}{\linewidth}
\centering
\includegraphics[width=0.96\textwidth]{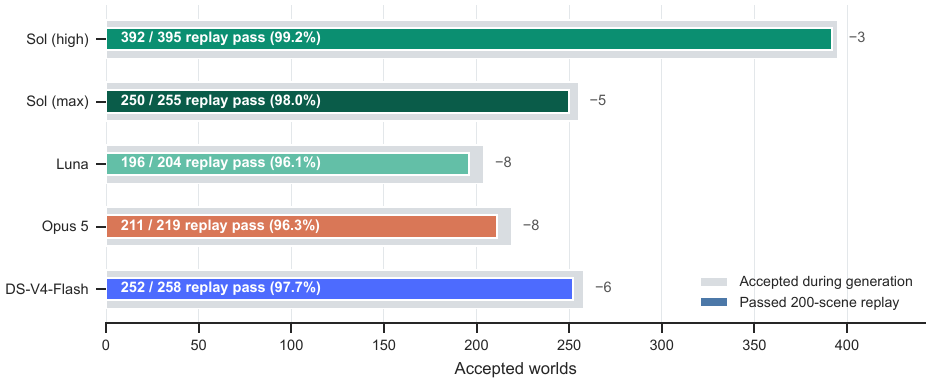}
\captionof{figure}{Generation-time acceptance and later 200-scene replay verification.
Gray bars show accepted worlds and colored overlays show replay-verified
worlds; right-hand labels report the corresponding gaps.}
\label{fig:profile-replay}
\end{minipage}
\end{center}

\subsubsection{Self-check repairs and final-check failures}
\label{app:profile-check-outcomes}

\paragraph{Self-check repairs}
\label{app:profile-repair}

High acceptance does not mean that every world passed on the first try. The run
logs identify 681 accepted worlds that first failed the self-checks and were
then repaired within the same episode. \Cref{fig:profile-repair} separates
first-pass acceptance from acceptance after repair for each configuration. Repairs after inverse-program failures, pooled over both experiments, are
classified by the files they changed in \cref{tab:inverse-fix-targets}.

\begin{center}
\begin{minipage}{\linewidth}
\centering
\includegraphics[width=0.96\textwidth]{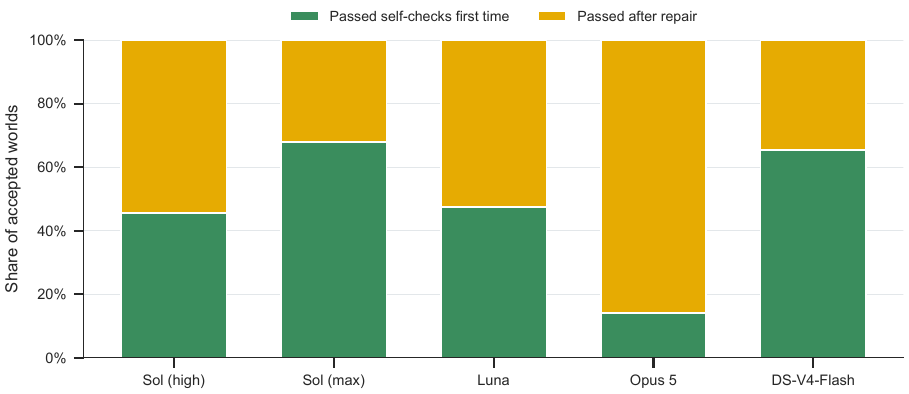}
\captionof{figure}{Repair paths among worlds accepted during generation. Green
denotes acceptance on the first completed self-check pass; yellow denotes
acceptance after a self-check failure and repair.}
\label{fig:profile-repair}
\end{minipage}
\end{center}
\paragraph{Failures found by final checks}
\label{app:profile-gates}

Across 1,414 episodes that reached final verification, the verifier
recorded 74 failed checks. The most common concerned the required interface,
stored evidence, execution, scene changes that should leave the image
unchanged, and coverage of at least two answer classes. \Cref{fig:profile-gates} reports failures per 100 checked episodes and
prints the raw count. The 74 failures occurred across 29 episodes; one world
may fail several checks, so the cells cannot be summed as rejected worlds. The
submitting agent was not resumed and could not repair the world. The agent
in the next episode could see the rejected submission and its report, but not
the protected comparison records. What each agent sees is described in
\cref{app:campaign-inputs}.

\begin{center}
\begin{minipage}{\linewidth}
\centering
\includegraphics[width=0.96\textwidth]{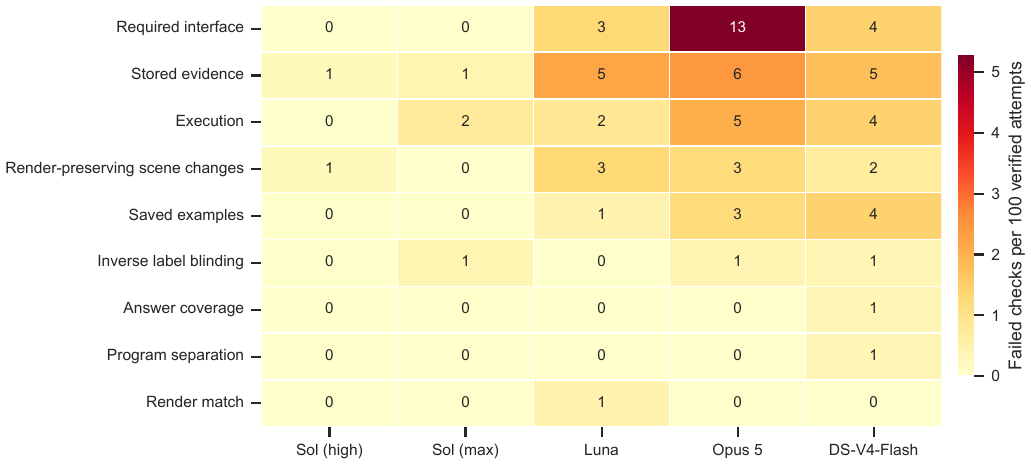}
\captionof{figure}{Failures found by final checks. Color reports failed checks per
100 checked episodes and cell text gives the raw failure count. The 74
failed checks occurred across 29 episodes and may co-occur within a world. The
submitting agent was not resumed after these checks.}
\label{fig:profile-gates}
\end{minipage}
\end{center}

\subsection{Spatially-steered generation}
\label{app:support-steering}

This experiment asks the agent to generate questions with a requested spatial pattern
of the answer's evidence. Verification determines whether a world is accepted. A
separate masking analysis measures its spatial pattern. The controller keeps
a smaller category record to guide later requests. We report generation and
replay outcomes, agreement with requests, and category coverage separately.

\subsubsection[Pattern measurement and request selection]{Pattern measurement and request selection}
\label{app:support-protocol}

Before each episode, a deterministic rule selects one of the nine spatial
patterns from the controller-maintained category record. The score favors
categories represented by fewer stored worlds, categories with more previous
target matches or fewer observations, and categories not requested in the
preceding episode; it penalizes repeated misses. The record holds at most three worlds per
category. The coding agent sees the selected request but does not assign the
measured category.

After submission, a separate perturbation analysis applies the fixed rules in
\cref{tab:support-measurement-rules}. An error caused by a deliberately
corrupted image is recorded as perturbation evidence; an inverse-program error
on an unmodified verification image still fails final verification.

\begin{center}
\begin{minipage}{0.98\linewidth}
\centering
\captionof{table}{Fixed spatial-pattern measurement and category-record rules.}
\label{tab:support-measurement-rules}
\small
\setlength{\tabcolsep}{4pt}
\renewcommand{\arraystretch}{1.08}
\begin{tabularx}{\linewidth}{@{}p{0.25\linewidth}>{\raggedright\arraybackslash}X@{}}
\toprule
Component & Fixed rule \\
\midrule
Fresh scenes & Four to six distinct scenes per submitted world. \\
Probe lattice & $8\times8$ positions; each region extends one quarter-cell beyond its nominal boundary on every side. \\
Replacement & Median color of the image's outer three-pixel border. \\
Affected position & The inverse answer changes from the unmodified image, or the inverse program raises an error on the corrupted image. \\
Scale & Maximum normalized span below 0.30 is focal; 0.30 to below 0.65 is regional; otherwise distributed. \\
Shape & At least two four-connected components is multipart. Otherwise, elongation at least 2.75 or fill at most 0.55 with nonzero span is pathlike; all remaining cases are compact. \\
Complete measurement & At least two thirds of scenes expose an affected region. \\
Stable category & At least two thirds of all analyzed scenes receive the aggregate category. \\
Category record & At most three worlds per category. A fixed weighted similarity over the declared mechanism fields and summary text must be below 0.68. \\
Behavior separation & A normalized 149-component vector must have root-mean-square distance at least 0.06 from every stored world and 0.10 from stored worlds in the same category. \\
Full category & Keep the three-world subset with the largest minimum pairwise behavior distance. \\
\bottomrule
\end{tabularx}
\end{minipage}
\end{center}

For each image, the analysis measures the positions affected by masking and
assigns a scale and shape. It assigns the world's category by applying the
same rules to the median geometry measurements across sampled images.
A measurement is complete if masking affects at least two thirds of the
images. A category is stable if at least two thirds of all images receive
the world-level category; images with no affected position do not count as
matches. Thus, masking can affect enough images for a complete measurement
without producing a stable category.

To avoid storing worlds with very similar masking responses, the controller
compares a 149-component vector for each world. It contains 64 centered
answer-change rates, 64 centered error rates, and 21 summaries of pattern
geometry, category stability, and image structure. The distance thresholds
in \cref{tab:support-measurement-rules} govern this category record.
Pattern measurement is separate from acceptance: a category mismatch does
not reject an otherwise accepted world, and a rejected submission may still
have a complete measurement. All thresholds were fixed before the experiment.

\subsubsection{Generation and replay evidence}
\label{app:support-replay}

The five configurations completed all nine profiles, producing 1,179 episodes
and 903 generation-time acceptances. Replay regenerated each accepted world on
200 fresh scenes using random seed 42. It verified 875 worlds. Of the 28-world gap,
17 have recorded replay failures and 11 \luna worlds are missing from the replay
records, with no recorded failure. In 15 of the 17 failures the inverse program was
involved: 4 answer disagreements and 11 inverse errors or abstentions. The other
two are a sampler failure and a failed ablation check. These are separate from the 11 missing worlds in the
profile-steered experiment; no shared cause is established.
We report omissions separately rather than counting them as failed worlds
(\cref{fig:support-reconciliation}).

\deepseek{} accepted only 25 worlds. 142 of its episodes reached the
20-minute limit without an accepted world. Of these, 63 produced no valid submission, 62 submitted a world that failed the
final checks, and 17 passed the final checks and retention criteria but
ended without the required submission-finalization record. The logs separate these
outcomes but do not isolate whether provider latency, harness overhead, or
agent iteration caused the timeout. Median episode duration rises from 625.23
seconds in profile-steered generation to 1,204.16 seconds under spatial steering,
while the median provider-turn count falls from 46 to 32.5.

\begin{center}
\begin{minipage}{0.82\linewidth}
\centering
\includegraphics[width=\linewidth]{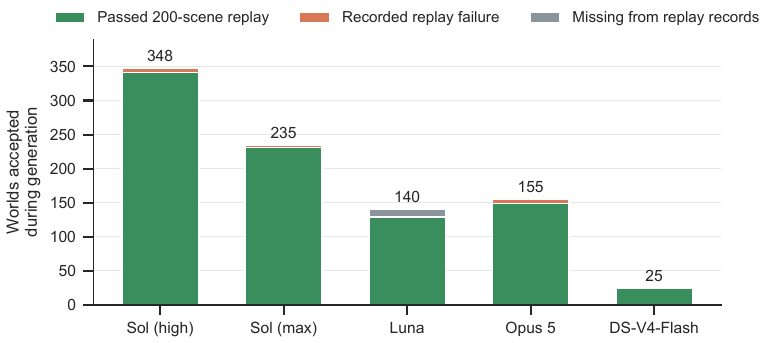}
\captionof{figure}{Reconciliation of generation-time accepted worlds with later
200-scene replay. Recorded replay failures and worlds missing from the replay records are reported separately from successful replay verification.}
\label{fig:support-reconciliation}
\end{minipage}
\end{center}

\subsubsection[Requested and observed spatial patterns]{Requested and observed spatial patterns}
\label{app:support-fidelity}

We report request matching for two populations: replay-verified worlds and
all episodes with a complete pattern measurement
(\cref{tab:support-fidelity-populations}). In each case, the rate is the
number matching the request divided by the number with complete measurements.
Measurements were made after submission, not repeated on the 200 replay
scenes. Replay determines inclusion in the first population.

Of 875 replay-verified worlds, 874 have complete pattern measurements
and 835 match the requested category (95.5\%). The remaining 39 measured worlds
have a different category. Rates range from 79.2\% for \opus{} to 99.6\% for
\solmax{}. The one incomplete measurement belongs to a \deepseek{} topology
world: masking exposed an affected region in only three of six scenes, below
the required two-thirds threshold. Its stored category is shown in the grid of all replay-verified worlds,
but this world is excluded from the match rate and the coverage comparison
requiring complete measurements. A missing or incomplete measurement is not counted as
a category mismatch.

\begin{table}[H]
\centering
\caption{Requested-category fidelity by generation outcome and replay
status. Measured denotes a complete pattern measurement; Missing includes
absent and incomplete measurements. Match rates divide Matches by Measured.
Accepted and Not accepted partition All episodes; Replay-verified is a subset
of Accepted.}
\label{tab:support-fidelity-populations}
\small
\begin{tabular}{@{}lrrrrr@{}}
\toprule
Population & Total & Measured & Missing & Matches & Match (\%) \\
\midrule
All episodes & 1,179 & 981 & 198 & 918 & 93.6 \\
Accepted & 903 & 902 & 1 & 860 & 95.3 \\
Not accepted & 276 & 79 & 197 & 58 & 73.4 \\
Replay-verified & 875 & 874 & 1 & 835 & 95.5 \\
\midrule
\multicolumn{6}{@{}l}{\emph{Replay-verified worlds by coding-agent configuration}} \\
\solhigh & 341 & 341 & 0 & 336 & 98.5 \\
\solmax & 231 & 231 & 0 & 230 & 99.6 \\
\luna & 129 & 129 & 0 & 128 & 99.2 \\
\opus & 149 & 149 & 0 & 118 & 79.2 \\
\deepseek & 25 & 24 & 1 & 23 & 95.8 \\
\bottomrule
\end{tabular}

\end{table}

Across all episodes with complete pattern measurements, 918 of 981 match
the request (93.6\%). This includes 860 of 902 accepted worlds (95.3\%) and
58 of 79 submissions that were not accepted (73.4\%).

The other 198 episodes lack a complete measurement: 64 have no recorded
measurement status, 130 are marked missing, and four are incomplete. Only
one produced an accepted world, the topology example described above.

Of the 276 episodes without acceptance, 272 ended at the session limit
without an accepted world (no valid submission, a failed final check, or no
finalization record), and four had other outcomes. Complete measurements were
available for 78 of these 272 episodes and one submission that passed verification
but failed retention. A pattern measurement can therefore be available even
when generation does not produce an accepted world.

Of 1,179 episodes, 835 produced an accepted world that passed replay and
had a complete pattern measurement matching the request (70.8\%). Across
269.21 episode-hours, this is 3.10 worlds per episode-hour, including time
spent on unsuccessful episodes. The 95.5\% match rate above instead uses
only replay-verified worlds with complete measurements.

\begin{figure}[t]
\centering
\includegraphics[width=0.70\textwidth]{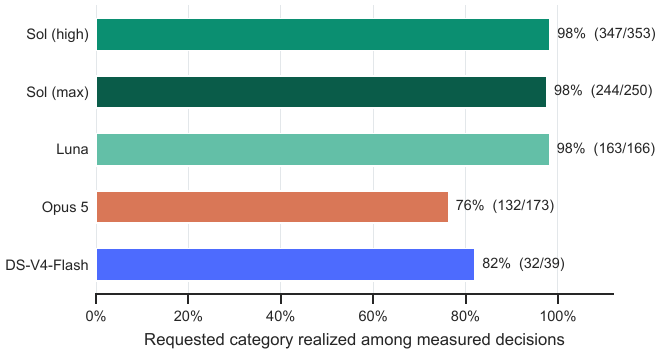}
\caption{Agreement between requested and measured categories by
configuration, over all episodes with a complete post-submission pattern
measurement, including submissions that were not accepted. The population
is not restricted to replay-verified worlds.}
\label{fig:support-fidelity}
\end{figure}

The remaining analyses use all 981 measured episodes, not the
replay-verified subset. \Cref{fig:support-fidelity} reports match rates
and the number of measured episodes for each configuration: the three
OpenAI configurations exceed 97\%, whereas \opus{} and \deepseek{} reach
76.3\% and 82.1\%.

For a descriptive comparison, we permute the requested
category among all 981 measured episodes within each model--profile campaign. Across
10,000 permutations, the mean match rate is 14.2\%, the central 95\% interval
is $[12.0,16.4]\%$, and no draw matches or exceeds the observed 93.6\% (Monte Carlo
$p<10^{-4}$ with random seed 20260902). The
within-campaign restriction preserves configuration- and profile-specific
category frequencies. Because the controller adapts later requests to its
campaign record, this permutation is a reference distribution rather than a
randomized treatment test.

\begin{figure}[t]
\centering
\includegraphics[width=0.94\textwidth]{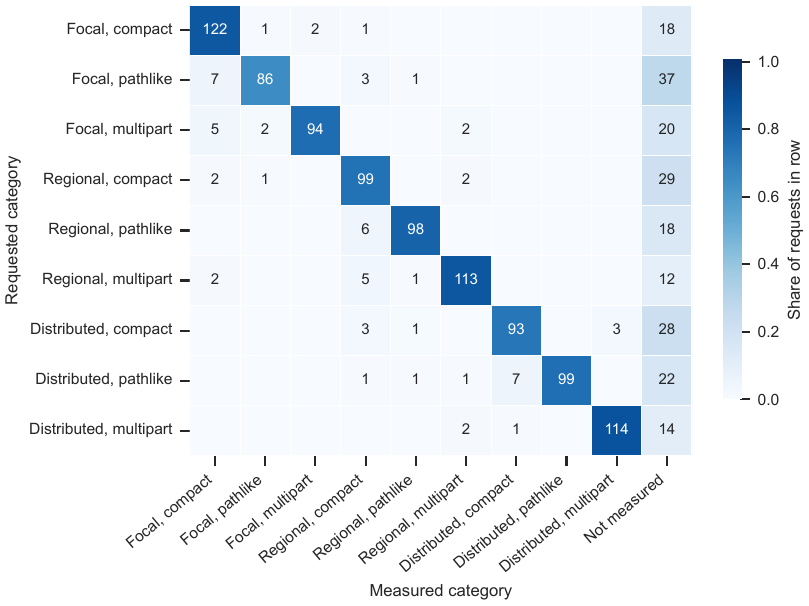}
\caption{Requested versus measured spatial pattern. Rows are requested
categories and columns are measurement outcomes. Each category names its
scale, then its shape. Numbers count all generation episodes, including submissions not accepted, and color is normalized within
each requested category.}
\label{fig:support-confusion}
\end{figure}

\Cref{fig:support-confusion} shows where mismatches occur. The final column
contains episodes for which no complete category was measured; these episodes
are excluded from the reported match rate. The concentration along the diagonal
shows agreement between requested and measured categories. The figure
includes episodes regardless of their verification or replay outcome.

\subsubsection{Category coverage and comparison with unsteered generation}
\label{app:support-coverage}
We compare spatial patterns within each coding-agent configuration
and profile. The comparison starts from all replay-verified worlds and
applies the pattern-measurement criteria below. It does not use the smaller
controller record, which stores at most three worlds per category.

\begin{figure}[t]
\centering
\includegraphics[width=0.58\textwidth]{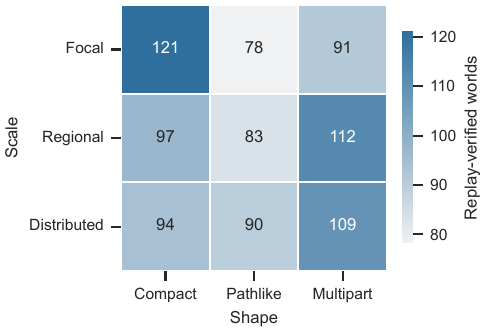}
\caption{Spatial patterns assigned to all 875 replay-verified worlds,
including one with an incomplete measurement that is excluded from the comparison below. Each
cell crosses scale with shape.}
\label{fig:support-occupancy}
\end{figure}

Together, the 875 replay-verified worlds cover every category
(\cref{fig:support-occupancy}). Counts range from 78 focal--pathlike worlds to
121 focal--compact worlds. This does not mean that every model--profile
combination contains every category.

\paragraph{Comparison within each configuration and profile}
\label{app:support-matched-routes}

The two experiments use the same five coding-agent configurations and nine
profiles, giving 45 model--profile combinations with six-hour budgets. The spatially-steered experiment measured
the spatial pattern during generation. The profile-steered experiment ran
earlier, so we apply the same fixed measurement to its saved replay images.
The main analysis requires a completed pattern measurement and a valid category.
Completion requires an affected region in at least two thirds of tested scenes;
it does not require the same category in two thirds of scenes.
These requirements are met
for 73.9\% of profile-steered replay worlds and 99.9\% of
spatially-steered replay worlds.

\begin{figure}[t]
\centering
\includegraphics[width=0.96\textwidth]{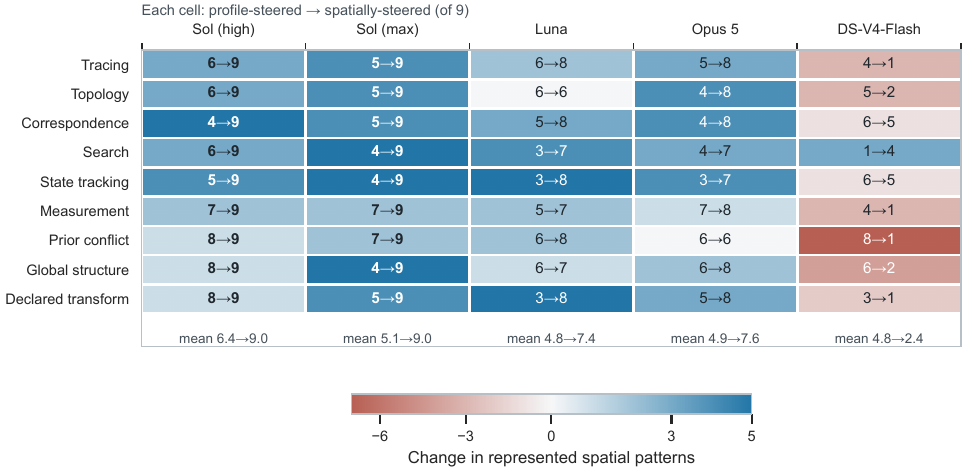}
\caption{Spatial patterns represented in every matched model--profile
combination. Each cell gives profile-steered $\rightarrow$
spatially-steered categories (of nine), while color encodes the change.
Bold endpoints indicate that all nine categories are represented. The means
summarize the nine profile rows rather than pooling worlds. The
\deepseek decrease coincides with its spatially-steered campaign, in which 142 episodes reached the session limit without an accepted world.}
\label{fig:support-route-changes}
\end{figure}

Under the main rule, the mean number of represented categories changes from
5.20 to 7.09 of nine. The changes in \cref{fig:support-route-changes} are
positive in 35 model--profile combinations, zero in two, and negative in eight. The negative results
are concentrated in \deepseek, whose accepted yield also falls from 258 to
25 worlds across the two experiments. The overall average therefore does not
describe every configuration.

\begin{figure}[t]
\centering
\includegraphics[width=0.94\textwidth]{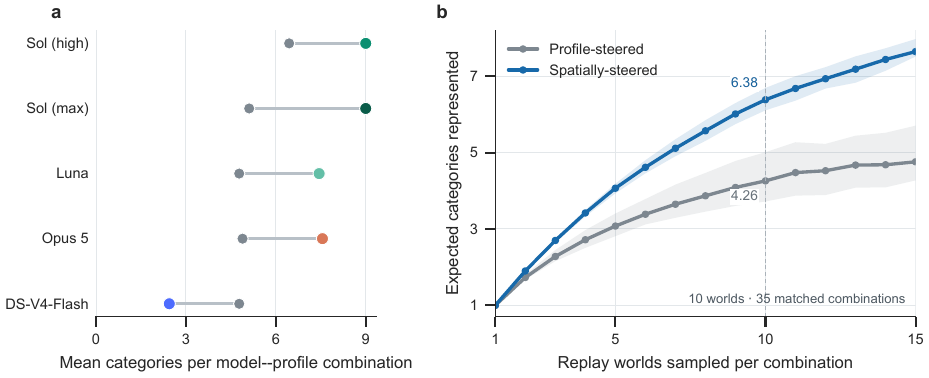}
\caption{Matched comparison of represented spatial patterns.
\textbf{(a)} Mean categories across the nine profiles for each coding-agent
configuration. Gray points denote profile-steered generation and colored
points denote spatially-steered generation. \textbf{(b)} Expected categories
after sampling equal numbers of replay worlds from each eligible matched
combination; bands show the interquartile range across combinations.}
\label{fig:support-comparison}
\end{figure}

Different numbers of accepted worlds could explain part of the difference.
We therefore compute the expected number of categories after sampling the same
number of replay worlds without replacement from each model--profile
combination. At ten worlds, 35 matched combinations have enough data: the expected
number is 4.26 categories
for profile-steered generation and 6.38 for spatially-steered generation,
a paired difference of 2.12 categories. The full curve appears in
\cref{fig:support-comparison}b. Because the experiments were not randomized or
executed concurrently, both the full-set and equal-count
comparisons remain descriptive.

\paragraph{Controller category records}
\label{app:support-routes}

\begin{figure}[!htbp]
\centering
\begin{subfigure}[t]{0.88\textwidth}
  \centering
  \includegraphics[width=\linewidth]{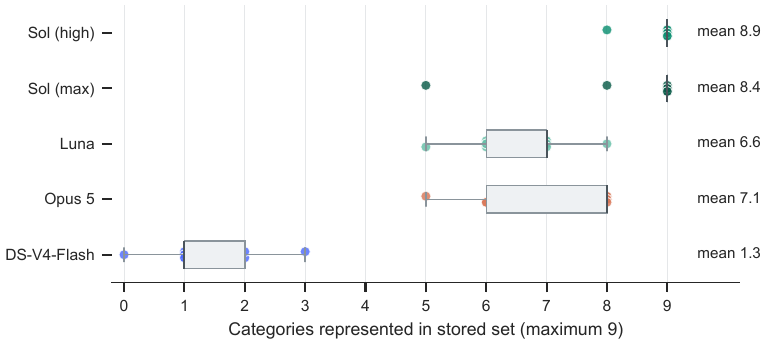}
  \caption{Final controller-maintained category record.}
\end{subfigure}\par\medskip
\begin{subfigure}[t]{0.88\textwidth}
  \centering
  \includegraphics[width=0.88\linewidth]{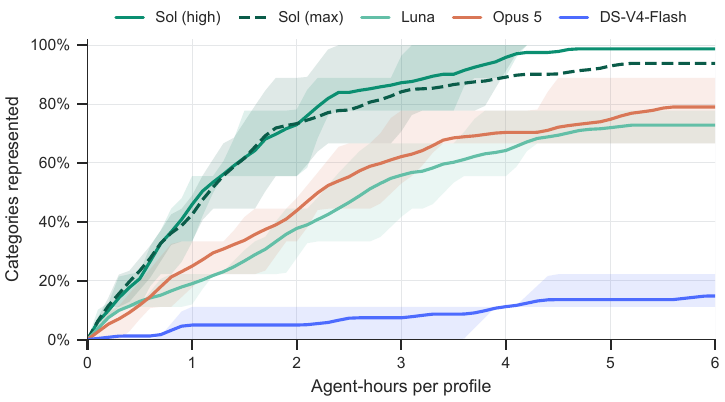}
  \caption{Categories represented over episode time.}
\end{subfigure}
\caption{Spatial patterns represented over time. Points or bands summarize the
nine profile runs for each configuration. The controller's category record is smaller than
the full replay-verified set used in the matched comparison.}
\label{fig:support-route-coverage}
\end{figure}

The controller-maintained category record reaches all nine categories in 15 of 45
model--profile combinations, but the result varies sharply by configuration. The mean
number of represented categories is 8.9 for \solhigh, 8.4 for \solmax, 6.6 for \luna, 7.1 for
\opus, and 1.3 for \deepseek. The corresponding trajectories in
\cref{fig:support-route-coverage} show that the two Sol configurations cover
most categories early, whereas \deepseek covers few.

\newpage
\subsection{Repetition and cross-world similarity}
\label{app:repetition-analysis}

We check whether a world generates the same image repeatedly and whether
different worlds share images or question texts. We also retrieve similar
worlds for inspection. Similarity scores identify possible duplicates, but
confirming semantic equivalence requires reviewing the questions and images.

\subsubsection{Profile-steered generation}
\label{app:profile-reuse}

\paragraph{Within-world repetition}
\label{app:profile-repetition}

Replay also shows how often a generator produces the exact same image. Across
all 260,200 decoded RGB scenes, 9,577 occurrences
(3.68\%) repeat an earlier pixel-identical scene within the same world. The
repetitions are concentrated: 167 of 1,301 worlds contain any repeat, while the median world
for every configuration contains 200 distinct scenes. \Cref{fig:profile-repetition}
reports both the repeated-scene rate and the fraction of affected worlds. Most
repetition therefore comes from a small subset of generators.

\begin{center}
\begin{minipage}{\linewidth}
\centering
\includegraphics[width=0.96\textwidth]{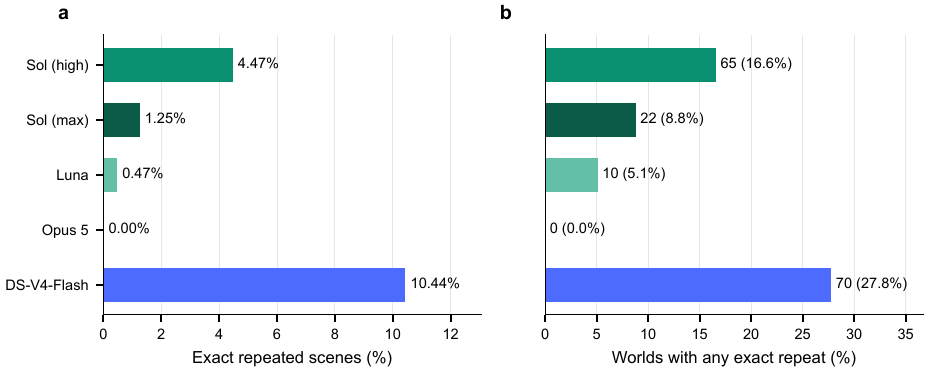}
\captionof{figure}{Exact decoded-pixel repetition in the 200-scene replay set. Panel (a)
counts repeated scene occurrences beyond the first identical RGB render; panel
(b) reports worlds containing at least one such repeat.}
\label{fig:profile-repetition}
\end{minipage}
\end{center}

\paragraph{Cross-world reuse and retrieval}
\label{app:profile-duplicates}

Exact reuse across worlds is much narrower: 102 shared exact images come
from only two world pairs, and no normalized question text is reused exactly. We
also compare worlds using fixed DINOv2 \citep{oquab2024dinov2} image representations and MiniLM \citep{wang2020minilm} text
representations. Among all 845,650 unordered pairs, 16 exceed 0.90 cosine
similarity for both image and question, and two exceed 0.95. \Cref{fig:profile-neighbors} shows the nearest-neighbor similarity
distributions for images, question texts, and their combined scores.

\begin{center}
\begin{minipage}{\linewidth}
\centering
\includegraphics[width=0.96\textwidth]{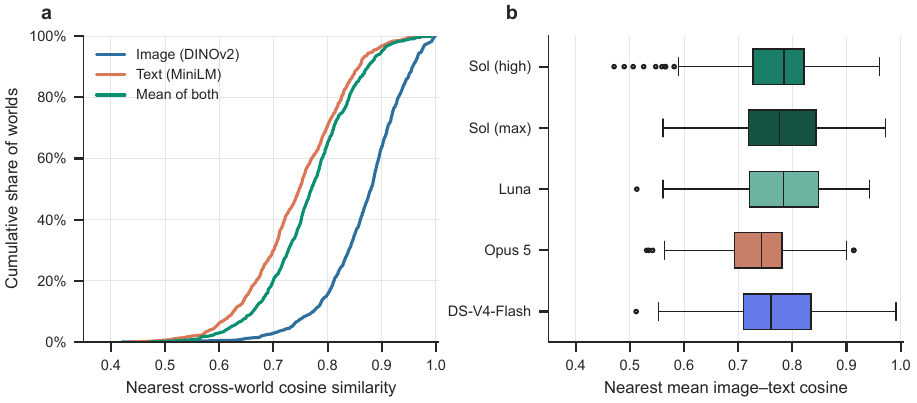}
\captionof{figure}{Cross-world nearest-neighbor retrieval. Panel (a) compares each world's
nearest image, text, and mean image--text cosine similarity; panel (b) stratifies
the nearest mean score by configuration. The scores are used only to rank pairs for human review and are not
probabilities that two worlds are duplicates.}
\label{fig:profile-neighbors}
\end{minipage}
\end{center}

\subsubsection{Spatially-steered generation}
\label{app:support-repetition}

\begin{figure}[t]
\centering
\includegraphics[width=0.82\textwidth]{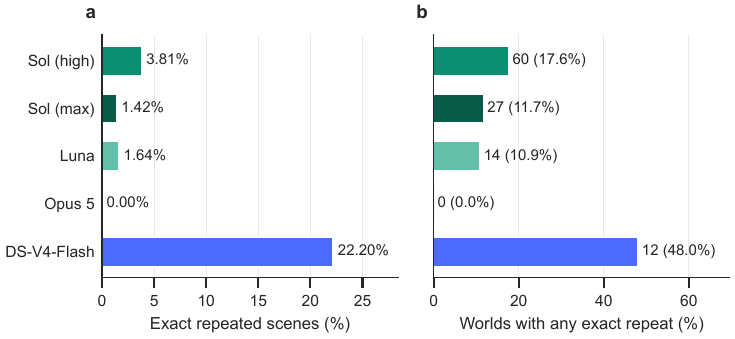}
\caption{Exact decoded-pixel repetition within executable worlds. Panel (a)
counts repeated scenes. Panel (b) reports worlds containing at
least one repeat.}
\label{fig:support-repetition}
\end{figure}

The replay check covers 175,000 scenes from 875 executable worlds. Within a
world, 4,786 scenes repeat another scene's decoded RGB pixels, or 2.73\% of all
scenes. Repetition is uneven: it is 22.2\% for \deepseek and zero for
\opus (\cref{fig:support-repetition}). No decoded-pixel signature and no
normalized question text is shared across two different worlds.

\begin{figure}[t]
\centering
\includegraphics[width=\linewidth]{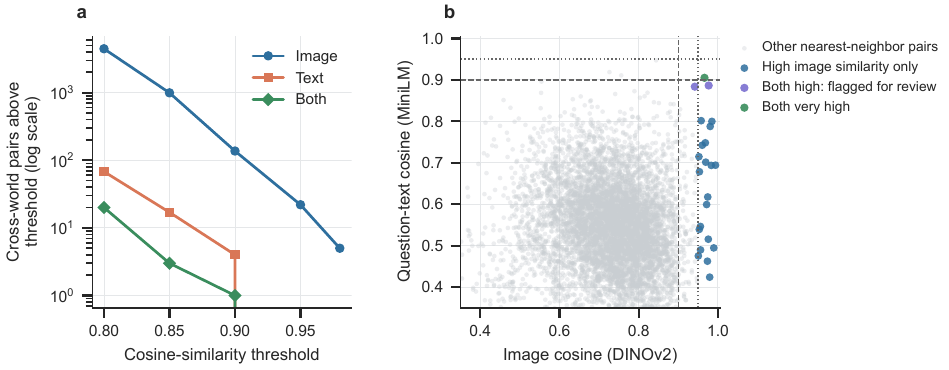}
\caption{Cross-world image and question-text comparison. The similarity scores
only identify pairs for review and are not probabilities that two worlds
are duplicates.}
\label{fig:support-retrieval}
\end{figure}

We also compare worlds using fixed DINOv2 image and MiniLM text
representations. Among all 382,375 cross-world pairs, no pair exceeds 0.95
cosine similarity for both image and question, and one exceeds 0.90 for both.
These thresholds only select pairs for review and do not decide whether two
worlds are duplicates
(\cref{fig:support-retrieval}).

\clearpage
\section{Generation Counts and Model Accuracy}
\label[appendix]{app:discovery-model-eval}

We report generation counts, then
results by discovery profile and generating configuration. The evaluation sets contain 1,298 profile-steered and 874 spatially-steered worlds, three and one fewer than the 1,301 and 875 replay-verified worlds, and all evaluation rates use the evaluated counts. Finally, we
identify the worlds with complete frontier evaluations eligible for the feedback example sets used in model-feedback-steered generation.

\subsection{Generation summary for profile- and spatially-steered generation}
\label{app:generation-summary}

\Cref{tab:discovery-generation} gives counts and rates for both
generation experiments; spatially-steered results are expanded in
\cref{app:support-steering}.

\begin{table}[!ht]
\caption{Episodes, accepted worlds, and replay results by coding-agent
configuration in profile-steered and spatially-steered generation. Accepted worlds/hour uses episode-hours. Replay counts worlds
that passed the later 200-scene replay.}
\label{tab:discovery-generation}
\centering
\footnotesize
\setlength{\tabcolsep}{2pt}
\renewcommand{\arraystretch}{1.03}
\begin{tabular*}{\linewidth}{@{\extracolsep{\fill}}lrrrrrrrr@{}}
\toprule
& \multicolumn{4}{c}{Profile-steered} & \multicolumn{4}{c}{Spatially-steered} \\
\cmidrule(lr){2-5}\cmidrule(l){6-9}
Configuration & Episodes & Accepted & Replay & Accepted/h & Episodes & Accepted & Replay & Accepted/h \\
\midrule
\solhigh      & 396 & 395 & 392 & 7.35 & 355 & 348 & 341 & 6.47 \\
\solmax       & 263 & 255 & 250 & 4.75 & 254 & 235 & 231 & 4.36 \\
\luna      & 230 & 204 & 196 & 3.79 & 199 & 140 & 129 & 2.60 \\
\opus     & 248 & 219 & 211 & 4.06 & 203 & 155 & 149 & 2.88 \\
\deepseek & 289 & 258 & 252 & 4.78 & 168 &  25 &  25 & 0.46 \\
\midrule
Overall       & 1,426 & 1,331 & 1,301 & 4.95 & 1,179 & 903 & 875 & 3.35 \\
\bottomrule
\end{tabular*}
\end{table}

\subsection{Results by discovery profile}

\Cref{tab:profile-evaluation} breaks down the evaluation in \cref{tab:discovery-generator-evaluation-preview} by discovery profile. Declared transforms have the
lowest accuracy for each frontier evaluator in both evaluation sets. Among
this profile's instances scored by all three frontier evaluators, at least two
are wrong on 18.4\% in profile-steered and 18.8\% in spatially-steered
generation.

\begin{table}[H]
\caption{Evaluator accuracy by discovery profile. Worlds counts evaluated worlds,
with five instances each; model columns report accuracy (\%) over scored
responses.
}
\label{tab:profile-evaluation}
\centering
\small
\setlength{\tabcolsep}{3pt}
\renewcommand{\arraystretch}{1.06}
\begin{tabular*}{\linewidth}{@{\extracolsep{\fill}}lrrrrrrr@{}}
\toprule
\multicolumn{8}{@{}l}{\textit{Profile-steered}} \\
\midrule
Profile & Worlds & \solshort & \opusshort & \geminishort & \gemmatwelveshort & \gemmathirtyoneshort & \qwenshort \\
\midrule
Tracing & 125 & 97.4 & 95.0 & 97.3 & 54.4 & 60.3 & 51.2 \\
Topology & 129 & 98.1 & 95.8 & 97.7 & 63.4 & 64.5 & 58.6 \\
Correspondence & 133 & 99.1 & 96.7 & 98.6 & 49.3 & 51.0 & 52.0 \\
Search & 138 & 98.4 & 93.9 & 96.2 & 53.5 & 60.6 & 54.5 \\
State tracking & 156 & 98.2 & 97.9 & 99.7 & 39.5 & 37.7 & 33.3 \\
Measurement & 169 & 99.2 & 99.4 & 98.6 & 67.5 & 71.6 & 63.4 \\
Prior conflict & 157 & 97.1 & 96.2 & 98.2 & 78.3 & 85.0 & 80.6 \\
Global structure & 148 & 96.2 & 93.6 & 95.1 & 63.6 & 71.1 & 62.6 \\
Declared transform & 143 & 81.2 & 73.8 & 80.2 & 40.0 & 44.5 & 39.4 \\
\midrule
Overall & 1,298 & 96.1 & 93.7 & 95.9 & 56.9 & 61.0 & 55.4 \\
\midrule
\multicolumn{8}{@{}l}{\textit{Spatially-steered}} \\
\midrule
Profile & Worlds & \solshort & \opusshort & \geminishort & \gemmatwelveshort & \gemmathirtyoneshort & \qwenshort \\
\midrule
Tracing & 94 & 97.4 & 93.6 & 98.6 & 48.5 & 54.3 & 55.3 \\
Topology & 91 & 95.8 & 96.3 & 99.3 & 60.9 & 68.6 & 62.2 \\
Correspondence & 103 & 93.8 & 85.4 & 95.0 & 39.4 & 41.4 & 39.8 \\
Search & 89 & 95.5 & 84.7 & 92.1 & 51.9 & 54.8 & 52.8 \\
State tracking & 114 & 91.2 & 84.7 & 93.8 & 32.6 & 32.8 & 34.0 \\
Measurement & 109 & 97.8 & 94.5 & 95.3 & 59.6 & 64.0 & 59.4 \\
Prior conflict & 89 & 94.4 & 90.5 & 95.1 & 65.8 & 70.6 & 71.5 \\
Global structure & 82 & 94.6 & 86.3 & 91.2 & 55.6 & 63.2 & 60.2 \\
Declared transform & 103 & 83.5 & 64.5 & 80.5 & 34.2 & 31.5 & 32.4 \\
\midrule
Overall & 874 & 93.7 & 86.5 & 93.6 & 49.1 & 52.5 & 51.1 \\
\bottomrule
\end{tabular*}
\end{table}

\clearpage
\subsection{Results by generating configuration}

\Cref{tab:discovery-evaluator-by-builder} separates the same evaluation by the
coding-agent configuration that generated each world. It is a descriptive
breakdown of complete configurations, not an estimate of a model-only effect.
\Cref{tab:profile-generator-1-1,tab:profile-generator-1-2} split
profile-steered generation further, by profile and generating configuration,
and \cref{tab:profile-generator-2-1,tab:profile-generator-2-2} do the same for
spatially-steered generation.

\begin{table}[H]
\caption{Accuracy by generating configuration and evaluator. Values are
percentages over scored responses. The last column reports instances on
which at least two frontier evaluators are incorrect, using only instances
with scored responses from all three. Worlds is the number in the
corresponding evaluation export.}
\label{tab:discovery-evaluator-by-builder}
\centering
\scriptsize
\setlength{\tabcolsep}{2.5pt}
\renewcommand{\arraystretch}{0.98}
\begin{tabular*}{\linewidth}{@{\extracolsep{\fill}}lrrrrrrrr@{}}
\toprule
Configuration & Worlds & \solshort & \opusshort & \geminishort & \gemmatwelveshort & \gemmathirtyoneshort & \qwenshort & \evalhead{$\geq 2$}{incorrect} \\
\midrule
\multicolumn{9}{@{}l}{\emph{Profile-steered}} \\
\solhigh      & 392 & 96.4 & 93.2 & 95.8 & 55.6 & 60.1 & 53.7 & 3.1 \\
\solmax       & 250 & 96.7 & 93.8 & 97.0 & 48.3 & 53.2 & 48.7 & 2.3 \\
\luna      & 196 & 95.3 & 94.5 & 95.9 & 65.4 & 68.3 & 62.8 & 3.7 \\
\opus     & 211 & 96.0 & 92.8 & 94.4 & 43.6 & 45.3 & 40.4 & 3.6 \\
\deepseek & 249 & 95.9 & 94.7 & 96.3 & 72.4 & 78.0 & 71.6 & 3.4 \\
\midrule
\multicolumn{9}{@{}l}{\emph{Spatially-steered}} \\
\solhigh      & 341 & 94.1 & 85.6 & 94.3 & 51.1 & 54.8 & 54.5 & 5.6 \\
\solmax       & 231 & 92.9 & 87.9 & 94.2 & 50.8 & 53.3 & 49.8 & 5.1 \\
\luna      & 129 & 93.0 & 86.7 & 91.2 & 56.0 & 60.0 & 58.1 & 6.0 \\
\opus     & 149 & 94.0 & 84.7 & 92.6 & 31.5 & 35.2 & 34.4 & 5.4 \\
\deepseek &  24 & 95.8 & 96.7 & 98.3 & 77.5 & 80.0 & 80.8 & 1.7 \\
\bottomrule
\end{tabular*}
\end{table}

\clearpage
\subsection{Generation and accuracy for every profile--configuration combination}
\label{app:profile-generator-detail}
The following tables report every combination of the nine profiles and five generating configurations in each experiment. Episodes counts generation attempts; Accepted counts worlds retained after verification. Evaluated counts worlds in the evaluation export, each with five instances. Accuracy is the percentage correct among scored responses for each evaluator; missing responses are excluded. A dash indicates no scored responses. The archived data retain correct and scored counts for every cell.
\begin{table}[H]
\caption{Profile-steered generation: episodes, accepted worlds and evaluator accuracy by profile and generating configuration. Episodes, Accepted, and Evaluated are counts; the six model columns are accuracies (\%) over scored responses.}
\label{tab:profile-generator-1-1}
\centering\footnotesize
\setlength{\tabcolsep}{3pt}
\begin{tabular*}{\linewidth}{@{\extracolsep{\fill}}l*{9}{r}@{}}
\toprule
Coding agent & Episodes & Accepted & Evaluated & \solshort & \opusshort & \geminishort & \gemmatwelveshort & \gemmathirtyoneshort & \qwenshort \\
\midrule
\multicolumn{10}{@{}l}{\emph{Tracing}} \\
\solhigh & 42 & 42 & 42 & 97.6 & 95.7 & 98.0 & 57.6 & 63.3 & 50.0 \\
\solmax & 29 & 28 & 28 & 95.7 & 93.6 & 94.5 & 35.7 & 42.9 & 40.7 \\
\luna & 21 & 18 & 16 & 98.8 & 100.0 & 98.7 & 72.5 & 76.2 & 63.8 \\
\opus & 27 & 23 & 22 & 98.2 & 91.8 & 97.9 & 51.8 & 48.2 & 45.5 \\
\deepseek & 26 & 19 & 17 & 97.6 & 95.3 & 97.6 & 63.5 & 82.4 & 67.1 \\
\addlinespace[4pt]
\multicolumn{10}{@{}l}{\emph{Topology}} \\
\solhigh & 41 & 41 & 41 & 97.1 & 94.6 & 95.2 & 54.6 & 57.6 & 55.6 \\
\solmax & 28 & 27 & 27 & 98.5 & 98.5 & 100.0 & 59.3 & 53.3 & 51.1 \\
\luna & 23 & 19 & 19 & 98.9 & 94.7 & 96.7 & 71.6 & 74.7 & 66.3 \\
\opus & 25 & 20 & 20 & 97.0 & 91.0 & 97.7 & 52.0 & 52.0 & 40.0 \\
\deepseek & 25 & 22 & 22 & 100.0 & 100.0 & 100.0 & 88.2 & 93.6 & 83.6 \\
\addlinespace[4pt]
\multicolumn{10}{@{}l}{\emph{Correspondence}} \\
\solhigh & 38 & 38 & 38 & 98.9 & 97.4 & 100.0 & 46.8 & 47.4 & 46.3 \\
\solmax & 29 & 28 & 28 & 97.9 & 94.2 & 98.4 & 39.3 & 45.0 & 41.4 \\
\luna & 24 & 19 & 19 & 100.0 & 95.8 & 97.8 & 66.3 & 64.2 & 75.8 \\
\opus & 28 & 24 & 22 & 99.1 & 100.0 & 99.0 & 35.5 & 41.8 & 33.6 \\
\deepseek & 29 & 27 & 26 & 100.0 & 96.2 & 96.8 & 63.1 & 60.8 & 70.0 \\
\addlinespace[4pt]
\multicolumn{10}{@{}l}{\emph{Search}} \\
\solhigh & 45 & 44 & 44 & 98.2 & 93.2 & 95.3 & 46.4 & 59.1 & 51.8 \\
\solmax & 29 & 28 & 27 & 100.0 & 96.3 & 100.0 & 48.9 & 56.3 & 52.6 \\
\luna & 24 & 18 & 18 & 100.0 & 95.6 & 97.6 & 64.4 & 66.7 & 54.4 \\
\opus & 28 & 25 & 25 & 94.4 & 87.9 & 89.7 & 38.4 & 42.4 & 40.8 \\
\deepseek & 34 & 25 & 24 & 100.0 & 97.5 & 99.1 & 79.2 & 82.5 & 75.8 \\
\addlinespace[4pt]
\multicolumn{10}{@{}l}{\emph{State tracking}} \\
\solhigh & 42 & 42 & 42 & 96.7 & 98.1 & 100.0 & 41.9 & 38.6 & 32.9 \\
\solmax & 27 & 25 & 24 & 98.3 & 94.9 & 100.0 & 30.8 & 27.5 & 25.8 \\
\luna & 31 & 30 & 30 & 100.0 & 100.0 & 100.0 & 36.7 & 30.0 & 31.3 \\
\opus & 29 & 28 & 27 & 98.5 & 97.8 & 99.2 & 25.2 & 23.7 & 20.0 \\
\deepseek & 35 & 35 & 33 & 98.2 & 98.2 & 99.4 & 57.0 & 62.4 & 52.1 \\
\addlinespace[4pt]
\bottomrule
\end{tabular*}
\end{table}
\clearpage
\begin{table}[H]
\caption{Profile-steered generation: episodes, accepted worlds and evaluator accuracy by profile and generating configuration (continued). Episodes, Accepted, and Evaluated are counts; the six model columns are accuracies (\%) over scored responses.}
\label{tab:profile-generator-1-2}
\centering\footnotesize
\setlength{\tabcolsep}{3pt}
\begin{tabular*}{\linewidth}{@{\extracolsep{\fill}}l*{9}{r}@{}}
\toprule
Coding agent & Episodes & Accepted & Evaluated & \solshort & \opusshort & \geminishort & \gemmatwelveshort & \gemmathirtyoneshort & \qwenshort \\
\midrule
\multicolumn{10}{@{}l}{\emph{Measurement}} \\
\solhigh & 48 & 48 & 47 & 99.1 & 99.1 & 100.0 & 70.2 & 71.5 & 63.8 \\
\solmax & 33 & 33 & 33 & 100.0 & 99.4 & 98.0 & 55.2 & 65.5 & 49.1 \\
\luna & 29 & 28 & 26 & 98.5 & 100.0 & 96.9 & 79.2 & 86.9 & 76.2 \\
\opus & 28 & 27 & 26 & 99.2 & 100.0 & 97.3 & 45.4 & 43.1 & 36.9 \\
\deepseek & 38 & 37 & 37 & 98.9 & 98.9 & 99.5 & 82.2 & 86.5 & 85.4 \\
\addlinespace[4pt]
\multicolumn{10}{@{}l}{\emph{Prior conflict}} \\
\solhigh & 49 & 49 & 48 & 95.8 & 95.0 & 98.3 & 82.9 & 86.2 & 83.3 \\
\solmax & 31 & 31 & 30 & 98.7 & 99.3 & 100.0 & 82.0 & 89.3 & 84.0 \\
\luna & 27 & 25 & 24 & 94.2 & 95.8 & 95.0 & 81.7 & 85.8 & 82.5 \\
\opus & 26 & 23 & 23 & 100.0 & 96.5 & 98.2 & 73.0 & 78.3 & 73.0 \\
\deepseek & 33 & 32 & 32 & 97.5 & 94.9 & 98.8 & 69.4 & 83.1 & 77.5 \\
\addlinespace[4pt]
\multicolumn{10}{@{}l}{\emph{Global structure}} \\
\solhigh & 47 & 47 & 46 & 95.2 & 93.0 & 91.6 & 61.7 & 73.0 & 61.7 \\
\solmax & 29 & 28 & 26 & 93.8 & 91.5 & 97.4 & 45.4 & 59.2 & 56.2 \\
\luna & 24 & 23 & 20 & 98.0 & 93.0 & 99.0 & 64.0 & 70.0 & 60.0 \\
\opus & 28 & 24 & 22 & 97.3 & 95.5 & 95.0 & 52.7 & 55.5 & 52.7 \\
\deepseek & 36 & 35 & 34 & 97.6 & 95.3 & 95.8 & 87.1 & 88.2 & 76.5 \\
\addlinespace[4pt]
\multicolumn{10}{@{}l}{\emph{Declared transform}} \\
\solhigh & 44 & 44 & 44 & 89.1 & 72.7 & 83.1 & 32.7 & 37.3 & 31.8 \\
\solmax & 28 & 27 & 27 & 86.7 & 74.6 & 83.6 & 31.9 & 31.1 & 31.9 \\
\luna & 27 & 24 & 24 & 72.3 & 75.8 & 81.8 & 61.7 & 70.8 & 62.5 \\
\opus & 29 & 25 & 24 & 80.8 & 74.2 & 75.0 & 24.2 & 29.2 & 25.8 \\
\deepseek & 33 & 26 & 24 & 70.0 & 72.5 & 74.5 & 56.7 & 61.7 & 52.5 \\
\addlinespace[4pt]
\bottomrule
\end{tabular*}
\end{table}
\clearpage
\begin{table}[H]
\caption{Spatially-steered generation: episodes, accepted worlds and evaluator accuracy by profile and generating configuration. Episodes, Accepted, and Evaluated are counts; the six model columns are accuracies (\%) over scored responses.}
\label{tab:profile-generator-2-1}
\centering\footnotesize
\setlength{\tabcolsep}{3pt}
\begin{tabular*}{\linewidth}{@{\extracolsep{\fill}}l*{9}{r}@{}}
\toprule
Coding agent & Episodes & Accepted & Evaluated & \solshort & \opusshort & \geminishort & \gemmatwelveshort & \gemmathirtyoneshort & \qwenshort \\
\midrule
\multicolumn{10}{@{}l}{\emph{Tracing}} \\
\solhigh & 36 & 36 & 36 & 98.3 & 95.6 & 98.2 & 52.8 & 55.6 & 61.1 \\
\solmax & 28 & 27 & 26 & 96.2 & 94.6 & 99.2 & 50.8 & 50.0 & 54.6 \\
\luna & 22 & 15 & 14 & 95.7 & 94.3 & 97.1 & 50.0 & 71.4 & 58.6 \\
\opus & 22 & 17 & 17 & 98.8 & 86.7 & 100.0 & 31.8 & 41.2 & 38.8 \\
\deepseek & 19 & 1 & 1 & 100.0 & 100.0 & 100.0 & 100.0 & 100.0 & 100.0 \\
\addlinespace[4pt]
\multicolumn{10}{@{}l}{\emph{Topology}} \\
\solhigh & 36 & 35 & 35 & 97.1 & 98.3 & 98.8 & 57.1 & 68.6 & 61.7 \\
\solmax & 27 & 25 & 25 & 93.6 & 96.0 & 99.2 & 63.2 & 66.4 & 65.6 \\
\luna & 22 & 14 & 14 & 97.1 & 98.6 & 100.0 & 75.7 & 87.1 & 72.9 \\
\opus & 21 & 14 & 14 & 94.3 & 88.6 & 100.0 & 44.3 & 47.1 & 38.6 \\
\deepseek & 19 & 3 & 3 & 100.0 & 100.0 & 100.0 & 93.3 & 100.0 & 100.0 \\
\addlinespace[4pt]
\multicolumn{10}{@{}l}{\emph{Correspondence}} \\
\solhigh & 33 & 32 & 31 & 92.3 & 76.1 & 94.7 & 35.5 & 37.4 & 38.1 \\
\solmax & 28 & 26 & 26 & 91.5 & 89.2 & 94.9 & 33.1 & 38.5 & 29.2 \\
\luna & 22 & 17 & 17 & 95.3 & 80.0 & 91.5 & 55.3 & 51.8 & 57.6 \\
\opus & 24 & 23 & 23 & 95.7 & 93.9 & 96.8 & 25.2 & 27.0 & 25.2 \\
\deepseek & 19 & 6 & 6 & 100.0 & 100.0 & 100.0 & 96.7 & 100.0 & 100.0 \\
\addlinespace[4pt]
\multicolumn{10}{@{}l}{\emph{Search}} \\
\solhigh & 37 & 37 & 37 & 94.6 & 81.1 & 89.6 & 54.6 & 58.4 & 59.5 \\
\solmax & 28 & 26 & 25 & 96.0 & 88.8 & 96.4 & 50.4 & 53.6 & 48.0 \\
\luna & 20 & 10 & 10 & 100.0 & 80.0 & 90.7 & 54.0 & 50.0 & 44.0 \\
\opus & 21 & 12 & 12 & 96.7 & 90.0 & 92.6 & 33.3 & 38.3 & 38.3 \\
\deepseek & 19 & 5 & 5 & 88.0 & 88.0 & 91.7 & 80.0 & 84.0 & 80.0 \\
\addlinespace[4pt]
\multicolumn{10}{@{}l}{\emph{State tracking}} \\
\solhigh & 46 & 46 & 46 & 93.9 & 90.4 & 96.1 & 35.2 & 33.9 & 34.8 \\
\solmax & 26 & 24 & 24 & 89.2 & 85.0 & 96.3 & 35.8 & 34.2 & 35.0 \\
\luna & 23 & 19 & 19 & 86.3 & 80.0 & 84.1 & 30.5 & 32.6 & 35.8 \\
\opus & 25 & 22 & 21 & 90.5 & 73.3 & 93.3 & 21.0 & 25.7 & 25.7 \\
\deepseek & 19 & 5 & 4 & 100.0 & 100.0 & 100.0 & 55.0 & 50.0 & 55.0 \\
\addlinespace[4pt]
\bottomrule
\end{tabular*}
\end{table}
\clearpage
\begin{table}[H]
\caption{Spatially-steered generation: episodes, accepted worlds and evaluator accuracy by profile and generating configuration (continued). Episodes, Accepted, and Evaluated are counts; the six model columns are accuracies (\%) over scored responses.}
\label{tab:profile-generator-2-2}
\centering\footnotesize
\setlength{\tabcolsep}{3pt}
\begin{tabular*}{\linewidth}{@{\extracolsep{\fill}}l*{9}{r}@{}}
\toprule
Coding agent & Episodes & Accepted & Evaluated & \solshort & \opusshort & \geminishort & \gemmatwelveshort & \gemmathirtyoneshort & \qwenshort \\
\midrule
\multicolumn{10}{@{}l}{\emph{Measurement}} \\
\solhigh & 45 & 45 & 43 & 100.0 & 95.8 & 98.6 & 66.0 & 69.3 & 65.6 \\
\solmax & 33 & 31 & 31 & 95.5 & 94.8 & 95.3 & 60.6 & 65.8 & 59.4 \\
\luna & 24 & 18 & 15 & 96.0 & 94.7 & 93.0 & 66.7 & 80.0 & 65.3 \\
\opus & 24 & 21 & 19 & 97.9 & 90.5 & 88.6 & 37.9 & 36.8 & 41.1 \\
\deepseek & 18 & 1 & 1 & 100.0 & 100.0 & 100.0 & 60.0 & 60.0 & 60.0 \\
\addlinespace[4pt]
\multicolumn{10}{@{}l}{\emph{Prior conflict}} \\
\solhigh & 40 & 38 & 38 & 92.6 & 90.0 & 94.1 & 71.6 & 76.8 & 77.4 \\
\solmax & 27 & 25 & 25 & 96.8 & 90.4 & 94.3 & 70.4 & 75.2 & 68.8 \\
\luna & 22 & 16 & 14 & 95.7 & 91.3 & 95.6 & 60.0 & 61.4 & 75.7 \\
\opus & 21 & 13 & 11 & 96.4 & 90.9 & 100.0 & 45.5 & 52.7 & 54.5 \\
\deepseek & 18 & 1 & 1 & 60.0 & 100.0 & 100.0 & 40.0 & 40.0 & 40.0 \\
\addlinespace[4pt]
\multicolumn{10}{@{}l}{\emph{Global structure}} \\
\solhigh & 40 & 38 & 34 & 95.3 & 85.8 & 92.4 & 58.2 & 69.4 & 63.5 \\
\solmax & 30 & 26 & 24 & 93.3 & 84.2 & 90.8 & 53.3 & 59.2 & 61.7 \\
\luna & 21 & 12 & 11 & 94.5 & 94.5 & 92.2 & 67.3 & 63.6 & 65.5 \\
\opus & 21 & 12 & 11 & 94.5 & 81.8 & 84.8 & 36.4 & 47.3 & 34.5 \\
\deepseek & 18 & 2 & 2 & 100.0 & 100.0 & 100.0 & 80.0 & 90.0 & 100.0 \\
\addlinespace[4pt]
\multicolumn{10}{@{}l}{\emph{Declared transform}} \\
\solhigh & 42 & 41 & 41 & 83.4 & 57.1 & 84.0 & 30.2 & 27.8 & 32.7 \\
\solmax & 27 & 25 & 25 & 83.2 & 66.1 & 78.1 & 37.6 & 34.4 & 24.0 \\
\luna & 23 & 19 & 15 & 81.3 & 71.2 & 76.7 & 54.7 & 50.7 & 53.3 \\
\opus & 24 & 21 & 21 & 84.8 & 71.4 & 78.3 & 23.8 & 21.9 & 27.6 \\
\deepseek & 19 & 1 & 1 & 100.0 & 80.0 & 100.0 & 20.0 & 20.0 & 20.0 \\
\addlinespace[4pt]
\bottomrule
\end{tabular*}
\end{table}

\subsection{Evaluation coverage and eligibility for model-feedback-steered generation}

All three frontier evaluators return scored responses for the same 6,078
profile-steered instances and 3,936 spatially-steered instances. At
least two of the three are incorrect on 192/6,078 (3.2\%) and 212/3,936
(5.4\%), respectively. All six evaluators are incorrect on 32/6,078 (0.5\%)
and 24/3,936 (0.6\%) instances with scored responses from all three frontier evaluators. Results by profile, generating
configuration, and their cross-product are retained in the released evaluation
record. Because the two generation experiments were separate campaigns, these
comparisons describe their evaluation sets and do not identify a causal
effect of spatial steering.

To be eligible as a feedback example, a world must have scored responses
from all three frontier evaluators on all five instances (15 responses). The
eligibility pool contains 1,547 such worlds. Of these, 70 (4.5\%) are
hard for frontier models: at least two frontier evaluators get two or more of the five
instances wrong. The other 625 of the 2,172 exported worlds have incomplete
frontier evaluations and are excluded from this rate.
Selection of the two feedback example sets from this pool is described in
\cref{app:model-feedback-inputs}.

\subsection{Evaluation cost}
\label{app:evaluation-cost}

Frontier evaluation of the 6,490 profile-steered and 4,370
spatially-steered instances cost \$425.74 through OpenRouter
(\cref{tab:frontier-eval-cost}). Costs include responses that were refused or
could not be parsed. Reasoning tokens account for over 96\% of completion
tokens for every evaluator.

\begin{table}[H]
\centering
\caption{Frontier-evaluator token usage (millions, prompt plus
completion) and OpenRouter cost (USD), over 6,490 profile-steered and 4,370
spatially-steered instances per evaluator.}
\label{tab:frontier-eval-cost}
\small
\begin{tabular}{@{}lrrrr@{}}
\toprule
& \multicolumn{2}{c}{Profile-steered} & \multicolumn{2}{c}{Spatially-steered} \\
\cmidrule(lr){2-3}\cmidrule(l){4-5}
Evaluator & Tokens & Cost & Tokens & Cost \\
\midrule
\solhigh     & 8.1  & 47.44  & 6.2  & 39.74 \\
\opus        & 11.2 & 156.34 & 7.6  & 105.50 \\
\geminiflash & 20.0 & 42.80  & 14.7 & 33.93 \\
\midrule
Total        & 39.3 & 246.57 & 28.5 & 179.17 \\
\bottomrule
\end{tabular}
\end{table}

\clearpage
\section{Model-Feedback-Steered Generation}
\label[appendix]{app:model-feedback}

Model-feedback-steered generation supplies earlier question implementations and
feedback from the three frontier evaluators to guide generation. We describe
these inputs and report the generated worlds, their evaluation results, and
the subset hard for frontier models. Generated examples appear in
\cref{app:model-feedback-gallery}.

\subsection{Feedback example sets and evaluator-error summaries}
\label{app:model-feedback-inputs}

The evaluation used to select feedback examples is reported in \cref{app:discovery-model-eval}.

The feedback examples were selected from 70 replay-verified worlds that were hard for frontier
models: 35 from profile-steered generation and 35 from
spatially-steered generation. Each had all 15 frontier responses, with
at least two evaluators answering at most three of five instances correctly.
A deterministic selection procedure formed two disjoint sets of ten worlds.
Each set contains five worlds from each experiment and two from each
coding-agent configuration. The sets share no exact question or image
matches and no near-duplicate clusters.

Each campaign receives the source and tests for its ten feedback examples, the three implementation demonstrations, and a card describing the feedback example set. Initial feedback supplies two detailed sample records per world,
including the question, answer choices, gold answer, evaluator predictions,
and correctness. Aggregate evaluator accuracies are computed from five
instances per world. Initial feedback contains neither recorded confidence
values nor public rationales. When a
new world passes the final checks, the controller renders ten deterministic
scenes and selects five unique images for the three evaluators. All three evaluators
are called through OpenRouter (\nolinkurl{openai/gpt-5.6-sol},
\nolinkurl{anthropic/claude-opus-5}, and \nolinkurl{google/gemini-3.7-flash})
with high reasoning and at most 65,536 completion tokens. Later agents
may receive predictions, correctness, confidence, and concise public
rationales from completed evaluations. The feedback channel does not
deliver evaluator images or private provider reasoning. Later episodes can,
however, receive gallery images from the most recent rejected submission.
A world with fewer than 15 responses remains in
the experiment record but is excluded from hardness rates and evaluator accuracy.

Feedback example set A also includes a retained 32-record manifest for one
feedback example, containing questions, answers, scene specifications, and random
seeds. Its referenced images are absent. The manifest was available to agents.
These feedback-example
records are distinct from final-verification scenes for new submissions.

The delivered instructions contain two inconsistencies. Initial
feedback prose states that gold answers remain controller-side, but the JSON
supplies them. The initial prompt also refers to five conceptual examples,
although ten feedback examples were supplied. The delivered artifacts
are preserved unchanged; their effect on generation was not measured.

All ten campaigns use the same difficulty-feedback policy. Both
\opus{} campaigns and the \deepseek{} campaign using feedback example set B additionally validate
the required fields in feedback records; the other seven campaigns do not
include this step.
The final checks, frontier evaluators,
five-instance rule, and hardness threshold did not change. Comparisons across
coding-agent configurations and feedback example sets are therefore
descriptive.

\subsection{Generation outcomes, replay, and excluded records}

\begin{figure}[!htbp]
\centering
\begin{subfigure}[t]{0.92\textwidth}
  \centering
  \includegraphics[width=\linewidth]{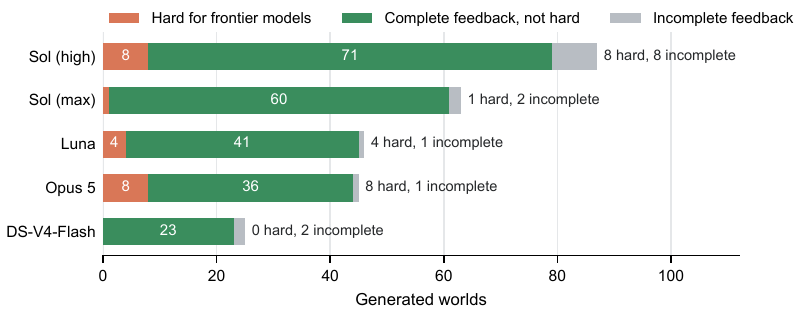}
  \caption{Generated-world outcomes by configuration.}
\end{subfigure}\par\medskip
\begin{subfigure}[t]{1.0\textwidth}
  \centering
  \includegraphics[width=\linewidth]{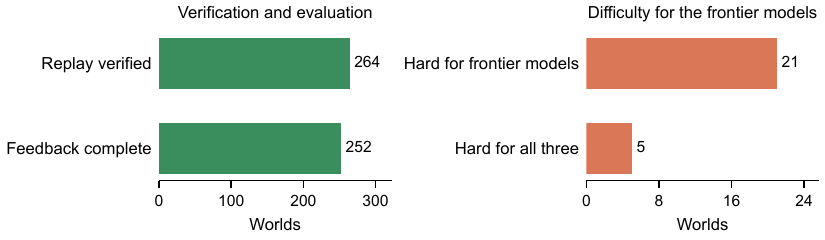}
  \caption{Final-check, evaluator, and human-review states.}
\end{subfigure}
\caption{Outcomes of model-feedback-steered generation. Complete frontier
evaluations, replay verification, hardness labels, and human-review coverage are
counted separately. Inclusion in the human-review sample does not mean a world
was judged valid.
}
\label{fig:model-feedback-accounting}
\end{figure}

The ten campaigns generated 266 worlds that passed the final checks in 295 episodes
(\cref{tab:model-feedback-arms,fig:model-feedback-accounting}). Complete frontier evaluations are available for
252 worlds; the 45 responses from 14 incomplete frontier evaluations are retained but excluded
from difficulty and accuracy estimates. Replay
verified 264 of the 266 worlds, including all 21 worlds hard for frontier models. Of the two
worlds that failed replay, the \deepseek{} world has an incomplete frontier evaluation and is
therefore already excluded from difficulty and accuracy estimates. The \opus{}
world has a complete frontier evaluation (14 of 15 responses correct, not hard for frontier models) and
remains in the 252-world evaluation, including the open-weight and fine-tuning
evaluations.

\begin{table}[b]
\caption{Model-feedback-steered generation outcomes by campaign. Complete denotes all
15 evaluator responses. Replay is reported over all worlds that passed the
final checks. Set is the feedback example set (A or B). Field checks indicates
whether the campaign validates the required fields in feedback records.}
\label{tab:model-feedback-arms}
\centering
\begin{tabular}{@{}llrrrrrr@{}}
\toprule
Configuration & Set & Episodes & Worlds & Complete & Hard & Replay & Field checks \\
\midrule
\solhigh       & A & 45 & 44 & 37 & 7 & 44/44 & No \\
\solhigh       & B & 43 & 43 & 42 & 1 & 43/43 & No \\
\solmax        & A & 32 & 31 & 29 & 1 & 31/31 & No \\
\solmax        & B & 32 & 32 & 32 & 0 & 32/32 & No \\
\luna       & A & 27 & 24 & 24 & 4 & 24/24 & No \\
\luna       & B & 24 & 22 & 21 & 0 & 22/22 & No \\
\opus      & A & 25 & 22 & 21 & 4 & 21/22 & Yes \\
\opus      & B & 27 & 23 & 23 & 4 & 23/23 & Yes \\
\deepseek  & A & 21 & 15 & 14 & 0 & 15/15 & No \\
\deepseek  & B & 19 & 10 & 9  & 0 & 9/10  & Yes \\
\midrule
Total          &   & 295 & 266 & 252 & 21 & 264/266 & \\
\bottomrule
\end{tabular}
\end{table}

\clearpage
\subsection{Frontier-model and post-run open-weight evaluation}
\label{app:model-feedback-evaluation}

\Cref{tab:model-feedback-summary} reports both evaluator groups by generating configuration. The frontier models supply feedback and determine which worlds count as hard. The open-weight models are evaluated only after generation.

\begin{table}[H]
\caption{Model-feedback-steered generation by coding-agent configuration. Passed counts worlds passing final checks; Replay counts worlds passing the later 200-scene replay. Hard counts worlds hard for frontier models among the $n$ worlds with all 15 frontier-model responses: at least two evaluators answer at most three of five instances correctly. In-loop accuracy is for the
frontier models that provide generation feedback. Post-run accuracy is for
open-weight models evaluated after generation; they provide no feedback and
do not determine which worlds count as hard. Accuracies (\%) use five instances per
world.
Post-run scores count unparseable responses as incorrect.
}
\label{tab:model-feedback-summary}
\centering
\footnotesize
\setlength{\tabcolsep}{1.5pt}
\renewcommand{\arraystretch}{1.08}
\begin{tabular*}{\linewidth}{@{\extracolsep{\fill}}lrrrrrrrrrrr@{}}
\toprule
& \multicolumn{5}{c}{Generation outcomes}
& \multicolumn{3}{c}{In-loop (\%)}
& \multicolumn{3}{c}{Post-run (\%)} \\
\cmidrule(lr){2-6}\cmidrule(lr){7-9}\cmidrule(l){10-12}
Configuration & Passed & $n$ & Replay & Hard & Hard (\%)
             & \solshort & \opusshort & \geminishort & \gemmatwelveshort & \gemmathirtyoneshort & \qwenshort \\
\midrule
\solhigh & 87 & 79 & 87 & 8 & 10.1 & 96.5 & 88.4 & 91.6 & 28.1 & 28.1 & 30.6 \\
\solmax & 63 & 61 & 63 & 1 & 1.6 & 97.4 & 93.4 & 97.0 & 29.2 & 26.2 & 23.0 \\
\luna & 46 & 45 & 46 & 4 & 8.9 & 97.8 & 93.8 & 90.7 & 42.2 & 40.4 & 37.3 \\
\opus & 45 & 44 & 44 & 8 & 18.2 & 90.9 & 87.3 & 88.6 & 20.9 & 25.5 & 21.4 \\
\deepseek & 25 & 23 & 24 & 0 & 0.0 & 100.0 & 98.3 & 100.0 & 51.3 & 42.6 & 46.1 \\
\midrule
Overall & 266 & 252 & 264 & 21 & 8.3 & 96.3 & 91.3 & 93.0 & 31.7 & 30.7 & 29.8 \\
\bottomrule
\end{tabular*}
\end{table}

The post-generation open-weight evaluation covers all 252 worlds with
complete frontier evaluations, five instances each. \gemmatwelve{},
\gemmathirtyone{}, and \qwentwentyseven{} answer 400, 387, and 375 of the
1,260 instances correctly. \gemmatwelve{} has seven unparseable responses,
all on \solhigh{} worlds, which are scored as incorrect. The other two
models have none. Per configuration, the accuracies are computed over five
times the $n$ worlds in \cref{tab:model-feedback-summary}: 395, 305, 225,
220, and 115 instances for \solhigh{}, \solmax{}, \luna{}, \opus{}, and
\deepseek{}. These evaluations supply no feedback during generation and
play no part in deciding which worlds are hard for frontier models.

\subsection{Worlds hard for frontier models and evaluator overlap}

Of the 252 worlds with all 15 frontier responses, 21 are hard for frontier models.
All three evaluators score at most 3/5 on five of these worlds; exactly two
evaluators do so on the other 16.

\begin{figure}[t]
\centering
\includegraphics[width=0.94\textwidth]{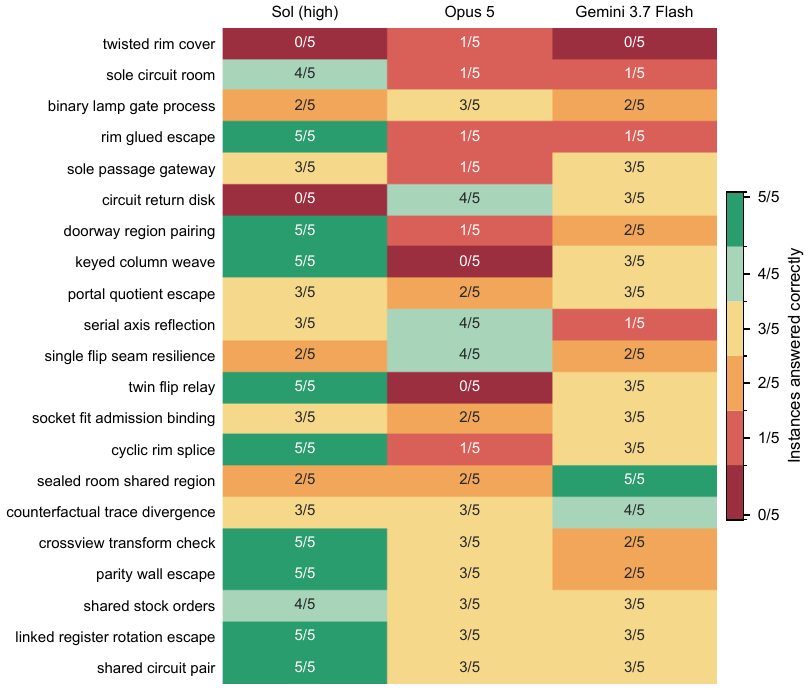}
\caption{Per-evaluator outcomes for all 21 worlds hard for frontier models. Each cell reports
correct answers out of five fixed instances. Cells at 3/5 or below count as an
evaluator failure under this criterion.}
\label{fig:model-feedback-matrix}
\end{figure}

\begin{figure}[!htbp]
\centering
\begin{subfigure}[t]{1.0\textwidth}
  \centering
  \includegraphics[width=\linewidth]{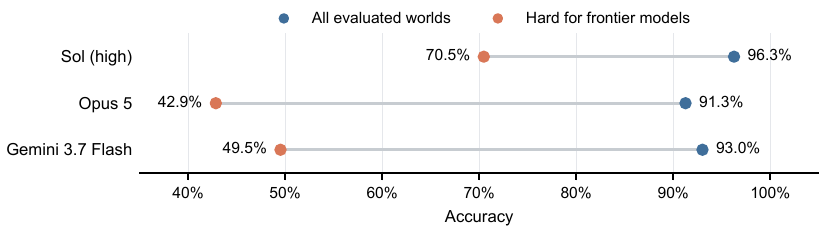}
  \caption{Worlds with complete frontier evaluations and the subset hard for frontier models.}
\end{subfigure}\par\medskip
\begin{subfigure}[t]{1.0\textwidth}
  \centering
  \includegraphics[width=\linewidth]{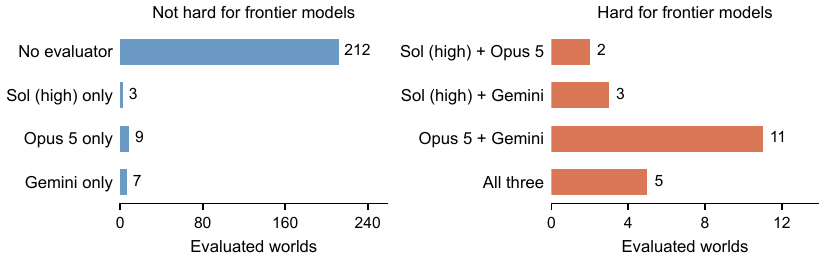}
  \caption{Mutually exclusive evaluator failure sets.}
\end{subfigure}
\caption{Evaluator outcomes in model-feedback-steered generation. The subset hard for frontier models
is selected by the same frontier models shown here and is not an independent benchmark.}
\label{fig:model-feedback-overlap}
\end{figure}

The evaluators' failures overlap only partly
(\cref{fig:model-feedback-matrix,fig:model-feedback-overlap}). Among the 21
worlds hard for frontier models, the most common failure pair is \opus{} with
\geminiflash{} (11 worlds). Accuracy
on this selected subset is 70.5\% for \solhigh{}, 42.9\% for \opus{}, and
49.5\% for \geminiflash{}. Because these same evaluators define the subset,
the values characterize the generated worlds and are not held-out estimates
of general model accuracy.

Selected generated questions and frontier-model scores appear in \cref{app:model-feedback-gallery}.

\subsection{Differences across coding-agent configurations, feedback example sets, and declared mechanisms}

\begin{figure}[!htbp]
\centering
\begin{subfigure}[t]{0.65\textwidth}
  \centering
  \includegraphics[width=0.76\linewidth]{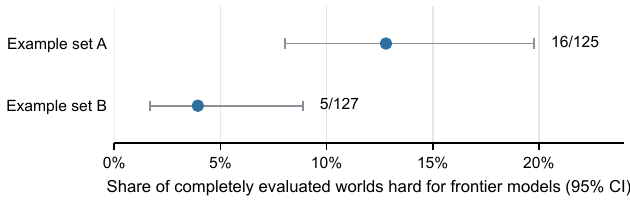}
  \caption{Share of worlds hard for frontier models, by feedback example set.}
\end{subfigure}\par\medskip
\begin{subfigure}[t]{0.85\textwidth}
  \centering
  \includegraphics[width=\linewidth]{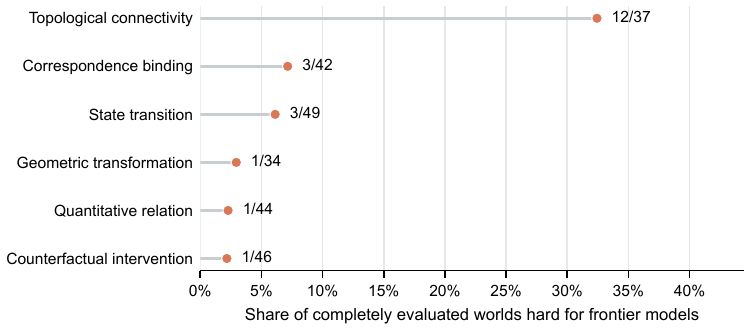}
  \caption{Descriptive rates by declared mechanism.}
\end{subfigure}
\caption{Variation across the two feedback example sets and the
mechanism declared for each generated world. Error bars in (a) are 95\%
Wilson intervals.}
\label{fig:model-feedback-variation}
\end{figure}

Campaigns using feedback example set A produced 16 worlds hard for frontier models
among 125 worlds with complete evaluator responses, compared with 5 among 127
for set B (\cref{fig:model-feedback-variation}a). The intervals overlap, and
each coding-agent configuration was run only once with each set. These rates
describe campaign outputs. With only one run per
coding-agent configuration and feedback set, we cannot determine how much of
the difference is due to the choice of feedback examples.
The mechanism labels in \cref{fig:model-feedback-variation}b
are declarations by the coding agents. Topological connectivity accounts for
12 worlds hard for frontier models among 37 completely evaluated worlds, but these labels are
neither exclusive nor assigned by an independent annotator.

\subsection{Evaluator cost}

\begin{figure}[!htbp]
\centering
\begin{subfigure}[t]{1.0\textwidth}
  \centering
  \includegraphics[width=\linewidth]{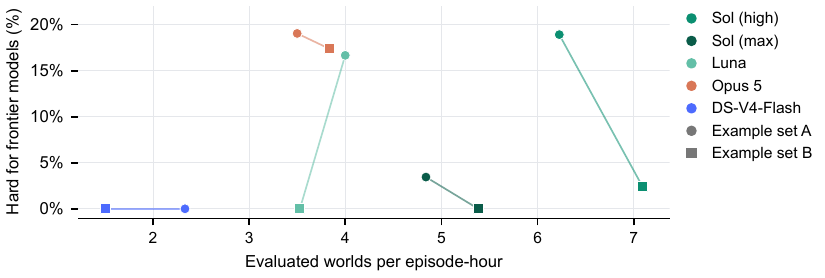}
  \caption{Yield of worlds hard for frontier models, and evaluator throughput.}
\end{subfigure}\par\medskip
\begin{subfigure}[t]{1.0\textwidth}
  \centering
  \includegraphics[width=\linewidth]{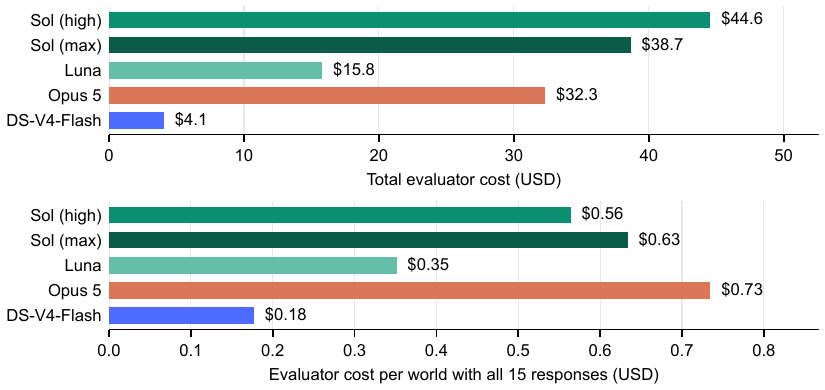}
  \caption{Evaluator spend and spend per complete frontier evaluation.}
\end{subfigure}
\caption{Campaign throughput and evaluator cost. Circles denote feedback example set A and squares denote feedback example set B. Lines join the two campaigns
of one coding-agent configuration only as a visual aid; comparisons spanning
differences in feedback-record validation are descriptive. Coding-agent subscription
costs are excluded from (b).}
\label{fig:model-feedback-arm-throughput}
\end{figure}

The three-model evaluations cost \$135.45 through OpenRouter, excluding
coding-agent subscriptions and usage charges. \Cref{fig:model-feedback-arm-throughput}
reports evaluator expenditure alongside campaign throughput.

\clearpage

\section{Topic-Steered Generation}
\label[appendix]{app:topic-steered}

\method{} can also be steered by subject. In this experiment the generation
instructions name a topic, such as music or sports, and give five text-only
example questions. The type of reasoning is left to the agent. We ran one
\solhigh{} campaign for each of seven topics, with a six-hour budget of
agent-session time per topic.

\begin{figure}[H]
  \centering
  \setlength{\fboxsep}{0pt}\setlength{\fboxrule}{0.3pt}
  \newcommand{\figdir}{figures/topic-fig}
  \newcommand{\figw}{0.30\linewidth}
  \newcommand{\figgap}{\hspace{0.015\linewidth}}
  \newcommand{\figimg}[1]{$\vcenter{\hbox{\fbox{\includegraphics[width=\figw]{\figdir/#1}}}}$}
  \newcommand{\figrow}[1]{$\vcenter{\hbox{\rotatebox{90}{\small\bfseries #1}}}$}
  \newcommand{\figq}[1]{\parbox[t]{\figw}{\centering\footnotesize\itshape #1}}
  \begin{tabular}{@{}c@{\hspace{5pt}}c@{}}
    \figrow{} &
    \begin{tabular}{@{}c@{\figgap}c@{\figgap}c@{}}
      \figimg{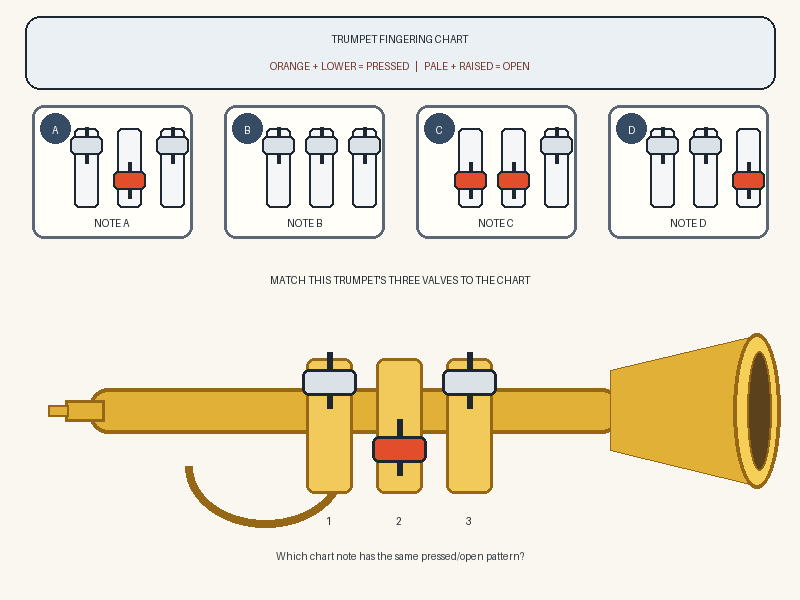} & \figimg{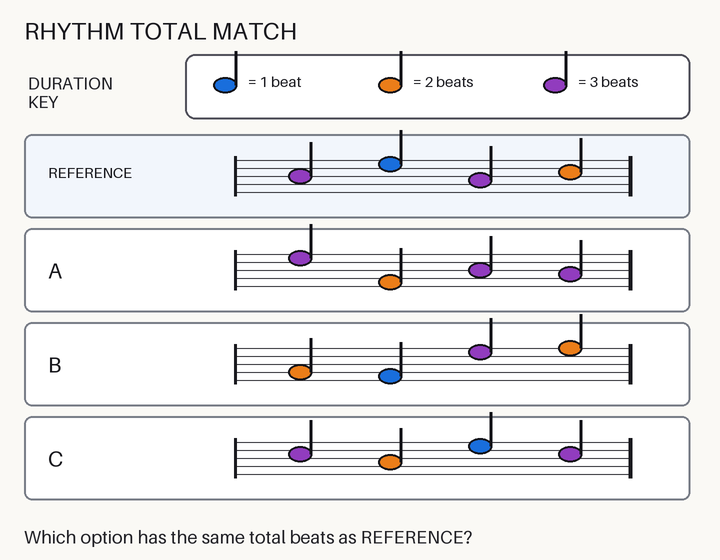} & \figimg{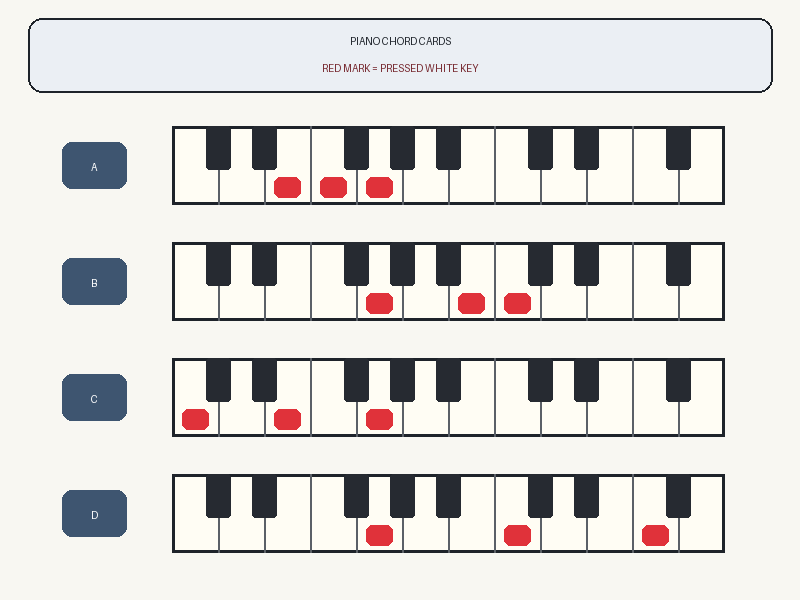} \\[2pt]
      \figq{The chart shows the three-valve fingering for each note. Which note matches the valves pressed on the trumpet? Answer A, B, C, or D.}
      & \figq{Using the duration key, which measure has the same total number of beats as the reference measure? Answer A, B, or C.}
      & \figq{Which chord highlights three consecutive white keys, with no unhighlighted white key between them? Answer A, B, C, or D.}
    \end{tabular} \\
    \noalign{\vskip 3pt}\hline\noalign{\vskip 5pt}
    \figrow{} &
    \begin{tabular}{@{}c@{\figgap}c@{\figgap}c@{}}
      \figimg{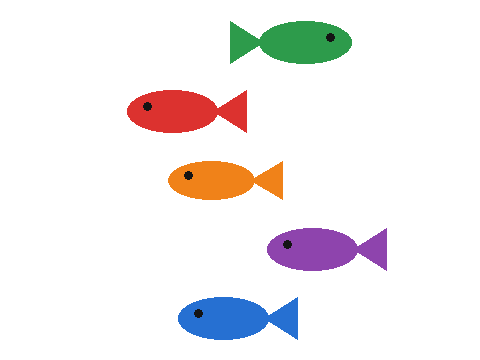} & \figimg{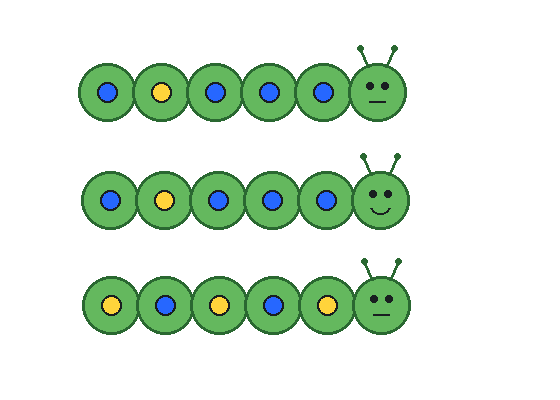} & \figimg{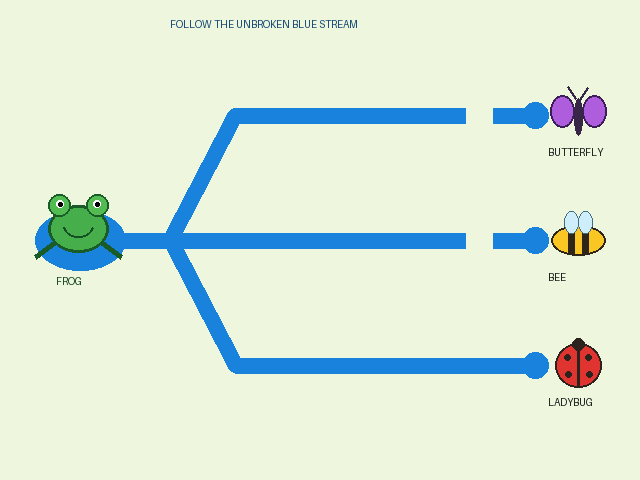} \\[2pt]
      \figq{Most fish face the same direction. What color is the one fish facing the opposite direction?}
      & \figq{Which caterpillar has blue and yellow spots that alternate at every step from left to right?}
      & \figq{Starting at the frog, follow the continuous blue stream. Which insect does it reach without crossing a white gap?}
    \end{tabular} \\
  \end{tabular}
  \caption{Topic-steered examples for Music (top) and Animals (bottom), each shown with its question.}
  \label{fig:topic-steered}
\end{figure}

The campaigns produced 371 accepted worlds with 7,184 distinct images and
13,700 questions (\cref{tab:topic-steered}); \cref{fig:topic-steered} shows examples. All 371 worlds passed a later
replay on 20 new scenes, a smaller check than the 200-scene replay of the other
experiments. 

\begin{table}[H]
\centering
\caption{Quantity of the topic-steered generation by topic, all with \solhigh{}.}
\label{tab:topic-steered}
\small
\begin{tabular}{@{}lrrr@{}}
\toprule
Topic & Worlds & Images & Questions \\
\midrule
Music & 53 & 1,054 & 1,948 \\
Animal & 46 & 887 & 1,754 \\
Diagrams and charts & 55 & 1,078 & 1,976 \\
Fashion & 50 & 970 & 1,856 \\
Food & 51 & 957 & 1,894 \\
Traffic and vehicles & 55 & 1,058 & 2,036 \\
Sports & 61 & 1,180 & 2,236 \\
\midrule
Total & 371 & 7,184 & 13,700 \\
\bottomrule
\end{tabular}
\end{table}

\clearpage

\section{Human Review}
\label[appendix]{app:human-review}

\subsection{Review procedure and sampling}

Two reviewers independently assessed the same 800 instances: 400 from
profile-steered generation, 200 from spatially-steered generation, and
200 from model-feedback-steered generation. They recorded an answer and could flag
an instance with a free-text explanation. 

Within each generation experiment, instances were sampled at random
within strata defined by the generating coding-agent configuration and, where
applicable, the discovery profile. The review tool showed each image and question, recorded
the reviewer's answer, and allowed a free-text reason for any flag. We then mapped each reason string to one of three outcomes: a concern about
the recorded answer, a concern about ambiguity or clarity, or no concern. Both
concern types count as \emph{invalid}. An ambiguous sample did not mean that the reviewer could not solve it, but rather that the problem could have been phrased more clearly. This is shown by the reviewers scoring 96\% correct on average.
The first reviewer flagged 37 instances and the second 43, of which 13
overlap.

\subsection{Review outcomes and classification}
\label{app:human-review-outcomes}

Under our reason classification, 67 of 800 instances (8.4\%) were classified as
invalid by at least one reviewer: 30 of 400 (7.5\%) from profile-steered
generation, 17 of 200 (8.5\%) from spatially-steered generation, and 20 of 200
(10.0\%) from model-feedback-steered generation.
This 8.4\% counts any concern from either reviewer, about the recorded answer or about ambiguity. It is not a rate of wrong labels.
\Cref{tab:human-review-outcomes} counts instances flagged by neither, one,
or both reviewers. \Cref{tab:human-review-by-model,tab:human-review-by-profile,tab:human-review-by-collection}
break the invalid rate down by generating model, discovery profile, and
generation experiment, and \cref{tab:human-review-agreement} reports agreement
between the two reviewers.

\begin{table}[H]
\centering
\caption{Human-review outcomes under our reason classification.
Neither, One, and Both count items classified as invalid by zero, one, or two reviewers,
respectively.}
\begin{tabular}{@{}lrrrr@{}}
\toprule
Experiment & Instances & Neither & One & Both \\
\midrule
Profile-steered & 400 & 370 & 25 & 5 \\
Spatially-steered & 200 & 183 & 13 & 4 \\
Model-feedback-steered & 200 & 180 & 16 & 4 \\
\midrule
Total & 800 & 733 & 54 & 13 \\
\bottomrule
\end{tabular}

\label{tab:human-review-outcomes}
\end{table}

The reviewers' classifications agree on 746 of 800 items (93.25\%).
They both identify a concern on 13 of the 67 items identified by at least
one reviewer; the remaining 54 are disagreements. Across the 1,600
reviewer--item judgments, 80 are classified as invalid.

\begin{table}[H]
\centering
\caption{Human-review invalid rate by generating configuration, pooling all three
generation experiments. Judgments are counted per reviewer--item pair (each
of the two reviewers' readings of an item counted separately).}
\label{tab:human-review-by-model}
\begin{tabular}{@{}lrrrrrr@{}}
\toprule
Model & \luna{} & \solhigh{} & \solmax{} & \opus{} & \deepseek{} & Total \\
\midrule
Rate (\%) & 6.2 & 5.7 & 4.7 & 3.8 & 3.8 & 5.0 \\
\bottomrule
\end{tabular}
\end{table}

The proportion of reviewer--item judgments classified as invalid ranges from
3.8\% for \opus{} and \deepseek{} to 6.2\% for \luna{}.
These pooled rates describe the reviewed sample. Without subgroup counts
and uncertainty estimates, they do not establish differences between
coding-agent configurations.

\begin{table}[H]
\centering
\caption{Human-review invalid rate by discovery profile, for
profile-steered and spatially-steered generation only.
Model-feedback-steered generation does not use the nine discovery profiles
and is excluded here.}
\begin{tabular}{@{}lr@{}}
\toprule
Profile & Rate (\%) \\
\midrule
Declared transform & 14.3 \\
Correspondence & 4.5 \\
Search & 4.3 \\
State tracking & 4.3 \\
Global structure & 4.0 \\
Measurement & 3.3 \\
Tracing & 2.7 \\
Topology & 1.5 \\
Prior conflict & 0.9 \\
\midrule
Total & 4.7 \\
\bottomrule
\end{tabular}
\label{tab:human-review-by-profile}
\end{table}

Among the reviewed profile-steered and spatially-steered instances,
the declared-transform profile has the highest reported judgment-level
invalid rate (14.3\%). The remaining profiles range from 0.9\% to 4.5\%.
These rates pool two experiments and both reviewers' judgments.

\begin{table}[H]
\centering
\caption{Human-review invalid rate by generation experiment, counting each
reviewer--item judgment separately (versus \cref{tab:human-review-outcomes},
which counts each item once).}
\begin{tabular}{@{}lr@{}}
\toprule
Experiment & Invalid rate (\%) \\
\midrule
Profile-steered & 4.38 \\
Spatially-steered & 5.25 \\
Model-feedback-steered & 6.00 \\
\midrule
Overall & 5.00 \\
\bottomrule
\end{tabular}
\label{tab:human-review-by-collection}
\end{table}

The judgment-level rates are 4.38\%, 5.25\%, and 6.00\% for
profile-steered, spatially-steered, and model-feedback-steered generation,
respectively. These correspond to 35 of 800, 21 of 400, and 24 of 400
judgments. The review does not isolate why these rates differ.

\begin{table}[H]
\centering
\caption{Agreement between the two reviewers on the invalid labels under the reason classification.
The coefficients use different adjustments for chance agreement; the raw
item counts are reported in \cref{tab:human-review-outcomes}.}
\begin{tabular}{@{}lrrr@{}}
\toprule
 & Cohen's kappa & PABAK & Gwet's AC1 \\
\midrule
Overall & 0.29 & 0.865 & 0.925 \\
\bottomrule
\end{tabular}
\label{tab:human-review-agreement}
\end{table}

Raw agreement is 93.25\%, largely because neither reviewer flagged 733 of
800 instances. Agreement on flagged instances is lower: both reviewers
flagged 13 of the 67 instances flagged by at least one reviewer.
Cohen's kappa is 0.29, PABAK is 0.865, and Gwet's AC1 is 0.925. These
coefficients treat chance agreement differently and can diverge when one
label is rare \citep{feinstein1990agreement,cicchetti1990resolving,byrt1993bias,gwet2008computing}.
They measure agreement on the classified labels, not whether an instance
is valid or whether the reviewers gave the same answer.

\clearpage
\subsection{Illustrative concerns}
\label{app:human-review-examples}

The following reviewer-selected examples illustrate unclear instructions
and competing interpretations. We preserve the question, recorded answer,
and each reviewer's response rather than assigning a new answer.
These examples are not a random sample of failures. Both come from profile-steered generation.

\newcommand{\reviewcard}[7]{%
  \samplecard{%
    \begin{minipage}[t]{62mm}\vspace{0pt}\sampleframeauto{62mm}{#4}\end{minipage}\hfill
    \begin{minipage}[t]{\dimexpr\linewidth-65.5mm\relax}\vspace{0pt}
      \sampletag{#1}\hfill{\scriptsize\sffamily #3}\par\vspace{3pt}
      {\sffamily\bfseries\small #2}\par\vspace{3pt}
      \samplebody{#5}{#6}\vspace{3pt}
      {\footnotesize\raggedright{\sffamily\scriptsize\color{samplemuted}REVIEWERS}\enspace #7\par}
    \end{minipage}}}

\reviewcard{Unclear instruction}{An unspecified comparison}{\luna}
  {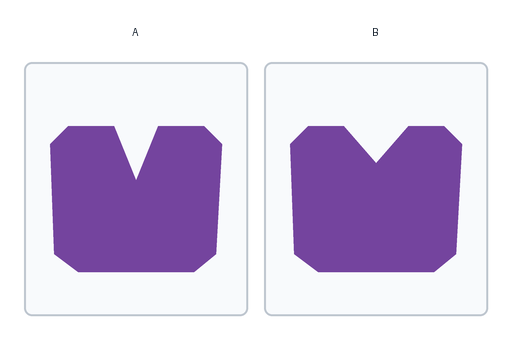}
  {The two filled outlines have controlled area and size. Using only the
  visible top-notch depth, choose panel A or B.}{A}
  {Both answered A. One flagged \textquotedblleft no clear instruction
  given\textquotedblright; the other did not flag the item. The question does
  not say whether to choose the deeper or the shallower notch.}

\reviewcard{Competing answers}{Competing names for the resulting shape}{\solhigh}
  {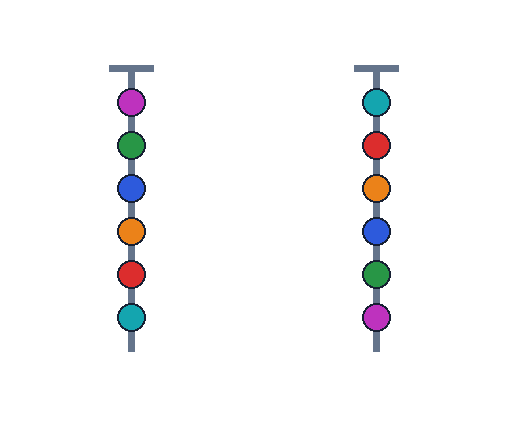}
  {Mentally draw a straight segment between every two dots that share a color.
  Is the resulting stitch a ladder, three Xs, a starburst, or a braid?}{starburst}
  {One answered starburst and flagged \textquotedblleft multiple valid right
  answers\textquotedblright. The other answered three Xs and also flagged the
  item. Their responses point to an ambiguity in how to name the constructed
  shape.}

\clearpage
\section{Training on Generated Questions}
\label[appendix]{app:downstream-adaptation}
\begingroup
\raggedbottom

We describe the training data and optimization, then report transfer to
model-feedback-steered worlds and external benchmarks. Additional evaluations cover
held-out profile-steered worlds, answer-option order, direct training on
model-feedback-steered worlds, and transfer to profiles excluded from training.

\subsection{Training data and optimization}

The main training data contains only profile-steered worlds.
The fixed split assigns 748 of 793 worlds to training and 45 to testing.
The training pool contains 27,751 instances, with 555 reserved for validation, leaving 27,196 for training;
the test set contains 1,691 instances. Transfer evaluation uses 1,260 instances
from 252 model-feedback-steered worlds with different world identifiers.

The 793 worlds are a subset of the 1,301 replay-verified
profile-steered worlds, spanning all five coding-agent configurations and
nine profiles. The retained share differs by configuration: 83 of 392 \solhigh{}
worlds, 147 of 250 \solmax{}, 172 of 196 \luna{}, 159 of 211 \opus{}, and 232 of
252 \deepseek{} worlds. Each retained world contributes between 11 and 100
instances with a median of 40. Each test split holds out one world from each of the 45 model--profile campaigns.
Worlds were retained by a stratified example subsample: for each
(campaign, prompt-family) group, at most 20 examples were kept (11 for
the \deepseek{} source, which has many more distinct prompt-family
variants per campaign than the other four). Worlds left with no
examples after the cap was applied were excluded.

Training uses \texttt{transformers.Trainer} and PEFT LoRA adapters
on the language model's attention and feed-forward projections; the vision
tower is not directly adapted. The main recipe uses rank 16, scaling 32,
dropout 0.05, bfloat16, one epoch, learning rate $10^{-4}$, cosine decay,
3\% warm-up, batch size two, and eight accumulation steps. The loss covers
only the assistant answer and turn-end token. Thinking mode is disabled for \qwentwentyseven{}.
Runs with sixteen accumulation steps are identified separately.

Training runs on NVIDIA A100-80GB GPUs, using two GPUs for
\gemmathirtyone{} and \qwentwentyseven{} and one for \gemmatwelve{}. Some
leave-one-profile-out runs used A100-40GB or H200 GPUs instead. The
software stack is PyTorch 2.13.0, Transformers 5.14.1, PEFT 0.20.0, and
CUDA 13.0. Fine-tuning on profile-steered worlds took approximately
3.5 hours for \gemmatwelve{}, 8.3 hours for \gemmathirtyone{}, and
17.8 hours for \qwentwentyseven{}, or 55.6 GPU-hours in total. Training
every model behind the main, four-seed, answer-option-order, and
leave-one-profile-out results took 946.7 GPU-hours.

\subsection{Transfer to model-feedback-steered questions}
\label{app:sft-paired}

We test whether training on profile-steered worlds improves performance
on worlds produced by model-feedback-steered generation. Using the training recipe
above, we evaluate four independently fine-tuned checkpoints per model on
1,260 instances from 252 model-feedback-steered worlds. All three models improve
on average across the four checkpoints (\cref{tab:sft-generated-transfer}).

\begin{table}[H]
\caption{Transfer from profile-steered training worlds to 1,260
instances from 252 model-feedback-steered worlds. Base is the unchanged
checkpoint's accuracy. SFT is the mean $\pm$ standard deviation across
four independently fine-tuned checkpoints. $\Delta$ is the mean
SFT$-$Base change.}
\label{tab:sft-generated-transfer}
\centering\small
\begin{tabular}{@{}lrrr@{}}
\toprule
Model & Base (\%) & SFT (\%) & $\Delta$ pp \\
\midrule
\gemmatwelve & 31.7 & $34.5{\scriptstyle\pm1.5}$ & \increase{2.8} \\
\gemmathirtyone & 30.7 & $37.8{\scriptstyle\pm0.5}$ & \increase{7.1} \\
\qwentwentyseven & 29.8 & $35.8{\scriptstyle\pm0.3}$ & \increase{6.0} \\
\midrule
Average & 30.7 & 36.0 & \increase{5.3} \\
\bottomrule
\end{tabular}
\end{table}

\subsection{External benchmark transfer}
\label{app:sft-external}

The 15 external benchmarks are VLMsAreBlind \citep{rahmanzadehgervi2025blind}, PuzzleVQA \citep{chia2024puzzlevqa}, VLMsAreBiased \citep{vo2026biased}, AlgoPuzzleVQA \citep{ghosal2025algopuzzlevqa}, PGM \citep{barrett2018abstract}, V* \citep{wu2023vstar}, NaturalBench \citep{li2024naturalbench}, VSR \citep{liu2023vsr}, CV-Bench \citep{tong2024cambrian}, GQA \citep{hudson2019gqa}, BLINK \citep{fu2024blink}, A-OKVQA \citep{schwenk2022aokvqa}, DocVQA \citep{mathew2021docvqa}, CLEVR \citep{clevr2017}, MathVista \citep{lu2024mathvista}.
The average change is \increase{1.3} pp over 15 benchmarks.
\Cref{tab:sft-multisplit} reports external-benchmark results across four
training splits. All three models have positive mean changes on
PuzzleVQA, VLMsAreBiased, AlgoPuzzleVQA, PGM, and NaturalBench. Transfer varies
by benchmark and model. We use four training splits to measure how consistent each
change is.

\begin{table}[H]
\caption{External-benchmark accuracy before and after SFT, across four
training splits. Base is the unchanged checkpoint's accuracy. SFT is the
mean $\pm$ standard deviation across four independently fine-tuned
checkpoints. $\Delta$ is the mean SFT$-$Base change (its standard deviation
equals SFT's, since Base is fixed across splits). Avg.\ $\Delta$ is the
mean change across all three models. DocVQA uses ANLS $\times 100$. BLINK covers IQ\_Test only. V* scores only use instances for which both the
base and the corresponding SFT checkpoint return a parseable answer.}
\label{tab:sft-multisplit}
\centering\footnotesize
\setlength{\tabcolsep}{2pt}
\begin{tabular*}{\linewidth}{@{\extracolsep{\fill}}l*{9}{r}r@{}}
\toprule
& \multicolumn{3}{c}{\gemmatwelve} & \multicolumn{3}{c}{\gemmathirtyone} & \multicolumn{3}{c}{\qwentwentyseven} & \\
\cmidrule(lr){2-4}\cmidrule(lr){5-7}\cmidrule(lr){8-10}
Benchmark & Base & SFT & $\Delta$ & Base & SFT & $\Delta$ & Base & SFT & $\Delta$ & Avg.\ $\Delta$ \\
\midrule
PuzzleVQA
& 58.0 & $63.5{\scriptstyle\pm2.3}$ & \increase{5.5} & 68.1 & $71.8{\scriptstyle\pm2.9}$ & \increase{3.7} & 58.6 & $68.7{\scriptstyle\pm2.2}$ & \increase{10.0} & \increase{6.4} \\
VLMsAreBiased
& 26.7 & $31.2{\scriptstyle\pm1.7}$ & \increase{4.5} & 23.6 & $28.6{\scriptstyle\pm3.1}$ & \increase{5.0} & 43.1 & $47.5{\scriptstyle\pm2.4}$ & \increase{4.4} & \increase{4.6} \\
AlgoPuzzleVQA
& 35.7 & $37.3{\scriptstyle\pm0.7}$ & \increase{1.6} & 38.8 & $43.3{\scriptstyle\pm1.4}$ & \increase{4.5} & 36.9 & $40.1{\scriptstyle\pm1.7}$ & \increase{3.2} & \increase{3.1} \\
PGM
& 13.2 & $14.0{\scriptstyle\pm1.4}$ & \increase{0.8} & 14.3 & $15.8{\scriptstyle\pm0.6}$ & \increase{1.5} & 15.8 & $17.7{\scriptstyle\pm1.0}$ & \increase{1.9} & \increase{1.4} \\
V*
& 56.2 & $55.6{\scriptstyle\pm0.9}$ & \decrease{0.6} & 75.1 & $72.1{\scriptstyle\pm1.3}$ & \decrease{3.1} & 81.7 & $89.6{\scriptstyle\pm1.2}$ & \increase{7.8} & \increase{1.4} \\
NaturalBench
& 78.6 & $79.8{\scriptstyle\pm0.5}$ & \increase{1.1} & 82.9 & $83.5{\scriptstyle\pm0.2}$ & \increase{0.6} & 81.4 & $83.1{\scriptstyle\pm0.5}$ & \increase{1.8} & \increase{1.2} \\
VLMsAreBlind
& 76.2 & $77.7{\scriptstyle\pm0.9}$ & \increase{1.5} & 85.3 & $84.2{\scriptstyle\pm0.8}$ & \decrease{1.1} & 91.4 & $94.3{\scriptstyle\pm0.6}$ & \increase{3.0} & \increase{1.1} \\
VSR
& 80.0 & $79.8{\scriptstyle\pm1.6}$ & \decrease{0.2} & 84.0 & $84.6{\scriptstyle\pm0.3}$ & \increase{0.6} & 85.8 & $87.5{\scriptstyle\pm0.5}$ & \increase{1.7} & \increase{0.7} \\
CV-Bench
& 83.2 & $83.0{\scriptstyle\pm0.9}$ & \decrease{0.2} & 85.6 & $86.3{\scriptstyle\pm0.5}$ & \increase{0.7} & 87.1 & $87.7{\scriptstyle\pm0.3}$ & \increase{0.6} & \increase{0.4} \\
MathVista
& 72.2 & $67.2{\scriptstyle\pm2.0}$ & \decrease{5.0} & 76.7 & $73.7{\scriptstyle\pm1.3}$ & \decrease{3.0} & 63.0 & $71.8{\scriptstyle\pm3.3}$ & \increase{8.8} & \increase{0.3} \\
GQA
& 56.3 & $56.4{\scriptstyle\pm1.0}$ & \increase{0.1} & 58.0 & $56.8{\scriptstyle\pm1.1}$ & \decrease{1.2} & 62.8 & $64.3{\scriptstyle\pm0.2}$ & \increase{1.5} & \increase{0.1} \\
BLINK
& 29.3 & $27.7{\scriptstyle\pm1.2}$ & \decrease{1.7} & 27.3 & $27.0{\scriptstyle\pm1.3}$ & \decrease{0.3} & 26.0 & $28.3{\scriptstyle\pm1.3}$ & \increase{2.3} & \increase{0.1} \\
A-OKVQA
& 84.1 & $81.4{\scriptstyle\pm0.9}$ & \decrease{2.7} & 89.3 & $89.8{\scriptstyle\pm0.3}$ & \increase{0.4} & 87.6 & $88.7{\scriptstyle\pm0.1}$ & \increase{1.1} & \decrease{0.4} \\
DocVQA
& 81.8 & $80.1{\scriptstyle\pm0.6}$ & \decrease{1.7} & 92.3 & $92.7{\scriptstyle\pm0.6}$ & \increase{0.3} & 96.0 & $96.2{\scriptstyle\pm0.4}$ & \increase{0.2} & \decrease{0.4} \\
CLEVR
& 60.0 & $54.7{\scriptstyle\pm1.0}$ & \decrease{5.3} & 68.4 & $69.4{\scriptstyle\pm3.7}$ & \increase{1.0} & 95.0 & $97.5{\scriptstyle\pm0.3}$ & \increase{2.5} & \decrease{0.6} \\
\midrule
Average & 59.4 & 59.3 & \decrease{0.1} & 64.7 & 65.3 & \increase{0.6} & 67.5 & 70.9 & \increase{3.4} & \increase{1.3} \\

\bottomrule
\end{tabular*}
\end{table}

\subsection{Evaluation on held-out profile-steered worlds}
\label{app:sft-sensitivity}

This evaluation tests new worlds from the same generation experiment used
for training. We report four independently trained checkpoints per model,
one per random split, using the main training recipe above
(\cref{sec:downstream-adaptation-results}). The fixed split contains 748
training worlds and 45 held-out worlds with 1,691 test instances.
Each of the other three splits holds out a different set of 45
worlds, with 1,682, 1,700, and 1,669 test instances; no world is held out in
all four splits, and any two splits share at most four test worlds. The
mean $\pm$ standard deviation therefore reflects variation in both the training
data and the test worlds. For \gemmatwelve{}, the four checkpoints mix eight- and
sixteen-step gradient accumulation.
Mean accuracy rises after fine-tuning for all three models
(\cref{tab:sft-indistribution}).

\begin{table}[H]
\caption{Accuracy on held-out profile-steered worlds before and after SFT, mean ± standard deviation across four independently trained checkpoints per model. Each checkpoint is evaluated on its own held-out split of 45 worlds (1,669–1,700 instances), disjoint from that checkpoint's training worlds.}
\label{tab:sft-indistribution}
\centering\small
\begin{tabular}{@{}lrrr@{}}
\toprule
Model & Base (\%) & SFT (\%) & $\Delta$ pp \\
\midrule
\gemmatwelve      & $57.8{\scriptstyle\pm1.0}$ & $69.2{\scriptstyle\pm3.7}$ & \increase{11.5} \\
\gemmathirtyone   & $64.4{\scriptstyle\pm1.7}$ & $74.6{\scriptstyle\pm3.8}$ & \increase{10.2} \\
\qwentwentyseven  & $59.8{\scriptstyle\pm2.2}$ & $70.2{\scriptstyle\pm4.7}$ & \increase{10.4} \\
\midrule
Average & 60.7 & 71.3 & \increase{10.7} \\
\bottomrule
\end{tabular}
\end{table}

\subsubsection{Answer-option order}

The coding agents that generate these worlds do not place the correct
answer uniformly across candidate positions. Since training and test
worlds come from the same generation process, a model could inflate
its measured accuracy by learning a positional bias instead
of the underlying visual task. To rule this out, we retrain and
re-evaluate each seed-42 checkpoint with every example's answer, in
both the training and test data, reassigned to a balanced-random
position, holding every other hyperparameter fixed. If the original
gain depended on exploiting answer position, this fully rebalanced
setup should score lower than the original checkpoint.
Instead, accuracy changes from 71.0\% to 71.5\% for \gemmatwelve{},
from 74.4\% to 75.7\% for \gemmathirtyone{}, and from 71.8\% to 72.5\%
for \qwentwentyseven{} -- a small, non-negative change in every case.
The SFT gain is therefore not attributable to answer-position leakage.
This comparison is a separate evaluation, not part of the four-split
means in \cref{tab:sft-indistribution}.

\subsection{Direct training on model-feedback-steered questions}
\label{app:sft-direct}

In a separate experiment, we train directly on replay-verified worlds from
model-feedback-steered generation. The training pool contains 63,857 instances from
214 worlds, capped at 32,560 instances. Evaluation uses 250 instances from
50 different worlds, all excluded from training. All three models use the
main LoRA recipe with eight-step gradient accumulation. Accuracy increases
by 0.8 percentage points for \gemmatwelve{}, 19.2 for \gemmathirtyone{},
and 12.8 for \qwentwentyseven{} (\cref{tab:sft-direct}).

\begin{table}[H]
\caption{Direct adaptation on model-feedback-steered worlds, evaluated on
250 instances from 50 held-out worlds.}
\label{tab:sft-direct}
\centering\small
\begin{tabular}{@{}lrrr@{}}
\toprule
Model & Base (\%) & SFT (\%) & $\Delta$ pp \\
\midrule
\gemmatwelve & 28.8 & 29.6 & \increase{0.8} \\
\gemmathirtyone & 27.2 & 46.4 & \increase{19.2} \\
\qwentwentyseven & 25.6 & 38.4 & \increase{12.8} \\
\midrule
Average & 27.2 & 38.1 & \increase{10.9} \\
\bottomrule
\end{tabular}
\end{table}

\subsection{Transfer to excluded profiles}
\label{app:sft-profile-transfer}

For each model, we train nine separate adapters, each excluding all worlds
from one discovery profile, and evaluate on the instances from the excluded
profile. The training sets contain roughly 660--720 worlds and
24,500--26,800 instances, depending on the profile. These runs use the main LoRA recipe. For \gemmatwelve{}, whose eight-step
runs collapsed on several profiles (\cref{tab:sft-run-ledger}), we use
sixteen accumulation steps instead. \gemmathirtyone{} and \qwentwentyseven{}
use the standard eight-step recipe throughout. Each cell reports a single
run. \Cref{app:lopo-seeds} repeats the study for \gemmatwelve{} with three training seeds.
With the fixed recipe, accuracy improves in all 18 combinations for \gemmathirtyone{} and \qwentwentyseven{}
(\cref{tab:sft-profile-holdout}). For \gemmatwelve{}, it improves in 8 of 9; the exception is
measurement, which decreases by 1.5 percentage points. Averaged over
profiles, the gain is \increase{6.8} pp for \gemmatwelve{},
\increase{7.3} pp for \gemmathirtyone{}, and \increase{11.4} pp for
\qwentwentyseven{}. 

\begin{table}[H]
\caption{Accuracy before and after SFT when an entire profile is excluded
from training and the checkpoint is evaluated on that profile's own
held-out worlds. One checkpoint per profile per model (single seed, not
averaged across seeds). Avg.\ $\Delta$ is the mean change across all
three models.}
\label{tab:sft-profile-holdout}
\centering\footnotesize
\setlength{\tabcolsep}{2pt}
\begin{tabular*}{\linewidth}{@{\extracolsep{\fill}}l*{9}{r}r@{}}
\toprule
& \multicolumn{3}{c}{\gemmatwelve} & \multicolumn{3}{c}{\gemmathirtyone} & \multicolumn{3}{c}{\qwentwentyseven} & \\
\cmidrule(lr){2-4}\cmidrule(lr){5-7}\cmidrule(lr){8-10}
Excluded profile & Base & SFT & $\Delta$ & Base & SFT & $\Delta$ & Base & SFT & $\Delta$ & Avg.\ $\Delta$ \\
\midrule
Correspondence
& 51.6 & 60.3 & \increase{8.7} & 54.9 & 67.9 & \increase{13.0} & 54.3 & 66.9 & \increase{12.6} & \increase{11.4} \\
Measurement
& 68.2 & 66.7 & \decrease{1.5} & 74.7 & 80.7 & \increase{6.0} & 65.2 & 79.0 & \increase{13.8} & \increase{6.1} \\
Prior conflict
& 77.9 & 84.3 & \increase{6.4} & 84.9 & 86.6 & \increase{1.7} & 80.7 & 87.8 & \increase{7.1} & \increase{5.1} \\
Declared transform
& 51.8 & 54.9 & \increase{3.1} & 58.6 & 61.3 & \increase{2.7} & 51.2 & 55.2 & \increase{4.0} & \increase{3.3} \\
Search
& 60.5 & 69.3 & \increase{8.8} & 65.1 & 74.8 & \increase{9.7} & 61.6 & 72.0 & \increase{10.5} & \increase{9.7} \\
Global structure
& 64.5 & 68.6 & \increase{4.1} & 69.7 & 70.9 & \increase{1.2} & 63.6 & 72.3 & \increase{8.6} & \increase{4.6} \\
State tracking
& 36.2 & 45.5 & \increase{9.3} & 40.7 & 49.8 & \increase{9.1} & 33.5 & 47.9 & \increase{14.4} & \increase{10.9} \\
Topology
& 63.0 & 74.8 & \increase{11.8} & 66.7 & 77.3 & \increase{10.6} & 60.3 & 74.9 & \increase{14.6} & \increase{12.3} \\
Tracing
& 56.3 & 67.0 & \increase{10.7} & 62.9 & 74.6 & \increase{11.7} & 53.9 & 70.5 & \increase{16.7} & \increase{13.0} \\
\midrule
Average & 58.9 & 65.7 & \increase{6.8} & 64.2 & 71.5 & \increase{7.3} & 58.3 & 69.6 & \increase{11.4} & \increase{8.5} \\
\bottomrule
\end{tabular*}
\end{table}

\subsubsection{Training-run comparison}

\Cref{tab:sft-run-ledger} reports \gemmatwelve{}'s eight- and sixteen-step
accumulation runs for the excluded-profile study (the other two models use
only the eight-step recipe throughout), including the available retries
with different random seeds. Results vary across recipes and runs. For example,
the eight-step measurement runs score 0.0\% and 75.6\%, while the
sixteen-step run scores 66.7\%. We report the sixteen-step run for every
profile in \cref{tab:sft-profile-holdout}. The table retains the other
runs, including those with higher accuracy, so the variation is visible.

\begin{table}[H]

\caption{Runs for the leave-one-profile-out study, by number of gradient-accumulation steps. Three profiles also have a repeat run with eight-step gradient accumulation and a different random seed.}
\label{tab:sft-run-ledger}
\centering\small
\begin{tabular}{@{}lrrrl@{}}
\toprule

Excluded profile & 8 steps (\%) & 16 steps (\%) & 8 steps, repeat (\%) \\
\midrule
Correspondence     & 61.9 & 60.3 & --    \\
Measurement        & 0.0 & 66.7 & 75.6 \\
Prior conflict     & 40.6 & 84.3 & 41.3  \\
Declared transform & 34.4 & 54.9 & --   \\
Global structure   & 68.2 & 68.6 & --    \\
Search             & 73.1 & 69.3 & --   \\
State tracking     & 26.2 & 45.5 & --    \\
Topology           & 71.3 & 74.8 & --    \\
Tracing            & 40.3 & 67.0 & 68.3  \\
\bottomrule
\end{tabular}
\end{table}

\subsection{Comparison with other training data}
\label{app:sft-other-data}

\paragraph{Experiment:}
We compare \method{} data with two other sources of training data: the data
released by two related methods, and existing benchmarks.

For the first comparison, we fine-tune \gemmatwelve{} on the released training data of Multimodal
Self-Instruct \citep{zhang2024mmselfinstruct} and CoSyn \citep{yang2025cosyn},
with the same recipe as for \method{} data and the same number of training examples each. The two
sets are converted to our multiple-choice format. From Multimodal Self-Instruct we use the chart
and table questions, because its other answers do not fit a multiple-choice
format; from CoSyn we use all figure types, sampled in proportion. The two
sets and \method{} data cover different task types. The comparison is
matched in the number of training examples, not in the budget spent to generate
them.

For the second comparison, we train on existing benchmarks: VLMsAreBlind and VLMsAreBiased
together provide 10,584 examples, which we compare with the same number of
\method{} examples. We also train on the two benchmarks with AlgoPuzzleVQA added
(12,348 examples), and on the two benchmarks combined with \method{} data. Each
model is trained once.

\paragraph{Results:}
On the 1,691 held-out \method{} instances, the base model scores 57.8\%. The
models trained on Multimodal Self-Instruct and CoSyn reach 59.4\% and 60.8\%,
and the model trained on \method{} data reaches 71.0\%. On the 15 external
benchmarks, \method{} data leaves the average unchanged ($-0.1$ pp), and the
other two sets lower it by 3.2 pp each. This comparison is not a ranking of
the methods and does not isolate the inverse program; the comparison in
\cref{app:matched-design} tests the inverse.

\Cref{tab:sft-existing-data} gives the results for existing benchmarks. At the
same size, training on \method{} data reaches better accuracy (70.3\%) than training on the other benchmarks (63.9\%). Adding
the benchmarks to \method{} data has negligible effect. Each row is a single training
run, so small differences between rows should not be read as effects. The test
set again favors \method{} data; the result shows that the existing data does
not substitute for it.

\begin{table}[H]
\caption{Fine-tuning \gemmatwelve{} on existing benchmarks and on \method{}
data, evaluated on 1,691 held-out \method{} instances. One training run per
row.}
\label{tab:sft-existing-data}
\centering\footnotesize
\begin{tabular}{@{}lrr@{}}
\toprule
Training data & Examples & Held-out (\%) \\
\midrule
None (base) & 0 & 57.8 \\
VLMsAreBlind + VLMsAreBiased + AlgoPuzzleVQA & 12,348 & 59.1 \\
VLMsAreBlind + VLMsAreBiased & 10,584 & 63.9 \\
\method{}, same size & 10,584 & 70.3 \\
VLMsAreBlind + VLMsAreBiased + \method{} & 27,196 & 70.7 \\
\bottomrule
\end{tabular}
\end{table}

\subsection{Training-set size}
\label{app:sft-scaling}

\paragraph{Experiment:}
We test how held-out accuracy changes with the amount of training data. We
fine-tune \gemmatwelve{} on five nested subsets of the main training data,
from 2,646 to 27,196 examples. 
We evaluate on the same
1,691 held-out instances and on the 15 external benchmarks of
\cref{tab:sft-multisplit}. Each size is a single training run with
sixteen-step gradient accumulation and a learning rate of $10^{-4}$.

\paragraph{Results:}
Held-out accuracy rises from 65.5\% at 2,646 examples to 73.7\% at 27,196
(\cref{tab:sft-scaling}).

\begin{table}[H]
\caption{Fine-tuning \gemmatwelve{} on subsets of the
training data. One training run per row. External is
the mean accuracy over the 15 external benchmarks of
\cref{tab:sft-multisplit}.}
\label{tab:sft-scaling}
\centering\footnotesize
\begin{tabular}{@{}rcrr@{}}
\toprule
Training examples & Held-out (\%) & External (\%) \\
\midrule
0 (base) & 57.8 & 59.4 \\
2,646 & 65.5 & 60.0 \\
5,292 & 65.9 & 59.3 \\
10,584 & 70.3 & 59.3 \\
18,900 & 71.1 & 59.3 \\
27,196 (full set) & 73.7 & 59.8 \\
\bottomrule
\end{tabular}
\end{table}

\subsection{Number of worlds at a fixed training size}
\label{app:sft-worlds}

\paragraph{Experiment:}
We test whether it matters how many worlds the training examples come from. We
hold the training size at about 27,700 examples and draw them from 136, 272,
or 1,256 worlds, sampled in the same way, so that fewer worlds contribute more
instances each. Each setting is a single training run of \gemmatwelve{} with
sixteen-step gradient accumulation.

\paragraph{Results:}
Held-out accuracy is 70.0\%, 71.3\%, and 70.2\% for 136, 272, and 1,256 worlds,
and the mean over eight external benchmarks is 51.9\%, 52.3\%, and 53.1\%
(base 52.2\%). The differences are within the variation between runs
(\cref{app:sft-scaling}); for the external mean, the difference between the
largest and smallest number of worlds is 1.2 pp ($p = 0.09$). This test
therefore does not separate the number of worlds from the number of instances
per world.

\subsection{Reinforcement learning with verifiable rewards}
\label{app:rl}

\paragraph{Experiment:}
Because every \method{} answer is verified, it can serve directly as a reward
for reinforcement learning. We train Qwen2.5-VL-7B with GRPO on the training
questions of the fixed split. The reward is zero unless the model's final
answer matches the recorded answer. A correct answer earns 0.5, plus 0.5 if
the response follows the required format of reasoning followed by a tagged
answer. We update all
weights, including the vision encoder, and use 8 rollouts per question at
temperature 1.0, a learning rate of $10^{-6}$, no KL penalty, and responses of
up to 4,096 tokens. We train once from the base model (1,156 steps, one epoch)
and once from the model after LoRA SFT on the same data (500 steps). For comparison, the SFT model is the base model fine-tuned with LoRA on the same training data.

We evaluate on the same 1,691 held-out instances, averaging over three sampling seeds, and on the 15
external benchmarks of \cref{tab:sft-multisplit}. 

\paragraph{Results:}
GRPO raises held-out accuracy from 44.5\% to 53.4\% (\increase{8.9} pp), about
the level that SFT reaches on the same data (52.4\%, \increase{7.9} pp), and
raises the external average from 60.7\% to 61.9\% (\increase{1.2} pp), more
than SFT (61.0\%, \increase{0.3} pp) (\cref{tab:rl}). Running GRPO after SFT
gives the highest held-out accuracy (55.2\%, \increase{10.7} pp) but lowers the
external average to 60.1\% (\decrease{0.6} pp). The verified answers can
therefore serve as a reward without any further labeling.

\begin{table}[H]
\caption{GRPO and SFT on Qwen2.5-VL-7B with \method{} data. Held-out is accuracy on 1,691 held-out instances, mean over three
sampling seeds. External is the mean over the 15 external benchmarks, scored
as in \cref{tab:sft-multisplit}. One training run each.}
\label{tab:rl}
\centering\footnotesize
\begin{tabular}{@{}lrr@{}}
\toprule
Model & Held-out (\%) & External (\%) \\
\midrule
Qwen2.5-VL-7B (base) & 44.5 & 60.7 \\
SFT (LoRA) & 52.4 & 61.0 \\
GRPO (full weights) & 53.4 & 61.9 \\
SFT, then GRPO & 55.2 & 60.1 \\
\bottomrule
\end{tabular}
\end{table}

\endgroup

\clearpage

\clearpage

\section{Comparison with Other Checkers}
\label[appendix]{app:matched-study}

This section compares the inverse program with three other ways of deciding
whether a world is kept. Only the checker changes, while the coding agent, discovery
profiles, prompts, and time budget are the same. It also reports a check of the
recorded answers by inverse programs that a different model wrote, and lists
what related methods check their answers against.

\subsection{Conditions and procedure}
\label{app:matched-design}

\paragraph{Experiment:}
A coding agent builds worlds under one of four conditions. We say that a world
is \emph{kept} when it passes the check of its condition.
\begin{itemize}
\item \textbf{Inverse program (\method{}).} A world is kept only if its inverse
program, reading the image alone, returns the forward answer on 24 new scenes.
\item \textbf{No check.} The agent writes the sampler, renderer, and forward
program without tools. The world is rendered once and kept if it passes the
checks that do not need an inverse program, which all four conditions share
(the \emph{shared checks}).
\item \textbf{Agent's own tests.} As above, but the agent may run its code and
look at its own images. There is no inverse program.
\item \textbf{VLM judge.} The inverse program is replaced by a VLM that answers
the same 24 questions from the image. A world is kept only if the judge agrees
with every forward answer.
\end{itemize}
Each condition is run with three coding agents (\solmed, \luna, and \deepseek)
on three discovery profiles, with a two-hour budget per profile. The number of
worlds is not fixed, so each condition keeps a different number. An earlier run
uses \solhigh{} with 72 scenes per world for the inverse-program and VLM-judge
conditions. The judge is \solmed{} for the worlds built by \solmed{} and by
\deepseek, and \luna{} for the worlds built by \luna. A world is only accepted
if all 24 answers agree.

To count the kept worlds that are flawed without relying on any condition's own
check, we use two VLMs that took no part in generation, which we call
\emph{readers}. \terrasixonefull{} answers every question of the worlds built by
\solmed{} and a sample of 72 questions per world for the other two agents.
\opusfivefivefull{} then answers every question that \terrasixone{} gets wrong. Each reader
sees only the re-encoded image, the question, and the answer choices; together
they make about 50,000 model calls. We flag a world when both readers get at
least one of its questions wrong, and an author, who knows the condition,
inspects every flagged world. We call a world \emph{defective} when this
inspection finds a wrong label, a broken render, or an ambiguous question.
Worlds that are not flagged are not inspected.

One detail of the procedure matters for the counts in
\cref{app:matched-throughput}. When a session runs out of time, the controller
still applies the shared checks to the final code in the two conditions without
a checker, but it does not run the inverse-program or VLM-judge check. Late work
therefore counts in two conditions and not in the other two. To compare the
conditions on equal terms, we later run the inverse-program check offline, with
the same rule, on the timed-out sessions of that condition, and we report both
counts.

\subsection{Defective worlds}
\label{app:matched-defects}

\paragraph{Results:}
We first ask how many of the kept worlds are defective. None of the 135 worlds
kept by the inverse program was defective. The two conditions without an inverse
program kept 298 worlds, and 7 of them were defective: one wrong label, one
broken render, and five ambiguous questions (one-sided Fisher exact test,
$p = 0.07$). The readers flagged ten of the 546 kept worlds in total. Inspection
found two of them valid, and one, from the condition with the agent's own
tests, could not be settled; it is not counted as defective.

\Cref{tab:matched-defects} gives the counts by coding agent. The difference is
small in absolute terms: with the strongest agent, the no-check condition kept
1 defective world in 111. The defect rate of that condition rises as the agent
gets weaker, from 0.9\% (\solmed) to 2.6\% (\luna) and 10\% (\deepseek).

\begin{table}[H]
\caption{Defective worlds among the worlds kept, by coding agent and checking
condition (defective / kept). Worlds were screened by two reader VLMs and the
flagged ones inspected by an author.}
\label{tab:matched-defects}
\centering\footnotesize
\begin{tabular}{@{}lrrrr@{}}
\toprule
Coding agent & Inverse program & No check & Agent's own tests & VLM judge \\
\midrule
\solmed & 0 / 101 & 1 / 111 & 1 / 89 & 0 / 75 \\
\luna & 0 / 29 & 1 / 38 & 2 / 39 & 0 / 31 \\
\deepseek & 0 / 5 & 1 / 10 & 1 / 11 & 0 / 7 \\
\midrule
Total & 0 / 135 & 3 / 159 & 4 / 139 & 0 / 113 \\
\bottomrule
\end{tabular}
\end{table}

Counted per question instead of per world, both readers were wrong on 0.04\% of
the questions from worlds kept by the inverse program, all from one world that
inspection found valid. For the no-check condition the figure is 0.29\%, or
0.12\% without the worlds that inspection found valid.

During generation with the inverse program, the agents' own first drafts
contained at least 11 forward-program or renderer defects that the inverse
program exposed and the agents then fixed, among them a visible gap in a
network that the forward answer treated as connected, and figures drawn partly
off the canvas.

\subsection{The VLM judge}
\label{app:matched-judge}

\paragraph{Results:}
A VLM judge is the most common alternative to the inverse program, so we look
at what its rejections mean. The VLM judge rejected worlds whose recorded
answers were correct. With \solmed, the judge disagreed with the recorded
answer on 119 questions. Both readers gave the recorded answer on 115 of them,
and on none did both readers give the judge's answer. With \luna, both readers gave the recorded answer on 12 of 25
such questions and the judge's answer on none; 12 of the remaining 13 belong to
one world that the judge rejected and that was never kept; we inspected it and
found it ambiguous. With \deepseek, the judge disagreed
on 4 questions, and both readers gave the recorded answer on all 4.

The judge's errors follow familiar values: it read a four-tip star as five
tips, six rings as five, a 24-sector dartboard as 20 sectors, and a 14-tick
clock as 12.

After a rejection, agents changed their worlds so that the judge would accept
them. In 8 worlds they added hints to the question text. They also drew
counting aids into the image, removed from the answer choices the values the
judge had missed, reduced the number of choices (8 to 4, and 4 to 2), and
simplified the task.

Ten worlds that the judge rejected were never kept within the budget: two for
\solmed, five for \luna, and three for \deepseek. In the \solhigh{} run, the inverse program accepted
60 of 60 worlds and the judge 36 of 46 (one-sided Fisher exact test,
$p = 1.3 \times 10^{-4}$).

The inverse program rejected one world in this study. The cause was an integer
overflow in the inverse program itself. The agent corrected the inverse
program alone, and the 72 images of the corrected world are byte-identical to
those of the rejected one.

\subsection{Worlds kept per session and cost}
\label{app:matched-throughput}

\paragraph{Results:}
An extra check takes time, so we compare how many worlds each condition kept in
the same two hours. With the strongest agent the inverse program cost little:
\solmed{} kept 101 worlds with the inverse program, 111 with no check, 89 with
its own tests, and 75 with the VLM judge.

With weaker agents it cost more. For this comparison we count usable worlds in
the same way for every condition: we add the timed-out sessions that pass the
offline check (\cref{app:matched-design}) and remove the defective worlds.
\luna{} then has 31 worlds with the inverse program and 37 in each of the two
conditions without it; \deepseek{} has 6, against 9 and 10. Most timed-out
sessions failed the offline check because the inverse program was unfinished.
One of them had exported a world with a wrong label, and the offline check
rejects it on the scene that carries the error.

\Cref{tab:matched-cost} gives the cost of checking one question. The inverse
program runs offline in about 0.05\,s of CPU time. A VLM judge costs between
\$0.0007 and \$0.0125 per question and takes 2 to 6\,s, and the cost recurs for
every new instance. For 100,000 questions this is about 83 minutes of CPU time
for the inverse program, and \$70 to \$1,250 for a judge.
The estimated API cost of generating all the worlds of one condition, computed
from the logged tokens, is \$53 with the inverse program, \$38 with no check,
\$52 with the agent's own tests, and \$69 with the VLM judge.

\begin{table}[H]
\caption{Cost of checking one question. Cost and tokens are means and time is
the median over the logged calls (754 to 51,882 per model).}
\label{tab:matched-cost}
\centering\footnotesize
\begin{tabular}{@{}lrrr@{}}
\toprule
Checker & API cost per question & Generated tokens & Median time \\
\midrule
Inverse program & \$0 & 0 & 0.05\,s (CPU) \\
GPT-5.6 Luna (judge) & \$0.0007 & 581 & 4.3\,s \\
\terrasixonefull{} (reader) & \$0.0011 & 77 & 2.1\,s \\
GPT-5.6 Sol (judge) & \$0.0046 & 109 & 2.0\,s \\
\opusfivefivefull{} (reader) & \$0.0125 & 432 & 6.4\,s \\
\bottomrule
\end{tabular}
\end{table}

\subsection{Inverse programs written by a different model}
\label{app:independent-inverse}

\paragraph{Experiment:}
In \method{}, one agent writes both programs. To check the recorded answers
with a program that shares nothing with the forward program, we had a different
model (\opusfivefivefull) write inverse programs for 105 worlds of this study.
It received only images and the question text, and never saw the forward
program, the scene specification, or any recorded answer. Each new inverse
program was then run on 24 new scenes of its world.

\paragraph{Results:}
The new inverse programs agreed with every recorded answer on 96 of the 105
worlds. They agreed on all 10 worlds kept by the original inverse program, on
51 of 53 worlds kept by the VLM judge, and on 33 of 35 unflagged worlds from the
two conditions without an inverse program. Of the 7 worlds we had classified as
defective, they agreed on only 2.

\subsection{What related methods check}
\label{app:related-checks}

\Cref{tab:related-checks} lists, for the methods discussed in
\cref{sec:related}, where each answer comes from and what it is checked
against, as described in each paper.

\begin{table}[H]
\caption{What each method checks its answers against. ``Reads the pixels''
asks whether the answer check uses the rendered image. ``Reusable generator''
asks whether one program produces and labels new instances without a new call
to a model.}
\label{tab:related-checks}
\scriptsize
\begin{tabularx}{\linewidth}{@{}p{0.17\linewidth}XXp{0.13\linewidth}p{0.12\linewidth}@{}}
\toprule
Method & Where the answer comes from & What checks it & Reads the pixels? & Reusable generator? \\
\midrule
Multimodal Self-Instruct \citep{zhang2024mmselfinstruct} & A language model writes it from the idea, data, and code & Self-consistency vote over text; a VLM rates image aesthetics; people rate a 10\% sample of the benchmark & Not for answers & No \\
CoSyn \citep{yang2025cosyn} & A language model writes it from the data and code & None described for answers; pointing data reads marked coordinates from the image & Only for pointing data & No \\
AlgoPuzzleVQA \citep{ghosal2025algopuzzlevqa} & Human-written solver on the sampled state & Nothing per instance & No & Yes (18 scripts) \\
VisionFoundry \citep{visionfoundry2026} & A language model writes it with the image prompt & A VLM judge answers yes or no on the image & Through a model & No \\
SynthRL \citep{wu2025synthrl} & Human-labeled seed answer & The base model's own samples & Through a model & No \\
MM-Zero, VisPlay \citep{mmzero2026,he2025visplay} & The solver's majority vote & Nothing independent & Through a model & No \\
\method{} & Forward program on the scene & Inverse program on the pixels, on new scenes & Yes, by a program & Yes \\
\bottomrule
\end{tabularx}
\end{table}

\clearpage
\section{Open-Weight Models with Reasoning Enabled}
\label[appendix]{app:open-weight-reasoning}

\paragraph{Experiment:}
In the main evaluation the open-weight models answer with one word and without
reasoning. We rerun the three models with reasoning enabled on every evaluation
question: 6,490 profile-steered, 4,370 spatially-steered, and 1,260
model-feedback-steered questions. The prompt asks the model to think step by
step and to end with one of the answer options; only the final message is
graded. \qwentwentyseven{} and \gemmathirtyone{} run through an API provider
with a limit of 32,000 generated tokens. \gemmatwelve{} runs locally with its
recommended sampling settings and a limit of 32,768 tokens. Each setting is a
single run.

\paragraph{Results:}
Accuracy rises for all three models on all three sets of questions
(\cref{tab:open-weight-reasoning}). The rise is largest on the
model-feedback-steered questions, where the three models are near chance
without reasoning and reach 80.6\%, 63.3\%, and 58.2\% with it. On these
questions the models generate 2,054, 4,569, and 15,708 reasoning tokens per
question on average. Pooled over the 10,860 profile- and spatially-steered
questions, as in \cref{tab:discovery-generator-evaluation-preview}, the three
models average 77.6\% with reasoning, against 55.0\% without it and 93.7\% for
the frontier models. On the model-feedback-steered questions they average
67.4\%, so these questions remain harder with reasoning enabled.

\begin{table}[H]
\caption{Accuracy (\%) of the open-weight models with and without reasoning on
all evaluation questions. Profile + spatial combines the 6,490 profile-steered and 4,370
spatially-steered questions, weighted by question count, as in
\cref{tab:discovery-generator-evaluation-preview}. Average is the mean of the
three models. One run per setting.}
\label{tab:open-weight-reasoning}
\centering\footnotesize
\setlength{\tabcolsep}{4.5pt}
\begin{tabular}{@{}llrrrr@{}}
\toprule
Model & Reasoning & Profile-steered & Spatially-steered & Profile + spatial & Model-feedback \\
\midrule
Chance & -- & 32.1 & 38.4 & 34.6 & 28.0 \\
\midrule
\qwentwentyseven{} & Off & 55.4 & 51.1 & 53.7 & 29.8 \\
 & On & 88.8 & 81.2 & 85.7 & 80.6 \\
\gemmathirtyone{} & Off & 61.0 & 52.5 & 57.6 & 30.7 \\
 & On & 80.1 & 69.3 & 75.8 & 63.3 \\
\gemmatwelve{} & Off & 56.9 & 49.1 & 53.8 & 31.7 \\
 & On & 75.3 & 65.6 & 71.4 & 58.2 \\
\midrule
Average & Off & 57.8 & 50.9 & 55.0 & 30.7 \\
 & On & 81.4 & 72.0 & 77.6 & 67.4 \\
\bottomrule
\end{tabular}
\end{table}

\clearpage
\section{Excluded-Profile Study with Repeated Training Runs}
\label[appendix]{app:lopo-seeds}

\paragraph{Experiment:}
Each cell of \cref{tab:sft-profile-holdout} is a single training run. To
measure how much one cell changes between runs, we repeat the study for
\gemmatwelve{} with three training seeds for each of the nine excluded profiles
(27 runs). The first seed is the run reported in
\cref{tab:sft-profile-holdout}. The data, the recipe with sixteen-step gradient
accumulation, and the evaluation are the same for every run; only the seed
changes. We call a run \emph{failed} when its training loss rises during
training and does not recover. After the 27 runs, we trained three more seeds
for the two profiles that had a failed run. We report these separately and do
not include them in the averages.

\paragraph{Results:}
In seven of the nine profiles all three runs improve over the base model, and
the three runs differ by at most 3.3 pp (\cref{tab:lopo-seeds}). In the other
two profiles one run failed: measurement (36.9\%, against 68.2\% for the base
model) and topology (59.2\% against 63.2\%). Over all 27 runs, 24 are above the
base model and the average gain is \increase{5.6} pp. Measurement is the only
profile with a negative average; its first run is also below the base model.
The three additional seeds all improved: 74.7\% and 75.3\% for measurement, and
72.0\% for topology. For this model the gain is therefore stable in seven
profiles, and on measurement it depends on whether training succeeds, as in the
eight-step runs of \cref{tab:sft-run-ledger}.

\begin{table}[H]
\caption{Accuracy (\%) of \gemmatwelve{} on each excluded profile for three
training seeds. Mean and $\Delta$ are over the three runs, with none removed.
$^\dagger$ marks a failed run.}
\label{tab:lopo-seeds}
\centering\footnotesize
\begin{tabular}{@{}lrrrrrr@{}}
\toprule
Excluded profile & Base & Run 1 & Run 2 & Run 3 & Mean & $\Delta$ \\
\midrule
Correspondence & 51.6 & 60.3 & 60.6 & 62.9 & 61.3 & \increase{9.7} \\
Measurement & 68.2 & 66.7 & 36.9$^\dagger$ & 75.9 & 59.8 & \decrease{8.4} \\
Prior conflict & 77.9 & 84.3 & 84.5 & 83.1 & 84.0 & \increase{6.1} \\
Declared transform & 51.8 & 54.9 & 54.9 & 55.4 & 55.1 & \increase{3.3} \\
Search & 60.5 & 69.3 & 72.6 & 72.4 & 71.4 & \increase{10.9} \\
Global structure & 64.5 & 68.6 & 68.8 & 68.6 & 68.6 & \increase{4.1} \\
State tracking & 36.2 & 45.5 & 43.6 & 42.3 & 43.8 & \increase{7.6} \\
Topology & 63.2 & 74.8 & 59.2$^\dagger$ & 73.1 & 69.0 & \increase{5.9} \\
Tracing & 56.3 & 67.0 & 68.3 & 67.7 & 67.7 & \increase{11.4} \\
\midrule
Average & 58.9 & 65.7 & 61.1 & 66.8 & 64.5 & \increase{5.6} \\
\bottomrule
\end{tabular}
\end{table}

\end{document}